\documentclass[10pt,twocolumn,letterpaper]{article}

\usepackage[pagenumbers]{cvpr}
\usepackage{multirow}
\usepackage{graphicx}

\newcommand{\new}[1]{#1}
\newcommand{\newb}[1]{{\color{blue}#1}}

\definecolor{cvprblue}{rgb}{0.21,0.49,0.74}
\usepackage[pagebackref,breaklinks,colorlinks,allcolors=cvprblue]{hyperref}

\def\confName{CVPR}
\def\confYear{2027}

\usepackage{xspace}
\usepackage{booktabs,multirow,tabularx,colortbl}
\usepackage{algorithm}
\usepackage{algpseudocode}
\usepackage{graphicx,xcolor,tikz}
\usepackage{multirow}
\usepackage{graphicx}
\usepackage{booktabs}
\usepackage{xcolor}
\usepackage{makecell}
\usepackage{adjustbox}
\usepackage{tabularx}
\usepackage{array}
\usepackage[table,xcdraw]{xcolor}

\definecolor{bestpurple}{HTML}{7040A0}
\definecolor{secondgreen}{HTML}{22834A}

\newcommand{\method}{\textsc{Splagent}\xspace}
\title{\method: 3DGS-Guided Agentic Discovery and Reconstruction of Compositional Indoor Scenes}

\author{
Xuqian Ren$^{1}$ \quad
Hao Li$^{2,3}$ \quad
Yalun Dai$^{2,3}$ \quad
Fangzhou Hong$^{2,3}$ \quad
Zhaoxi Chen$^{2,3}$ \\
Kim-Hui Yap$^{2}$ \quad
Juho Kannala$^{4,5}$ \quad
Minye Wu$^{6}$ \quad
Ziwei Liu$^{2,3}$ \\[2mm]
$^{1}$Tampere University \quad
$^{2}$Nanyang Technological University \quad
$^{3}$Ropedia \\
$^{4}$University of Oulu \quad
$^{5}$Aalto University \quad
$^{6}$University of Derby
}
\begin{document}
\newb{\twocolumn[{%
  \renewcommand\twocolumn[1][]{#1}%
  \maketitle
  \vspace{-21pt}
  \centerline{\small \url{https://xuqianren.github.io/Splagent/}}
  \vspace{10pt}
  \begin{center}
    \includegraphics[width=\textwidth]{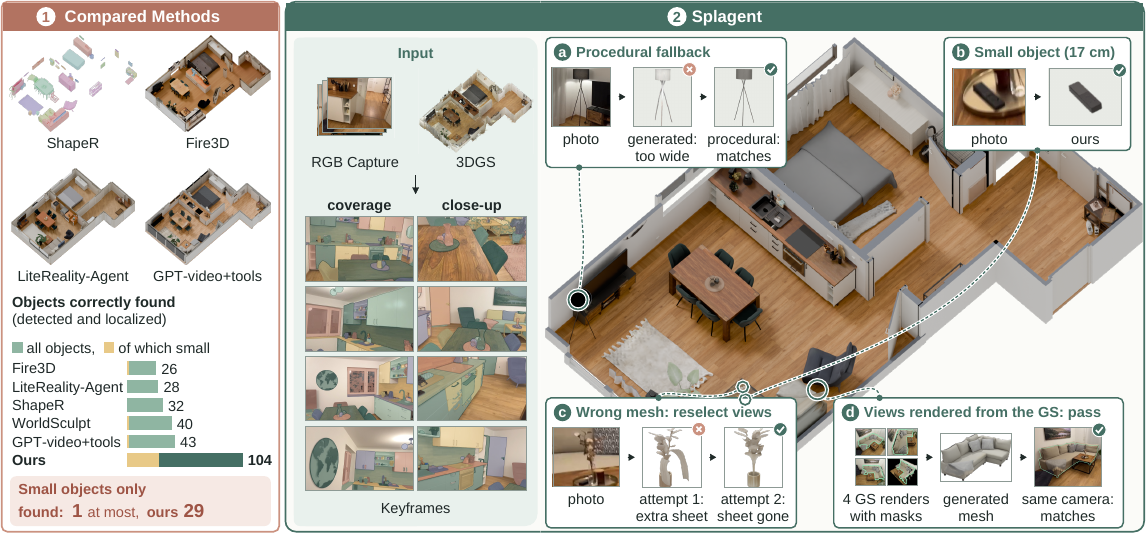}
    \captionof{figure}{%
      \textbf{\method} uses a shared 3DGS scene to connect object discovery, measurement, and reconstruction. Left: reconstructed scenes and counts of reference objects found on the scene; yellow denotes small objects with a longest side below 20\,cm. GPT-video+tools is the autonomous baseline defined in Table~\ref{tab:prompt-comparison}. Right: examples of procedural fallback, small-object reconstruction, view reselection after a mesh error, and generation from object-centric Gaussian renderings.
    }
    \label{fig:teaser}
  \end{center}
  \vspace{0.5em}
}]}

\begin{abstract}
Object-level reconstruction allows individual objects in an indoor scene to be edited and manipulated independently. Yet existing methods often miss objects that are visible in the input images, particularly small objects that appear in only a few views. We present \method{}, an agentic framework that uses a shared 3D Gaussian Splatting (3DGS) scene to reconstruct indoor environments as collections of compositional assets. Its vision-language agents search calibrated images for objects, using full-resolution close-ups to help identify small instances. They use the scene geometry to associate detections across views and reconcile them with a scene-level layout inventory. The resulting inventory links each object to its supporting observations and a measured 3D bounding box, guiding procedural construction and mesh generation. When a generated asset fails verification against the source observations, the framework can revisit the same Gaussian scene to adjust its placement, remeasure its box, or render alternative views for regeneration. On ScanNet++ and our captured indoor scenes, \method{} outperforms the evaluated multi-view baselines in both overall and small-object recovery. The full pipeline also produces more accurate reconstruction geometry. In transfer experiments, replacing native proposals with the measured inventory improves foreground reconstruction for some backends.
\end{abstract}
\section{Introduction}
\label{sec:introduction}

Object-level indoor scene reconstruction aims to identify the objects in a real environment and recover their geometry and spatial arrangement. Representing them as separate, editable assets supports scene editing and embodied interaction. If a small object is omitted or merged with its support, the reconstructed scene loses a distinct item that a user may want to move or a robot may need to grasp.

Building a scene-wide object inventory involves reconciling partial observations across views. A small object that is readily recognizable in a close-up may be overlooked or grouped with the surface it rests on in a wider view. When nearby objects look alike, it can also be difficult to tell whether different frames show the same instance or distinct ones. Even with correct associations, parts of an object may remain occluded across the available views, leaving its metric size and position uncertain.

Multi-view discovery methods identify object instances by associating observations across frames using appearance, geometry, or mask agreement~\cite{dong2026replicateanyscene,gu2024conceptgraphs,yan2024maskclustering}. The resulting masks or boxes can guide CAD retrieval and alignment~\cite{avetisyan2019scan2cad,kuo2020mask2cad,huang2025litereality} or mesh generation from images or 3D observations~\cite{chen2026sam,shi2026scenemaker,niu2026worldsculpt,xia2026fire3d,zadaianchuk2026recgen}. Recent agentic systems also edit scene programs initialized from scan detections~\cite{huang2026literealityagent} or refine multi-view instance graphs to guide asset placement~\cite{qin2026lucida}. Once objects have been proposed, reconstruction often focuses on their shape and placement, with less attention to which instances may still be missing. Small objects, in particular, may be overlooked or merged with their support across views. In backends that generate one mesh per proposal~\cite{siddiqui2026shaperrobustconditional3d}, such objects are missing from the reconstructed scene altogether.

To reduce such omissions, we introduce \method{}, an agentic framework for reconstructing indoor scenes as collections of editable 3D assets. Its vision-language model (VLM) agents use a shared 3D Gaussian Splatting (3DGS) scene~\cite{kerbl20233d} to build and audit an object inventory. This representation supports both geometric queries and object-centric rendering in a common coordinate frame. Each entry in the resulting inventory links an object to its supporting observations and a metric 3D bounding box. The inventory guides asset construction in our pipeline and can also replace the native proposals used by other reconstruction backends.

To build its object inventory, \method{} combines scene-level analysis of room structure and large furniture with an independent search across the source images. The image search aims for broad coverage and includes a dedicated pass over full-resolution close-ups to help detect small objects. Prompted VLM agents use appearance and 3D position to associate detections across views. During the audit, they reconcile the resulting instances with the scene-level inventory by merging duplicate entries, separating objects that were grouped together, and correcting labels. The workflow then uses the Gaussian scene to measure a 3D bounding box for each retained object. It assembles objects with regular geometry from measured primitives and uses image-conditioned mesh generation for more complex shapes. The agents check each generated asset against the source observations. If they find a mismatch, the workflow can revisit the Gaussian scene to adjust the asset’s placement, remeasure its box, or select new views for regeneration.

Our contributions are as follows.

\begin{itemize}
    \item We present \method{}, an agentic framework for reconstructing indoor scenes as collections of editable 3D assets. Its agents and geometric tools share a single 3DGS scene, which is used to associate observations across views, measure objects in a common coordinate frame, and render object-centric views for mesh generation and verification.

    \item To improve object coverage before construction, we reconcile a scene-level layout inventory with instances found through an independent image search. This search includes a dedicated pass over full-resolution close-ups to help identify small objects. In our transfer experiments, replacing native proposals with the resulting measured inventory improves foreground reconstruction for some of the evaluated backends.

    \item On ScanNet++~\cite{yeshwanth2023scannet++} and our captured indoor scenes, \method{} outperforms the evaluated multi-view baselines in object recovery, both overall and for small objects. The full pipeline also produces more accurate foreground reconstructions on ScanNet++.
\end{itemize}
\begin{figure*}
    \centering
    \includegraphics[width=\linewidth]{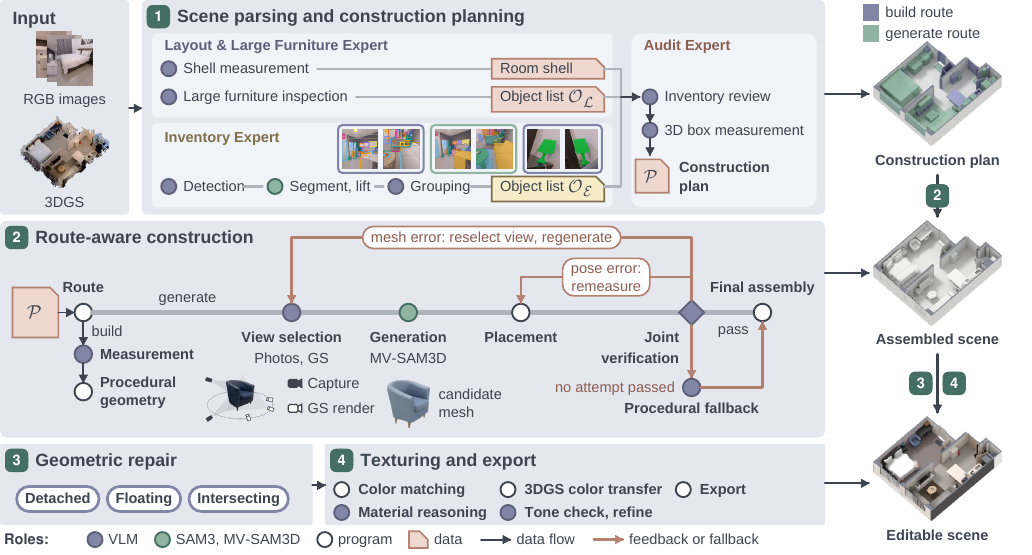}
    \caption{\textbf{Overview of \method.} Calibrated images and a 3DGS reconstruction provide a shared scene reference. \textbf{(1)} Layout analysis and image-based discovery produce complementary inventories; cross-view association and auditing consolidate them into measured object instances. \textbf{(2)} The construction plan assigns procedural or generative routes. The Gaussian scene supports measurement, object-centric view rendering, placement, and verification; feedback can trigger pose correction, box remeasurement, or view reselection. Eligible objects can use procedural fallback. \textbf{(3)} Bounded geometric repairs address detached components, support gaps, and confirmed intersections. \textbf{(4)} Appearance is assigned, and the scene is exported as separate, editable assets.}

\label{fig:pipeline}
\end{figure*}

\section{Related Work}
\label{sec:related_work}

\paragraph{Holistic indoor scene reconstruction.}
Indoor scenes can be represented through TSDF fusion~\cite{curless1996volumetric,newcombe2011kinectfusion,dai2017bundlefusion}, neural radiance fields~\cite{mildenhall2021nerf}, implicit surfaces~\cite{wang2021neus,yu2022monosdf,guo2022neural,wang2022neuris,wang2022go}, 3DGS and its geometric variants~\cite{kerbl20233d,huang20242d,chen2024pgsr,yu2024gaussian,turkulainen2025dn,ren2025ags}, and feed-forward reconstruction models~\cite{wang2024dust3r,wang2025vggt}. These representations provide scene-level geometry or appearance, but do not by themselves provide a collection of complete, separately editable object meshes. Instance-level decompositions~\cite{wu2022object,wu2023objectsdf++,ye2024gaussian} support object separation, while completion of unobserved geometry remains a further task.

\paragraph{Compositional indoor scene reconstruction.}
Compositional methods recover a scene as separate object assets. CAD retrieval-and-alignment methods~\cite{avetisyan2019scan2cad,kuo2020mask2cad,gao2024diffcad,huang2025litereality,yu2025metascenes} and real-to-sim pipelines~\cite{dai2024acdc,chen2024urdformer,ni2024phyrecon,xia2025drawer} use structured assets and geometric constraints to recover scene composition. Retrieval quality depends on the available asset collection. Generation-based approaches instead reconstruct objects from multi-view images or videos~\cite{xia2026fire3d,li2026mv,niu2026worldsculpt,xia2026holoscene,siddiqui2026shaperrobustconditional3d}, or from a single image~\cite{chen2026sam,shi2026scenemaker,meng2026scenegen,huang2025midi,zadaianchuk2026recgen,yao2025cast}. Their outputs depend on the instances supplied for reconstruction and the observations available for each instance. \method{} addresses this interface by constructing a measured inventory from image observations and a shared 3DGS reference before asset construction.

\paragraph{Object discovery.}
Open-vocabulary 3D instance segmentation methods combine multi-view observations with scene geometry to identify individual objects~\cite{nguyen2024open3dis,yan2024maskclustering,chen2024bridging,chen2024sam,chen2025point}. ConceptGraphs organizes objects into scene graphs~\cite{gu2024conceptgraphs}, while LangSplat and OpenGaussian support language queries over Gaussian scenes~\cite{qin2024langsplat,wu2024opengaussian}. ReplicateAnyScene uses a VLM to identify object categories, tracks segmented objects across views, and consolidates instances in 3D~\cite{dong2026replicateanyscene}. \method{} includes a dedicated search for small objects in close-up views and lifts image detections into the Gaussian scene for cross-view association. An audit reconciles these instances with the layout inventory and measures a 3D box for each object to be reconstructed.

\paragraph{Agentic modeling and verification.}
Language agents can write procedural modeling code~\cite{sun20253d,hu2024scenecraft} and refine 3D content using rendered feedback~\cite{huang2024blenderalchemy}. For indoor scene reconstruction, LiteReality-Agent uses RoomPlan layouts and object detections to guide iterative edits to scene code~\cite{huang2026literealityagent}. Lucida associates instances across views, prepares images of each object for generation, and uses a trained VLM policy to place the resulting assets~\cite{qin2026lucida}. In \method{}, prompted VLMs use calibrated images and an aligned Gaussian scene to recover the room layout and build a measured object inventory. During construction, the system revisits the Gaussian scene to check an asset's placement, remeasure its box, or select new views for mesh generation.

\section{Method}

Given calibrated RGB observations $\mathcal{I}=\{(I_i,K_i,T_i)\}_{i=1}^{N}$ and an aligned 3DGS reconstruction $\mathcal{G}$, we recover a scene of separate, editable object assets. Here, $K_i$ and $T_i$ denote camera intrinsics and pose. The Gaussian scene is used throughout the pipeline as a common reference for associating observations, measuring objects, preparing views, and checking reconstruction outputs. The pipeline has four stages (\cref{fig:pipeline}): scene parsing and planning (\cref{sec:parsing}), route-aware construction (\cref{sec:construct}), geometric repair (\cref{sec:physics}), and texturing and export (\cref{sec:delivery}). Within a fixed workflow, prompted VLMs select observations, call tools for geometric measurement, rendering, and alignment, and evaluate candidate reconstructions. Each object is assembled from parametric primitives or reconstructed using an image-conditioned mesh generator.

\subsection{Scene Parsing and Construction Planning}
\label{sec:parsing}
Scene parsing converts image observations and scene geometry into a measured object inventory. The Layout \& Large Furniture Expert $\mathcal{L}$ returns the room shell and an inventory $\mathcal{O}_{\mathcal{L}}$ of large furniture. Independently, the Inventory Expert $\mathcal{E}$ detects objects across views and consolidates them into an inventory $\mathcal{O}_{\mathcal{E}}$ using image evidence and positions lifted into $\mathcal{G}$. The Audit Expert $\mathcal{R}$ reconciles the inventories and completes the required 3D box measurements. Each expert is a prompted VLM with a fixed tool set, rather than a separately trained model.
The final inventory $\mathcal{O}$ defines a construction plan $\mathcal{P}=\{P_o\}_{o\in\mathcal{O}}$. Each entry $P_o$ contains an instance identifier, image--mask observations, a 3D box $B_o$, and a route $r_o\in\{\mathrm{build},\mathrm{generate}\}$. The build route assembles parametric solids; the generate route uses an image-conditioned mesh generator. Generate-route entries additionally record whether the object is rigid or soft and what supports it.

\paragraph{Layout \& Large Furniture Expert.}
Large furniture and structural surfaces are often only partially visible in individual images. The expert $\mathcal{L}$ therefore combines calibrated source images with the 3DGS scene $\mathcal{G}$. It measures planes along the room axes to reconstruct the floor, ceiling, walls, and openings, and infers hidden surface placement where supported by the visible structure. It then inspects program-selected top-down views and source frames to identify large furniture, whose boxes are measured later by the audit. Each object receives a construction route: simple, regular geometry is assigned to procedural construction, and complex or irregular geometry to mesh generation. The output is the room shell and $\mathcal{O}_{\mathcal{L}}$, containing object instances and routes.

\paragraph{Inventory Expert.}
The expert $\mathcal{E}$ operates independently of $\mathcal{L}$ in four steps. (1)~\emph{Keyframe selection.} Frames are selected to cover surfaces not observed in earlier keyframes or to provide closer observations. A coverage keyframe is retained when at least half of its image depicts newly covered surface, assessed using the reconstructed scene. (2)~\emph{Detection.} A VLM predicts category names and 2D boxes in the selected frames. A separate pass over full-resolution close-ups searches for small objects. (3)~\emph{Segmentation and lifting.} SAM3~\cite{carion2026sam} segments the detections, excluding thin cables and structural elements. For each mask, Gaussian centres projecting inside the mask are selected, and occluded centres are removed using a depth test based on Gaussian radii. The retained centres provide spatial samples for associating the observation with the scene. (4)~\emph{Cross-view grouping.} The expert combines image evidence with these lifted 3D positions to associate observations of the same physical object. Grouping assigns existing observations to objects: it may discard a detection as a false positive, or replace a mask that covers several objects with separate detections. It does not measure boxes. The consolidated entries form $\mathcal{O}_{\mathcal{E}}$.

\paragraph{Audit Expert.}
The Audit Expert $\mathcal{R}$ combines the layout inventory $\mathcal{O}_{\mathcal{L}}$ and the image-based inventory $\mathcal{O}_{\mathcal{E}}$ into a single scene-wide inventory. To review the entries, it examines frames showing the scene layout and a gallery of views and masks for each listed object. When needed, it can inspect additional frames and query the Gaussian scene $\mathcal{G}$ for the 3D locations of image regions.
For each entry, the expert decides whether to keep, rename, merge, remove, or split it. Merging pools the observations of the same physical object. When observations of different objects have been grouped together, the audit splits the entry by assigning each observation to its corresponding object. The expert can also add an object missed by both inventories. It identifies the object in a source frame, then segments it and lifts the detection into 3D as in the discovery stage.
The audit produces the 3D boxes for construction using $\mathcal{G}$ and the calibrated images $\mathcal{I}$. For objects that will be generated from photographs, the expert identifies extremal points in at least two frames and uses their 3D positions to measure each box. For structural parts modeled during the audit, it uses planes fitted to the Gaussian geometry and 3D points triangulated from marked image locations across views. For each object assigned to mesh generation, the expert also records its body type $b_o$ and support annotation $s_o$ and seeks additional whole-object masks when needed. The resulting measured inventory $\mathcal{O}$ guides asset construction.

\subsection{Route-aware Construction}
\label{sec:construct}

We construct each object according to the route recorded in its inventory entry, using the measured box and associated observations as references.

\subsubsection{Procedural Construction}

Build-route objects are assembled from parametric primitives and templates. A VLM determines the part decomposition and measures the required parameters using 3DGS scene points, supporting planes, and calibrated image correspondences. Image overlays support inspection and refinement of the proposed geometry. A program then constructs the object directly in scene coordinates. Repeated instances may share geometry with separate poses.

\subsubsection{Generative Construction}
For generative construction, we use four modules: view selection and generation, placement, joint verification, and correction and fallback. The first two generate a candidate mesh from selected image--mask pairs and place it in scene coordinates. The latter two check its shape and placement against the observations and correct errors when needed. If generation fails, rigid objects that can be represented by a few parametric solids are eligible for procedural fallback. We describe each module below.

\paragraph{View selection and generation.}
Candidate inputs include source images and 3DGS renderings around $B_o$, each paired with a segmentation mask. A VLM screens the candidates for target visibility and mask quality, then ranks them by object coverage, sharpness, and viewing-direction diversity. A program assembles the selected image--mask pairs $\mathcal{U}_o$, prioritizing views that show the complete object in the initial attempt. Additional 3DGS views can be rendered for subsequent attempts, which increasingly favor Gaussian renderings. For beds, sofas, and armchairs, an image-editing model (\texttt{gpt-image-2}) removes objects resting on them and completes the occluded regions. These edited images are used only as generation inputs; placement and verification retain the original observations. MV-SAM3D~\cite{li2026mv} generates a candidate mesh $\mathcal{M}_o$ from $\mathcal{U}_o$.

\paragraph{Placement.}
The measured box $B_o$ initializes object placement. For rigid objects with sufficient lifted 3DGS points, registration evaluates several yaw hypotheses and searches translation, uniform scale, and a small rotation about the vertical axis to minimize point-to-mesh surface distance. Otherwise, translation and scale are fitted to multi-view masks, testing the measured box orientation and its opposite. A VLM selects among the rendered placements by comparison with the source images.

\paragraph{Joint verification.}
A VLM checks the candidate's shape and placement using isolated mesh views, matched-camera renders compared with source images, and depth or silhouette overlays on the object masks. Clean 3DGS renderings provide additional references when photographs are insufficient. Where applicable, a size check compares horizontal mesh dimensions with $B_o$, and a cavity check examines whether container openings and interior depth agree with the observations. A candidate passes only if it satisfies the visual review and all applicable checks. If no candidate passes within the permitted attempts, the best available attempt is retained and flagged.

\begin{table*}[t]
\centering
\color{black}
\caption{Object recovery on ScanNet++ and KReal, and scene reconstruction on ScanNet++, compared with multi-view baselines. Detection is evaluated from boxes fitted to final reconstructed object meshes. All-object and small-object F1 are class-agnostic, computed at IoU 0.25 and averaged over scenes; small objects have a longest side below 0.2\,m. Results average 20 ScanNet++ and 15 KReal scenes. Reconstruction is evaluated for the full scene and for foreground surfaces with room structure removed. Best and second-best values are highlighted with \colorbox[HTML]{A9A6D2}{\strut deep purple} and \colorbox[HTML]{E1E2EA}{\strut light purple} cell backgrounds, respectively.}
\label{scene_reconstruction_tab}
\setlength{\tabcolsep}{4pt}
\renewcommand{\arraystretch}{1.15}
\resizebox{\textwidth}{!}{%
\begin{tabular}{*{15}{>{\color{black}}c}}
\toprule
\multirow{4}{*}{Methods}
& \multicolumn{11}{c}{ScanNet++}
& \multicolumn{3}{c}{KReal} \\
\cmidrule(lr){2-12}\cmidrule(lr){13-15}
& \multicolumn{3}{c}{Object recovery}
& \multicolumn{8}{c}{3D Reconstruction}
& \multicolumn{3}{c}{Object recovery} \\
\cmidrule(lr){2-4}\cmidrule(lr){5-12}\cmidrule(lr){13-15}
& \multicolumn{3}{c}{}
& \multicolumn{4}{c}{Full scene}
& \multicolumn{4}{c}{Foreground only}
& \multicolumn{3}{c}{} \\
\cmidrule(lr){5-8}\cmidrule(lr){9-12}
& All F1 (\%)$\uparrow$ & Small F1 (\%)$\uparrow$ & 3D IoU (\%)$\uparrow$
& Acc (m)$\downarrow$ & Comp (m)$\downarrow$ & CD (m)$\downarrow$ & F@5cm$\uparrow$
& Acc (m)$\downarrow$ & Comp (m)$\downarrow$ & CD (m)$\downarrow$ & F@5cm$\uparrow$
& All F1 (\%)$\uparrow$ & Small F1 (\%)$\uparrow$ & 3D IoU (\%)$\uparrow$ \\
\midrule
Fire3D~\cite{xia2026fire3d}
& 30.81 & 1.89 & 29.11 & 0.132 & 0.063 & \cellcolor[HTML]{E1E2EA}0.097 & 47.01 & 0.343 & \cellcolor[HTML]{A9A6D2}\textbf{0.049} & \cellcolor[HTML]{E1E2EA}0.196 & 32.04 & \cellcolor[HTML]{E1E2EA}43.74 & 2.60 & 35.52 \\
WorldSculpt~\cite{niu2026worldsculpt}
& \cellcolor[HTML]{E1E2EA}36.99 & \cellcolor[HTML]{E1E2EA}12.96 & 25.87 & 0.151 & 0.368 & 0.259 & 31.07 & 0.268 & 0.144 & 0.206 & 45.06 & 33.83 & \cellcolor[HTML]{E1E2EA}8.74 & 18.17 \\
ShapeR~\cite{siddiqui2026shaperrobustconditional3d}
& 33.80 & 0.09 & \cellcolor[HTML]{E1E2EA}42.73 & \cellcolor[HTML]{A9A6D2}\textbf{0.059} & 0.622 & 0.340 & 31.09 & \cellcolor[HTML]{E1E2EA}0.094 & 0.307 & 0.201 & \cellcolor[HTML]{E1E2EA}57.02 & 40.94 & 1.94 & \cellcolor[HTML]{E1E2EA}40.25 \\
LiteReality~\cite{huang2025litereality}
& 32.34 & 0.00 & 36.02 & 0.305 & 0.263 & 0.284 & 31.83 & 0.585 & 0.215 & 0.400 & 16.19 & 31.58 & 1.56 & 32.88 \\
LiteReality-Agent~\cite{huang2026literealityagent}
& 29.42 & 1.40 & 40.83 & 0.175 & \cellcolor[HTML]{E1E2EA}0.052 & 0.114 & \cellcolor[HTML]{E1E2EA}48.05 & 0.447 & \cellcolor[HTML]{E1E2EA}0.071 & 0.259 & 24.48 & 28.97 & 0.97 & 39.78 \\
\textbf{Ours}
& \cellcolor[HTML]{A9A6D2}\textbf{59.35} & \cellcolor[HTML]{A9A6D2}\textbf{34.68} & \cellcolor[HTML]{A9A6D2}\textbf{56.61} & \cellcolor[HTML]{E1E2EA}0.096 & \cellcolor[HTML]{A9A6D2}\textbf{0.016} & \cellcolor[HTML]{A9A6D2}\textbf{0.056} & \cellcolor[HTML]{A9A6D2}\textbf{64.73} & \cellcolor[HTML]{A9A6D2}\textbf{0.079} & 0.092 & \cellcolor[HTML]{A9A6D2}\textbf{0.086} & \cellcolor[HTML]{A9A6D2}\textbf{71.88} & \cellcolor[HTML]{A9A6D2}\textbf{49.77} & \cellcolor[HTML]{A9A6D2}\textbf{16.48} & \cellcolor[HTML]{A9A6D2}\textbf{62.11} \\
\bottomrule
\end{tabular}%
}
\end{table*}

\begin{figure*}[t]
  \centering
  \graphicspath{{figures/main_mesh/}{./}}
  \definecolor{CmpSage}{HTML}{8FB5A2}
  \definecolor{CmpLavender}{HTML}{8185A6}
  \setlength{\tabcolsep}{0pt}
  \ifdefined\cmpPanelWidth\else\newlength{\cmpPanelWidth}\fi
  \ifdefined\cmpGroupWidth\else\newlength{\cmpGroupWidth}\fi
  \setlength{\cmpPanelWidth}{\dimexpr(\linewidth-12pt)/7\relax}
  \setlength{\cmpGroupWidth}{\dimexpr3\cmpPanelWidth+4pt\relax}
  \newcommand{\comparisontitle}[2]{%
    \begin{tikzpicture}[baseline=(title.base)]
      \node[fill=#1, rounded corners=4pt,
        inner xsep=0pt, inner ysep=3pt, outer sep=0pt,
        text width=\cmpGroupWidth, align=center,
        font=\footnotesize\bfseries] (title) {\strut #2};
    \end{tikzpicture}%
  }
  \newcommand{\comparisonpanel}[1]{%
    \includegraphics[width=\cmpPanelWidth]{#1}%
  }
  \newcommand{\croppedcomparisonpanel}[2][0pt]{%
    \begin{tikzpicture}
      \path[use as bounding box]
        (0,0) rectangle (\cmpPanelWidth,0.75\cmpPanelWidth);
      \begin{pgfinterruptboundingbox}
        \clip (0,0) rectangle (\cmpPanelWidth,0.75\cmpPanelWidth);
        \node[anchor=north west, inner sep=0pt, outer sep=0pt]
          at (0,{\dimexpr0.75\cmpPanelWidth+#1\relax})
          {\includegraphics[width=\cmpPanelWidth]{#2}};
      \end{pgfinterruptboundingbox}
    \end{tikzpicture}%
  }
  \newcommand{\scanpanel}[1]{%
    \comparisonpanel{2a1b555966_view_02_frame_000000001770/#1}%
  }
  \newcommand{\classroompanel}[1]{%
    \comparisonpanel{08bbbdcc3d_view_07_frame_000000005720/#1}%
  }
  \newcommand{\kosmopanel}[1]{%
    \croppedcomparisonpanel{LH_B-21-08_view_01_frame_000000/#1}%
  }
  \newcommand{\kosmotvpanel}[1]{%
    \croppedcomparisonpanel[0.2\cmpPanelWidth]{LH_17761_view_01_frame_000067/#1}%
  }
  \makebox[\linewidth][c]{%
    \scriptsize
    \renewcommand{\arraystretch}{0}
    \begin{tabular}{@{}c@{\hspace{2pt}}c@{\hspace{2pt}}c@{\hspace{2pt}}c@{\hspace{2pt}}c@{\hspace{2pt}}c@{\hspace{2pt}}c@{}}
      \scanpanel{01_Input_image.jpg} &
      \scanpanel{08_ShapeR.jpg} &
      \scanpanel{09_WorldSculpt.jpg} &
      \scanpanel{05_Fire3D.jpg} &
      \scanpanel{10_LiteReality.jpg} &
      \scanpanel{06_LiteReality-Agent.jpg} &
      \scanpanel{07_Ours.jpg} \\[2pt]
      \classroompanel{01_Input_image.jpg} &
      \classroompanel{08_ShapeR.jpg} &
      \classroompanel{09_WorldSculpt.jpg} &
      \classroompanel{05_Fire3D.jpg} &
      \classroompanel{10_LiteReality.jpg} &
      \classroompanel{06_LiteReality-Agent.jpg} &
      \classroompanel{07_Ours.jpg} \\[2pt]
      \kosmopanel{01_Input_image.jpg} &
      \kosmopanel{08_ShapeR.jpg} &
      \kosmopanel{09_WorldSculpt.jpg} &
      \kosmopanel{05_Fire3D.jpg} &
      \kosmopanel{10_LiteReality.jpg} &
      \kosmopanel{06_LiteReality-Agent.jpg} &
      \kosmopanel{07_Ours.jpg} \\[2pt]
      \kosmotvpanel{01_Input_image.jpg} &
      \kosmotvpanel{08_ShapeR.jpg} &
      \kosmotvpanel{09_WorldSculpt.jpg} &
      \kosmotvpanel{05_Fire3D.jpg} &
      \kosmotvpanel{10_LiteReality.jpg} &
      \kosmotvpanel{06_LiteReality-Agent.jpg} &
      \kosmotvpanel{07_Ours.jpg} \\[2pt]
      RGB Capture &
      ShapeR~\cite{siddiqui2026shaperrobustconditional3d} &
      WorldSculpt~\cite{niu2026worldsculpt} &
      Fire3D~\cite{xia2026fire3d} &
      LiteReality~\cite{huang2025litereality} &
      \makebox[\cmpPanelWidth][c]{LiteReality-Agent~\cite{huang2026literealityagent}} &
      \textbf{Ours}
    \end{tabular}%
  }
  \caption{Qualitative comparison on ScanNet++ (top two rows) and KReal (bottom two rows). Each row shows a captured view and the corresponding reconstructions. The examples illustrate differences in object recovery, geometry, and appearance. Methods differ in their material representations, so the images show the complete outputs rather than a geometry-only comparison.}
  \label{fig:scannetpp-2a1b555966-view02}
\end{figure*}

\paragraph{Correction and fallback.}
Verification feedback determines the next operation. Placement errors trigger bounded adjustments to position, orientation, and uniform scale; unresolved placement is flagged without regenerating the mesh. Incorrect boxes are remeasured before placing the same mesh again. Mesh errors trigger view reselection and regeneration within the attempt and budget limits. If generation fails, eligible objects are constructed procedurally and reviewed at their constructed pose, after which a candidate is selected from the generated and procedural attempts. The attempt limits and decision rules for view preparation, verification, inventory processing, and routing are provided in the supplementary material.

\subsection{Geometric Repair}
\label{sec:physics}
Geometric repair applies bounded adjustments to reattach detached components, place objects on their supports, and resolve confirmed intersections. This stage does not run a physics simulation. The repair rules and limits are provided in the supplementary material.

\subsection{Texturing and Export}
\label{sec:delivery}
With geometry fixed, we assign appearance using comparisons with 3DGS renderings from calibrated viewpoints after correcting global exposure and white balance. A VLM assigns material types and surface properties to object parts. Gaussian-scene colors are transferred to the meshes, with compensation for baked-in shading where this improves agreement with the observations. The scene is exported in metric coordinates as separate Blender and glTF assets. Additional appearance-processing details are provided in the supplementary material.

\section{Experiments}

\subsection{Experimental Setup}

\paragraph{Datasets.}
We evaluate object recovery on ScanNet++~\cite{yeshwanth2023scannet++} and KReal, and scene reconstruction on ScanNet++. For ScanNet++, we use 20 randomly selected scenes with posed iPhone RGB frames and the SceneSplat~\cite{li2025scenesplat} 3DGS reconstructions, with the dataset's camera intrinsics and poses; reference boxes are minimum-volume yaw-oriented boxes fitted to the instance-annotated laser-scan meshes. KReal contains 15 indoor scenes captured with a handheld Kosmo spatial camera, with posed RGB sequences, manually annotated 3D boxes, and a 3DGS reconstruction. We treat both sets of boxes as pseudo ground truth. \method{} runs the same pipeline on both datasets.

\paragraph{Implementation details.}
Agent roles use GPT-6 Astra and object detection uses Gemini~3 Flash; SAM3~\cite{carion2026sam}, MV-SAM3D~\cite{li2026mv}, and Blender provide segmentation, meshes, and scene construction. All methods receive the same source RGB images plus the inputs their pipelines require; the cost of constructing the 3DGS is not counted. Prompts, thresholds, and routing rules were developed on two KReal scenes outside the evaluation set; settings are in the supplement, and we will release the code. Budgets are not matched, so comparisons characterize output quality, not efficiency.

\paragraph{Metrics.}
We fit a yaw-oriented box to each predicted object mesh and exclude room structure from both predictions and references. We report class-agnostic F1 for all objects and for small objects, defined by a longest side below 0.2\,m. F1 is computed at an IoU threshold of 0.25 within each scene and averaged across scenes. We also report 3D IoU, averaged across scenes.
For reconstruction, we sample 200k points from each predicted and reference mesh and report accuracy (Acc), completeness (Comp), Chamfer distance (CD), and F-score at 5\,cm for the full scene and for foreground only. These metrics measure agreement with the scanned surfaces; since the scans are incomplete, they do not verify completed, unobserved geometry.

\paragraph{Baselines.}
We compare with multi-view methods that reconstruct scenes as individual object assets: Fire3D~\cite{xia2026fire3d}, WorldSculpt~\cite{niu2026worldsculpt}, ShapeR~\cite{siddiqui2026shaperrobustconditional3d}, LiteReality~\cite{huang2025litereality}, and LiteReality-Agent~\cite{huang2026literealityagent}. Foreground metrics are reported alongside full-scene metrics because ShapeR and WorldSculpt omit room structure.

\begin{figure}[t]
\centering
\includegraphics[width=\columnwidth]{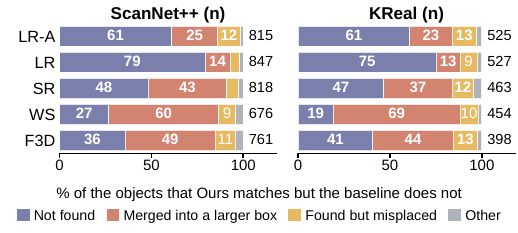}
\caption{\textbf{Errors on objects recovered only by \method{}.} Failure types of each baseline (LR: LiteReality; LR-A: LiteReality-Agent; SR: ShapeR; WS: WorldSculpt; F3D: Fire3D) on reference objects matched by \method{} but not by the baseline: no corresponding box, merged into a larger box, found but misplaced, or other. Numbers beside bars give subset sizes; objects recovered only by a baseline are not included.}
\label{fig:attribution}
\end{figure}

\subsection{Scene Reconstruction Performance}

\method{} achieves the highest all-object and small-object F1 on both datasets, with the largest small-object gain on ScanNet++. On ScanNet++, it leads in full-scene and foreground Chamfer distance and F-score, as well as foreground accuracy (Table~\ref{scene_reconstruction_tab}).
For each baseline, Figure~\ref{fig:attribution} breaks down the errors on reference objects that \method{} recovers but the baseline misses. For ShapeR, LiteReality, and LiteReality-Agent, the most common error is a missing detection. For Fire3D and WorldSculpt, the most common error is merging multiple objects into a single instance. Figure~\ref{fig:scannetpp-2a1b555966-view02} shows the reconstructed scenes from the same viewpoints as the reference images. Visual differences reflect both the reconstructed geometry and the materials used by each method.

\subsection{Object Inventory Analysis}
\label{sec:inventory_analysis}

\begin{table}[t]
\centering
\caption{Transfer of our inventory to existing backends on 20 ScanNet++ scenes: foreground CD (m) and F@5cm (\%), own boxes $\rightarrow$ stated source. Rows A to C use ShapeR reconstructions: CI, the instances found with both ShapeR's own boxes and ours, with meshes generated from ShapeR's own boxes (A) or from ours (B); NI, the instances found only with our boxes, added in C. A to C contain only matched instances, so their CD is not comparable with the other rows.}
\label{tab:inventory_transfer}
\setlength{\tabcolsep}{4pt}
\renewcommand{\arraystretch}{1.1}
\resizebox{\columnwidth}{!}{%
\begin{tabular}{@{}lcc@{}}
\toprule
Backend & CD (m)$\downarrow$ & F@5cm (\%)$\uparrow$ \\
\midrule
Fire3D + our inventory  & 0.196 $\rightarrow$ 0.159 & 32.04 $\rightarrow$ 42.83 \\
WorldSculpt + our inventory & 0.206 $\rightarrow$ 0.225 & 45.06 $\rightarrow$ 41.20 \\
ShapeR + MaskClustering & 0.201 $\rightarrow$ 0.143 & 57.02 $\rightarrow$ 45.24 \\
ShapeR + our inventory  & 0.201 $\rightarrow$ 0.082 & 57.02 $\rightarrow$ 68.15 \\
\quad A: CI, own boxes & 0.280 & 51.62 \\
\quad B: CI, our boxes & 0.282 & 51.41 \\
\quad C: B + NI & 0.103 & 68.50 \\
\midrule
\textbf{Ours} & \textbf{0.086} & \textbf{71.88} \\
\bottomrule
\end{tabular}}
\end{table}

\begin{table}[t]
\centering
\caption{Inventory ablations on three ScanNet++ scenes. SAM3-T: our pipeline with SAM3 text-prompted detection (generic vocabulary).}
\label{tab:inventory_main}
\renewcommand{\arraystretch}{0.95}
\begin{adjustbox}{width=\columnwidth}
\begin{tabular}{@{}lcccc@{}}
\toprule
Variant
    & All F1 $\uparrow$
    & Small F1 $\uparrow$
    & Matched all / small $\uparrow$
    & 3D IoU $\uparrow$ \\
\midrule
Gemini+Boxer
    & 36.93 & 18.19 & 181 / 33 & 42.53 \\
MaskClustering
    & 32.66 & 11.73 & 191 / 14 & 17.53 \\
SAM3-T
    & 50.68 & 34.46 & 253 / 44 & 56.12 \\
\midrule
w/o close-up pass
    & 49.29 & 34.03 & 264 / 48 & 57.08 \\
w/o verification
    & 54.54 & 36.20 & 294 / 56 & 59.23 \\
Ours
    & \textbf{56.68} & \textbf{38.89} & \textbf{314 / 64} & \textbf{61.66} \\
\bottomrule
\end{tabular}
\end{adjustbox}
\end{table}

\paragraph{Transfer to other reconstruction backends.}
On ScanNet++, we replace each backend's native proposals with our measured inventory, keeping all other inputs fixed (Table~\ref{tab:inventory_transfer}). This lowers foreground Chamfer distance and raises foreground F-score for ShapeR and Fire3D. WorldSculpt recovers more instances (702 versus 641), but both metrics worsen, possibly because our masks and boxes differ from its native inputs.
For ShapeR, switching boxes has little effect on instances recovered by both inventories (rows A--B). Most of the foreground F-score gain comes from reconstructing instances missed by its native proposals (rows B--C).

\paragraph{Inventory construction and object recovery.}
Table~\ref{tab:inventory_main} reports object recovery on three ScanNet++ scenes, with one run per configuration. We compare our full pipeline with three alternatives: Gemini detections lifted by Boxer~\cite{detone2026boxer}, MaskClustering~\cite{yan2024maskclustering} on posed RGB-D frames, and a variant of our pipeline with vocabulary-prompted SAM3 detection (SAM3-T). Our full pipeline matches more reference objects than any of the three alternatives, both overall and in the small-object subset. Removing the close-up pass also reduces both match counts.

\subsection{Comparison with Autonomous Agents}
\label{sec:autonomous}
\begin{figure}[t]
  \centering
  \includegraphics[width=\linewidth]{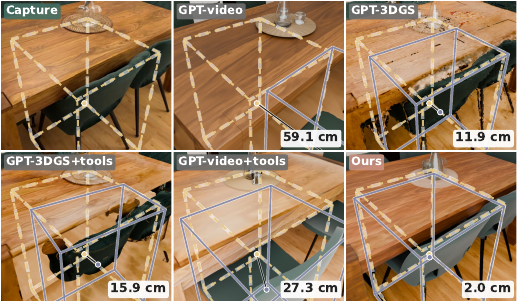}
  \caption{Object localization example on ScanNet++ scene \texttt{2a1b555966}. Each reconstruction is rendered from the capture camera with the reference box of the chair nearest the camera (dashed) and the reconstructed chair's box (solid); numbers are box-centre distances in cm after each method's registration to the ground-truth frame. It complements Table~\ref{tab:prompt-comparison}.}
  \label{fig:gpt_baselines}
\end{figure}

\paragraph{Autonomous GPT baselines.}
We compare the fixed \method{} workflow with GPT-6 Astra acting autonomously under four configurations: GPT-video (video and Blender); GPT-3DGS (additionally the Gaussian scene, calibrated cameras, and gsplat~\cite{ye2025gsplat}); GPT-3DGS+tools (also SAM3 and MV-SAM3D); and GPT-video+tools (these tools with video-only input).
On the three randomly selected ScanNet++ scenes, \method{} achieves higher object-recovery F1 and 3D IoU than these configurations (Table~\ref{tab:prompt-comparison}). GPT-3DGS and GPT-3DGS+tools use the same Gaussian scene and cameras but recover fewer objects. Each configuration is run once, and \method{} uses more computation, so the comparison does not isolate workflow structure from inference budget. Figure~\ref{fig:gpt_baselines} illustrates a localization difference.

\paragraph{Without the 3DGS input.}
Table~\ref{tab:prompt-comparison} evaluates 3DGS as a shared reference for measurement and reconstruction: replacing it with a point cloud fused from Pi3X~\cite{wang2026pi} depth predictions substantially lowers the final all-object F1. This comparison combines the effect of changing the geometry with that of removing novel-view rendering. Table~\ref{tab:view_ablation} isolates the latter: for the same first-attempt failures, with the inventory and regeneration seed fixed, adding 3DGS views to agent-selected captures modestly raises blinded acceptance under both judges.

\begin{table}[t]
    \centering
    \color{black}
    \caption{Autonomous GPT baselines and a 3DGS-replacement variant on three ScanNet++ scenes. Each configuration is run once; budgets are not matched.}
    \label{tab:prompt-comparison}
    \footnotesize
    \setlength{\tabcolsep}{5pt}
    \renewcommand{\arraystretch}{1.0}
    \begin{tabular}{@{}lccc@{}}
        \toprule
        Method & All F1 (\%)$\uparrow$ & Small F1 (\%)$\uparrow$ & 3D IoU (\%)$\uparrow$ \\
        \midrule
        GPT-video        & 7.34  & 0.00  & 33.47 \\
        GPT-3DGS         & 28.54 & 1.74  & 49.51 \\
        GPT-3DGS+tools   & 30.11 & 8.60  & 41.47 \\
        GPT-video+tools  & 20.11 & 0.00  & 47.14 \\
        Ours w/o 3DGS    & 25.56 & 10.47 & 48.82 \\
        \textbf{Ours}    & \textbf{56.68} & \textbf{38.89} & \textbf{61.66} \\
        \bottomrule
    \end{tabular}
\end{table}

\subsection{Revisiting the 3DGS in Generation}
\paragraph{Revisiting the 3DGS for mesh generation.}
After a failed attempt, the agent revisits the 3DGS scene to render closer views from new directions and select generation inputs from these renderings and captured images (Fig.~\ref{fig:gs_ablation_main}). We regenerate each rejected object under each input condition using the same new seed, then present the meshes to GPT and Claude Sonnet in randomized order for blinded shape review (Table~\ref{tab:view_ablation}). Both judges favor agent-selected captures and renderings over random selection and, by a modest margin, over regenerating from the original views. The judges see mesh shape only, whereas the online verifier also checks size and pose.

\begin{table}[t]
\centering
\caption{View-selection ablation on 100 ScanNet++ objects whose first generation was rejected. \emph{Pass} (\%): blinded acceptance by GPT-6 Astra (GPT) and Claude Sonnet~5.5 (Claude); rows below the rule are regenerated with a new seed; \emph{Rank}: mean rank under GPT-6 Astra. Cap: captured photos; GS: 3DGS renderings; agent, program, random: who selects the views. Best in bold, second-best underlined.}
\label{tab:view_ablation}
\small
\setlength{\tabcolsep}{5pt}
\renewcommand{\arraystretch}{0.95}
\begin{tabular}{@{}lccc@{}}
\toprule
Input views & GPT Pass$\uparrow$ & Claude Pass$\uparrow$ & Rank$\downarrow$ \\
\midrule
First attempt (rejected) & 50.0 & 50.0 & 3.97 \\
Cap + GS, agent (pipeline) & \underline{59.0} & \underline{63.0} & \underline{3.69} \\
\midrule
Rejected views & 48.0 & 55.0 & 3.88 \\
Cap, program & 48.0 & 53.0 & 4.02 \\
Cap, agent & 54.0 & 53.0 & 3.75 \\
Cap + GS, random & 29.0 & 29.0 & 5.35 \\
Cap + GS, agent & \textbf{60.0} & \textbf{64.0} & \textbf{3.30} \\
\bottomrule
\end{tabular}
\end{table}

\definecolor{TowelCaptureTag}{HTML}{456F64}
\definecolor{TowelGSTag}{HTML}{CB9280}

\ifdefined\towelw\else\newlength{\towelw}\fi
\ifdefined\towellabelw\else\newlength{\towellabelw}\fi
\ifdefined\towellabelsep\else\newlength{\towellabelsep}\fi
\ifdefined\towelsep\else\newlength{\towelsep}\fi
\ifdefined\towelgroupsep\else\newlength{\towelgroupsep}\fi

\providecommand{\towelimg}[2][]{%
  \includegraphics[width=\towelw,#1]{#2}%
}

\providecommand{\toweltagfont}{\sffamily\bfseries\fontsize{5}{6}\selectfont}

\providecommand{\toweltag}[3]{%
  \begin{tikzpicture}[baseline=(img.south)]
    \node[inner sep=0pt,outer sep=0pt,anchor=south west]
      (img) at (0,0) {#3};
    \node[
      anchor=north west,
      fill=#1,fill opacity=0.88,
      text=white,text opacity=1,
      rounded corners=0.9pt,
      inner xsep=1.6pt,inner ysep=1.1pt,
      font=\toweltagfont
    ] at ([xshift=1.5pt,yshift=-1.5pt]img.north west) {#2};
  \end{tikzpicture}%
}

\providecommand{\towelcapture}[1]{%
  \toweltag{TowelCaptureTag}{capture}{#1}%
}
\providecommand{\towelgs}[1]{%
  \toweltag{TowelGSTag}{gs}{#1}%
}

\providecommand{\towellabelstyle}{\sffamily\mdseries\scriptsize}
\providecommand{\towelrowlabel}[1]{%
  \makebox[\towellabelw][c]{%
    \rotatebox{90}{%
      \makebox[\towelw][c]{{\towellabelstyle #1}}%
    }%
  }%
}

\begin{figure}[t]
  \centering
  \setlength{\tabcolsep}{0pt}
  \renewcommand{\arraystretch}{0}

  \setlength{\towellabelw}{6pt}
  \setlength{\towellabelsep}{1.5pt}
  \setlength{\towelsep}{1.5pt}
  \setlength{\towelgroupsep}{5pt}
  \setlength{\towelw}{\dimexpr(\linewidth-\towellabelw-\towellabelsep-4\towelsep-\towelgroupsep)/6\relax}

  \begin{tabular}{
    @{}c@{\hspace{\towellabelsep}}
    c@{\hspace{\towelsep}}
    c@{\hspace{\towelsep}}
    c@{\hspace{\towelsep}}
    c@{\hspace{\towelgroupsep}}
    c@{\hspace{\towelsep}}
    c@{}
  }
    \towelrowlabel{First} &
    \towelcapture{\towelimg[trim=520 1103 616 545,clip]{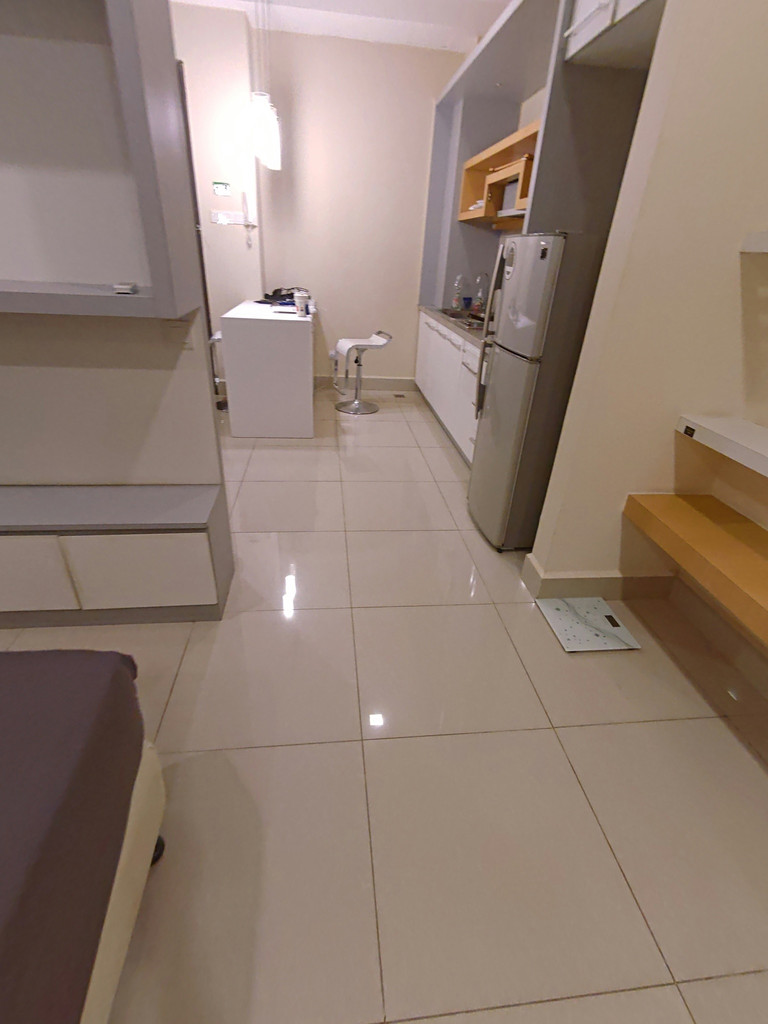}} &
    \towelcapture{\towelimg[trim=109 131 1027 1517,clip]{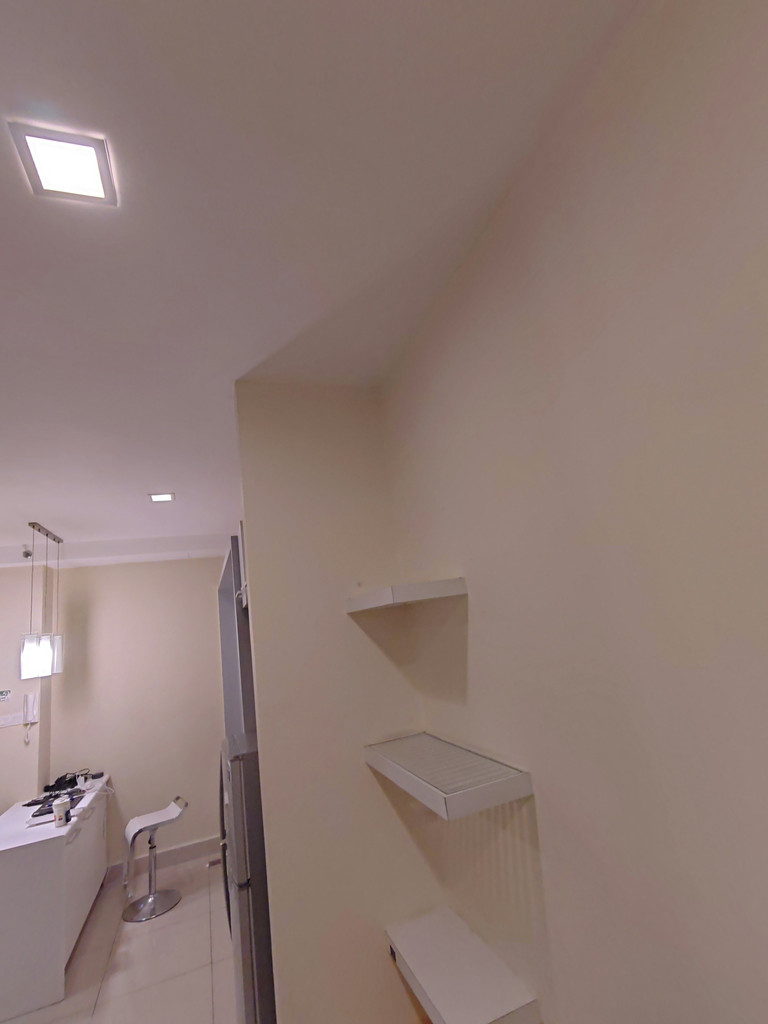}} &
    \towelcapture{\towelimg[trim=0 858 1136 790,clip]{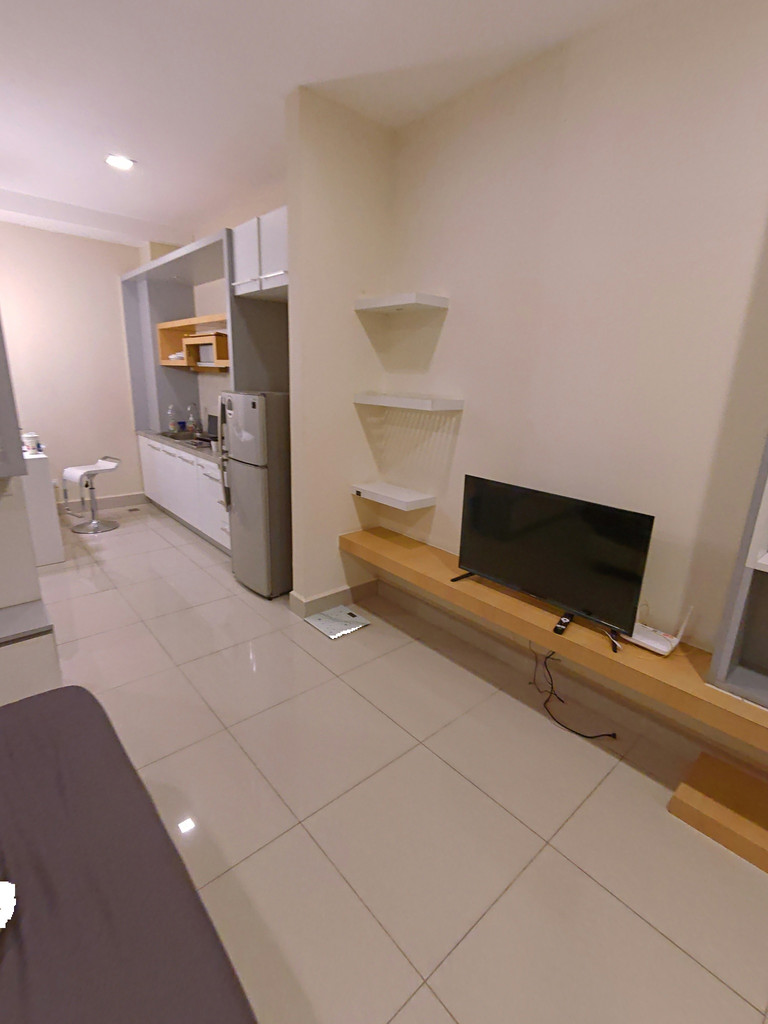}} &
    \towelcapture{\towelimg[trim=0 39 1136 1609,clip]{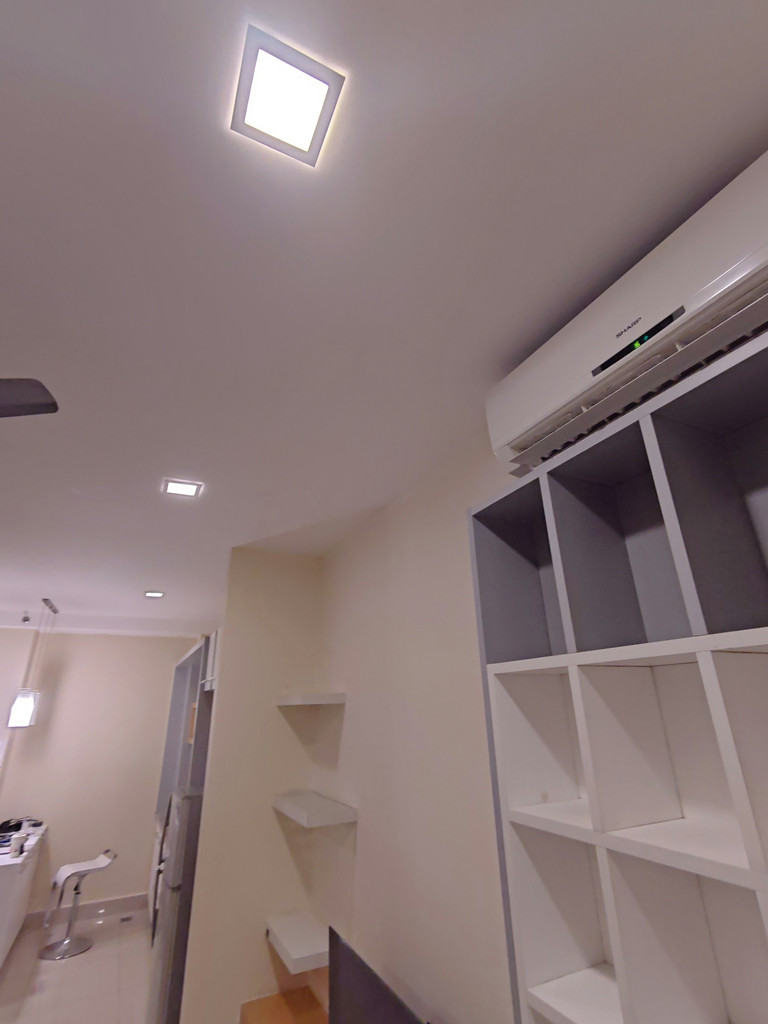}} &
    \towelimg{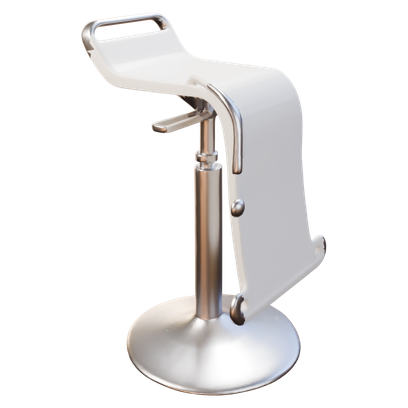} &
    \towelimg{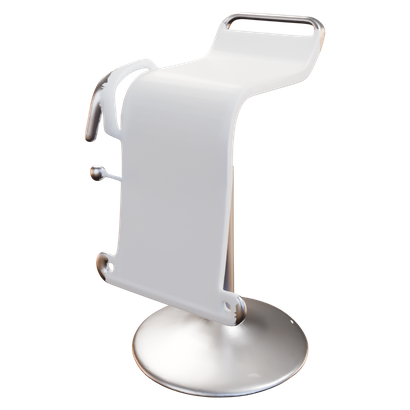}
    \\[\towelsep]

    \towelrowlabel{Second} &
    \towelcapture{\towelimg[trim=1032 200 104 1448,clip]{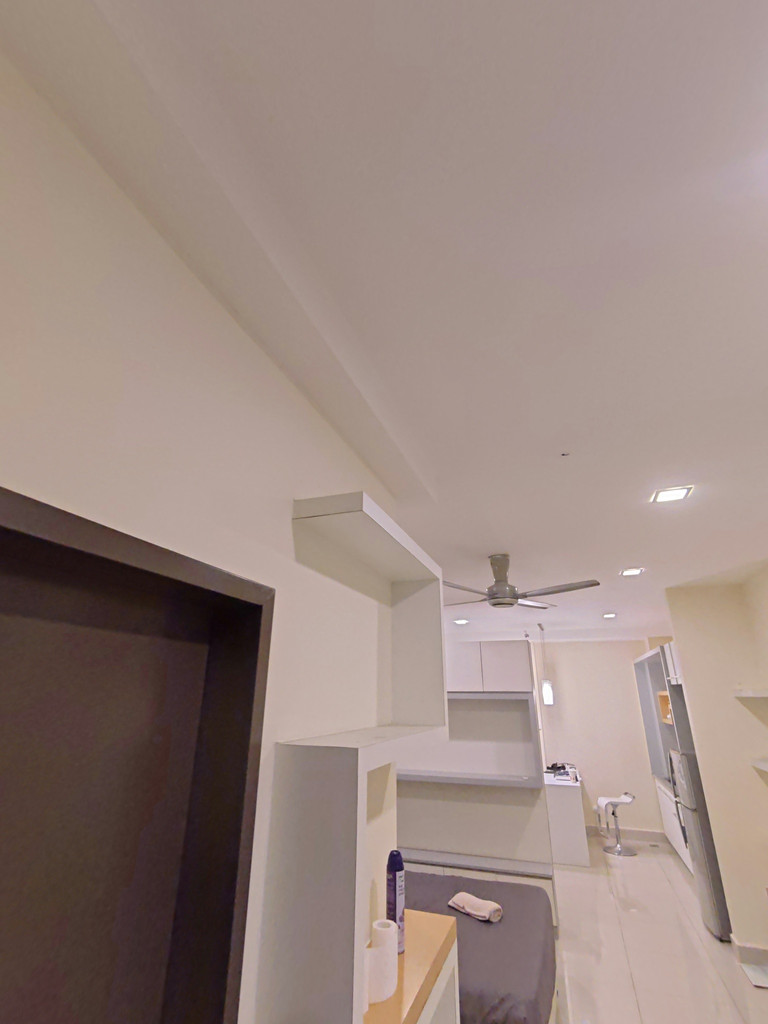}} &
    \towelgs{\towelimg[trim=92 79 72 85,clip]{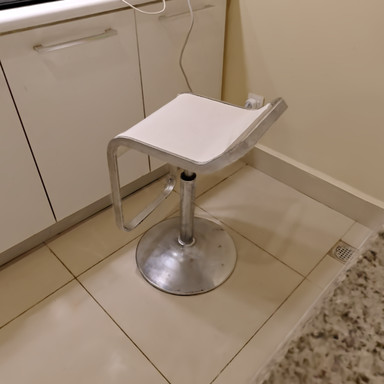}} &
    \towelgs{\towelimg[trim=48 55 44 37,clip]{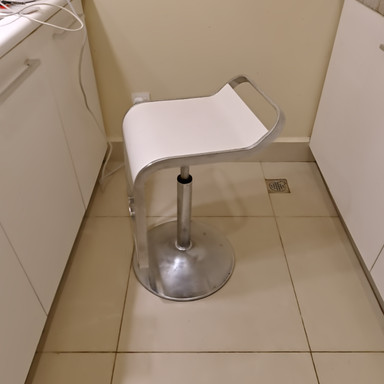}} &
    \towelgs{\towelimg[trim=0 0 0 0,clip]{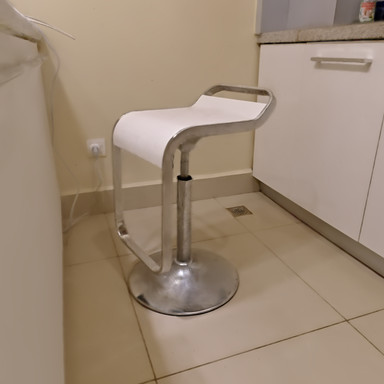}} &
    \towelimg{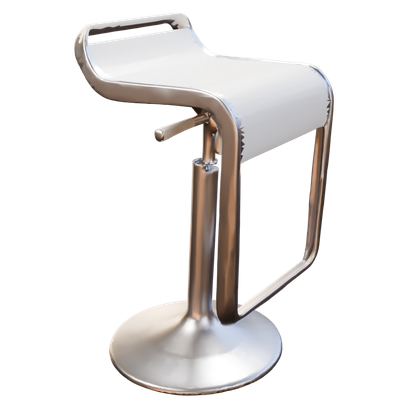} &
    \towelimg{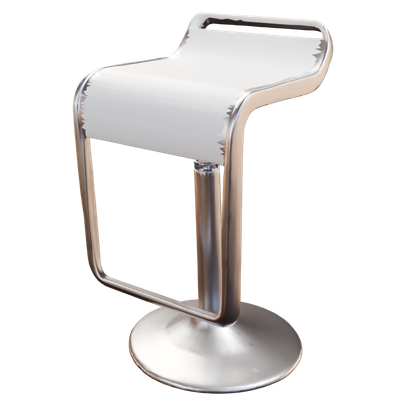}
    \\[2.5pt]

    & \multicolumn{4}{@{}c@{\hspace{\towelgroupsep}}}{{\towellabelstyle Input Views}}
    & \multicolumn{2}{@{}c@{}}{{\towellabelstyle Generated Mesh}}
  \end{tabular}

\caption{\textbf{Refining object reconstruction with Gaussian-scene views.}
After a failed first attempt, the agent renders new, closer views from the 3DGS scene for regeneration; the regenerated stool better matches the photos. All views are selected automatically.}
\label{fig:gs_ablation_main}
\end{figure}

\paragraph{Verification and correction.}
We show that verifying meshes and poses and then correcting poses, reselecting views, regenerating meshes, or using a procedural fallback as needed can also help improve quality (Table~\ref{tab:inventory_main}, bottom). This comparison evaluates the correction loop as a whole.

\section{Conclusion}
We presented \method{}, a framework that uses a shared 3DGS reference to connect object discovery with compositional reconstruction. Image-based observations are associated and audited in the common scene frame to produce a measured inventory, which guides asset construction and placement. The same reference supports object-centric rendering and verification during reconstruction. Experiments show improved object recovery, particularly for small objects on ScanNet++, and improved reconstruction under the reported metrics. Transferring the measured inventory to ShapeR and Fire3D also improves their surface reconstruction.

\noindent\textbf{Limitations.}
Our method recovers more small objects, but its median surface error is
similar to WorldSculpt's on objects both methods recover. Most controlled
comparisons use single runs on few scenes with unmatched budgets, making
it difficult to separate workflow gains from the effects of additional
computation. Replacing the Gaussian scene changes both geometry and
rendering capability. The view-selection study relies on VLM judgments,
and incomplete annotations leave some unmatched predictions unresolved.

\section*{Acknowledgement}
We acknowledge the computational resources provided by the
Aalto Science-IT project. We acknowledge funding from the Research Council of Finland (353138,
362407, 352788, 357301, 339730).
We also thank Zanxi Ruan for helpful suggestions on paper writing.

\section*{LLM Usage Statement}
Claude Opus~5.5 and Claude Sonnet~5.5 (via Claude Code) were used as assistants for programming (code writing and debugging)
and for polishing the wording of the paper's sentences.
All research ideas, experimental design, results, and claims are our own,
and the authors reviewed and take full responsibility for all code and text.
Separately, the method itself calls LLMs/VLMs as pipeline components:
GPT-6 Astra for the Layout and Audit Experts, view selection, procedural modeling,
and verification, and Gemini~3 Flash for object detection and grouping in the Inventory Expert
(Sec.~4.1). The image model gpt-image-2 generates textures and removes objects resting on beds, sofas, and armchairs from generation inputs, and GPT-6 Astra and Claude Sonnet~5.5 serve as judges in the view-selection study.

{
    \small
    \bibliographystyle{ieeenat_fullname}
    \bibliography{main}
}

\clearpage
\setcounter{page}{1}
\setcounter{section}{0}
\setcounter{subsection}{0}
\setcounter{figure}{0}
\setcounter{table}{0}
\setcounter{equation}{0}
\renewcommand{\thesection}{\Alph{section}}
\renewcommand{\thefigure}{S\arabic{figure}}
\renewcommand{\thetable}{S\arabic{table}}
\renewcommand{\theequation}{S\arabic{equation}}
\providecommand{\suppdraftnote}[1]{\par\smallskip\noindent\textbf{Draft note.} #1\par\smallskip}
\maketitlesupplementary
\section{\texorpdfstring{Method Details}{Method Details}}
\label{supp:method}

\subsection{Core Decision Rules}
\label{supp:rules}

\paragraph{Inventory and audit.}
The Inventory Expert uses Gemini to decide which detections across views belong to the same physical object. For each request, a program assigns every detection a unique label and overlays its SAM3 mask and label on the source frame. Gemini receives all frames containing detections in the request, together with each detection's name and lifted 3D position. For each object type, it also receives the maximum number of detections of that type in any single frame.

Gemini reviews each labeled detection. It can (i) assign the detection to an object as an observation of the whole object or one of its parts, (ii) reject the detection and state a reason, such as a reflection, duplicate box, tiny debris, or other false detection, or (iii) identify a mask that covers multiple objects and provide a separate box for each. For a detection observed in only one frame, Gemini checks the other views of the same area already included in the request.

When Gemini splits a detection, the program discards the original mask, segments each new box with SAM3, and lifts the resulting masks into 3D. It records one entry per object with its supporting frames, masks, and 3DGS surface. If Gemini omits a label, the program assigns that detection to the object with the greatest overlap in 3DGS surface.

The Audit Expert reconciles the grouped instances with the layout inventory. It reviews the layout frames, the full scene-wide list, and a gallery of views and masks for each entry. It can keep, rename, merge, remove, or split entries and add missing objects. The audit uses the aligned 3DGS scene and calibrated views to measure object boxes, with plane fitting and ray triangulation where applicable.

\begin{table}[t]
\centering
\scriptsize
\caption{VLM decisions and program operations in the fixed workflow.}
\label{tab:supp:decisions}
\setlength{\tabcolsep}{3pt}
\begin{tabular}{@{}p{0.18\columnwidth}p{0.36\columnwidth}p{0.39\columnwidth}@{}}
\toprule
Step & VLM decisions & Program operations \\
\midrule
Inventory
& Detect and group instances across views. Audit the inventory.
& Lift masks to 3D, flag potential duplicates, and check frame support. \\

Measurement
& Mark points for measurement.
& Fit planes and triangulate marked points. \\

Route and plan
& Choose the construction route and specify procedural geometry.
& Execute the construction plan. \\

View selection
& Screen and rank photos and rendered views.
& Render candidate views, check mask--box overlap, and select diverse viewpoints. \\

Verification
& Check shape and placement. Identify shape, pose, or box errors.
& Allow up to two generation attempts, three pose corrections (one for scan-fitted poses), and one remeasurement. Apply fallback when eligible. \\

Repair
& Identify detached parts, support gaps, and intersections.
& Apply bounded geometric repairs. \\
\bottomrule
\end{tabular}
\end{table}

\paragraph{Construction routes.}
The procedural route handles simple rigid solids, doors, panels, built-in cabinetry, fixtures, and wall or ceiling elements. The generative route handles objects with detailed geometry, soft objects, plants, and decorative lights. For each object assigned to generation, the system records its body type and support. Soft objects include items that can drape or compress, such as towels, rugs, and pillows. The support identifies the surface or object that holds the item in place, such as the floor, a wall, the ceiling, or another object.

\paragraph{View selection, verification, and retries.}
For each object assigned to generation, the system renders 16 candidate views around its measured box using eight azimuths at two elevations. The framing is set to $1.35$ times the box half-diagonal. For objects with cavities, the system adds eight steeper views to show the interior. It can render further views as needed and keeps those in which the box is largely visible and unoccluded.

The VLM screens up to eight captured photos and eight 3DGS renderings, each paired with a SAM3 mask. It retains views whose masks isolate the target and ranks them by quality. A program discards views whose mask ray misses the measured box and selects photos from different viewing directions. Each generation attempt typically uses up to four views. The first attempt favors captured photos showing the whole object.

The verifier checks the candidate's identity, proportions, parts, openings, placement, and orientation. For container-like objects such as basins and drawers, it also checks that the opening is unobstructed and that the interior depth agrees with the observations. Its findings determine the next step.
\begin{itemize}
    \item \emph{Shape or identity error.} The VLM re-screens the candidate views using the verifier's reason for rejection. The system renders additional 3DGS views for this attempt, and later attempts increasingly favor Gaussian renderings. The system regenerates the mesh once, allowing at most two generation attempts in total.
    \item \emph{Pose error with correct shape.} The system applies up to three rounds of bounded correction of position, orientation, and uniform scale. If the pose was fitted to the scan, it allows one correction round.
    \item \emph{Box error.} The system remeasures the box once and places the same mesh again.
    \item \emph{Neither generation attempt passes.} Eligible objects proceed to procedural fallback.
\end{itemize}

\begin{table}[t]
\centering
\footnotesize
\caption{Key settings for object discovery, reconstruction, and texturing.}
\label{tab:supp:hyperparams}
\setlength{\tabcolsep}{4pt}
\begin{tabular}{@{}p{0.30\columnwidth}p{0.66\columnwidth}@{}}
\toprule
Setting & Value \\
\midrule
Small-object search
& Up to 400 close-up frames within 1.5\,m. \\

Duplicate review
& Flag same-type entries with centers at most
  $\max(0.3\,\mathrm{m}, s/2)$ apart, where $s$ is the size of the
  smaller object. \\

Frame support
& Target at least 4 frames per object. Seek additional views for
  entries below this target and remove those still supported by
  only one frame. \\

3DGS candidate views
& 16 views at 768\,px (8 azimuths $\times$ 2 elevations), framed at
  $1.35\times$ the box half-diagonal. Add 8 steeper views for objects
  with cavities. \\

View screening
& Up to 8 captured photos and 8 renderings per object. \\

Generation inputs
& Up to 4 views per attempt. \\

Generation attempts
& At most 2 per object. \\

Pose correction
& Up to 3 rounds, or 1 round if the pose was fitted to the scan. \\

GPT-6 Astra reasoning effort
& \texttt{xhigh} for the Layout \& Large Furniture Expert and the Audit
  Expert. \texttt{medium} for view selection, procedural modeling,
  and verification. \\

Texturing
& 1024\,px texture from 12 views. \\
\bottomrule
\end{tabular}
\end{table}

\paragraph{Assembly and geometric repair.}
Instances of the same fixed-shape model share a mesh unless verification fails. During assembly, the system may add missing fittings or substitute a better-aligned mesh of the same model. Stage~3 then applies bounded repairs without physics simulation. It reattaches detached components and translates objects to bring them into contact with their supports or resolve confirmed overlaps. These translations preserve object shape and orientation. A VLM reviews ambiguous cases, and the system reports any remaining gaps or overlaps.

\paragraph{Texturing and export.}
Once geometry is fixed, the system compares mesh renderings with 3DGS renderings from the same calibrated viewpoints. It first corrects for differences in global exposure and white balance. A VLM then compares each object with its 3DGS view and assigns each part a material type, such as wood, metal, or glass, and surface parameters such as roughness and metallic value. The system transfers colors from the 3DGS to the meshes and compensates for baked-in shading where this improves agreement with the observations. It exports the scene in metric coordinates as Blender and glTF assets. We compute box metrics before texturing and do not evaluate geometric repair or texturing separately.

\paragraph{Related methods and scope of comparison.}
DP-Recon~\cite{ni2025decompositional}, Amodal3R~\cite{wu2025amodal3r}, and InstaScene~\cite{yang2025instascene} use instance masks or learned instance features to decompose scenes or complete occluded objects. We exclude them from our end-to-end comparison because our evaluation also covers object discovery and metric localization. Open-vocabulary 3D instance segmentation followed by single-image 3D generation offers a straightforward baseline for this task. We evaluate MaskClustering~\cite{yan2024maskclustering} as an inventory baseline.

SimRecon~\cite{xia2026simrecon} and ReplicateAnyScene~\cite{dong2026replicateanyscene} are closer to our end-to-end task. Both reconstruct compositional scenes from video. SimRecon optimizes projected views for object completion, while ReplicateAnyScene composes scenes by aligning textual, visual, and spatial cues. The contribution of \method{} lies in how it connects discovery, measurement, and verification. A VLM identifies instances across views, each instance receives a measured 3D box in the shared 3DGS scene, and verification can trigger view reselection for generation or box remeasurement. We did not evaluate either system directly, so their relative performance on small objects remains open.

Incomplete reference annotations also make it difficult to determine whether an unmatched small-object prediction is a false positive or a real object missing from the annotations. Future evaluation on a densely annotated benchmark such as CA-1M~\cite{lazarow2025cubify} could help distinguish these cases.

\begin{table*}[t]
\centering
\footnotesize
\caption{Per-scene GPU usage and wall-clock time.
Ranges give the minimum and maximum across scenes. Timing excludes
earlier pipeline stages and per-scene 3DGS reconstruction.}
\label{tab:supp:cost}
\setlength{\tabcolsep}{6pt}
\begin{tabular}{@{}lrrrr@{}}
\toprule
& \multicolumn{2}{c}{ScanNet++ (20 scenes)}
& \multicolumn{2}{c}{KReal (15 scenes)} \\
\cmidrule(lr){2-3}\cmidrule(lr){4-5}
Per-scene statistic & Mean & Range & Mean & Range \\
\midrule

\multicolumn{5}{@{}l}{\textit{Cumulative GPU usage (H200 GPU-hours)}} \\
Total for MV-SAM3D generation and SAM3 mask processing
    & 1.9 & 0.2--5.5 & 1.9 & 0.2--3.5 \\
\quad MV-SAM3D generation alone
    & 1.6 & 0.1--4.9 & 1.5 & 0.1--2.9 \\
\addlinespace
\multicolumn{5}{@{}l}{\textit{Wall-clock time (hours)}} \\
Time with at least one MV-SAM3D generation job running
    & 0.39 & 0.06--1.18 & 0.74 & 0.06--1.58 \\
Stages 02--04, excluding MV-SAM3D generation
    & 0.56 & 0.02--2.63 & 0.69 & 0.04--3.40 \\
\bottomrule
\end{tabular}
\end{table*}

\begin{table*}[t]
\centering
\footnotesize
\caption{Construction routes and verification outcomes across the
evaluation scenes. Each dataset column pair gives the total number
of objects and the mean per scene. The indented fallback row is a
subset of all procedural fallbacks. Verification outcomes can overlap.}
\label{tab:supp:routes}
\setlength{\tabcolsep}{5pt}
\begin{tabular}{@{}lrrrr@{}}
\toprule
& \multicolumn{2}{c}{ScanNet++ (20 scenes)}
& \multicolumn{2}{c}{KReal (15 scenes)} \\
\cmidrule(lr){2-3}\cmidrule(lr){4-5}
Object count & Total & Per scene & Total & Per scene \\
\midrule
\multicolumn{5}{@{}l}{\textit{Final construction route}} \\
GPT-authored procedural structure and layout elements
    & 1{,}044 & 52.2 & 1{,}060 & 70.7 \\
GPT-built procedural fallbacks
    & 342 & 17.1 & 255 & 17.0 \\
\quad Fallback after a generated mesh was rejected
    & 177 & 8.8 & 176 & 11.7 \\
Retained MV-SAM3D meshes
    & 1{,}225 & 61.2 & 869 & 57.9 \\
\addlinespace
\multicolumn{5}{@{}l}{\textit{Verification outcomes for retained MV-SAM3D meshes}} \\
Rejected by the shape or pose check at least once
    & 479 & 23.9 & 217 & 14.5 \\
Regenerated after the first attempt
    & 275 & 13.8 & 164 & 10.9 \\
Pose corrected during verification
    & 264 & 13.2 & 165 & 11.0 \\
Best attempt retained after the retry limit without passing verification
    & 359 & 18.0 & 112 & 7.5 \\
\bottomrule
\end{tabular}
\end{table*}

\subsection{Reproducibility details}

\paragraph{Models and implementation.}
We use GPT-6 Astra (\texttt{gpt-6-astra}) for layout analysis, inventory
auditing, view selection, procedural modeling, and verification. The
Inventory Expert uses Gemini~3 Flash (\texttt{gemini-3-flash-preview})
for detection, cross-view grouping, and duplicate review. We accessed
both models in October--November 2026. SAM3 produces the segmentation
masks, MV-SAM3D generates object meshes, and Blender handles scene
construction and rendering. Table~\ref{tab:supp:hyperparams} lists the
reasoning effort for each GPT-6 Astra role, the view-selection settings,
and the limits on generation and pose correction.

\paragraph{Image editing and texture generation.}
We use \texttt{gpt-image-2} for two tasks. When generating a bed, sofa,
or armchair, we use the model to remove objects resting on it, such as
pillows, covers, or clothing, if they have separate entries in the
construction plan. The model fills in the occluded surface where these
objects leave holes covering 0.3\% to 60\% of the target mask. The mesh
generator uses the edited images, while placement and verification use
the original observations. The optional material step also uses
\texttt{gpt-image-2} to generate fine texture details.

\paragraph{Compute and runtime.}
Table~\ref{tab:supp:cost} reports per-scene cumulative GPU usage and
wall-clock time. Mesh generation and mask processing together
average 1.9 H200 GPU-hours per scene on each dataset. MV-SAM3D generation
jobs run in parallel, with a mean per-scene peak of 7.6 concurrent jobs
on ScanNet++ and 4.8 on KReal. To measure active generation time, we
count each interval during which at least one generation job is running,
counting overlapping intervals only once. We report the time spent on
other operations in stages 02--04 separately. Earlier stages and
per-scene 3DGS reconstruction were not timed. We use ``training-free''
to mean that the foundation models remain frozen. The pipeline still
requires per-scene 3DGS optimization.

\paragraph{Construction and verification outcomes.}
Table~\ref{tab:supp:routes} reports how the final objects were built
and how often generated meshes underwent regeneration or pose
correction.
Each generation attempt, including retries for the same object,
contributes to the workload in Table~\ref{tab:supp:cost}.
The route counts in Table~\ref{tab:supp:routes} describe the final
object retained after these decisions.

\paragraph{Controlled comparisons.}
Given the cost of a full run, we ran each controlled ablation
variant once per scene on the same three scenes used for the controlled
baseline comparison. A single run per configuration per scene provides
no estimate of run-to-run variability. Differences of a few percentage
points, such as the change in precision after removing the small-object
pass, should therefore be interpreted cautiously.

\paragraph{Development, evaluation, and release.}
We developed the prompts, thresholds, and routing rules on two KReal
scenes outside the evaluation set. Object discovery, view selection,
construction, and verification operate without access to the pseudo
ground-truth 3D boxes or reference meshes. We use these references only
for evaluation. We will release the code and full configuration,
including the prompts for each pipeline stage and evaluation judge,
the VLM sampling parameters, and the specifications for procedural
primitives and templates.

\newcommand{\kosmodir}{figures/kosmo_dataset_overview}

\newlength{\kosmogap}
\newlength{\kosmog}
\newlength{\kosmogsw}

\newcommand{\kosmocell}[1]{%
  $\vcenter{\hbox{#1}}$%
}

\newcommand{\kosmogs}[1]{%
  \kosmocell{%
    \includegraphics[width=\kosmogsw]{\kosmodir/#1}%
  }%
}

\newcommand{\kosmorgb}[1]{%
  \kosmocell{%
    \vbox{\offinterlineskip
      \hbox{%
        \includegraphics[
          height=\dimexpr(\kosmog-\kosmogap)/2\relax
        ]{\kosmodir/#1_rgb_1.jpg}%
        \hspace{\kosmogap}%
        \includegraphics[
          height=\dimexpr(\kosmog-\kosmogap)/2\relax
        ]{\kosmodir/#1_rgb_2.jpg}%
      }%
      \vskip\kosmogap
      \hbox{%
        \includegraphics[
          height=\dimexpr(\kosmog-\kosmogap)/2\relax
        ]{\kosmodir/#1_rgb_3.jpg}%
        \hspace{\kosmogap}%
        \includegraphics[
          height=\dimexpr(\kosmog-\kosmogap)/2\relax
        ]{\kosmodir/#1_rgb_4.jpg}%
      }%
    }%
  }%
}

\newcommand{\kosmorow}[1]{%
  \noindent\makebox[\linewidth][c]{%
    \kosmogs{#1_gs.jpg}%
    \hspace{\kosmogap}%
    \kosmogs{#1_gs_gtbox.jpg}%
    \hspace{\kosmogap}%
    \kosmorgb{#1}%
  }\par
}

\begin{figure*}[t]
  \centering

  \setlength{\kosmogap}{2pt}
  \setlength{\kosmog}{0.36\textwidth}
  \setlength{\kosmogsw}{%
    \dimexpr(\textwidth-0.75\kosmog-2.25\kosmogap)/2\relax
  }

  \kosmorow{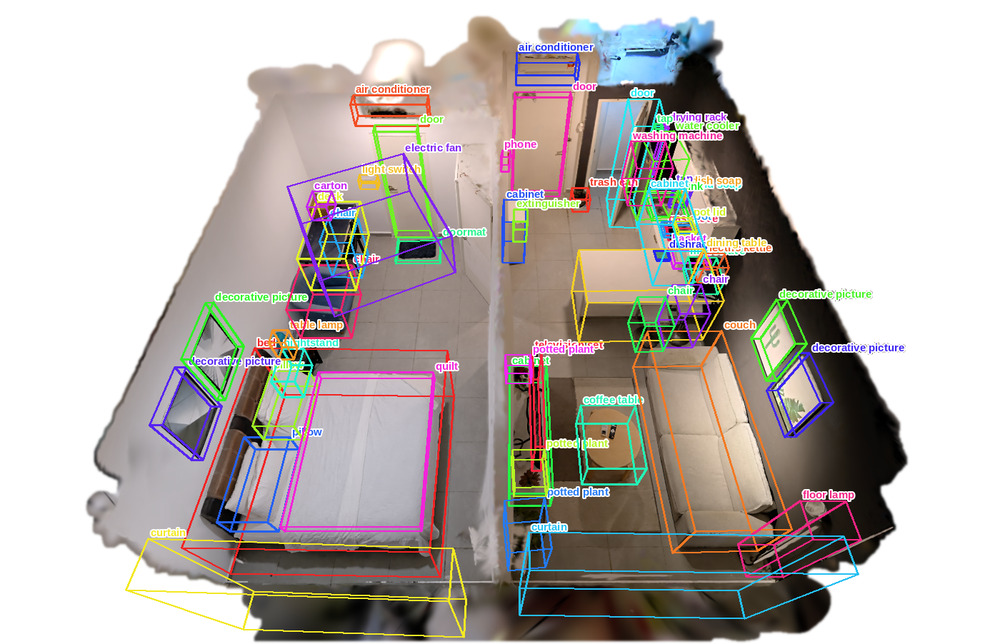}
  \vspace{3pt}
  \kosmorow{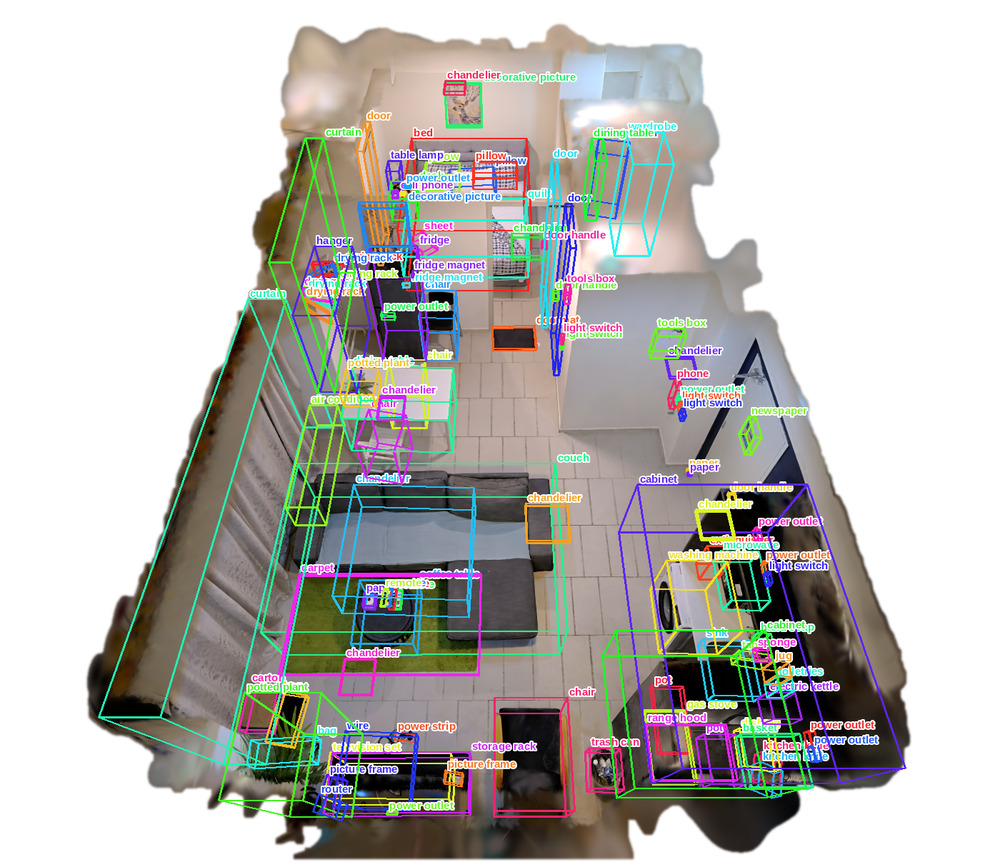}
  \vspace{3pt}
  \kosmorow{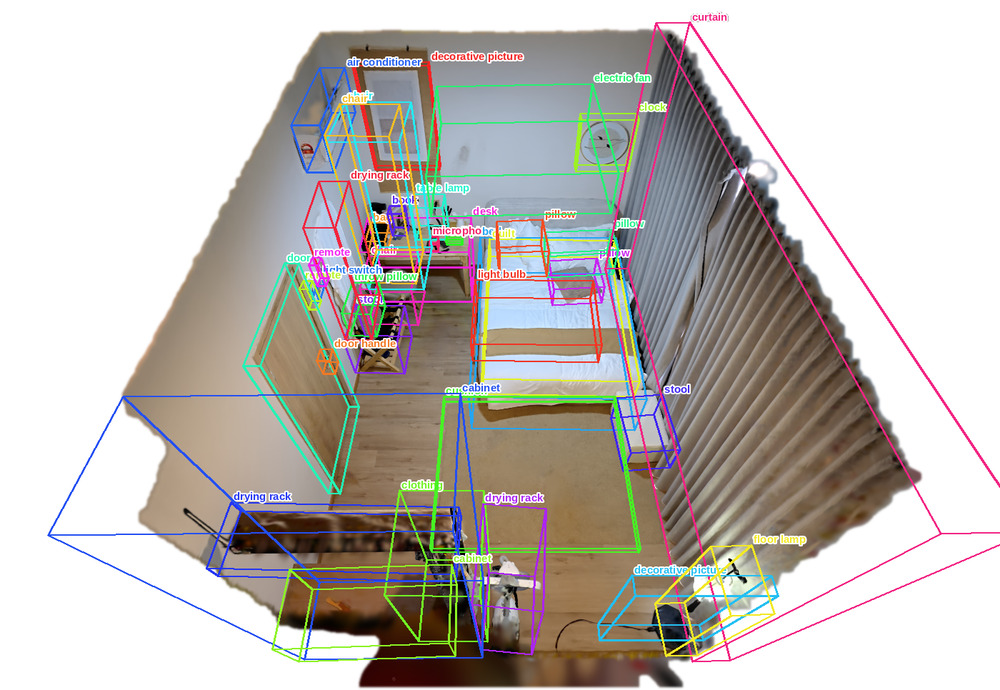}

  \vspace{3pt}
  \noindent\makebox[\linewidth][c]{%
    \makebox[\kosmogsw][c]{\small 3DGS Render}%
    \hspace{\kosmogap}%
    \makebox[\kosmogsw][c]{\small GT Bbox}%
    \hspace{\kosmogap}%
    \makebox[\dimexpr\textwidth-2\kosmogsw-2\kosmogap\relax][c]{\small RGB Capture}%
  }\par

  \caption{Example KReal scenes. Left: the reconstructed Gaussian
  scene viewed from above, with the ceiling and the wall facing
  the camera removed. Middle: the same view with pseudo ground-truth
  3D bounding boxes. Right: four RGB frame examples captured in the scene.}
  \label{fig:supp:kosmo_overview}
\end{figure*}

\section{\texorpdfstring{Experimental Details}{Experimental Details}}
\label{supp:experiments}

\subsection{Datasets and compared methods}
\paragraph{Evaluation scenes.}
Table~\ref{tab:supp:scenes} lists the evaluation scenes.
\begin{table*}[t]
\centering\scriptsize
\caption{Evaluation scenes.}
\label{tab:supp:scenes}
\begin{tabular}{@{}llll@{\hspace{8.5em}}llll@{}}
\toprule
\multicolumn{4}{c}{ScanNet++ (20 scenes)} & \multicolumn{4}{c}{KReal (15 scenes)} \\
\cmidrule(lr){1-4}\cmidrule(lr){5-8}
\texttt{01ce24e652} & \texttt{08bbbdcc3d} & \texttt{0f69aefe3d} & \texttt{12c0f7a7da} & K01 & K02 & K03 & K04 \\
\texttt{16c9bd2e1e} & \texttt{1841a0b525} & \texttt{2a1b555966} & \texttt{2ab7bea148} & K05 & K06 & K07 & K08 \\
\texttt{2c7c10379b} & \texttt{32280ecbca} & \texttt{3549335582} & \texttt{390eda9157} & K09 & K10 & K11 & K12 \\
\texttt{52599ae063} & \texttt{6e420fd87a} & \texttt{72f527a47c} & \texttt{791a5c253d} & K13 & K14 & K15 & \\
\texttt{8be0cd3817} & \texttt{9ad3639fbe} & \texttt{9f79564dbf} & \texttt{ec614d4e30} & & & & \\
\bottomrule
\end{tabular}
\end{table*}

\paragraph{\new{KReal captures.}}
\new{Figure~\ref{fig:supp:kosmo_overview} shows the capture coverage and object annotations for three of the 15 KReal scenes. For each scene, the figure pairs an overview of the 3DGS reconstruction with four captured images. The overview shows the manually annotated 3D bounding boxes, which serve as pseudo ground truth for evaluating object recovery and localization. We use anonymous scene identifiers K01--K15 (Table~\ref{tab:supp:scenes}). All scenes were captured with the informed consent of the occupants. No people appear in the captures.}

\paragraph{Inputs to the compared methods.}
Table~\ref{tab:supp:inputs} lists the inputs to each method. All methods use the same source RGB images. We provide each baseline with the auxiliary inputs required by its pipeline, using recent open models to compute image-derived inputs. LiteReality and LiteReality-Agent also receive depth: the iPhone depth on ScanNet++ and rendered depth on KReal. \method{} uses the calibrated images and a 3DGS reconstruction built from them. This evaluation therefore compares complete systems under their respective input requirements.

\begin{table}[t]
\centering\scriptsize\color{black}
\caption{Inputs of the compared methods; all start from the same posed RGB frames.}
\label{tab:supp:inputs}
\setlength{\tabcolsep}{3pt}
\begin{tabular}{@{}p{0.25\columnwidth}p{0.68\columnwidth}@{}}
\toprule
Method & Inputs \\
\midrule
Fire3D & RGB frames; depth predicted by Pi3X~\cite{wang2026pi} \\
WorldSculpt & RGB frames with camera poses; depth predicted by Pi3X; SAM3 mask tracks prompted with a fixed generic vocabulary, from which its instance masks and 3D boxes are derived (the recipe of its 3DGS-world application) \\
ShapeR & RGB frames; object boxes predicted by EFM3D~\cite{straub2024efm3d} \\
LiteReality, LiteReality-Agent & RGB frames and depth (iPhone depth on ScanNet++, rendered depth on KReal); room layout from SpatialLM~\cite{SpatialLM}, object boxes from Boxer~\cite{detone2026boxer}, orientations from Orient Anything~\cite{wang2024orient} (in place of the RoomPlan output that neither dataset provides) \\
\method{} & RGB frames; a 3DGS reconstruction built per scene from the same frames (preprocessing not counted) \\
\bottomrule
\end{tabular}
\end{table}

\subsection{Additional Evaluation Protocols}
\label{supp:protocol:frames}

\paragraph{Frame-wise comparison with single-image methods.}
\new{Table~\ref{supp:frame_wise_tab} compares \method{} with six single-image reconstruction methods: SceneGen~\cite{meng2026scenegen}, SceneMaker~\cite{shi2026scenemaker}, MIDI~\cite{huang2025midi}, Gen3DSR~\cite{11125592}, SAM3D~\cite{chen2026sam}, and RecGen~\cite{zadaianchuk2026recgen}. We exclude frames that contain no objects or are dominated by doors, windows, or curtains, then randomly select 10 of the remaining frames per scene. This yields 200 frames for ScanNet++ and 150 for KReal. Each baseline reconstructs the scene from a single selected frame. We align its output to the reference depth for that frame and remove objects predicted as doors, windows, or curtains.}

\new{For \method{}, we select objects from the multi-view reconstruction using the same camera viewpoint. We account for occlusion by room structure and retain the full mesh of each predicted instance with at least 2,000 visible pixels in the selected frame. This selection uses only the predicted scene and camera parameters.}

\paragraph{Comparison with 3D object detectors.}
Table~\ref{tab:supp:box_detection} compares \method{} with four 3D object detectors: Boxer~\cite{detone2026boxer}, EFM3D~\cite{straub2024efm3d}, SceneScript~\cite{avetisyan2024scenescript}, and WildDet3D~\cite{huang2026wilddet3d}. These methods output oriented boxes, so we evaluate them using box metrics. On ScanNet++, we run the detectors on the same posed iPhone frames and transform their predicted boxes into the reference coordinate frame.

\begin{table*}[t]
\centering
\color{black}
\caption{\new{Frame-wise foreground comparison with single-image baselines on ScanNet++ and KReal. All methods are
evaluated on the same per-frame target; baselines use a single image, whereas the foreground of Ours is extracted from
our multi-view reconstruction. Best and second-best results are highlighted as in the main table.} Results are averaged over 20 ScanNet++ and 15 KReal scenes.}
\label{supp:frame_wise_tab}
\setlength{\tabcolsep}{4pt}
\renewcommand{\arraystretch}{1.15}
\resizebox{\ifdim\width>\textwidth\textwidth\else\width\fi}{!}{%
\begin{tabular}{*{19}{>{\color{black}}c}}
\toprule
\multirow{4}{*}{Methods}
& \multicolumn{11}{c}{ScanNet++}
& \multicolumn{7}{c}{KReal} \\
\cmidrule(lr){2-12}\cmidrule(lr){13-19}
& \multicolumn{7}{c}{3D Objects Detection}
& \multicolumn{4}{c}{\multirow{2}{*}{3D Scene Reconstruction}}
& \multicolumn{7}{c}{3D Objects Detection} \\
& \multicolumn{3}{c}{All Objects (\%)$\uparrow$}
& \multicolumn{3}{c}{Small Objects (\%)$\uparrow$}
&
& \multicolumn{4}{c}{}
& \multicolumn{3}{c}{All Objects (\%)$\uparrow$}
& \multicolumn{3}{c}{Small Objects (\%)$\uparrow$}
& \\
\cmidrule(lr){2-4}\cmidrule(lr){5-7}
\cmidrule(lr){9-12}
\cmidrule(lr){13-15}\cmidrule(lr){16-18}
& P & R & F1 & P & R & F1 & 3D IoU (\%)$\uparrow$
& Acc (m)$\downarrow$ & Comp (m)$\downarrow$
& CD (m)$\downarrow$ & F@5cm$\uparrow$
& P & R & F1 & P & R & F1 & 3D IoU (\%)$\uparrow$ \\
\cmidrule[\lightrulewidth](r){1-8}
\cmidrule[\lightrulewidth](lr){9-12}
\cmidrule[\lightrulewidth](l){13-19}
SceneGen~\cite{meng2026scenegen}
& 19.52 & 12.42 & 14.70 & 2.11 & 0.09 & 0.16 & 21.28
& 0.289 & 0.443 & 0.366 & 15.27
& 18.79 & 15.70 & 16.82 & 0.00 & 0.00 & 0.00 & 19.39 \\
SceneMaker~\cite{shi2026scenemaker}
& 24.52 & 17.67 & 20.14 & 1.72 & 0.59 & 0.83 & 22.13
& 0.216 & 0.392 & 0.304 & 20.97
& 28.30 & 25.92 & 26.69 & 0.20 & 0.11 & 0.15 & 26.44 \\
MIDI~\cite{huang2025midi}
& 18.12 & 12.87 & 14.81 & 0.62 & 0.32 & 0.41 & 16.41
& 0.231 & 0.624 & 0.427 & 22.57
& 19.63 & 18.90 & 18.86 & 0.27 & 0.33 & 0.31 & 20.20 \\
Gen3DSR~\cite{11125592}
& 22.72 & \cellcolor[HTML]{E1E2EA}32.11 & 26.41 & 5.99 & \cellcolor[HTML]{E1E2EA}18.27 & \cellcolor[HTML]{E1E2EA}8.95 & 17.05
& 0.925 & \cellcolor[HTML]{E1E2EA}0.364 & 0.644 & 21.87
& 25.41 & 39.49 & 30.65 & 4.07 & \cellcolor[HTML]{E1E2EA}11.66 & 6.11 & 21.68 \\
SAM3D~\cite{chen2026sam}
& 35.84 & 27.15 & 30.36 & 5.54 & 3.15 & 3.67 & \cellcolor[HTML]{E1E2EA}28.17
& \cellcolor[HTML]{E1E2EA}0.126 & 0.370 & \cellcolor[HTML]{E1E2EA}0.248 & 32.84
& 34.51 & 35.54 & 34.40 & 4.63 & 4.46 & 4.46 & 29.99 \\
RecGen~\cite{zadaianchuk2026recgen}
& \cellcolor[HTML]{E1E2EA}37.80 & 28.15 & \cellcolor[HTML]{E1E2EA}31.77 & \cellcolor[HTML]{E1E2EA}11.83 & 5.93 & 7.76 & 23.77
& \cellcolor[HTML]{A9A6D2}\textbf{0.108} & 0.393 & 0.251 & \cellcolor[HTML]{E1E2EA}36.55
& \cellcolor[HTML]{E1E2EA}40.94 & \cellcolor[HTML]{E1E2EA}41.50 & \cellcolor[HTML]{E1E2EA}40.52 & \cellcolor[HTML]{E1E2EA}7.11 & 6.11 & \cellcolor[HTML]{E1E2EA}6.37 & \cellcolor[HTML]{E1E2EA}30.19 \\
\textbf{Ours}
& \cellcolor[HTML]{A9A6D2}\textbf{63.51} & \cellcolor[HTML]{A9A6D2}\textbf{70.92} & \cellcolor[HTML]{A9A6D2}\textbf{66.53} & \cellcolor[HTML]{A9A6D2}\textbf{35.89} & \cellcolor[HTML]{A9A6D2}\textbf{50.32} & \cellcolor[HTML]{A9A6D2}\textbf{39.12} & \cellcolor[HTML]{A9A6D2}\textbf{59.25}
& 0.142 & \cellcolor[HTML]{A9A6D2}\textbf{0.083} & \cellcolor[HTML]{A9A6D2}\textbf{0.112} & \cellcolor[HTML]{A9A6D2}\textbf{66.05}
& \cellcolor[HTML]{A9A6D2}\textbf{60.24} & \cellcolor[HTML]{A9A6D2}\textbf{74.74} & \cellcolor[HTML]{A9A6D2}\textbf{65.91} & \cellcolor[HTML]{A9A6D2}\textbf{18.61} & \cellcolor[HTML]{A9A6D2}\textbf{32.28} & \cellcolor[HTML]{A9A6D2}\textbf{22.95} & \cellcolor[HTML]{A9A6D2}\textbf{64.02} \\
\bottomrule
\end{tabular}%
}
\end{table*}

\begin{table*}[t]
\centering
\color{black}
\caption{Precision, recall, and F1 (\%) behind the detection columns of Table 1 (means over 20 ScanNet++ and 15 KReal scenes; small = longest side below 0.2\,m). P, R, and F1 are computed per scene and then averaged. Highlighting as in Table 1.}
\label{tab:supp:main_prf}
\setlength{\tabcolsep}{3pt}
\renewcommand{\arraystretch}{1.15}
\resizebox{\ifdim\width>0.8\textwidth 0.8\textwidth\else\width\fi}{!}{%
\begin{tabular}{*{13}{>{\color{black}}c}}
\toprule
\multirow{3}{*}{Methods}
& \multicolumn{6}{c}{ScanNet++}
& \multicolumn{6}{c}{KReal} \\
\cmidrule(lr){2-7}\cmidrule(lr){8-13}
& \multicolumn{3}{c}{All Objects (\%)$\uparrow$} & \multicolumn{3}{c}{Small Objects (\%)$\uparrow$}
& \multicolumn{3}{c}{All Objects (\%)$\uparrow$} & \multicolumn{3}{c}{Small Objects (\%)$\uparrow$} \\
\cmidrule(lr){2-4}\cmidrule(lr){5-7}\cmidrule(lr){8-10}\cmidrule(lr){11-13}
& P & R & F1 & P & R & F1 & P & R & F1 & P & R & F1 \\
\midrule
Fire3D~\cite{xia2026fire3d}
& 40.29 & 26.00 & 30.81 & 4.27 & 1.26 & 1.89
& \cellcolor[HTML]{A9A6D2}\textbf{53.61} & \cellcolor[HTML]{E1E2EA}38.06 & \cellcolor[HTML]{E1E2EA}43.74 & 4.72 & 2.17 & 2.60 \\
WorldSculpt~\cite{niu2026worldsculpt}
& 42.65 & \cellcolor[HTML]{E1E2EA}34.13 & \cellcolor[HTML]{E1E2EA}36.99 & \cellcolor[HTML]{A9A6D2}\textbf{34.88} & \cellcolor[HTML]{E1E2EA}9.32 & \cellcolor[HTML]{E1E2EA}12.96
& 34.35 & 34.68 & 33.83 & 11.69 & \cellcolor[HTML]{E1E2EA}11.07 & \cellcolor[HTML]{E1E2EA}8.74 \\
ShapeR~\cite{siddiqui2026shaperrobustconditional3d}
& \cellcolor[HTML]{E1E2EA}65.40 & 23.92 & 33.80 & 2.50 & 0.05 & 0.09
& \cellcolor[HTML]{E1E2EA}52.00 & 34.93 & 40.94 & \cellcolor[HTML]{E1E2EA}13.33 & 1.06 & 1.94 \\
LiteReality~\cite{huang2025litereality}
& \cellcolor[HTML]{A9A6D2}\textbf{68.06} & 22.10 & 32.34 & 0.00 & 0.00 & 0.00
& 51.69 & 23.89 & 31.58 & 4.44 & 0.99 & 1.56 \\
LiteReality-Agent~\cite{huang2026literealityagent}
& 35.45 & 27.25 & 29.42 & 1.20 & 1.88 & 1.40
& 31.63 & 27.97 & 28.97 & 1.00 & 0.99 & 0.97 \\
\textbf{Ours}
& 54.36 & \cellcolor[HTML]{A9A6D2}\textbf{68.19} & \cellcolor[HTML]{A9A6D2}\textbf{59.35} & \cellcolor[HTML]{E1E2EA}29.61 & \cellcolor[HTML]{A9A6D2}\textbf{52.52} & \cellcolor[HTML]{A9A6D2}\textbf{34.68}
& 40.64 & \cellcolor[HTML]{A9A6D2}\textbf{67.77} & \cellcolor[HTML]{A9A6D2}\textbf{49.77} & \cellcolor[HTML]{A9A6D2}\textbf{13.51} & \cellcolor[HTML]{A9A6D2}\textbf{36.98} & \cellcolor[HTML]{A9A6D2}\textbf{16.48} \\
\bottomrule
\end{tabular}%
}
\end{table*}
\begin{table}[t]
\centering\scriptsize\color{black}
\caption{Precision, recall, and F1 (\%) behind Table 4 (autonomous GPT baselines and \method{} on three ScanNet++ scenes; boxes of the final reconstruction).}
\label{tab:supp:gpt_prf}
\setlength{\tabcolsep}{3pt}
\resizebox{\ifdim\width>\columnwidth\columnwidth\else\width\fi}{!}{%
\begin{tabular}{@{}lcccccc@{}}
\toprule
 & \multicolumn{3}{c}{All objects $\uparrow$} & \multicolumn{3}{c}{Small objects $\uparrow$} \\
\cmidrule(lr){2-4}\cmidrule(l){5-7}
Method & P & R & F1 & P & R & F1 \\
\midrule
GPT-video & 9.36 & 7.02 & 7.34 & 0.00 & 0.00 & 0.00 \\
GPT-3DGS & 38.74 & 22.82 & 28.54 & 6.94 & 1.04 & 1.74 \\
GPT-3DGS+tools & 42.99 & 23.22 & 30.11 & 16.67 & 5.80 & 8.60 \\
GPT-video+tools & 27.26 & 16.61 & 20.11 & 0.00 & 0.00 & 0.00 \\
Ours w/o 3DGS & 26.08 & 25.31 & 25.56 & 11.94 & 9.33 & 10.47 \\
\textbf{Ours} & 57.31 & 56.34 & 56.68 & 34.88 & 44.34 & 38.89 \\
\bottomrule
\end{tabular}}
\end{table}

\begin{table*}[t]
\centering\scriptsize\color{black}
\caption{All objects. P, R, and F1 (\%) of the full-scene comparison at three IoU thresholds (the IoU $0.25$ column is the value reported in Table 1). P, R, and F1 are computed per scene and then averaged; the best value of each column is in bold.}
\label{tab:supp:iou}
\setlength{\tabcolsep}{3pt}
\resizebox{\ifdim\width>\textwidth\textwidth\else\width\fi}{!}{%
\begin{tabular}{lccccccccc}
\toprule
\multirow{2}{*}{Methods} & \multicolumn{3}{c}{IoU $0.1$ $\uparrow$} & \multicolumn{3}{c}{IoU $0.25$ $\uparrow$} & \multicolumn{3}{c}{IoU $0.5$ $\uparrow$} \\
\cmidrule(lr){2-4}\cmidrule(lr){5-7}\cmidrule(lr){8-10}
& P & R & F1 & P & R & F1 & P & R & F1 \\
\midrule
\multicolumn{10}{l}{\textit{ScanNet++ (20 scenes)}} \\
Fire3D~\cite{xia2026fire3d} & 62.43 & 38.75 & 46.76 & 40.29 & 26.00 & 30.81 & 17.38 & 10.54 & 12.77 \\
WorldSculpt~\cite{niu2026worldsculpt} & 62.65 & 47.92 & 53.10 & 42.65 & 34.13 & 36.99 & 20.40 & 15.67 & 16.99 \\
ShapeR~\cite{siddiqui2026shaperrobustconditional3d} & \textbf{85.12} & 30.92 & 44.05 & 65.40 & 23.92 & 33.80 & 36.03 & 13.88 & 19.04 \\
LiteReality~\cite{huang2025litereality} & 80.01 & 25.91 & 37.95 & \textbf{68.06} & 22.10 & 32.34 & \textbf{39.93} & 12.32 & 18.27 \\
LiteReality-Agent~\cite{huang2026literealityagent} & 49.07 & 37.82 & 40.76 & 35.45 & 27.25 & 29.42 & 15.79 & 12.94 & 13.42 \\
\textbf{Ours} & 64.45 & \textbf{80.06} & \textbf{70.17} & 54.36 & \textbf{68.19} & \textbf{59.35} & 28.41 & \textbf{36.23} & \textbf{31.21} \\
\midrule
\multicolumn{10}{l}{\textit{KReal (15 scenes)}} \\
Fire3D~\cite{xia2026fire3d} & \textbf{70.08} & 49.31 & 56.84 & \textbf{53.61} & 38.06 & 43.74 & 27.21 & 19.48 & 22.20 \\
WorldSculpt~\cite{niu2026worldsculpt} & 51.33 & 52.07 & 50.68 & 34.35 & 34.68 & 33.83 & 12.84 & 12.18 & 12.30 \\
ShapeR~\cite{siddiqui2026shaperrobustconditional3d} & 63.90 & 42.21 & 49.82 & 52.00 & 34.93 & 40.94 & 29.27 & 20.01 & 23.37 \\
LiteReality~\cite{huang2025litereality} & 61.65 & 28.53 & 37.76 & 51.69 & 23.89 & 31.58 & \textbf{33.39} & 14.60 & 19.45 \\
LiteReality-Agent~\cite{huang2026literealityagent} & 44.04 & 36.62 & 39.04 & 31.63 & 27.97 & 28.97 & 16.76 & 15.57 & 15.63 \\
\textbf{Ours} & 49.09 & \textbf{79.42} & \textbf{59.27} & 40.64 & \textbf{67.77} & \textbf{49.77} & 23.58 & \textbf{40.80} & \textbf{29.37} \\
\bottomrule
\end{tabular}}
\end{table*}

\begin{table*}[t]
\centering\scriptsize\color{black}
\caption{Small objects (longest side below 0.2\,m). P, R, and F1 (\%) of the full-scene comparison at three IoU thresholds (the IoU $0.25$ column is the value reported in Table 1). P, R, and F1 are computed per scene and then averaged; the best value of each column is in bold.}
\label{tab:supp:iou_small}
\setlength{\tabcolsep}{3pt}
\resizebox{\ifdim\width>\textwidth\textwidth\else\width\fi}{!}{%
\begin{tabular}{lccccccccc}
\toprule
\multirow{2}{*}{Methods} & \multicolumn{3}{c}{IoU $0.1$ $\uparrow$} & \multicolumn{3}{c}{IoU $0.25$ $\uparrow$} & \multicolumn{3}{c}{IoU $0.5$ $\uparrow$} \\
\cmidrule(lr){2-4}\cmidrule(lr){5-7}\cmidrule(lr){8-10}
& P & R & F1 & P & R & F1 & P & R & F1 \\
\midrule
\multicolumn{10}{l}{\textit{ScanNet++ (20 scenes)}} \\
Fire3D~\cite{xia2026fire3d} & 19.36 & 6.99 & 9.78 & 4.27 & 1.26 & 1.89 & 0.00 & 0.00 & 0.00 \\
WorldSculpt~\cite{niu2026worldsculpt} & \textbf{48.98} & 14.49 & 19.71 & \textbf{34.88} & 9.32 & 12.96 & \textbf{9.32} & 2.12 & 2.53 \\
ShapeR~\cite{siddiqui2026shaperrobustconditional3d} & 20.00 & 0.47 & 0.92 & 2.50 & 0.05 & 0.09 & 2.50 & 0.05 & 0.09 \\
LiteReality~\cite{huang2025litereality} & 15.00 & 0.34 & 0.66 & 0.00 & 0.00 & 0.00 & 0.00 & 0.00 & 0.00 \\
LiteReality-Agent~\cite{huang2026literealityagent} & 13.81 & 8.93 & 7.75 & 1.20 & 1.88 & 1.40 & 0.56 & 1.25 & 0.77 \\
\textbf{Ours} & 40.31 & \textbf{67.85} & \textbf{46.66} & 29.61 & \textbf{52.52} & \textbf{34.68} & 7.39 & \textbf{13.99} & \textbf{8.73} \\
\midrule
\multicolumn{10}{l}{\textit{KReal (15 scenes)}} \\
Fire3D~\cite{xia2026fire3d} & 27.56 & 12.54 & 15.12 & 4.72 & 2.17 & 2.60 & 0.00 & 0.00 & 0.00 \\
WorldSculpt~\cite{niu2026worldsculpt} & \textbf{28.30} & 23.39 & 18.65 & 11.69 & 11.07 & 8.74 & 6.23 & 5.17 & \textbf{4.04} \\
ShapeR~\cite{siddiqui2026shaperrobustconditional3d} & 20.00 & 4.95 & 6.97 & 13.33 & 1.06 & 1.94 & \textbf{6.67} & 0.74 & 1.33 \\
LiteReality~\cite{huang2025litereality} & 11.11 & 1.37 & 2.28 & 4.44 & 0.99 & 1.56 & 0.00 & 0.00 & 0.00 \\
LiteReality-Agent~\cite{huang2026literealityagent} & 5.20 & 3.44 & 4.05 & 1.00 & 0.99 & 0.97 & 0.00 & 0.00 & 0.00 \\
\textbf{Ours} & 17.50 & \textbf{57.87} & \textbf{22.29} & \textbf{13.51} & \textbf{36.98} & \textbf{16.48} & 2.60 & \textbf{11.43} & 3.62 \\
\bottomrule
\end{tabular}}
\end{table*}

\section{Additional Results}
\label{supp:results}

\subsection{Object Recovery}

\begin{table*}[t]
\centering
\color{black}
\caption{Comparison with 3D bounding-box detection baselines on ScanNet++ and KReal, reporting P, R, and F1 (\%) for all and small objects and 3D IoU. Results are averaged over 20 ScanNet++ scenes and 15 KReal scenes. The best and second-best value of each metric are highlighted with \colorbox[HTML]{A9A6D2}{\strut deep purple} and \colorbox[HTML]{E1E2EA}{\strut light purple} cell backgrounds, respectively.}
\label{tab:supp:box_detection}
\setlength{\tabcolsep}{3pt}
\renewcommand{\arraystretch}{1.15}
\resizebox{\ifdim\width>0.8\textwidth 0.8\textwidth\else\width\fi}{!}{%
\begin{tabular}{*{15}{>{\color{black}}c}}
\toprule
\multirow{3}{*}{Methods}
& \multicolumn{7}{c}{ScanNet++}
& \multicolumn{7}{c}{KReal} \\
\cmidrule(lr){2-8}\cmidrule(lr){9-15}
& \multicolumn{3}{c}{All Objects (\%)$\uparrow$} & \multicolumn{3}{c}{Small Objects (\%)$\uparrow$} &
& \multicolumn{3}{c}{All Objects (\%)$\uparrow$} & \multicolumn{3}{c}{Small Objects (\%)$\uparrow$} & \\
\cmidrule(lr){2-4}\cmidrule(lr){5-7}\cmidrule(lr){9-11}\cmidrule(lr){12-14}
& P & R & F1 & P & R & F1 & 3D IoU
& P & R & F1 & P & R & F1 & 3D IoU \\
\midrule
Boxer~\cite{detone2026boxer}
& \cellcolor[HTML]{A9A6D2}\textbf{71.98} & \cellcolor[HTML]{E1E2EA}25.06 & \cellcolor[HTML]{E1E2EA}36.28 & 0.00 & 0.00 & 0.00 & 40.04
& \cellcolor[HTML]{E1E2EA}56.13 & 28.44 & 36.77 & 5.56 & 1.23 & 1.97 & 36.82 \\
EFM3D~\cite{straub2024efm3d}
& 61.04 & 23.48 & 32.68 & \cellcolor[HTML]{E1E2EA}5.00 & \cellcolor[HTML]{E1E2EA}0.05 & \cellcolor[HTML]{E1E2EA}0.09 & \cellcolor[HTML]{E1E2EA}40.49
& 50.84 & \cellcolor[HTML]{E1E2EA}34.66 & \cellcolor[HTML]{E1E2EA}40.44 & \cellcolor[HTML]{E1E2EA}13.33 & \cellcolor[HTML]{E1E2EA}1.80 & \cellcolor[HTML]{E1E2EA}3.03 & \cellcolor[HTML]{E1E2EA}39.41 \\
SceneScript~\cite{avetisyan2024scenescript}
& \cellcolor[HTML]{E1E2EA}64.67 & 12.21 & 18.89 & 0.00 & 0.00 & 0.00 & 31.45
& \cellcolor[HTML]{A9A6D2}\textbf{76.15} & 9.53 & 15.55 & 0.00 & 0.00 & 0.00 & 22.40 \\
WildDet3D~\cite{huang2026wilddet3d}
& 9.03 & 5.74 & 6.62 & 0.00 & 0.00 & 0.00 & 8.90
& 1.45 & 3.48 & 2.01 & 6.67 & 0.74 & 1.33 & 6.12 \\
\textbf{Ours}
& 54.36 & \cellcolor[HTML]{A9A6D2}\textbf{68.19} & \cellcolor[HTML]{A9A6D2}\textbf{59.35} & \cellcolor[HTML]{A9A6D2}\textbf{29.61} & \cellcolor[HTML]{A9A6D2}\textbf{52.52} & \cellcolor[HTML]{A9A6D2}\textbf{34.68} & \cellcolor[HTML]{A9A6D2}\textbf{56.61}
& 40.64 & \cellcolor[HTML]{A9A6D2}\textbf{67.77} & \cellcolor[HTML]{A9A6D2}\textbf{49.77} & \cellcolor[HTML]{A9A6D2}\textbf{13.51} & \cellcolor[HTML]{A9A6D2}\textbf{36.98} & \cellcolor[HTML]{A9A6D2}\textbf{16.48} & \cellcolor[HTML]{A9A6D2}\textbf{62.11} \\
\bottomrule
\end{tabular}%
}
\end{table*}

\paragraph{\new{Comparison with 3D object detectors.}}
\label{supp:results:detection}
Table~\ref{tab:supp:box_detection} compares boxes fitted to our reconstructed
meshes with predictions from dedicated 3D object detectors. On the 20
ScanNet++ scenes, \method{} achieves an all-object F1 of 59.35\%, compared
with 36.28\% for Boxer, the strongest detector on this dataset. On the 15
KReal scenes, \method{} achieves 49.77\%, compared with 40.44\% for EFM3D.
For small objects, \method{} achieves F1 scores of 34.68\% on ScanNet++
and 16.48\% on KReal. The best detector scores are 0.09\% and 3.03\%,
respectively.

\paragraph{Precision and recall.}
Table~\ref{tab:supp:main_prf} reports precision, recall, and F1 for the
multi-view reconstruction comparison in Table 1.
Among these methods, \method{} achieves the highest recall and F1 on both
datasets for all objects and for small objects. Its all-object precision
is lower than that of ShapeR and LiteReality on ScanNet++ and lower than
that of Fire3D, ShapeR, and LiteReality on KReal. On ScanNet++, however,
\method{} recovers 68.19\% of the reference objects, compared with
23.92\% for ShapeR and 22.10\% for LiteReality. For small objects on
ScanNet++, \method{} ranks second in precision (29.61\%) to WorldSculpt
(34.88\%) and achieves substantially higher recall (52.52\% versus
9.32\%).
This mainly reflects how many objects each method reports. ShapeR and
LiteReality are conservative: judging from their precision and recall, they
output fewer than half as many boxes as there are reference objects, mostly
large furniture, which gives a high precision at the cost of a low recall.
\method{} reports more than twice as many boxes, including small and less
prominent objects, so some of its additional predictions are inevitably
wrong.

The reference boxes are fitted to incomplete laser-scan meshes on
ScanNet++ and annotated manually on KReal. A prediction of a real
object missing from the annotations counts as a false positive. We did
not manually verify unmatched predictions, so we cannot quantify how
much annotation coverage affects the reported precision.

Table~\ref{tab:supp:gpt_prf} gives the corresponding results for the
autonomous-agent comparison in Table 4.
In this comparison, \method{} achieves the highest all-object precision
(57.31\%), recall, and F1.

\paragraph{Sensitivity to the IoU threshold.}
Tables~\ref{tab:supp:iou} and~\ref{tab:supp:iou_small} report precision,
recall, and F1 at IoU thresholds of 0.1, 0.25, and 0.5. We use 0.25
for the main comparison. On ScanNet++, \method{} achieves the highest F1
at all three thresholds, both overall and for small objects. On KReal,
\method{} also leads in overall F1 at all three thresholds and in
small-object F1 at 0.1 and 0.25. At 0.5, WorldSculpt achieves higher
small-object precision and a slightly higher F1 (4.04\% versus 3.62\%),
while \method{} retains more than twice WorldSculpt's recall
(11.43\% versus 5.17\%).

\begin{table}[t]
\centering\scriptsize\color{black}
\caption{One-sided surface accuracy (Acc, m; lower is better) on the reference objects matched by both the baseline and \method{} (20 ScanNet++ scenes): mean, median, and share of sampled points within 5\,cm.}
\label{tab:supp:objshape}
\setlength{\tabcolsep}{3pt}
\resizebox{\ifdim\width>\columnwidth\columnwidth\else\width\fi}{!}{%
\begin{tabular}{@{}lccccc@{}}
\toprule
 & & \multicolumn{2}{c}{Baseline} & \multicolumn{2}{c}{\method{}} \\
\cmidrule(lr){3-4}\cmidrule(l){5-6}
Baseline & Shared & Mean / median & $\leq$5\,cm & Mean / median & $\leq$5\,cm \\
\midrule
Fire3D & 348 & 0.093 / 0.070 & 45.5\% & 0.060 / 0.046 & 65.8\% \\
WorldSculpt & 434 & 0.062 / 0.040 & 68.8\% & 0.051 / 0.039 & 70.7\% \\
ShapeR & 292 & 0.088 / 0.071 & 55.9\% & 0.058 / 0.044 & 67.6\% \\
LiteReality & 263 & 0.092 / 0.077 & 48.4\% & 0.065 / 0.046 & 64.5\% \\
LiteReality-Agent & 295 & 0.095 / 0.084 & 45.0\% & 0.063 / 0.045 & 65.7\% \\
\bottomrule
\end{tabular}}
\end{table}

\subsection{Reconstruction Quality}

\paragraph{Surface accuracy on shared instances.}
Table~\ref{tab:supp:objshape} compares \method{} with each baseline on
the reference objects \textbf{that both methods recover}. We use the
class-agnostic box matching protocol from
Table 1, with IoU $\geq 0.25$ and room
structure excluded. For each matched prediction, we sample 20,000 points
on its mesh and measure their distances to the matched reference
surface. We report this one-sided distance because the reference meshes
are incomplete. Each row uses a different set of shared instances, so
the two methods should be compared within each row.

\subsection{Controlled Pipeline Comparisons}

\paragraph{Object inventory construction.}
Table~\ref{tab:supp:inventory_baselines} compares our measured inventory with two alternative methods for obtaining object boxes on the three scenes used for the controlled comparisons.
The first four rows use Gemini detections as box prompts for Boxer~\cite{detone2026boxer}, with Boxer's default confidence threshold. We consolidate boxes with the same name across frames using 3D non-maximum suppression at an IoU threshold of 0.25. These variants omit VLM grouping, inventory auditing, and 3DGS-based measurement. The \emph{All-object detections} row uses only the first Gemini pass, which searches for objects of all sizes. The next two rows test separate changes to this baseline. \emph{+ small-object detections} adds detections from a second pass dedicated to small objects. \emph{Keep boxes seen in $\geq 2$ frames} removes boxes supported by only one frame, since these are often false detections. The fourth row combines both changes. All rules were fixed before evaluation.
The next two rows use the official MaskClustering~\cite{yan2024maskclustering} implementation with posed iPhone RGB frames, LiDAR depth, and a scene point cloud fused from that depth (Table~\ref{tab:supp:inputs}). MaskClustering groups CropFormer masks across views and produces one yaw-oriented box per 3D instance. We use a locally available CropFormer checkpoint and evaluate the boxes using class-agnostic matching. The \emph{Default settings} row uses the original configuration without tuning on the reference annotations. The \emph{+ size filter} row also removes instances whose longest side exceeds 3\,m or whose shortest side is below 2\,cm. We fixed the filter before evaluation and ran each configuration once.

\begin{table}[t]
\centering\scriptsize\color{black}
\caption{Inventory baselines on three ScanNet++ scenes (mean over scenes), with the alignment of Table 1.}
\label{tab:supp:inventory_baselines}
\setlength{\tabcolsep}{3pt}
\resizebox{\ifdim\width>\columnwidth\columnwidth\else\width\fi}{!}{%
\begin{tabular}{@{}lcccccc@{}}
\toprule
 & \multicolumn{3}{c}{All objects $\uparrow$} & \multicolumn{3}{c}{Small objects $\uparrow$} \\
\cmidrule(lr){2-4}\cmidrule(l){5-7}
Variant & P & R & F1 & P & R & F1 \\
\midrule
\multicolumn{7}{l}{\textit{Gemini 2D detections lifted to 3D with Boxer}} \\
All-object detections & 19.37 & 50.95 & 28.00 & 9.87 & 33.47 & 15.25 \\
\quad + small-object detections & 16.31 & 52.95 & 24.86 & 6.66 & 35.65 & 11.21 \\
\quad keep boxes seen in $\geq$2 frames & 43.60 & 40.71 & 37.91 & 17.59 & 23.91 & 20.26 \\
\quad + small-object detections, seen in $\geq$2 frames & 41.32 & 41.42 & 36.93 & 14.71 & 23.91 & 18.19 \\
\midrule
\multicolumn{7}{l}{\textit{MaskClustering~\cite{yan2024maskclustering}, 3D instance proposals}} \\
Default settings & 32.97 & 33.02 & 32.66 & 18.30 & 9.33 & 11.73 \\
\quad + size filter & 33.60 & 32.07 & 32.56 & 19.60 & 9.33 & 12.18 \\
\midrule
Ours & 57.31 & 56.34 & 56.68 & 34.88 & 44.34 & 38.89 \\
\bottomrule
\end{tabular}}
\end{table}

\paragraph{Open-weight VLMs for object detection.}
We test whether Qwen2.5-VL can replace Gemini~3 Flash for object detection. We compare Gemini with the 72B and 7B versions of Qwen on the same keyframes from three ScanNet++ scenes (Table~\ref{tab:supp:openvlm}).

All three models start with the same layout instances and use the same steps after detection. SAM3 produces a mask for each predicted box when possible. We lift each mask into the 3DGS scene and merge detections that have the same name and whose 3D centers are within 0.3\,m of each other. Variant~a keeps all resulting groups. Variant~b keeps a group only if it contains detections from at least two keyframes. This approximates the full pipeline's removal of single-frame fragments. Both variants omit VLM grouping, duplicate review, object review, and the final audit.

We made two changes to run Qwen. First, we asked it to return boxes in its own pixel-coordinate format and converted them to the format used by our pipeline. Second, we sent one frame per request because the 7B model repeated its answer for the first frame when given two frames together. About 44\% of Qwen's responses needed formatting corrections before the program could read them. For the 7B model, 6 of 451 responses remained unreadable after correction. SAM3 also failed to produce a mask for about 11\% of Qwen's boxes, compared with 0.3\% of Gemini's.

With the two-frame requirement (variant~b), Qwen-72B scored close to Gemini on both all-object F1 (42.1 versus 44.1) and small-object F1 (25.0 versus 26.0). Qwen-7B achieved a similar all-object F1 to Qwen-72B (42.3), but its small-object F1 was lower (20.6). Requiring two-frame support improved all-object F1 for every model: scores rose by 4.4 to 6.8 points, including a rise from 37.3 to 44.1 for Gemini.

These results show that Qwen can serve as the detector in this simplified pipeline. We tested each configuration once per scene, so small score differences should be interpreted cautiously. Qwen's performance in the full pipeline remains untested.

\paragraph{Incremental discovery of new object names.}
We test a simplified strategy inspired by ReplicateAnyScene~\cite{dong2026replicateanyscene}. Gemini~3 Flash processes 20 evenly spaced keyframes per scene in temporal order. For each frame, it receives a list of previously detected object names and is asked to detect objects with new names. We segment, lift, and merge these detections using the steps described above. This variant skips the close-up pass, layout expert, audit, and category-vocabulary stage.

With one run per scene, this variant achieves an all-object F1 of 23.7 and a small-object F1 of 11.9, compared with 56.68 and 38.89 for \method{} (Table~\ref{tab:supp:inventory_baselines}). Asking only for new names can miss repeated instances. Once ``chair'' is on the list, for example, the model is no longer asked to find additional chairs. ReplicateAnyScene addresses this by using the discovered names to segment and track instances across the video with SAM3. Our variant omits that step, so these results apply only to the simplified strategy evaluated here.

\begin{table}[t]
\centering\scriptsize\color{black}
\caption{Detection variants on three ScanNet++ scenes (mean over scenes), P, R, and F1 (\%). The first block uses one program-only path; \emph{b} keeps clusters seen in at least two keyframes, \emph{a} keeps all clusters.}
\label{tab:supp:openvlm}
\setlength{\tabcolsep}{3pt}
\resizebox{\ifdim\width>\columnwidth\columnwidth\else\width\fi}{!}{%
\begin{tabular}{@{}lcccccc@{}}
\toprule
 & \multicolumn{3}{c}{All objects $\uparrow$} & \multicolumn{3}{c}{Small objects $\uparrow$} \\
\cmidrule(lr){2-4}\cmidrule(l){5-7}
Detection & P & R & F1 & P & R & F1 \\
\midrule
Layout expert only & 61.7 & 23.1 & 32.7 & 34.8 & 13.8 & 19.7 \\
Gemini 3 Flash, b & 44.2 & 44.8 & 44.1 & 30.9 & 22.8 & 26.0 \\
Qwen2.5-VL-72B, b & 46.5 & 39.6 & 42.1 & 33.0 & 20.3 & 25.0 \\
Qwen2.5-VL-7B, b & 51.5 & 36.8 & 42.3 & 29.3 & 15.9 & 20.6 \\
Gemini 3 Flash, a & 30.2 & 49.3 & 37.3 & 16.7 & 25.4 & 20.1 \\
Qwen2.5-VL-72B, a & 28.8 & 46.1 & 35.3 & 17.4 & 23.8 & 20.0 \\
Qwen2.5-VL-7B, a & 32.2 & 46.7 & 37.9 & 15.6 & 22.8 & 18.4 \\
\midrule
\shortstack[l]{Incremental new-name discovery\\(Gemini 3 Flash)} & 28.8 & 20.5 & 23.7 & 19.6 & 8.5 & 11.9 \\
\bottomrule
\end{tabular}}
\end{table}

\begin{table*}[t]
\centering\scriptsize\color{black}
\caption{Outcome of the reference objects (\%) at IoU 0.25, 20 ScanNet++ scenes; the shares are computed per scene and averaged over the scenes. Missed$\downarrow$ (no predicted box matches or covers it), mislocalized$\downarrow$, and wrong shape$\downarrow$ are not correct outcomes; correct$\uparrow$ is the remainder, including objects covered by a box matched to another object.}
\label{tab:supp:errdecomp}
\setlength{\tabcolsep}{2pt}
\resizebox{\ifdim\width>\textwidth\textwidth\else\width\fi}{!}{%
\begin{tabular}{@{}lcccccccc@{}}
\toprule
 & \multicolumn{4}{c}{All objects} & \multicolumn{4}{c}{Small objects} \\
\cmidrule(lr){2-5}\cmidrule(l){6-9}
Method & Missed & Mislocalized & Wrong shape & Correct & Missed & Mislocalized & Wrong shape & Correct \\
\midrule
Fire3D & 74.0 & 13.5 & 7.2 & 5.4 & 98.7 & 1.3 & 0.0 & 0.0 \\
WorldSculpt & 65.9 & 16.5 & 4.2 & 13.4 & 90.7 & 7.0 & 0.0 & 2.3 \\
ShapeR & 76.1 & 8.2 & 5.8 & 10.0 & 100.0 & 0.0 & 0.0 & 0.0 \\
LiteReality & 77.9 & 8.0 & 6.2 & 7.9 & 100.0 & 0.0 & 0.0 & 0.0 \\
LiteReality-Agent & 72.8 & 13.6 & 6.1 & 7.5 & 98.1 & 0.6 & 0.0 & 1.2 \\
\midrule
\textbf{\method{}} & 31.8 & 32.8 & 7.0 & 28.4 & 47.5 & 38.0 & 0.0 & 14.5 \\
\bottomrule
\end{tabular}}
\end{table*}

\begin{table*}[t]
\centering\scriptsize\color{black}
\caption{Causes of missed reference objects at IoU 0.25 on ScanNet++.
Counts are pooled across scenes. Parentheses show mean per-scene
percentages among missed objects.
Columns (a)--(e) indicate the last pipeline stage reached.}
\label{tab:supp:misscauses}
\setlength{\tabcolsep}{2pt}
\resizebox{\ifdim\width>\textwidth\textwidth\else\width\fi}{!}{%
\begin{tabular}{@{}lcccccc@{}}
\toprule
 & & \multicolumn{2}{c}{2D Detection error} & \multicolumn{3}{c}{3D BBox error} \\
\cmidrule(lr){3-4}\cmidrule(l){5-7}
Objects & Missed & (a) Not visible & (b) No 2D box & (c) No mask/lift & (d) Grouping & (e) Box error \\
\midrule
All & 763 & 69 (5.9) & 69 (6.4) & 49 (2.2) & 189 (25.4) & 387 (60.1) \\
Small & 286 & 43 (8.5) & 26 (3.1) & 23 (2.0) & 81 (35.1) & 113 (51.3) \\
\bottomrule
\end{tabular}}
\end{table*}

\begin{figure*}[t]
  \centering
  \includegraphics[width=0.9\textwidth]{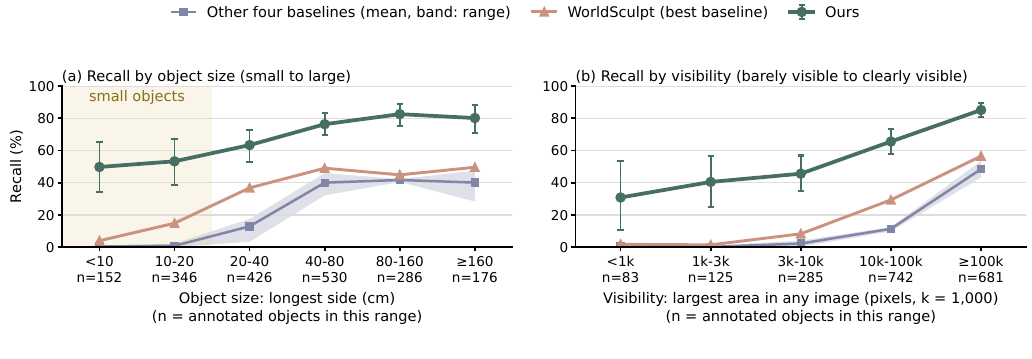}
  \caption{Recall by object size (a) and by visibility (b) at IoU 0.25, averaged over the 20 ScanNet++ scenes. Size is the longest side of the reference object; visibility is the largest area (in pixels) the object covers in any image. $n$ is the number of annotated (reference) objects in each range, i.e., the denominator of recall; it is identical for all methods. Error bars show 95\% bootstrap intervals over scenes.}
  \label{fig:recall_size_full}
\end{figure*}

\paragraph{Error decomposition.}
Table~\ref{tab:supp:errdecomp} assigns each reference object in the 20 ScanNet++ scenes to one of four categories. We first match boxes at IoU 0.25, then classify the outcomes as follows.
\begin{itemize}
    \item \emph{Missed.} No predicted box matches or covers the object.
    \item \emph{Mislocalized.} The object is matched with box IoU below 0.5.
    \item \emph{Wrong shape.} The object is matched with box IoU of at least 0.5, but its mean prediction-to-reference surface distance exceeds 5\,cm.
    \item \emph{Correct.} All other objects, including objects that are not matched but are covered by a box matched to another object.
\end{itemize}

The main improvement is fewer missed objects. The baselines miss
66--78\% of all reference objects and 91--100\% of small objects,
compared with 32\% and 48\% for \method{}, respectively. Localization
remains a major source of error. For \method{}, mislocalized objects
account for 33\% of the references, approximately as many as missed
objects (32\%). Further gains therefore require both finding the
remaining objects and improving the placement and size of recovered
ones.
Every method is evaluated on all 1,916 reference objects, including
498 small objects. We compute category percentages per scene and
average them over the 20 scenes, following the matching protocols in
Tables~\ref{tab:supp:iou} and~\ref{tab:supp:iou_small}.
The shape-error category provides limited evidence about small-object
geometry. It includes only matched objects with box IoU of at least
0.5, and the prediction-to-reference surface distance rarely exceeds
the 5\,cm threshold for small objects. Incomplete reference meshes
also affect this distance. A zero in this column therefore means
only that none of the evaluated objects exceeds the threshold.

\paragraph{Where missed objects are lost.}
We trace missed reference objects through the saved pipeline outputs
to identify where they are lost (Table~\ref{tab:supp:misscauses}).
Most losses occur after detection. The largest share (60.1\% of
misses) is box error: the object is removed during review and layout
processing (17.7\%), or its final box overlaps the reference but is too
inaccurate to reach IoU 0.25 (42.5\%). Another 25.4\% are merged with
neighboring instances during grouping. The remaining misses arise from
limited visibility, missing detections, or incorrect lifting into 3D.

For small objects, merging is particularly common, accounting for
35.1\% of misses. These results suggest that better instance grouping,
inventory review, and localization could recover many objects already
detected in the images. Percentages are averaged over scenes, and the
attribution is approximate because it is reconstructed from stage logs.

\paragraph{Recall by size and visibility.}
Figure~\ref{fig:recall_size_full} reports recall at IoU 0.25 by object
size and visible image area. We measure visibility by ray casting the
reference mesh into the camera frames and taking the largest visible
pixel count for each object. Recall is computed per scene and averaged
over scenes containing objects in each bin.
Most missed objects are visible in at least one frame. Among objects
missed by \method{}, 93\% occupy at least 1,000 pixels in some frame,
and 84\% occupy at least 3,000 pixels. For missed small objects, these
shares are 91\% and 72\%, respectively. Across the baselines, 95--96\%
of missed objects and 93--94\% of missed small objects reach at least
1,000 visible pixels.
Even when objects occupy 1,000--10,000 pixels, baseline recall remains
low. The highest score in these bins is 8.3\%, achieved by WorldSculpt
in the 3,000--10,000-pixel bin. The 1,000--3,000 and 3,000--10,000 bins
contain 125 and 285 reference objects, respectively, so their recall
estimates should be interpreted with these sample sizes in mind.
These results suggest that limited image visibility alone does not
explain most misses.

\subsection{Qualitative results}
\begin{figure*}[p]
\centering
\begingroup
\setlength{\tabcolsep}{0pt}
\renewcommand{\arraystretch}{1}
\def\suppcellwidth{\dimexpr(\textwidth-14pt)/8\relax}
\begin{tabular}{@{}c@{\hspace{2pt}}c@{\hspace{2pt}}c@{\hspace{2pt}}c@{\hspace{2pt}}c@{\hspace{2pt}}c@{\hspace{2pt}}c@{\hspace{2pt}}c@{}}
\makebox[\suppcellwidth][c]{\scriptsize \shortstack{RGB\\Capture}} & \makebox[\suppcellwidth][c]{\scriptsize SceneGen} & \makebox[\suppcellwidth][c]{\scriptsize SceneMaker} & \makebox[\suppcellwidth][c]{\scriptsize MIDI} & \makebox[\suppcellwidth][c]{\scriptsize Gen3DSR} & \makebox[\suppcellwidth][c]{\scriptsize SAM3D} & \makebox[\suppcellwidth][c]{\scriptsize RecGen} & \makebox[\suppcellwidth][c]{\scriptsize \textbf{Ours}} \\[3pt]
\includegraphics[width=\suppcellwidth]{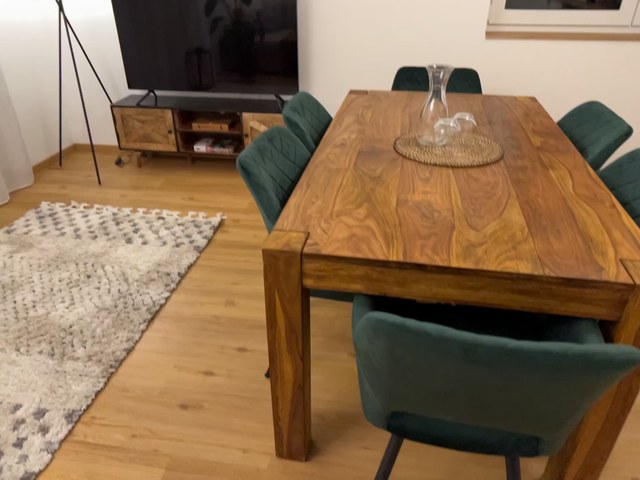} &
\includegraphics[width=\suppcellwidth]{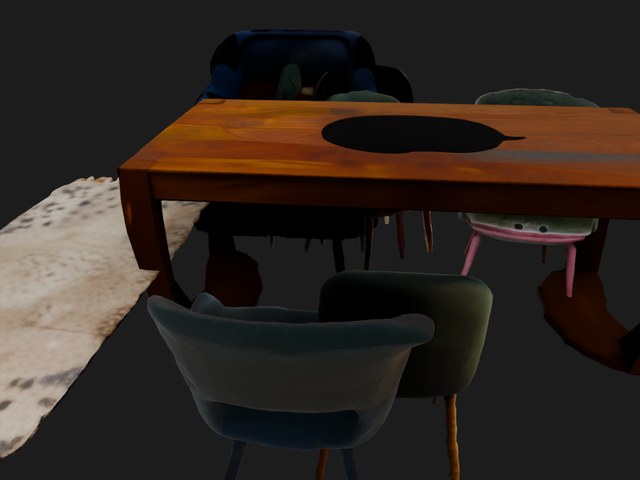} &
\includegraphics[width=\suppcellwidth]{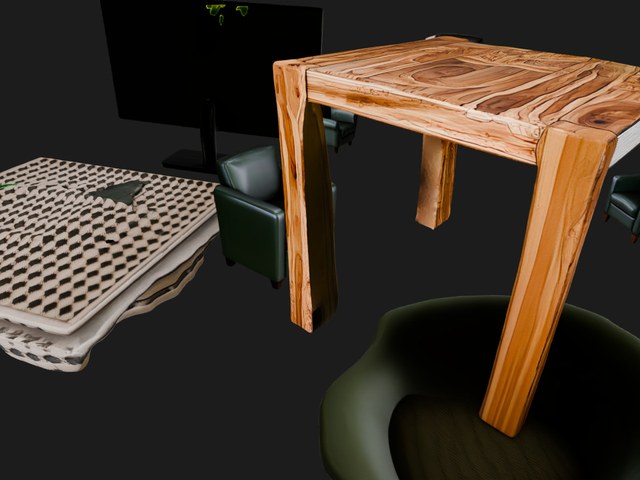} &
\includegraphics[width=\suppcellwidth]{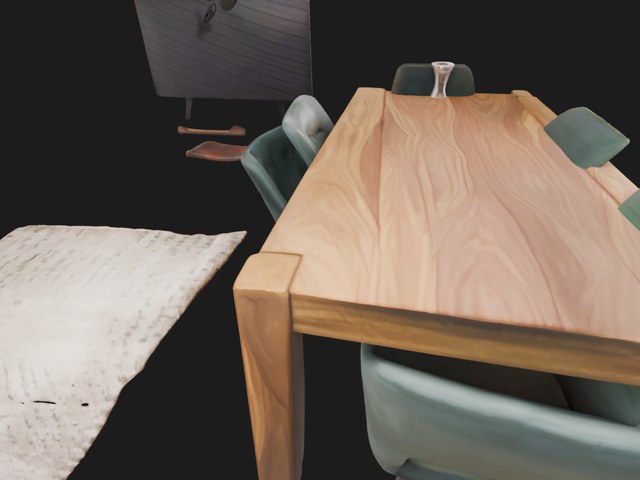} &
\includegraphics[width=\suppcellwidth]{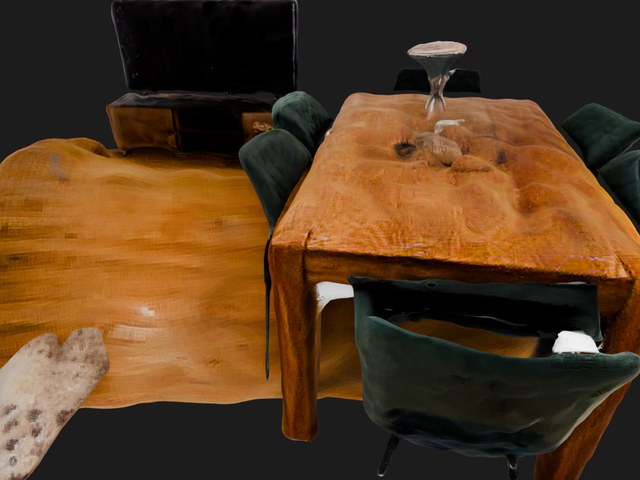} &
\includegraphics[width=\suppcellwidth]{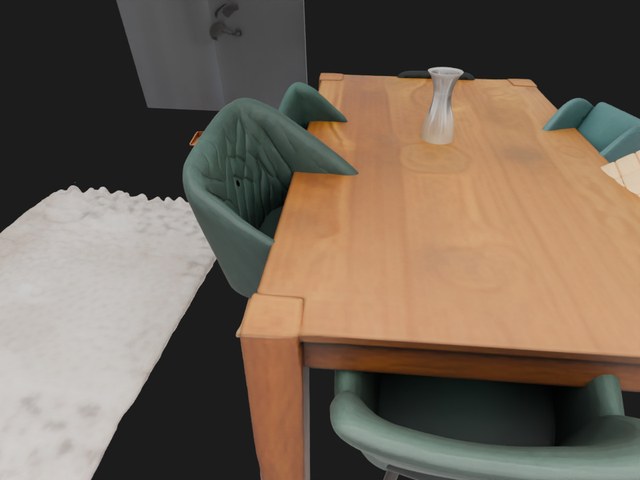} &
\includegraphics[width=\suppcellwidth]{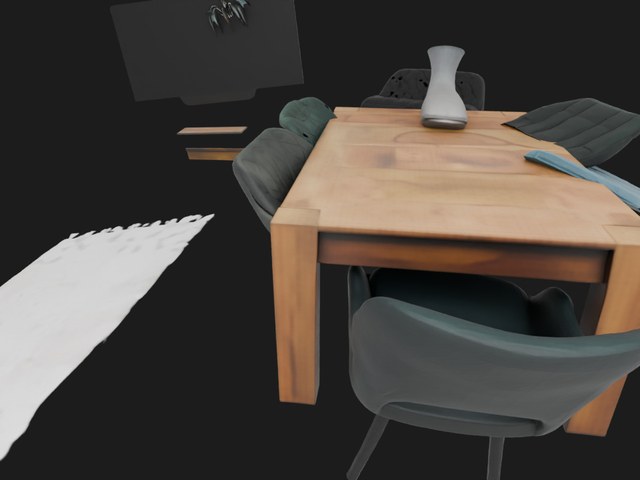} &
\includegraphics[width=\suppcellwidth]{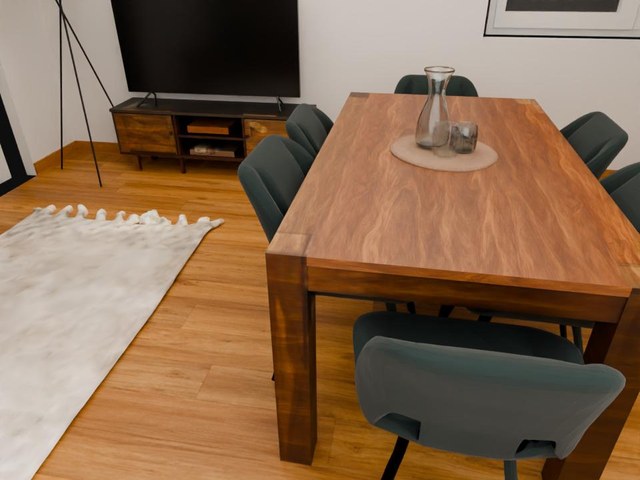} \\[2pt]
\includegraphics[width=\suppcellwidth]{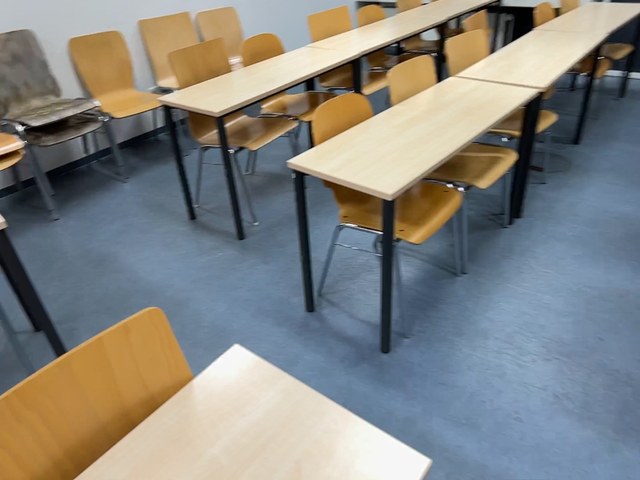} &
\includegraphics[width=\suppcellwidth]{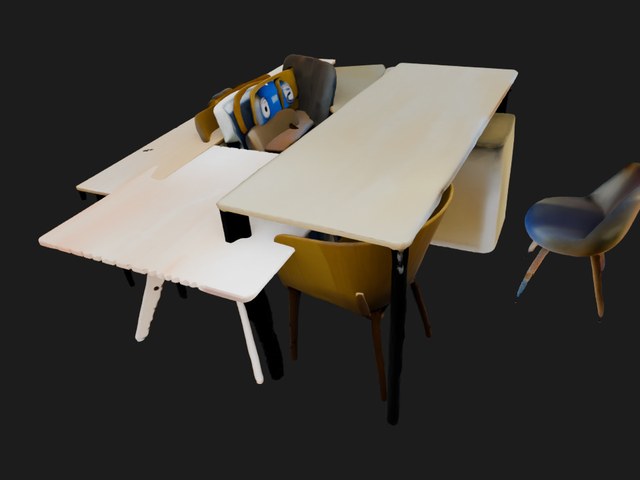} &
\includegraphics[width=\suppcellwidth]{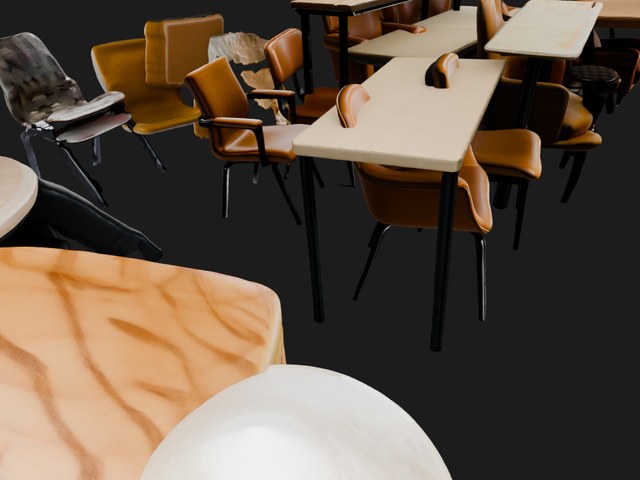} &
\includegraphics[width=\suppcellwidth]{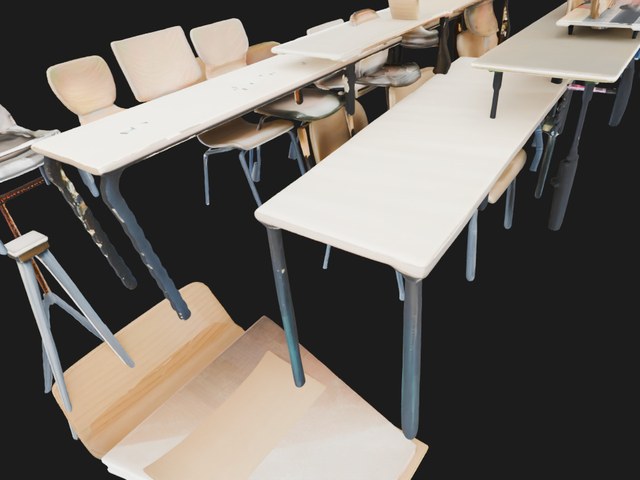} &
\includegraphics[width=\suppcellwidth]{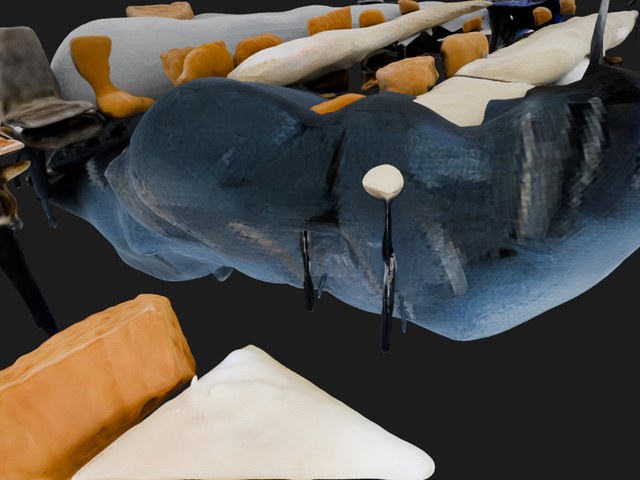} &
\includegraphics[width=\suppcellwidth]{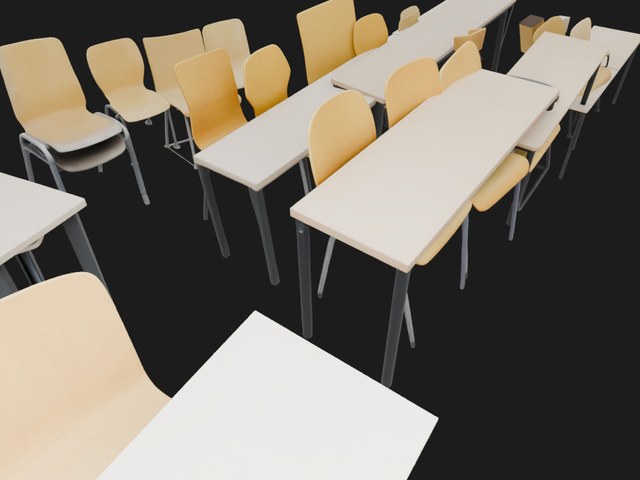} &
\includegraphics[width=\suppcellwidth]{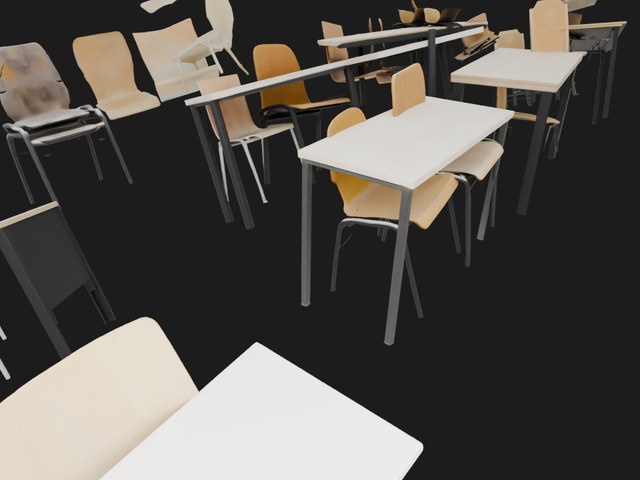} &
\includegraphics[width=\suppcellwidth]{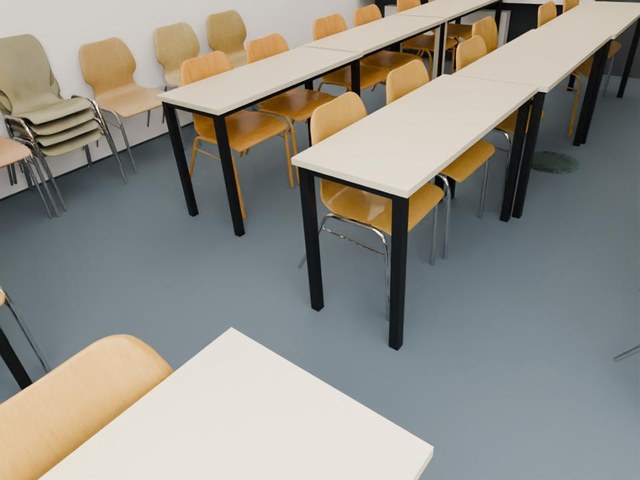} \\[2pt]
\includegraphics[width=\suppcellwidth]{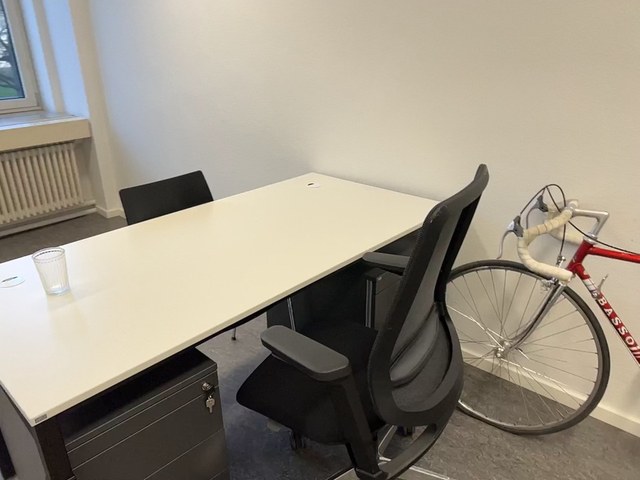} &
\includegraphics[width=\suppcellwidth]{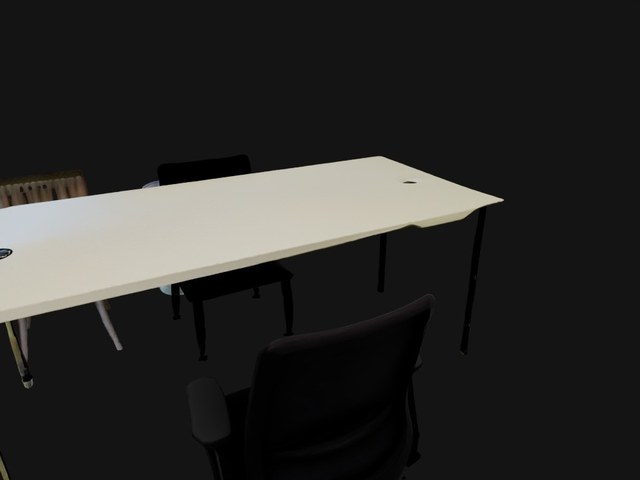} &
\includegraphics[width=\suppcellwidth]{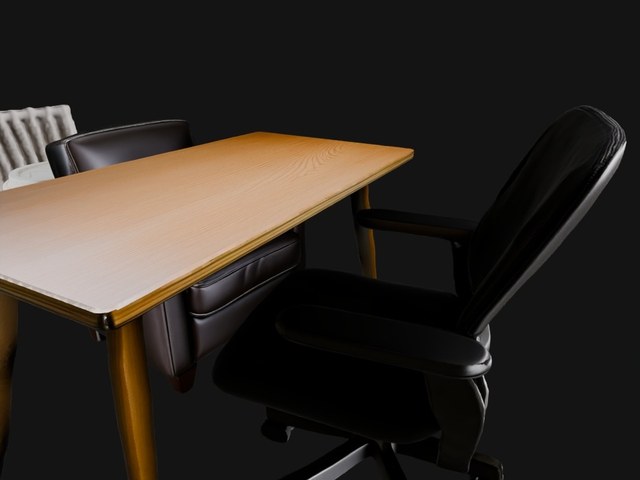} &
\includegraphics[width=\suppcellwidth]{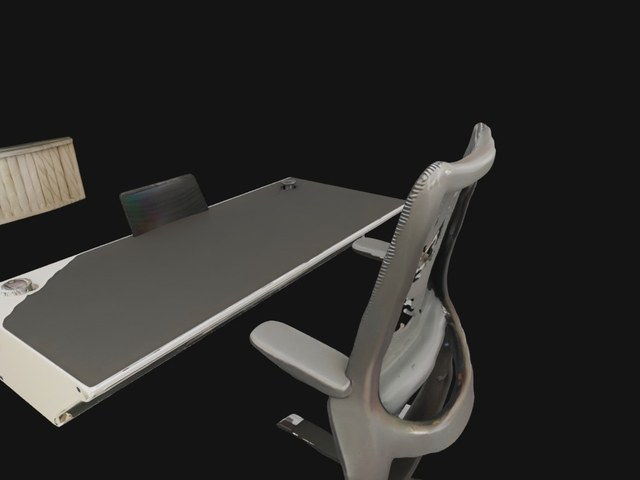} &
\includegraphics[width=\suppcellwidth]{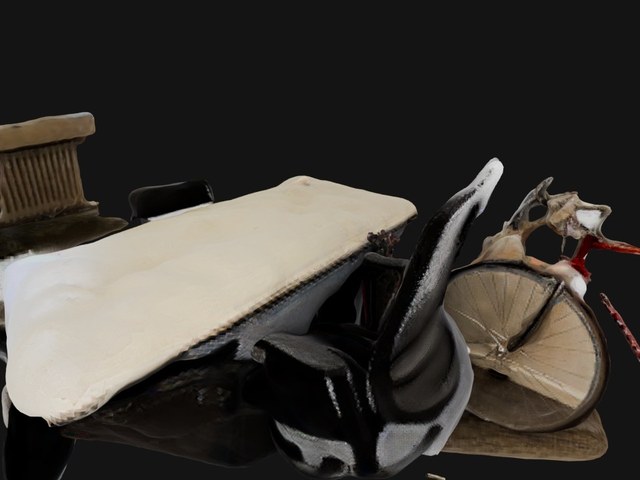} &
\includegraphics[width=\suppcellwidth]{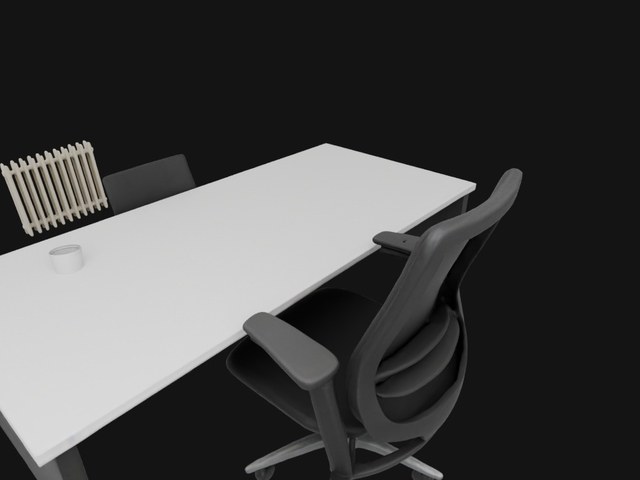} &
\includegraphics[width=\suppcellwidth]{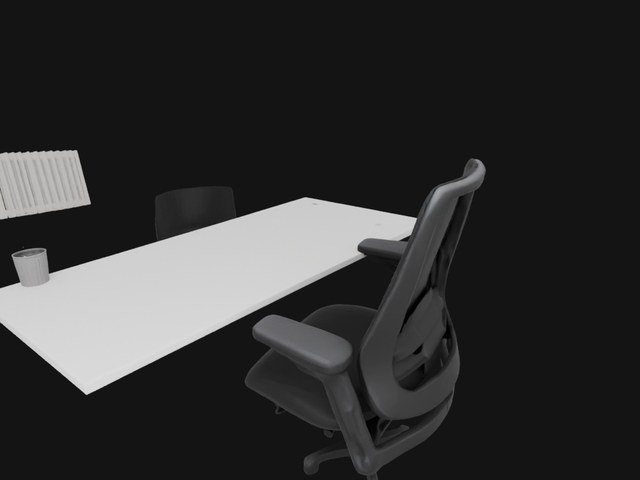} &
\includegraphics[width=\suppcellwidth]{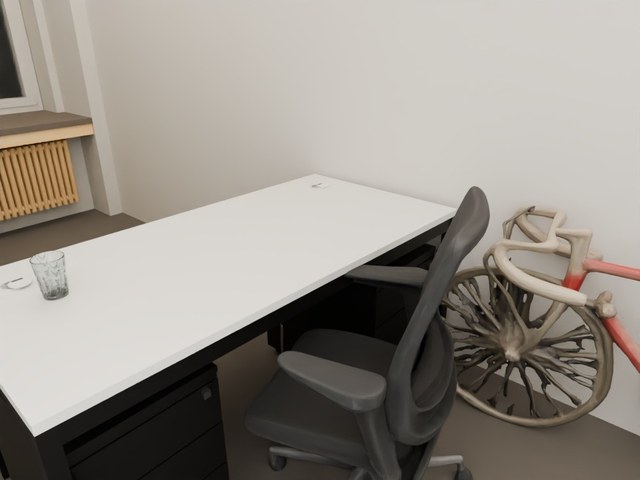} \\[2pt]
\includegraphics[width=\suppcellwidth]{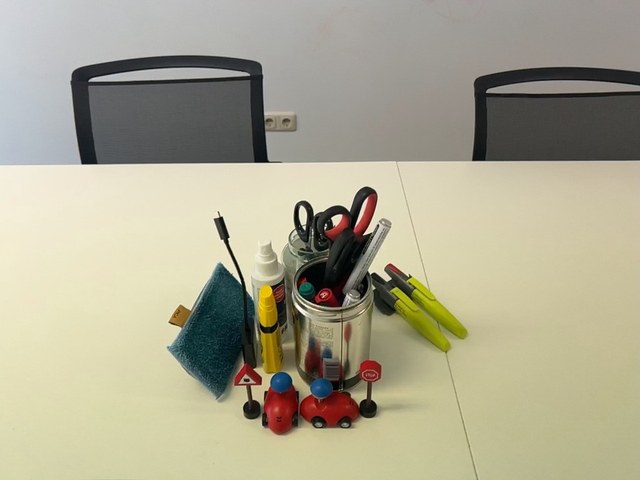} &
\includegraphics[width=\suppcellwidth]{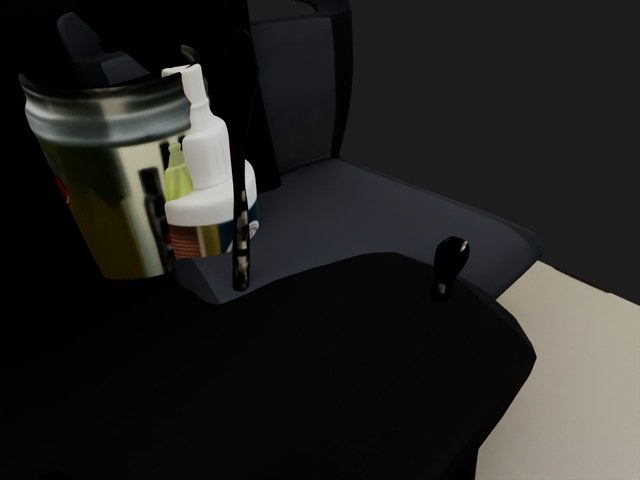} &
\includegraphics[width=\suppcellwidth]{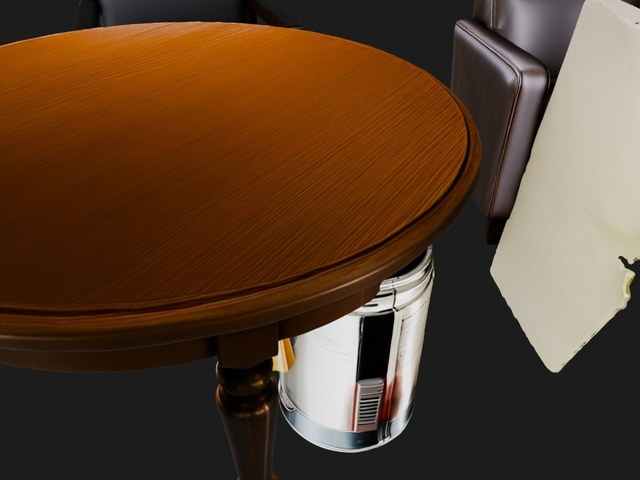} &
\includegraphics[width=\suppcellwidth]{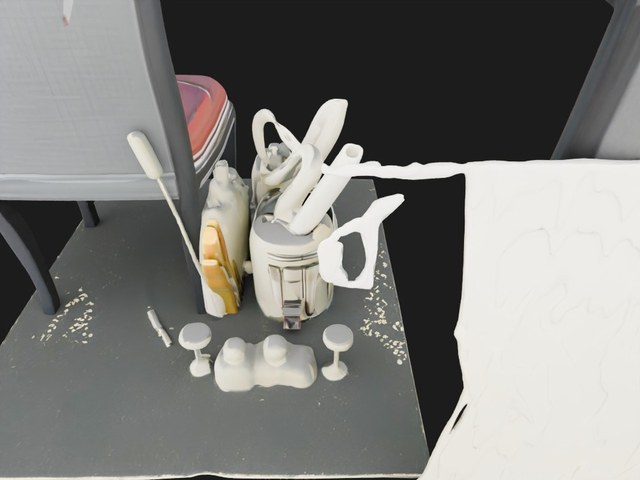} &
\includegraphics[width=\suppcellwidth]{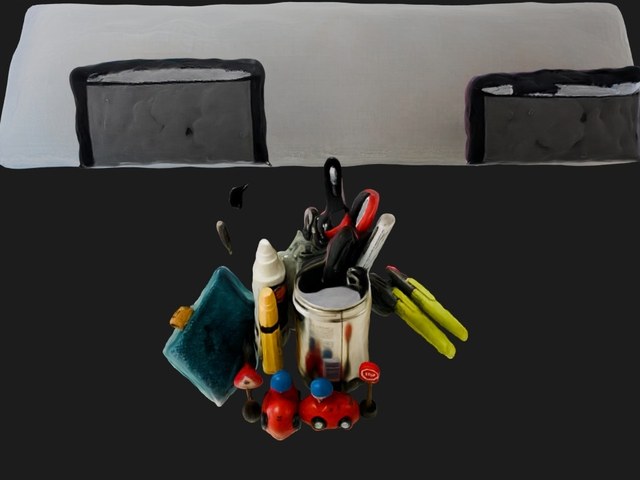} &
\includegraphics[width=\suppcellwidth]{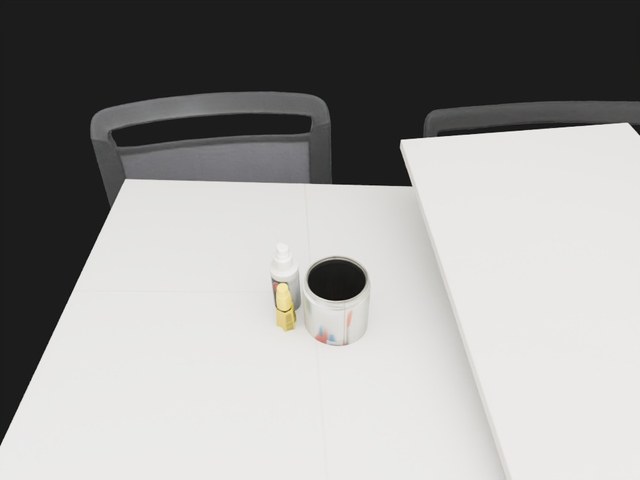} &
\includegraphics[width=\suppcellwidth]{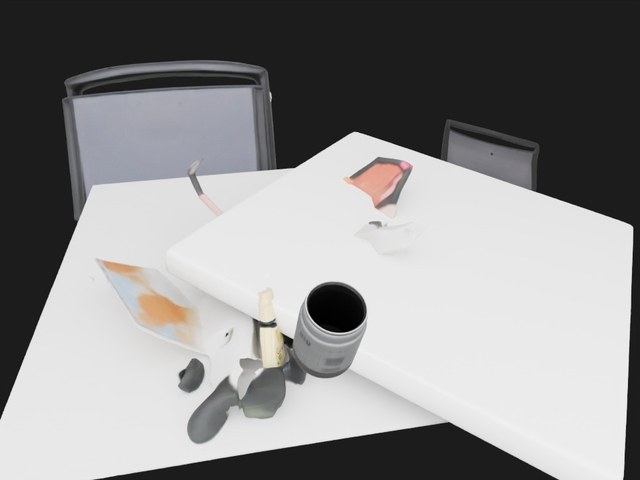} &
\includegraphics[width=\suppcellwidth]{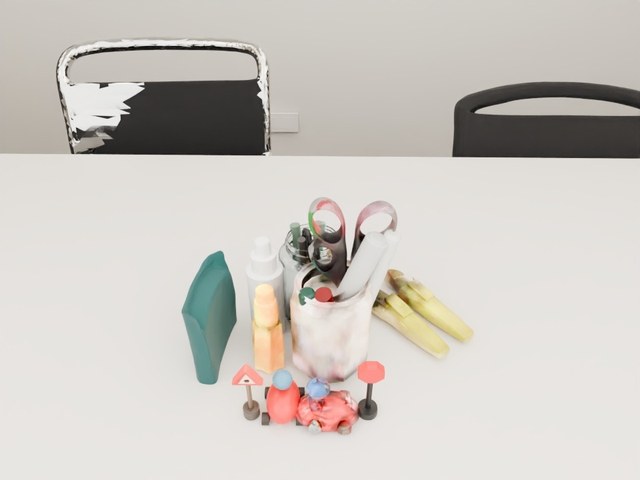} \\[2pt]
\includegraphics[width=\suppcellwidth]{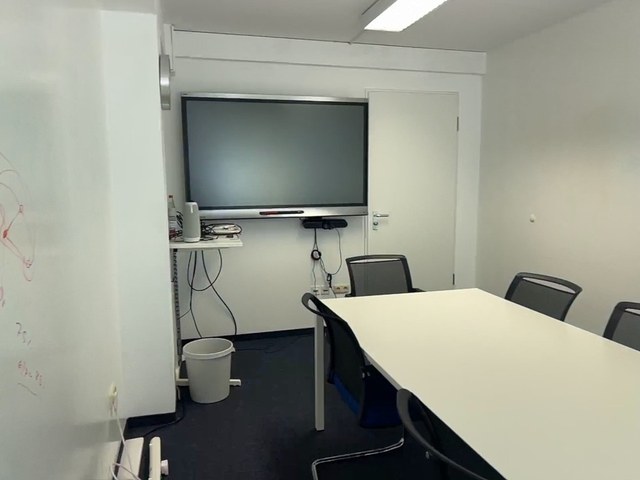} &
\includegraphics[width=\suppcellwidth]{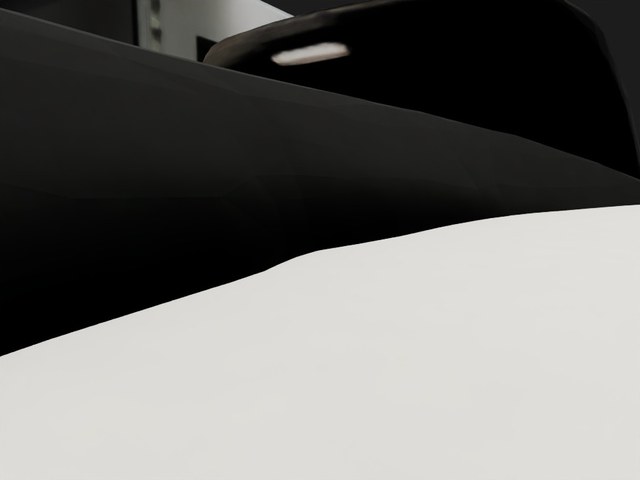} &
\includegraphics[width=\suppcellwidth]{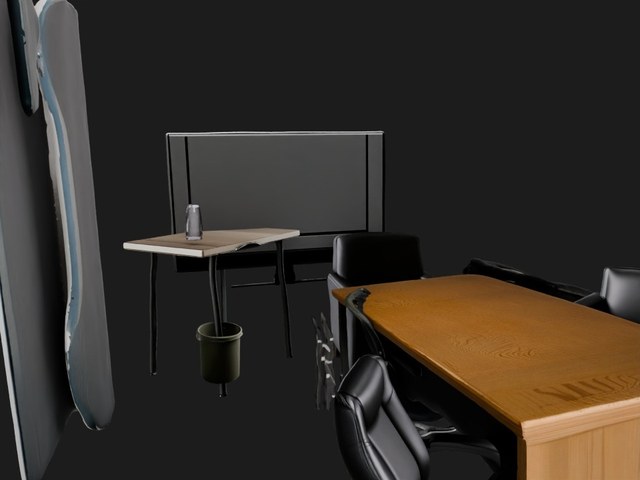} &
\includegraphics[width=\suppcellwidth]{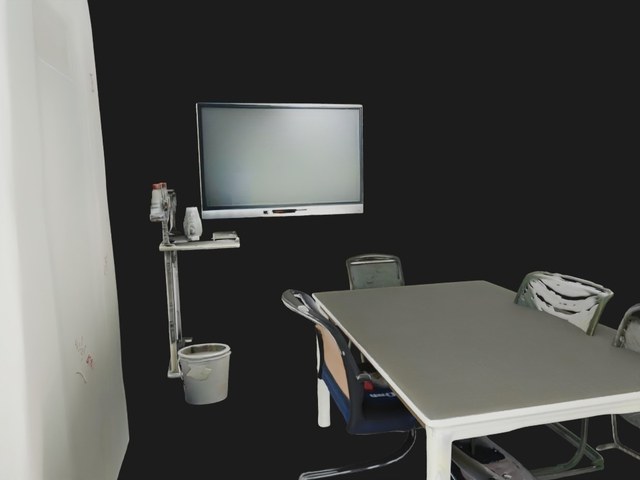} &
\includegraphics[width=\suppcellwidth]{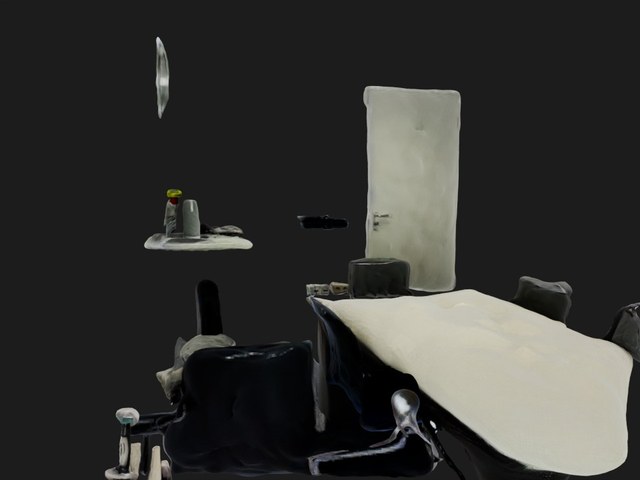} &
\includegraphics[width=\suppcellwidth]{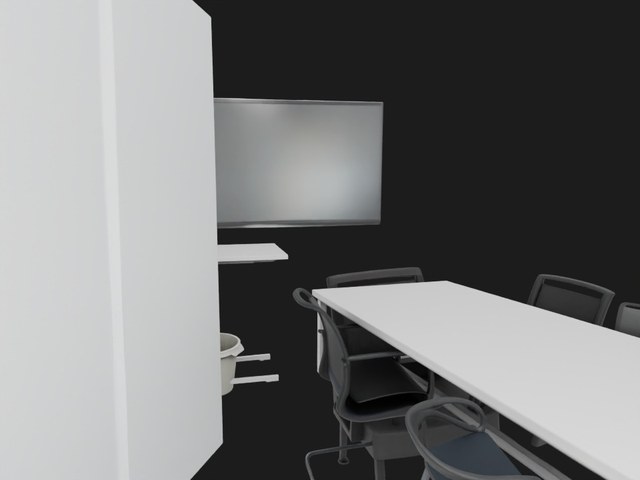} &
\includegraphics[width=\suppcellwidth]{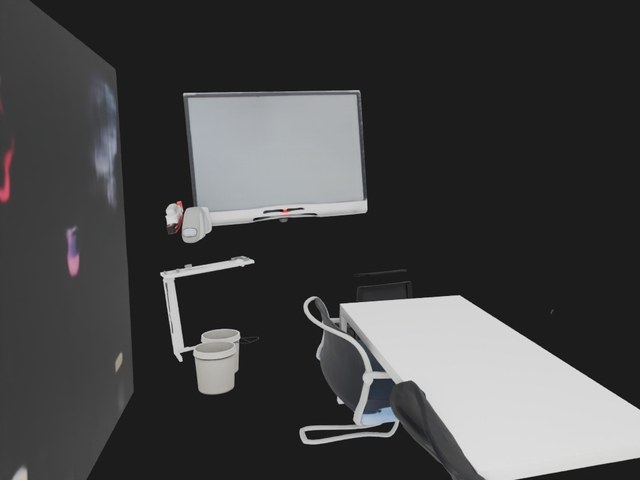} &
\includegraphics[width=\suppcellwidth]{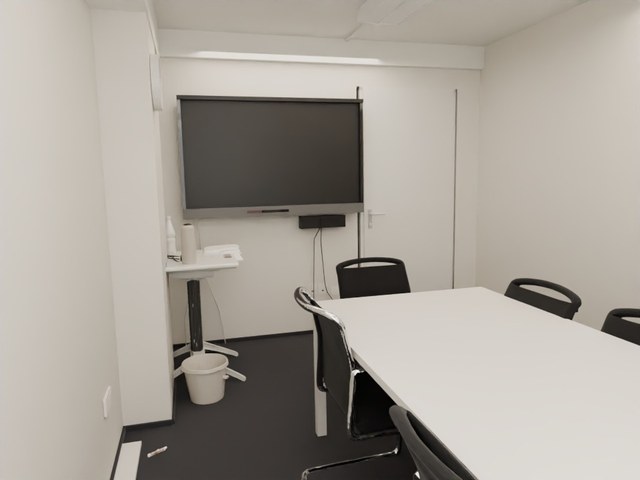} \\[2pt]
\includegraphics[width=\suppcellwidth]{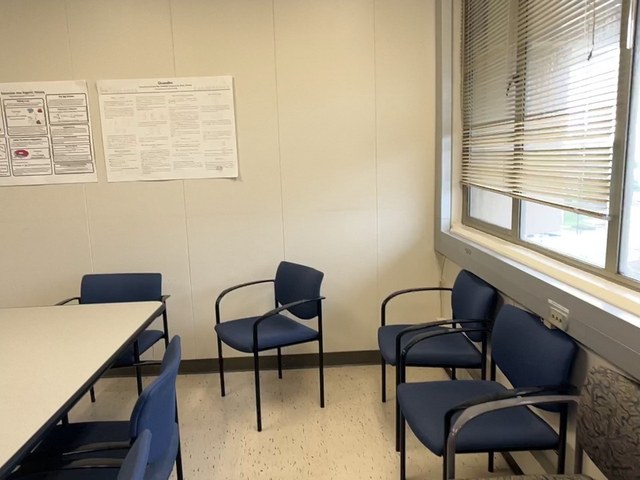} &
\includegraphics[width=\suppcellwidth]{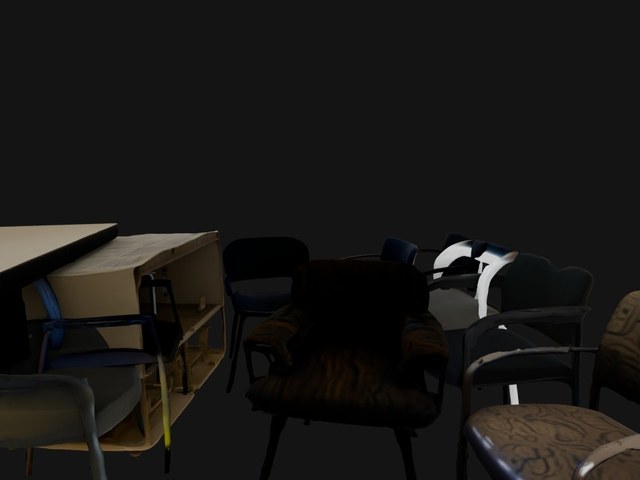} &
\includegraphics[width=\suppcellwidth]{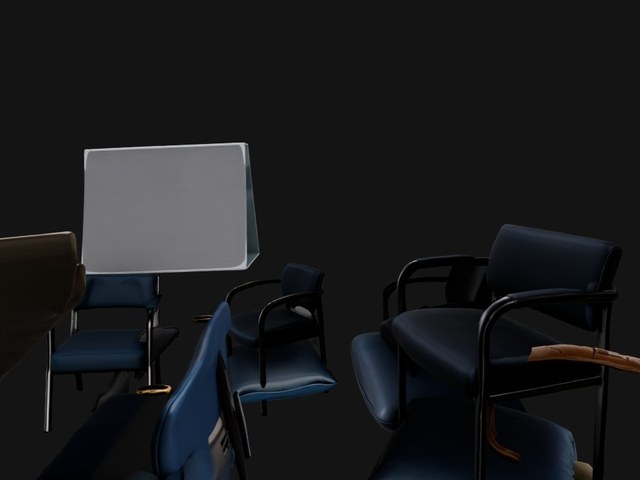} &
\includegraphics[width=\suppcellwidth]{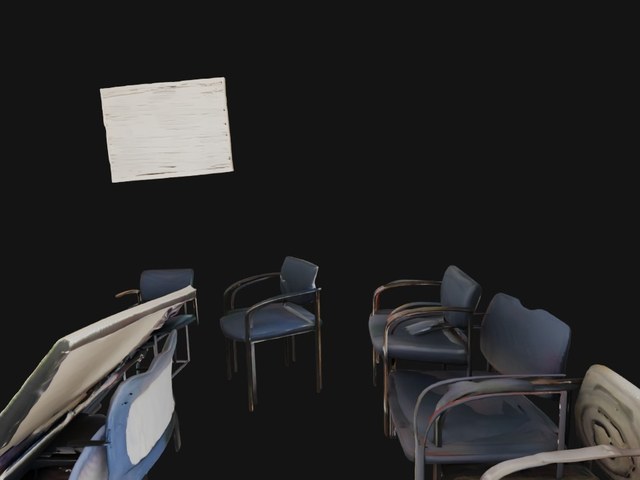} &
\includegraphics[width=\suppcellwidth]{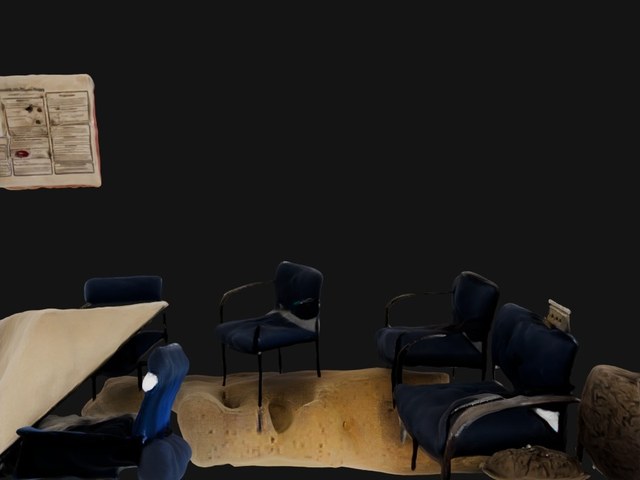} &
\includegraphics[width=\suppcellwidth]{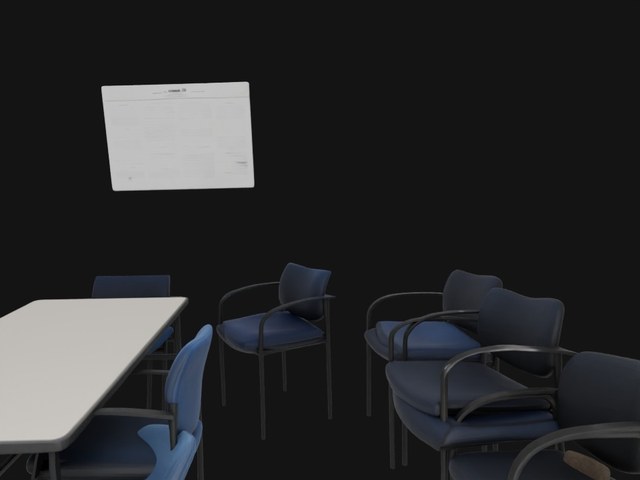} &
\includegraphics[width=\suppcellwidth]{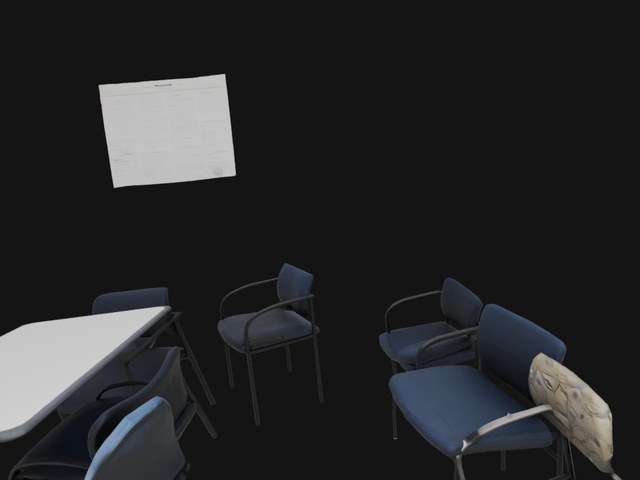} &
\includegraphics[width=\suppcellwidth]{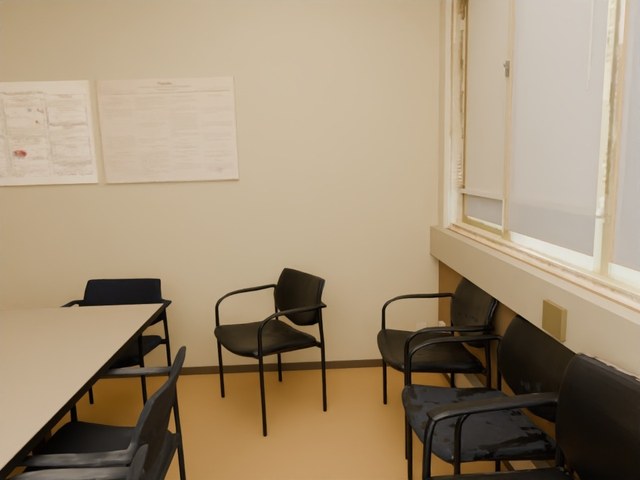} \\[2pt]
\includegraphics[width=\suppcellwidth]{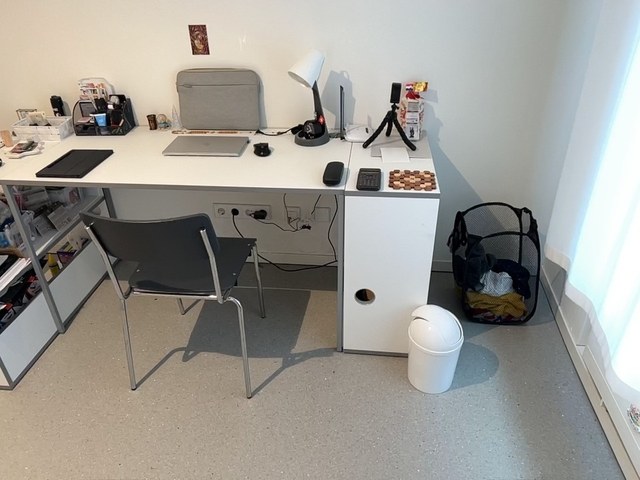} &
\includegraphics[width=\suppcellwidth]{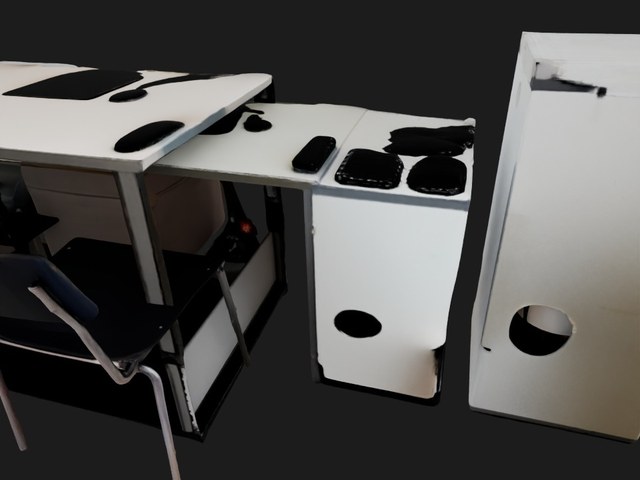} &
\includegraphics[width=\suppcellwidth]{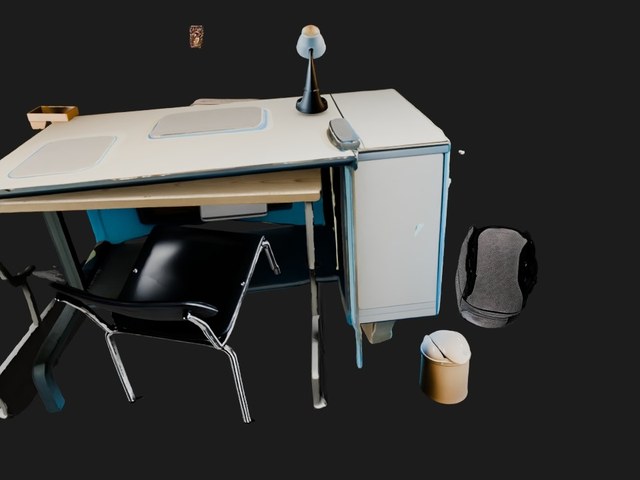} &
\includegraphics[width=\suppcellwidth]{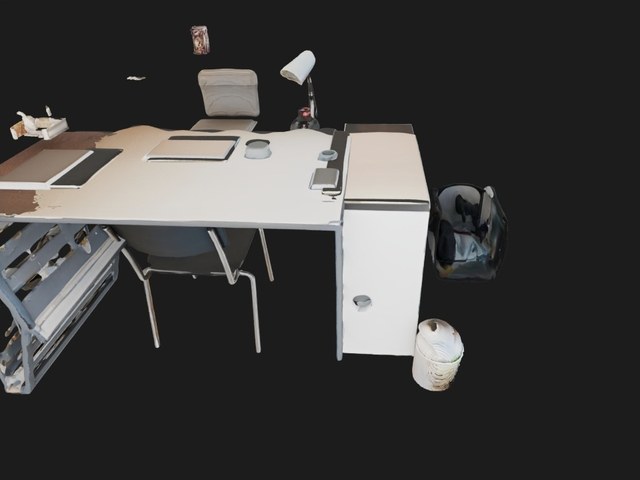} &
\includegraphics[width=\suppcellwidth]{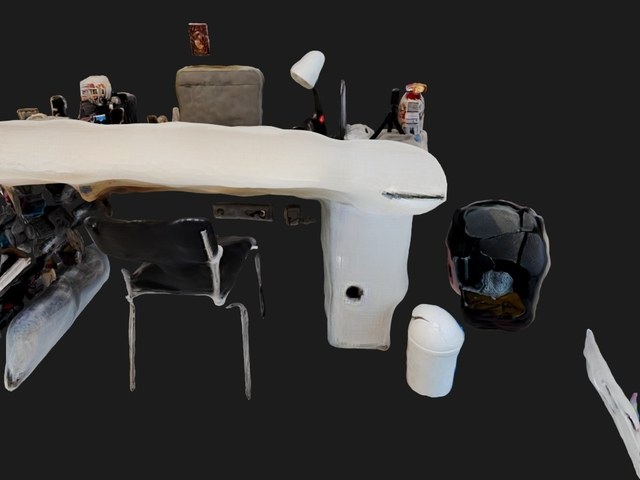} &
\includegraphics[width=\suppcellwidth]{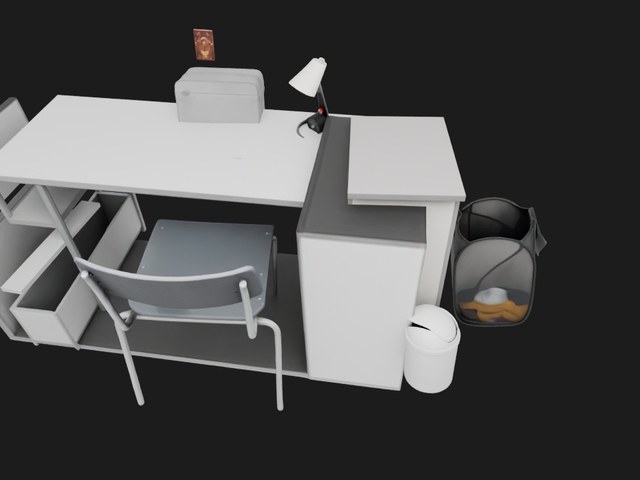} &
\includegraphics[width=\suppcellwidth]{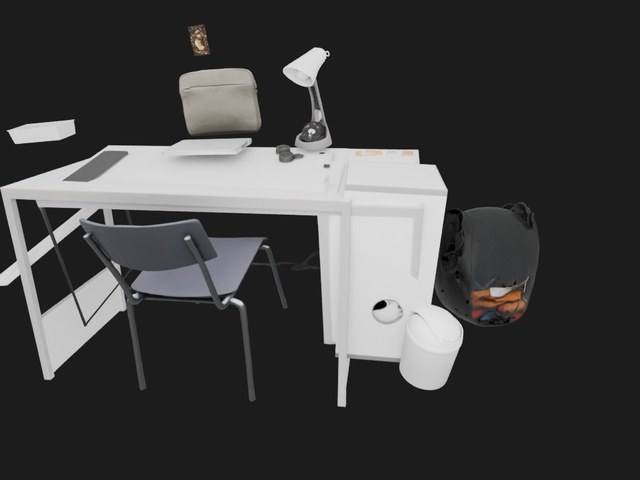} &
\includegraphics[width=\suppcellwidth]{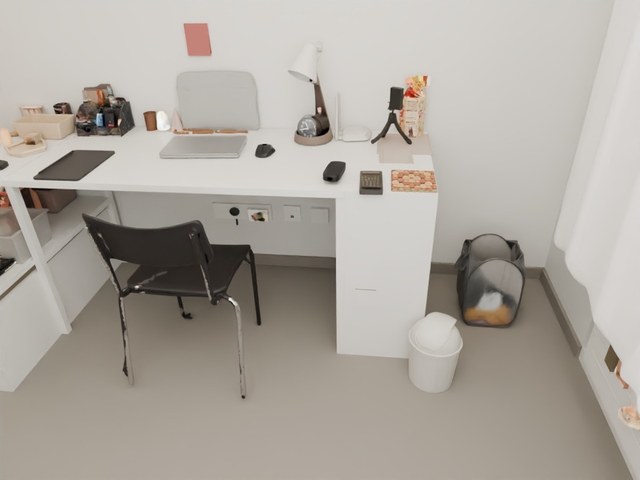} \\[2pt]
\includegraphics[width=\suppcellwidth]{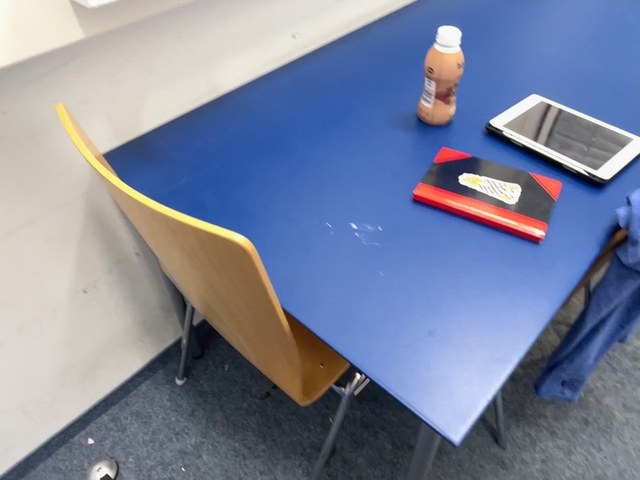} &
\includegraphics[width=\suppcellwidth]{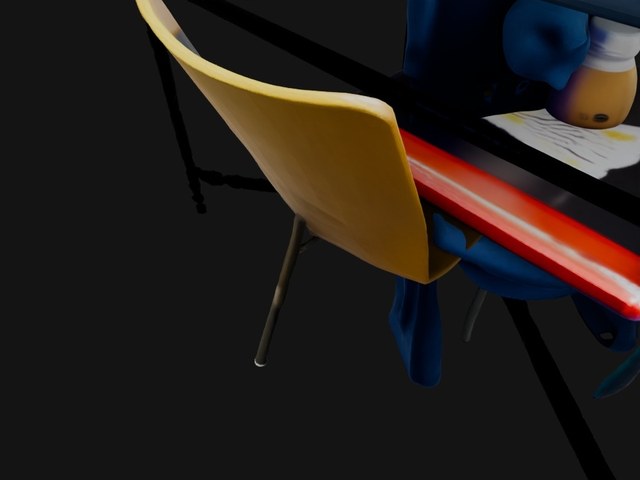} &
\includegraphics[width=\suppcellwidth]{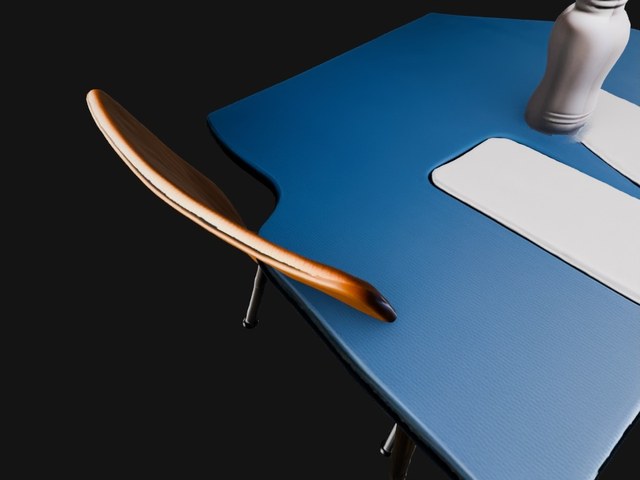} &
\includegraphics[width=\suppcellwidth]{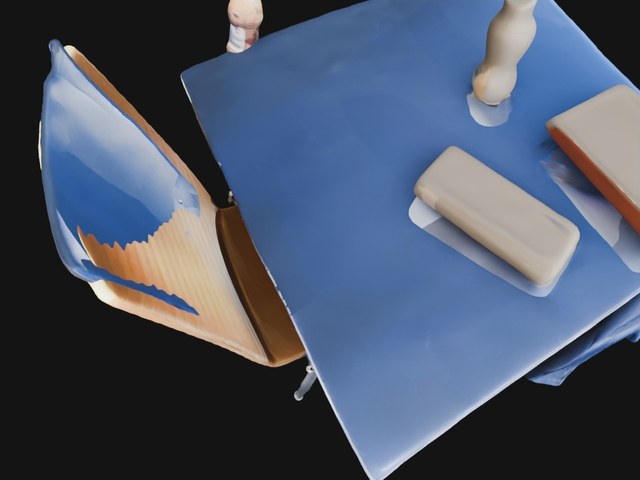} &
\includegraphics[width=\suppcellwidth]{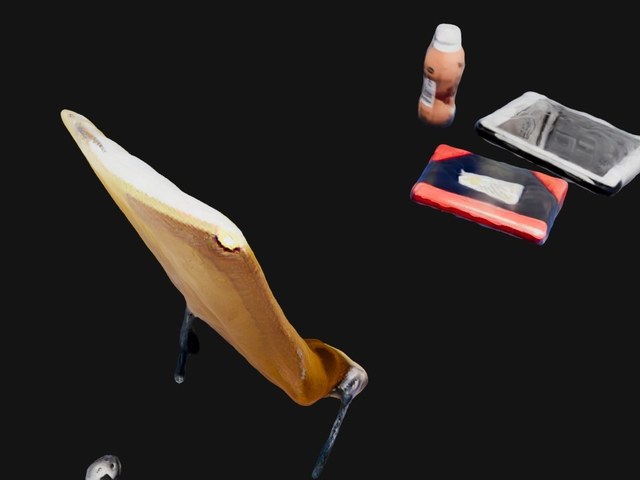} &
\includegraphics[width=\suppcellwidth]{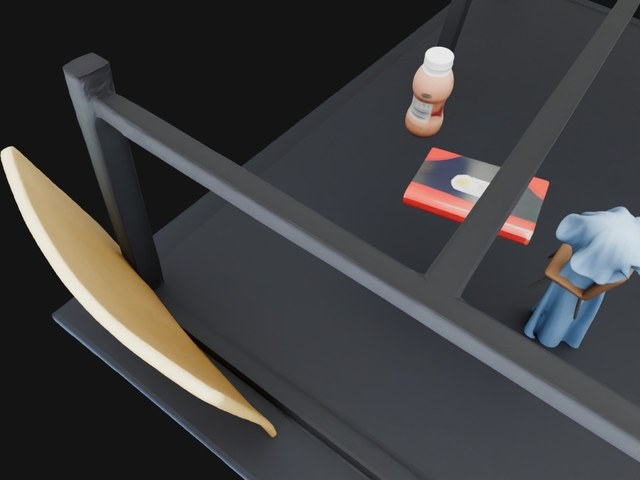} &
\includegraphics[width=\suppcellwidth]{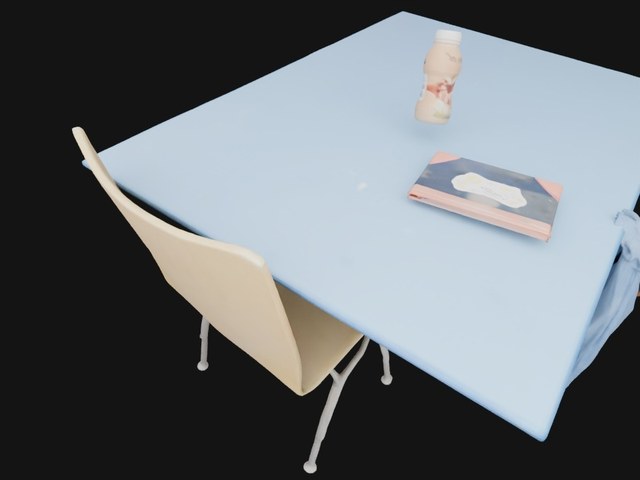} &
\includegraphics[width=\suppcellwidth]{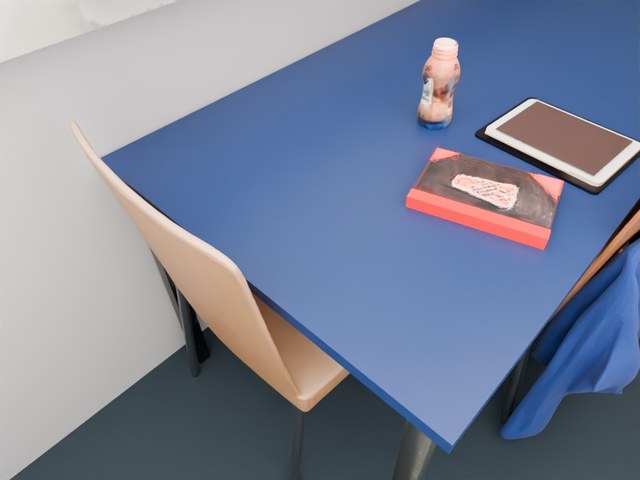} \\[2pt]
\includegraphics[width=\suppcellwidth]{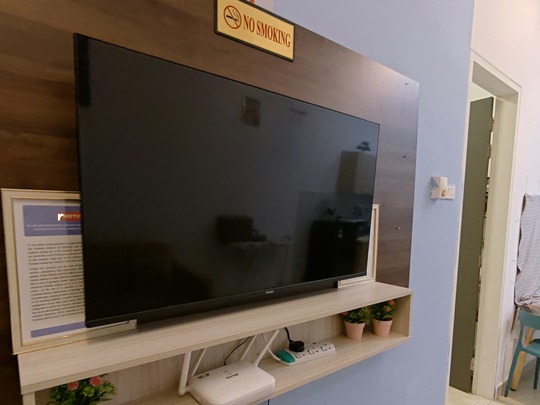} &
\includegraphics[width=\suppcellwidth]{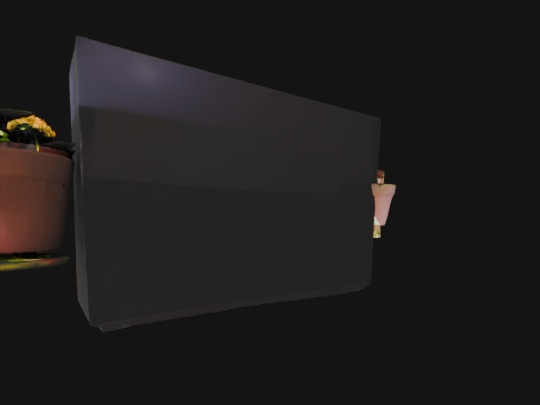} &
\includegraphics[width=\suppcellwidth]{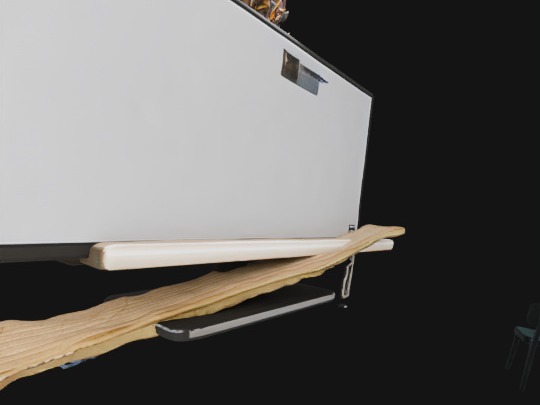} &
\includegraphics[width=\suppcellwidth]{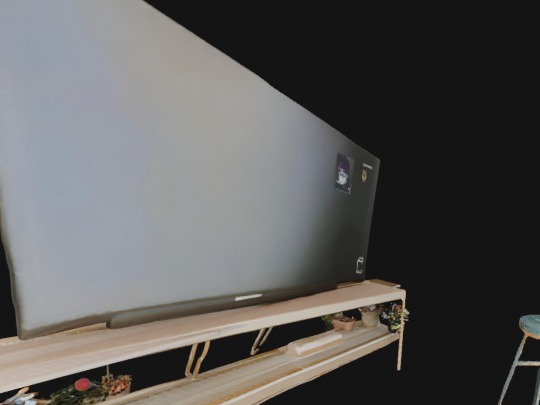} &
\includegraphics[width=\suppcellwidth]{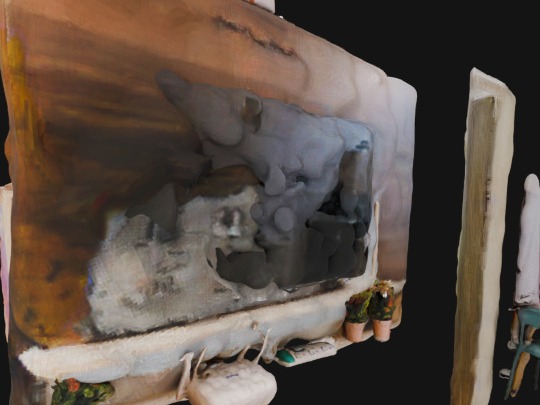} &
\includegraphics[width=\suppcellwidth]{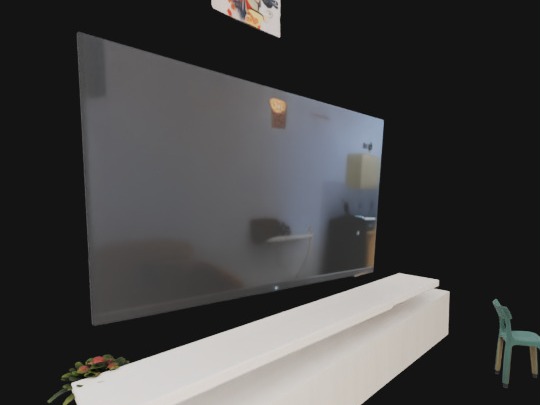} &
\includegraphics[width=\suppcellwidth]{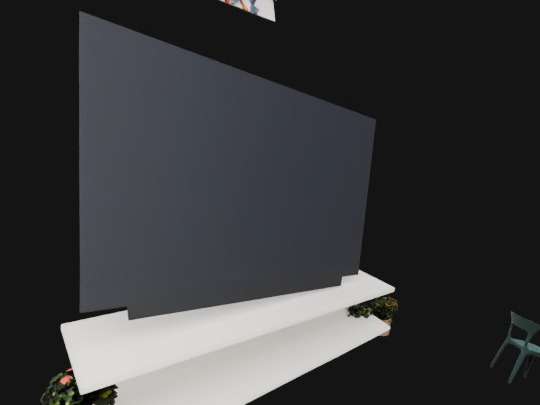} &
\includegraphics[width=\suppcellwidth]{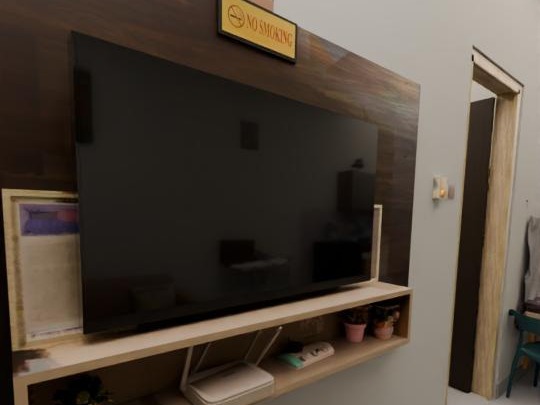} \\[2pt]
\includegraphics[width=\suppcellwidth]{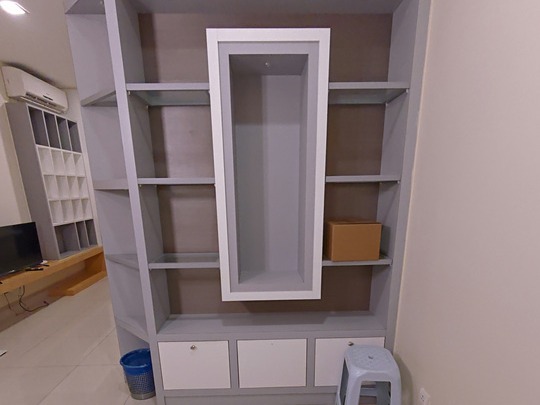} &
\includegraphics[width=\suppcellwidth]{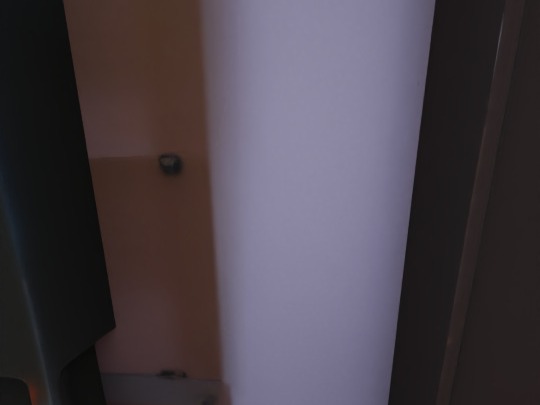} &
\includegraphics[width=\suppcellwidth]{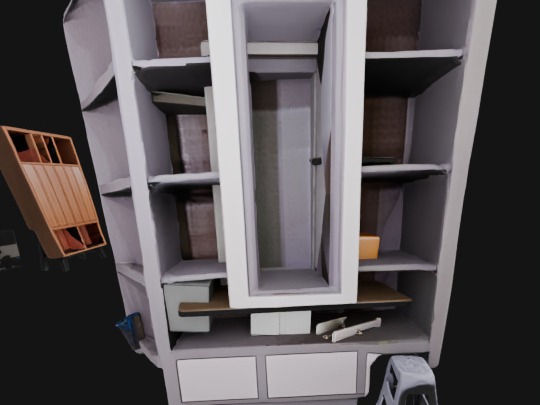} &
\includegraphics[width=\suppcellwidth]{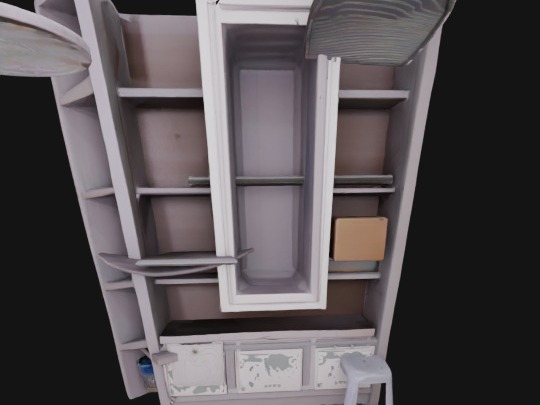} &
\includegraphics[width=\suppcellwidth]{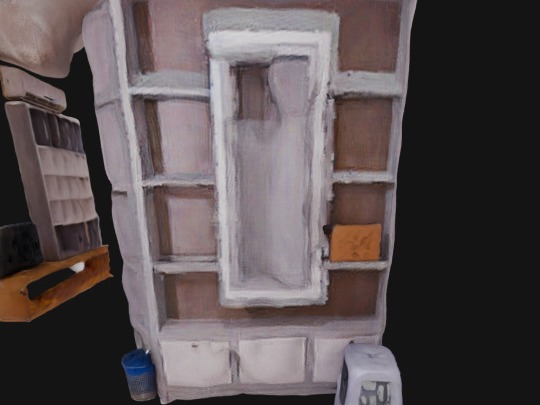} &
\includegraphics[width=\suppcellwidth]{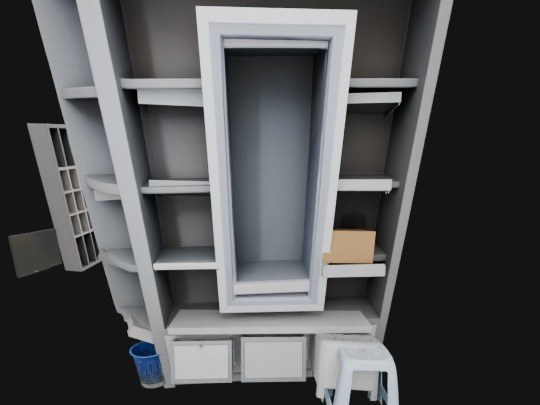} &
\includegraphics[width=\suppcellwidth]{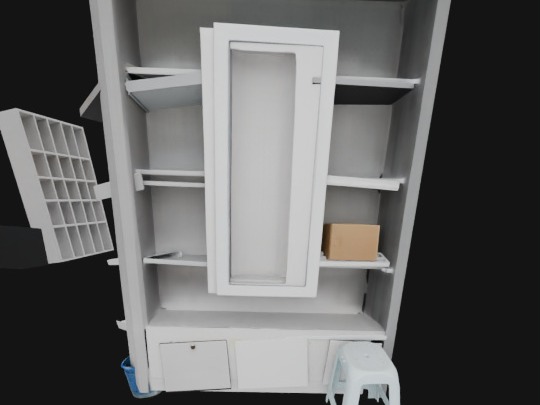} &
\includegraphics[width=\suppcellwidth]{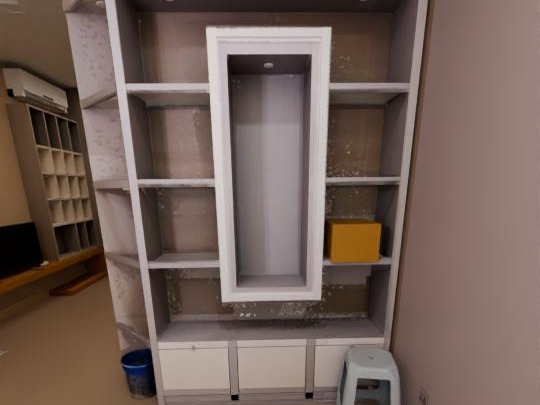} \\[2pt]
\includegraphics[width=\suppcellwidth]{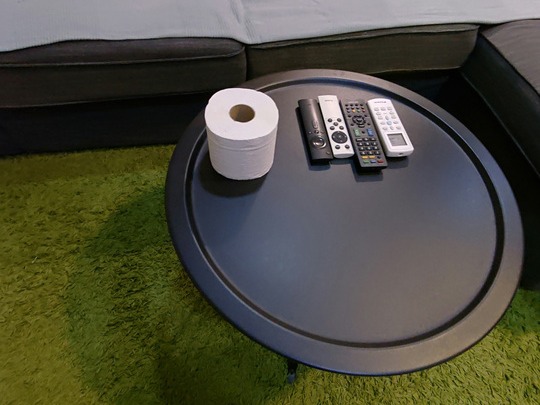} &
\includegraphics[width=\suppcellwidth]{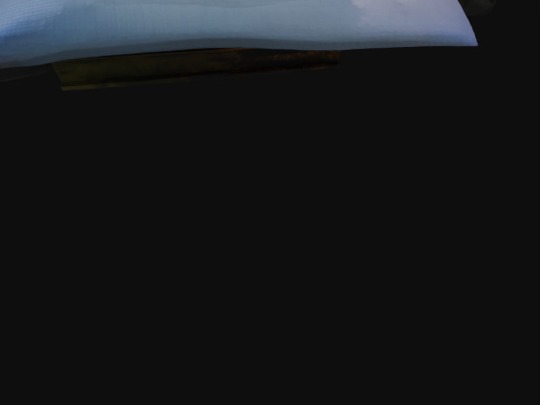} &
\includegraphics[width=\suppcellwidth]{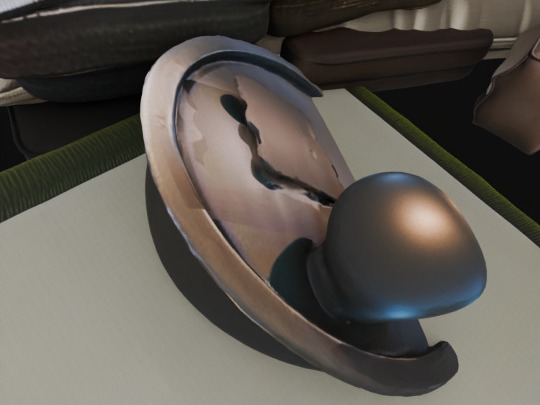} &
\includegraphics[width=\suppcellwidth]{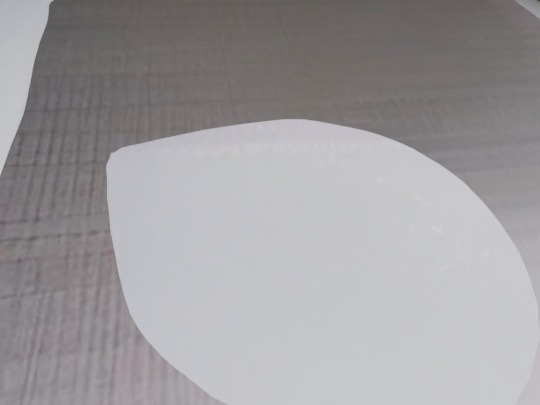} &
\includegraphics[width=\suppcellwidth]{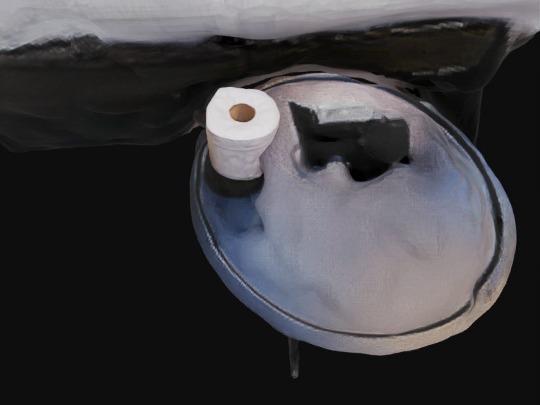} &
\includegraphics[width=\suppcellwidth]{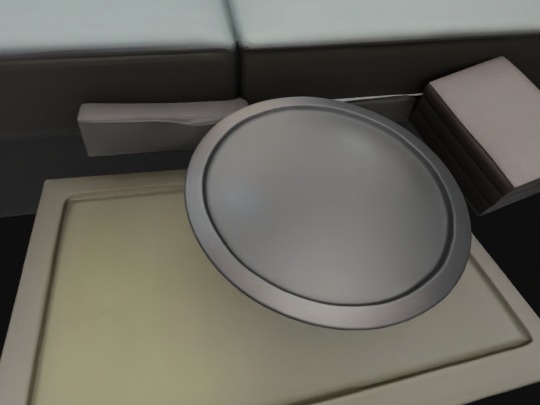} &
\includegraphics[width=\suppcellwidth]{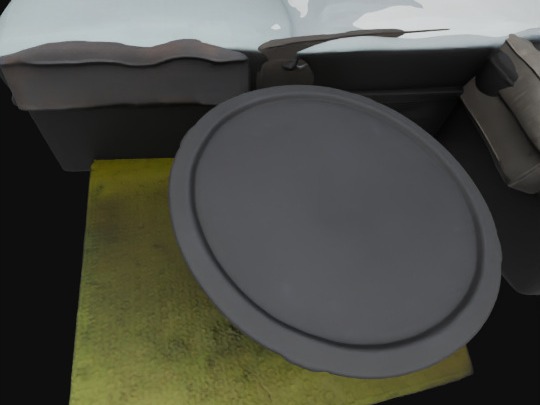} &
\includegraphics[width=\suppcellwidth]{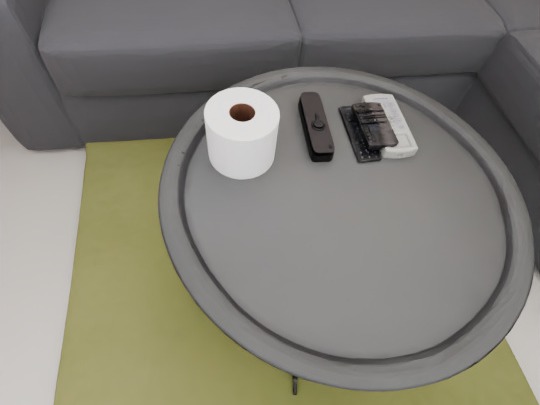} \\[2pt]
\end{tabular}
\endgroup
\caption{Comparison with all six single-image reconstruction baselines (quantitative results in Table~\ref{supp:frame_wise_tab}). Each baseline receives the RGB capture in the first column; Ours is rendered from the full scene reconstructed using multi-view inputs. The first eight rows are ScanNet++ scenes and the last three rows are KReal scenes; the KReal images are cropped to the same aspect ratio as the ScanNet++ ones. Each row uses the same camera across methods. The input conditions differ; this is a comparison of reconstructed outputs, not an equal-input ablation.}
\label{fig:supp:single_image}
\end{figure*}

\begin{figure*}[p]
\centering
\begingroup
\setlength{\tabcolsep}{0pt}
\renewcommand{\arraystretch}{1}
\def\suppcellwidth{\dimexpr(\textwidth-12pt)/7\relax}
\begin{tabular}{@{}c@{\hspace{2pt}}c@{\hspace{2pt}}c@{\hspace{2pt}}c@{\hspace{2pt}}c@{\hspace{2pt}}c@{\hspace{2pt}}c@{}}
\makebox[\suppcellwidth][c]{\scriptsize \shortstack{RGB\\Capture}} & \makebox[\suppcellwidth][c]{\scriptsize Fire3D} & \makebox[\suppcellwidth][c]{\scriptsize WorldSculpt} & \makebox[\suppcellwidth][c]{\scriptsize ShapeR} & \makebox[\suppcellwidth][c]{\scriptsize LiteReality} & \makebox[\suppcellwidth][c]{\scriptsize \shortstack{LiteReality-\\Agent}} & \makebox[\suppcellwidth][c]{\scriptsize \textbf{Ours}} \\[3pt]
\includegraphics[width=\suppcellwidth]{figures/supp_comparisons/16c9bd2e1e_v01_Input_image.jpg} &
\includegraphics[width=\suppcellwidth]{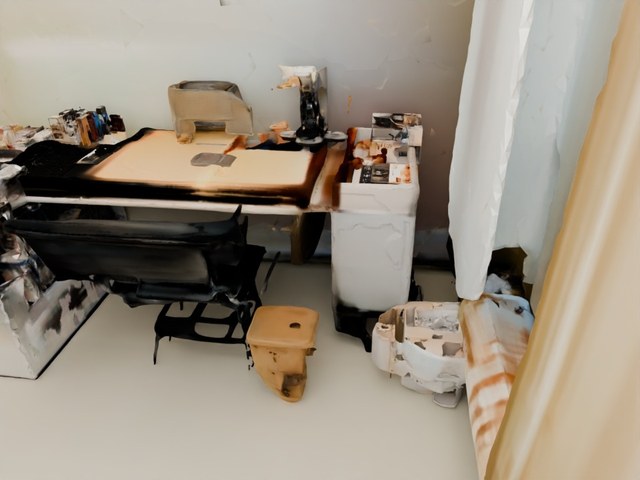} &
\includegraphics[width=\suppcellwidth]{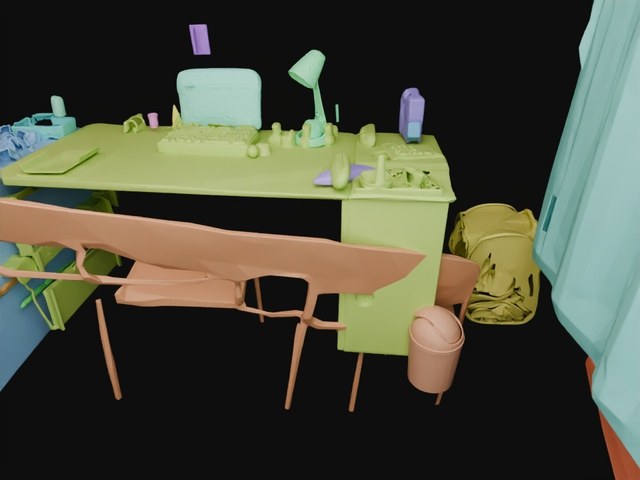} &
\includegraphics[width=\suppcellwidth]{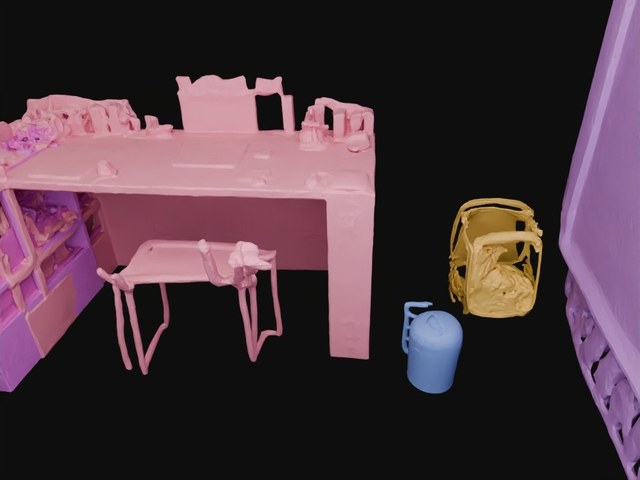} &
\includegraphics[width=\suppcellwidth]{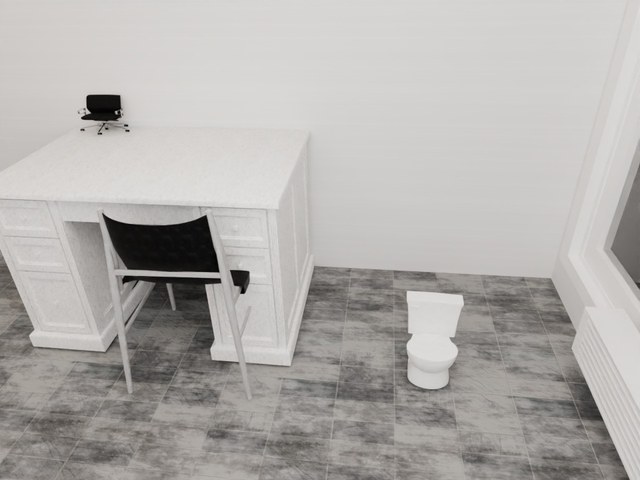} &
\includegraphics[width=\suppcellwidth]{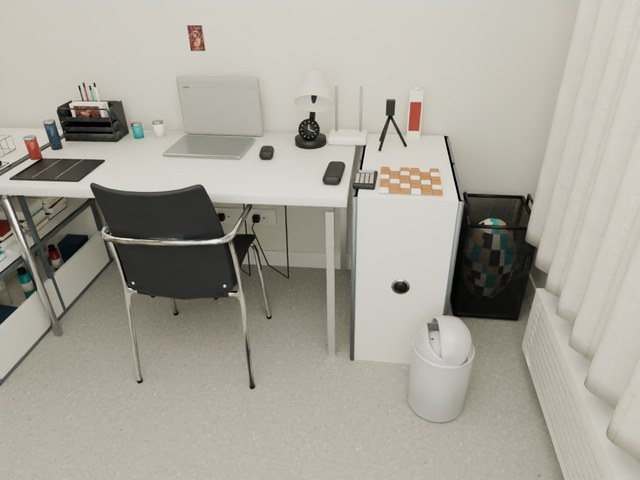} &
\includegraphics[width=\suppcellwidth]{figures/supp_comparisons/16c9bd2e1e_v01_Ours.jpg} \\[2pt]
\includegraphics[width=\suppcellwidth]{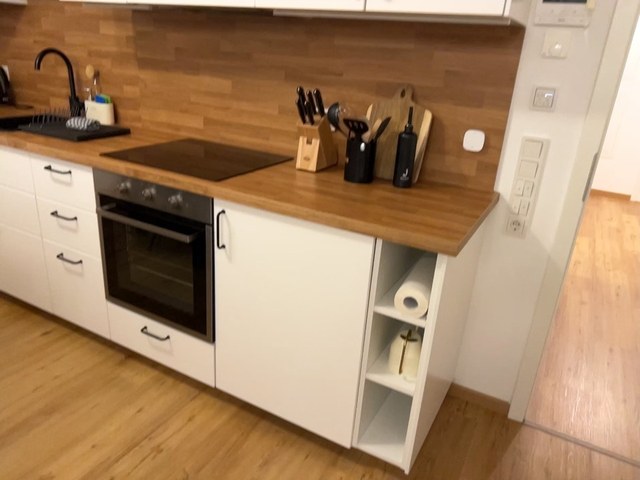} &
\includegraphics[width=\suppcellwidth]{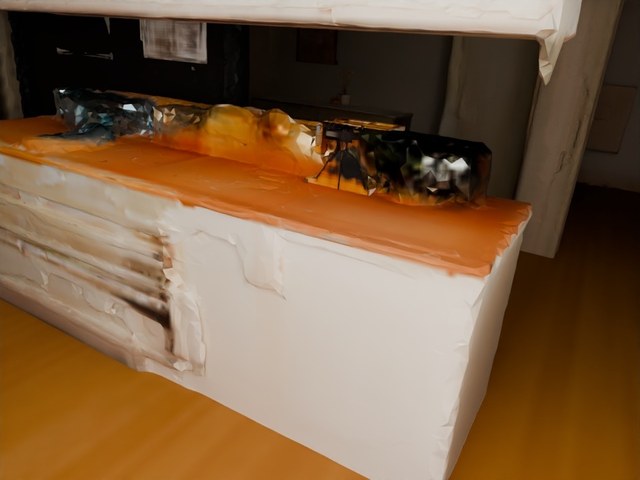} &
\includegraphics[width=\suppcellwidth]{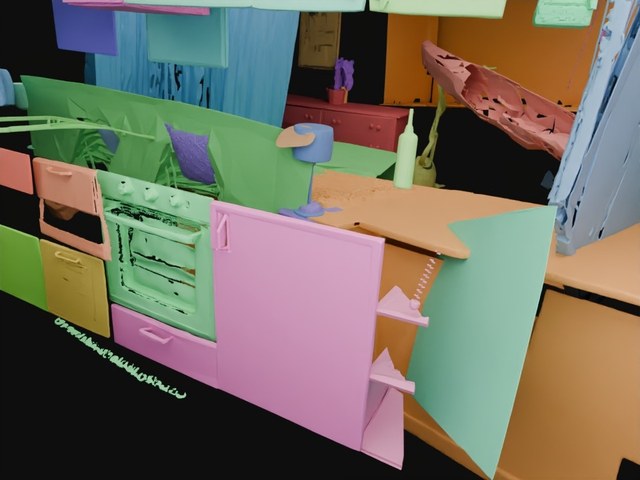} &
\includegraphics[width=\suppcellwidth]{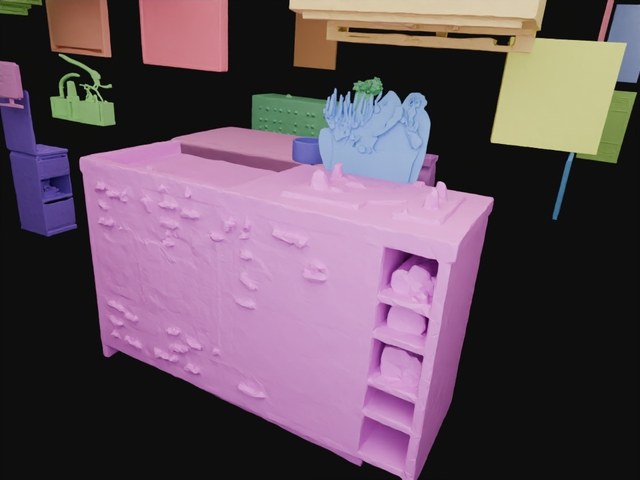} &
\includegraphics[width=\suppcellwidth]{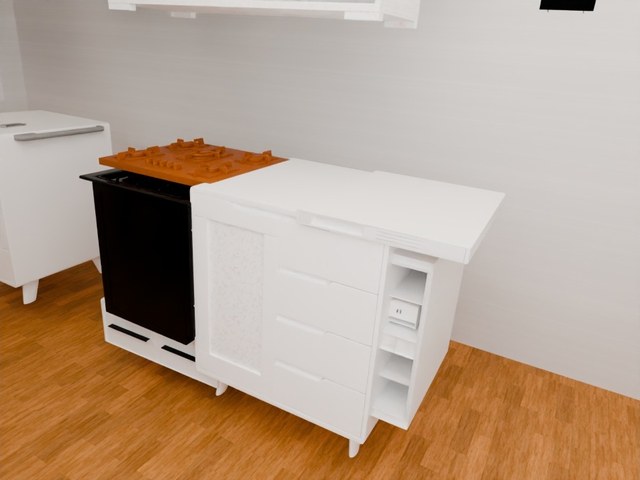} &
\includegraphics[width=\suppcellwidth]{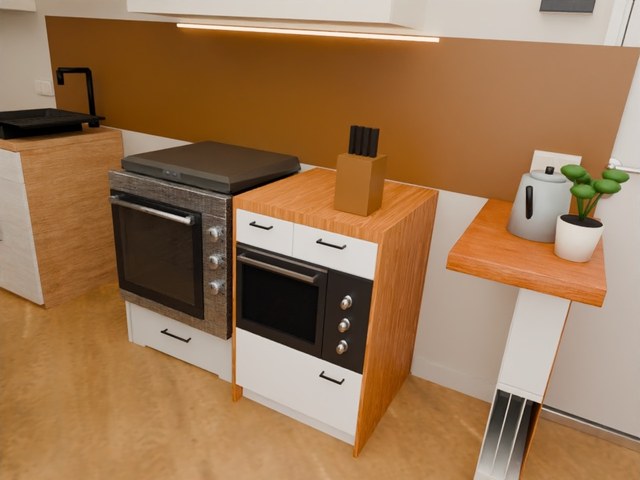} &
\includegraphics[width=\suppcellwidth]{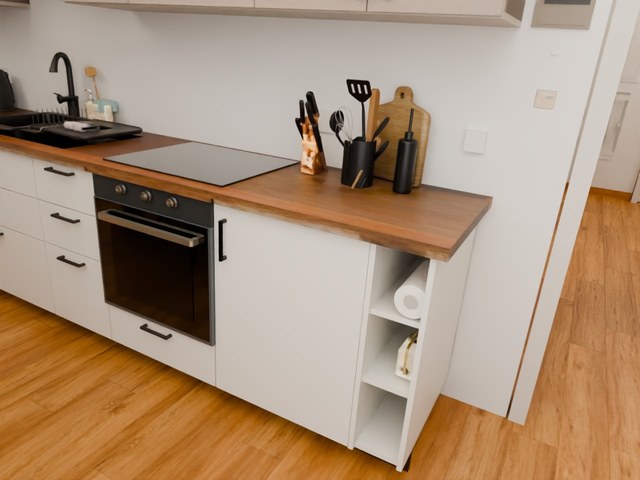} \\[2pt]
\includegraphics[width=\suppcellwidth]{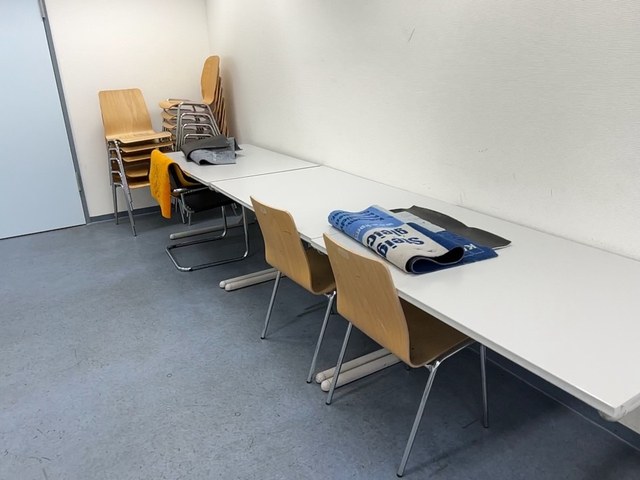} &
\includegraphics[width=\suppcellwidth]{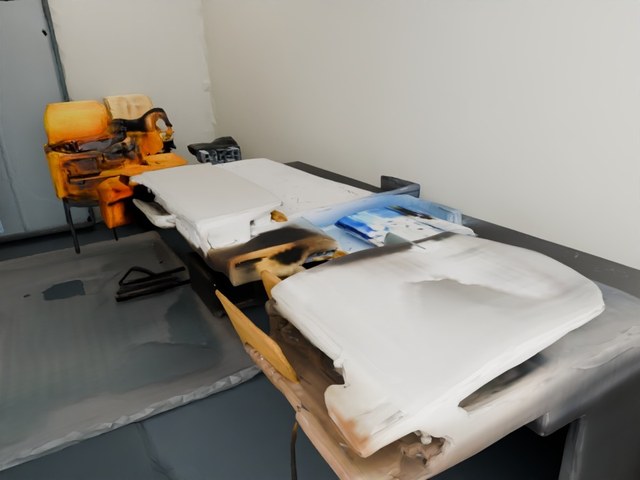} &
\includegraphics[width=\suppcellwidth]{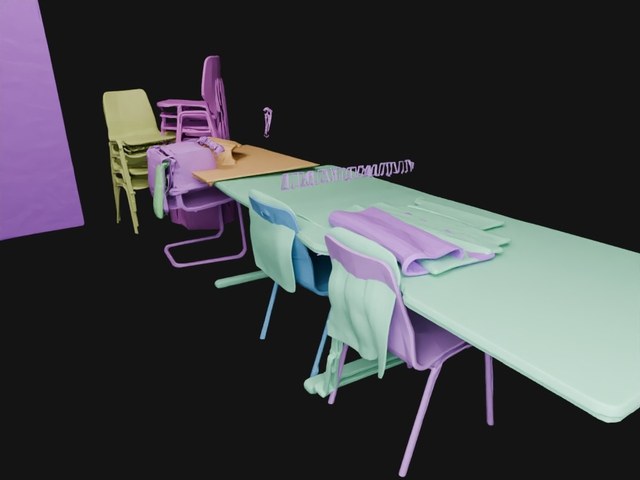} &
\includegraphics[width=\suppcellwidth]{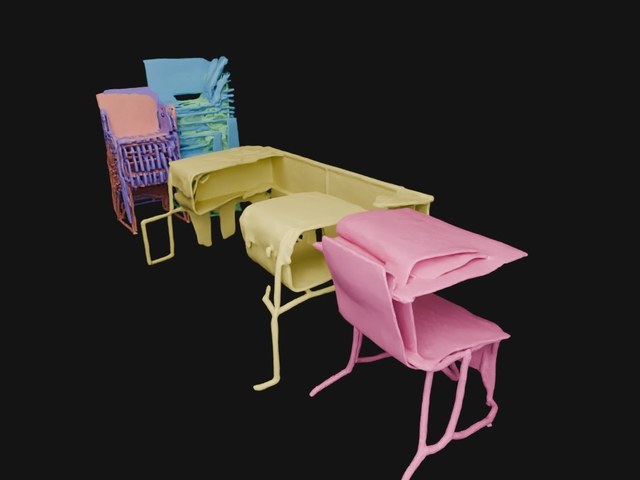} &
\includegraphics[width=\suppcellwidth]{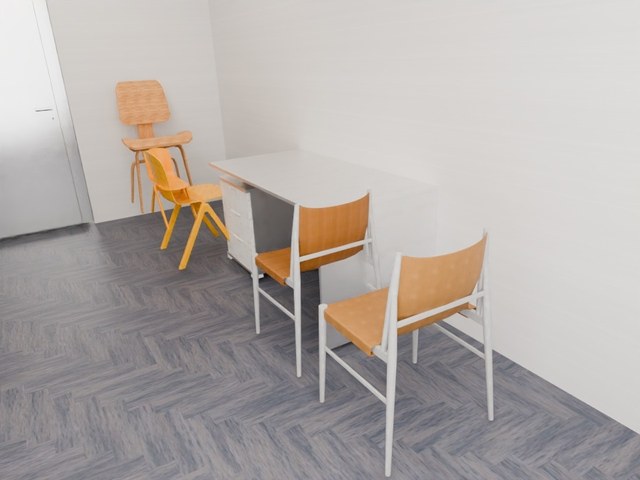} &
\includegraphics[width=\suppcellwidth]{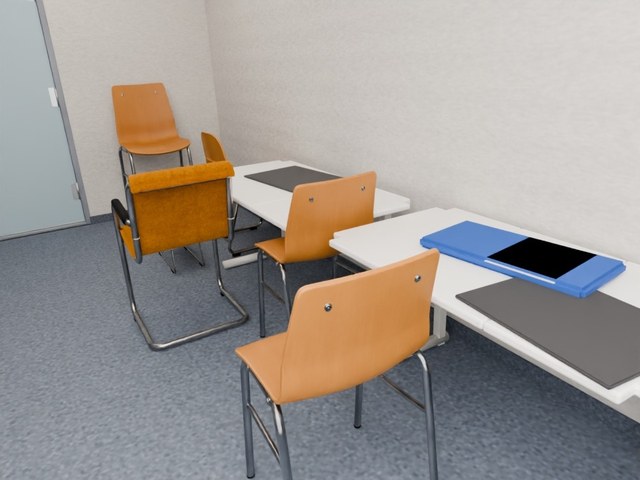} &
\includegraphics[width=\suppcellwidth]{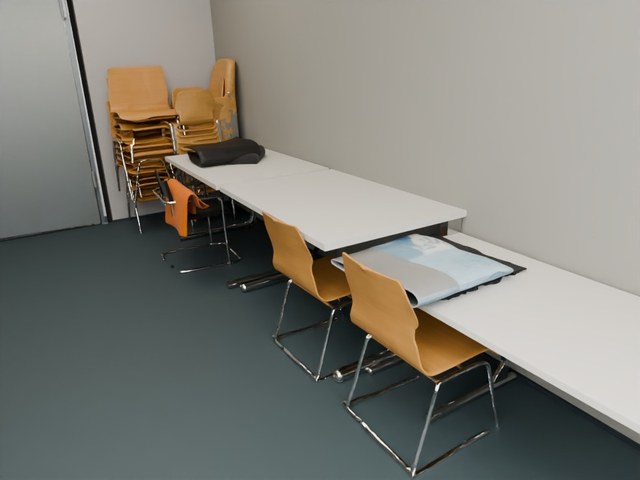} \\[2pt]
\includegraphics[width=\suppcellwidth]{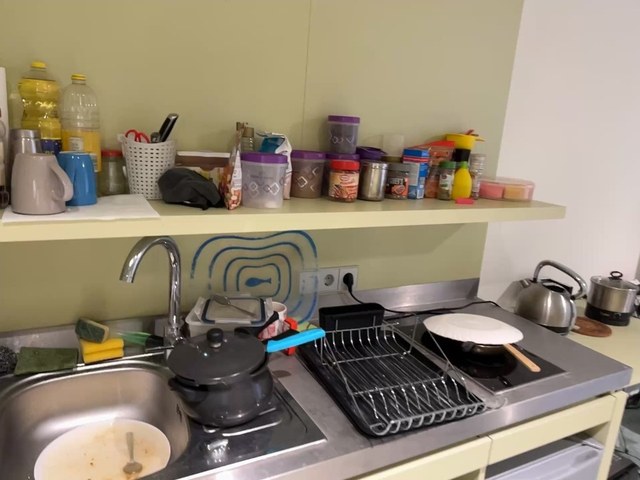} &
\includegraphics[width=\suppcellwidth]{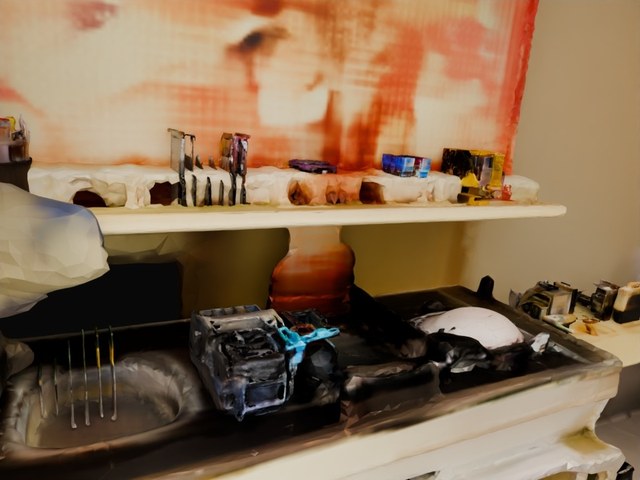} &
\includegraphics[width=\suppcellwidth]{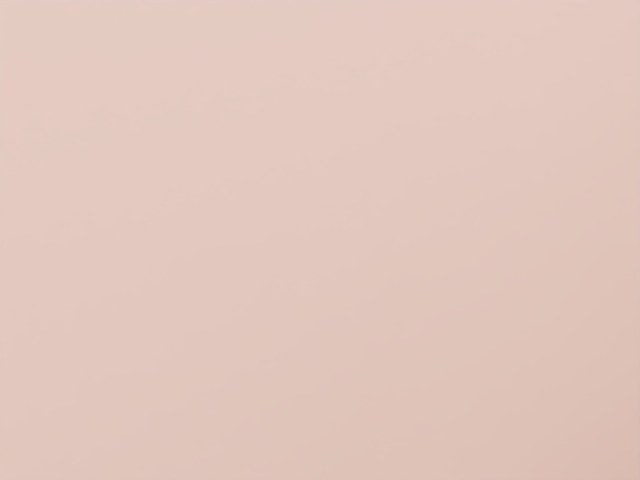} &
\includegraphics[width=\suppcellwidth]{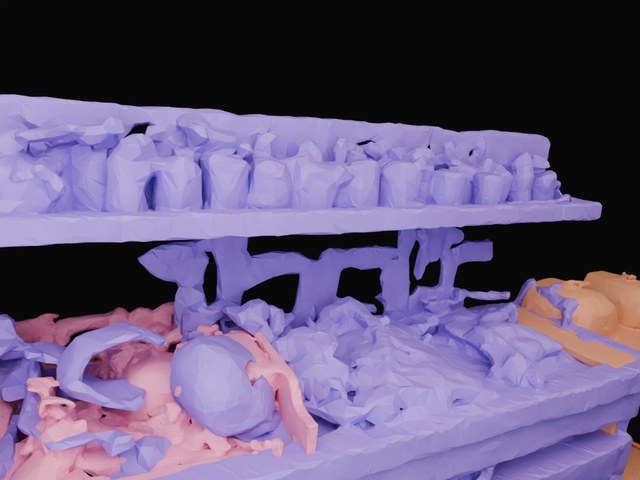} &
\includegraphics[width=\suppcellwidth]{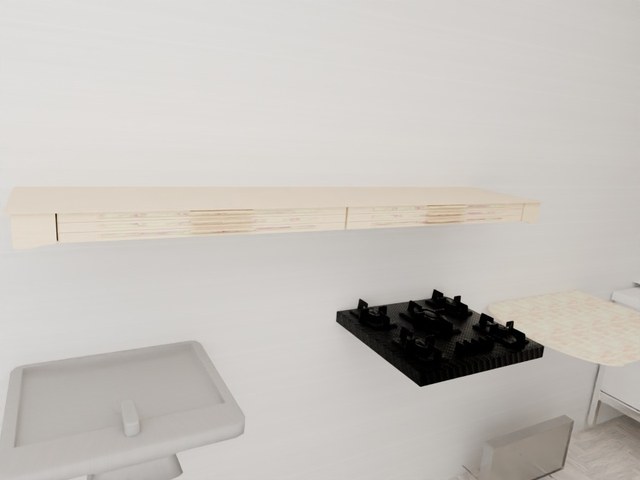} &
\includegraphics[width=\suppcellwidth]{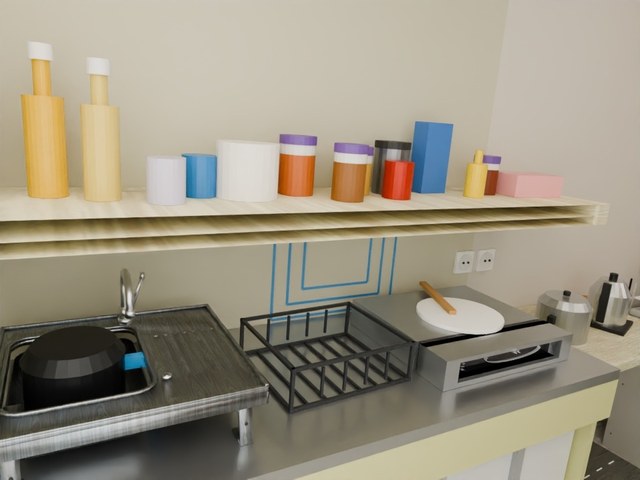} &
\includegraphics[width=\suppcellwidth]{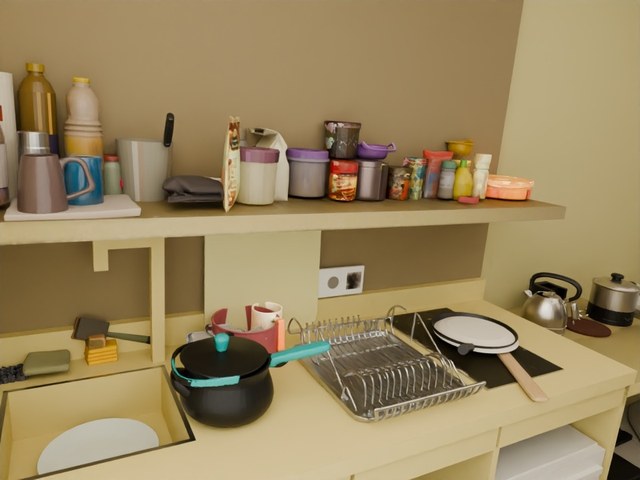} \\[2pt]
\includegraphics[width=\suppcellwidth]{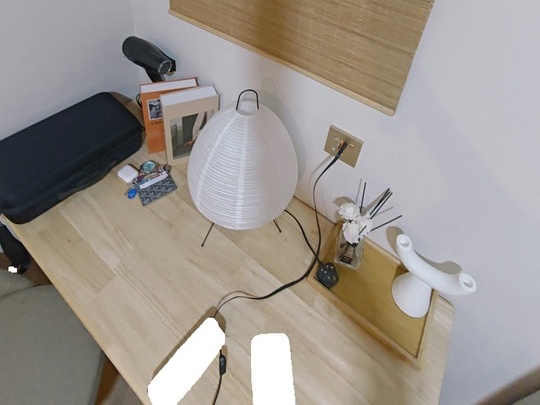} &
\includegraphics[width=\suppcellwidth]{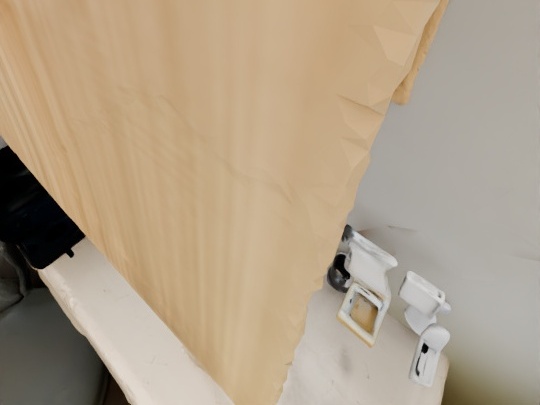} &
\includegraphics[width=\suppcellwidth]{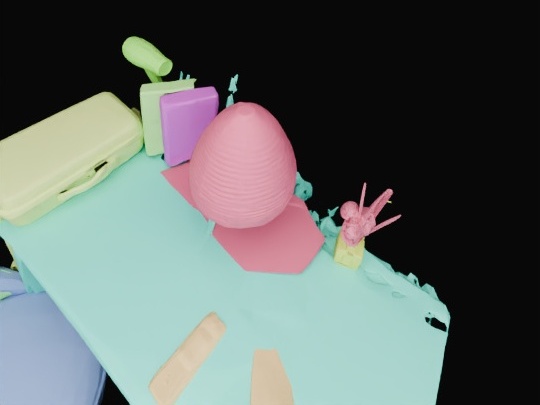} &
\includegraphics[width=\suppcellwidth]{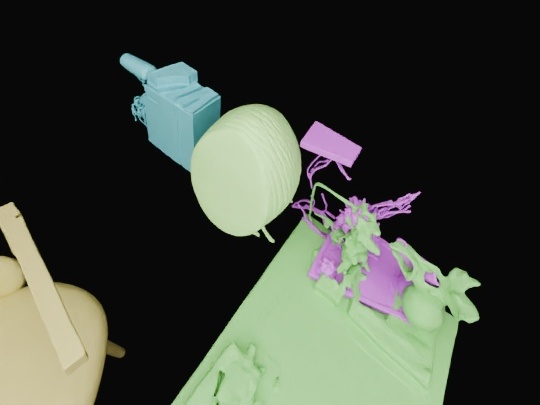} &
\includegraphics[width=\suppcellwidth]{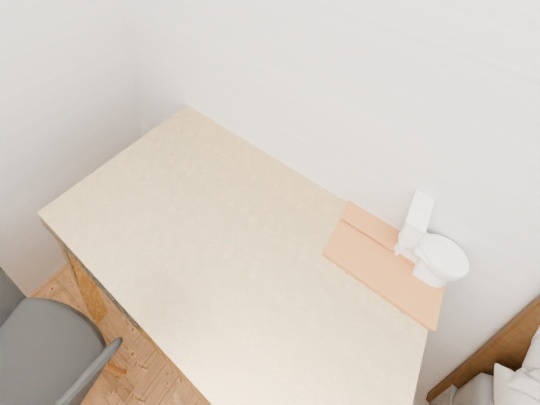} &
\includegraphics[width=\suppcellwidth]{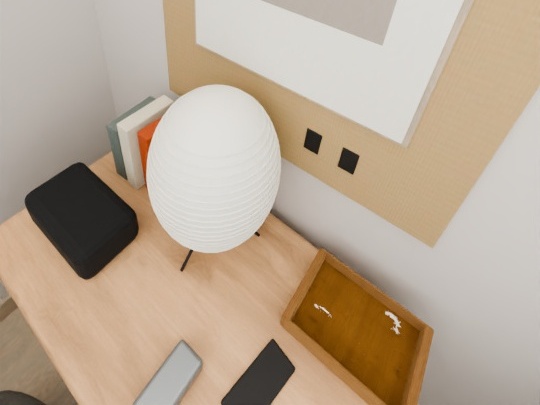} &
\includegraphics[width=\suppcellwidth]{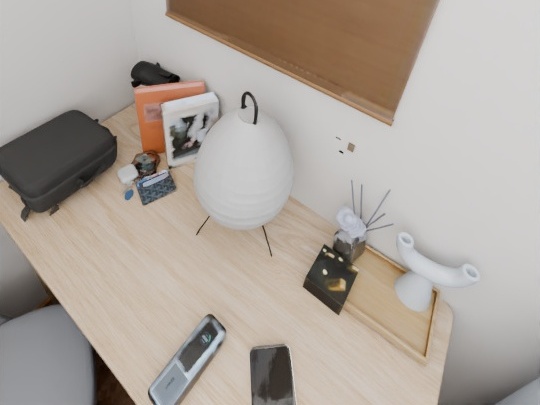} \\[2pt]
\includegraphics[width=\suppcellwidth]{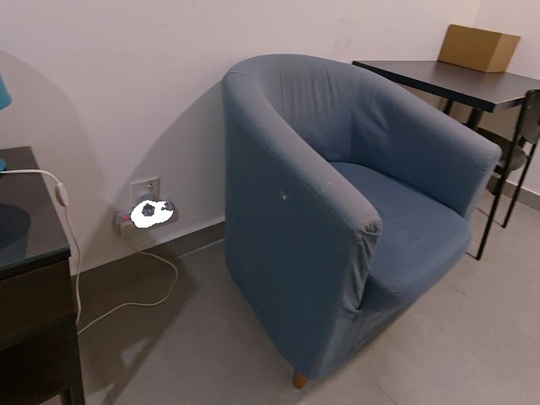} &
\includegraphics[width=\suppcellwidth]{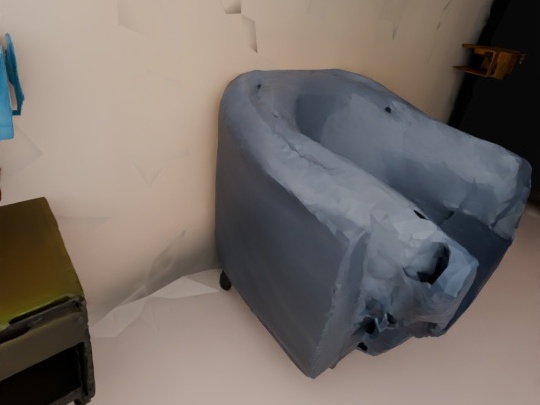} &
\includegraphics[width=\suppcellwidth]{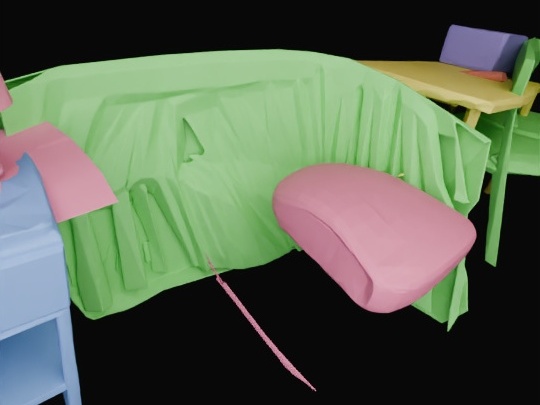} &
\includegraphics[width=\suppcellwidth]{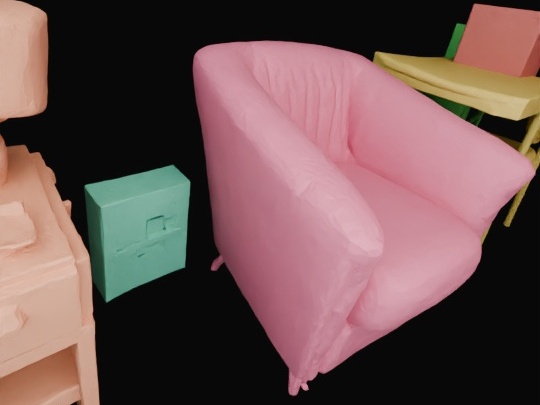} &
\includegraphics[width=\suppcellwidth]{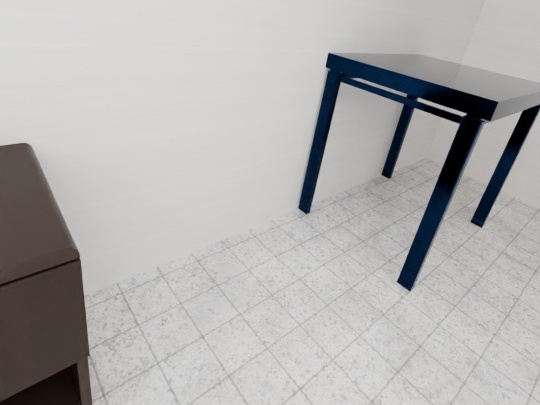} &
\includegraphics[width=\suppcellwidth]{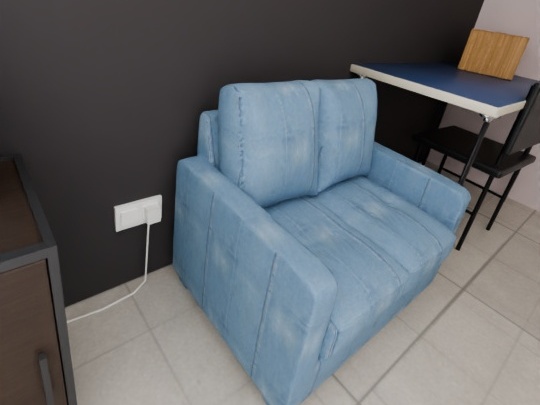} &
\includegraphics[width=\suppcellwidth]{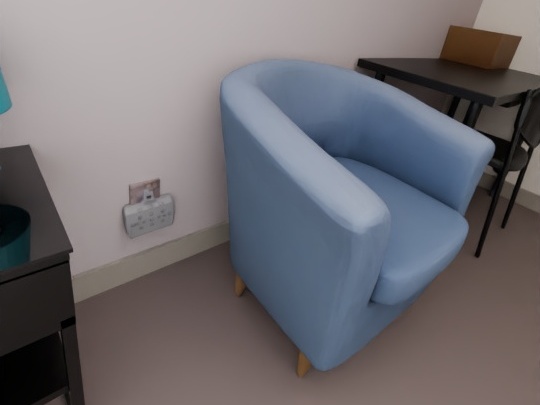} \\[2pt]
\includegraphics[width=\suppcellwidth]{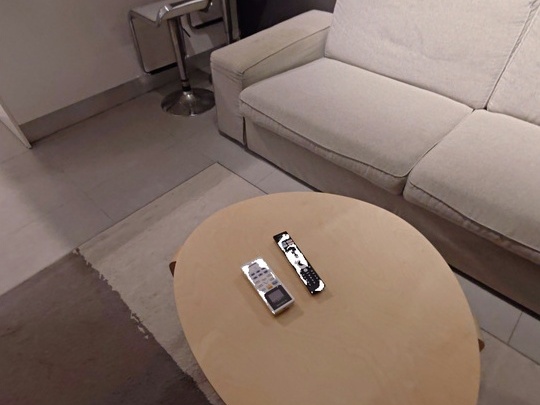} &
\includegraphics[width=\suppcellwidth]{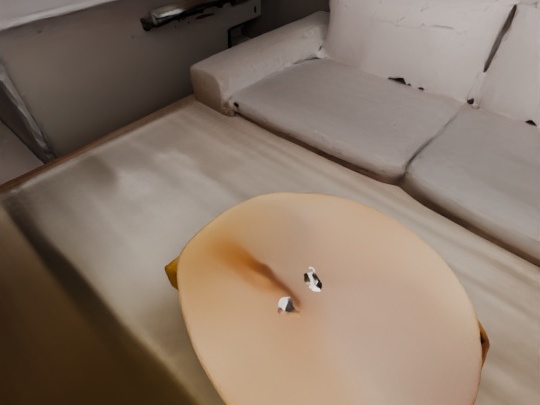} &
\includegraphics[width=\suppcellwidth]{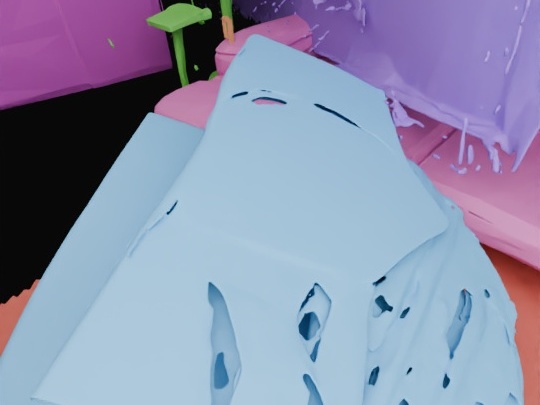} &
\includegraphics[width=\suppcellwidth]{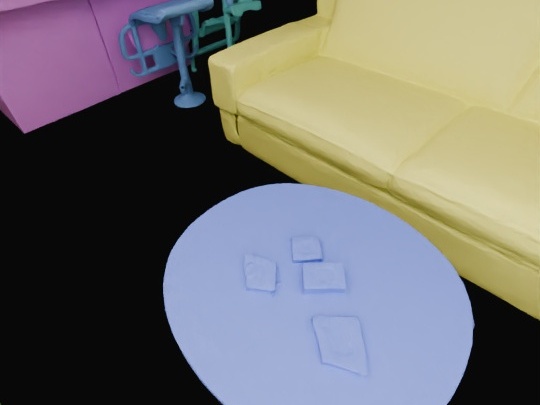} &
\includegraphics[width=\suppcellwidth]{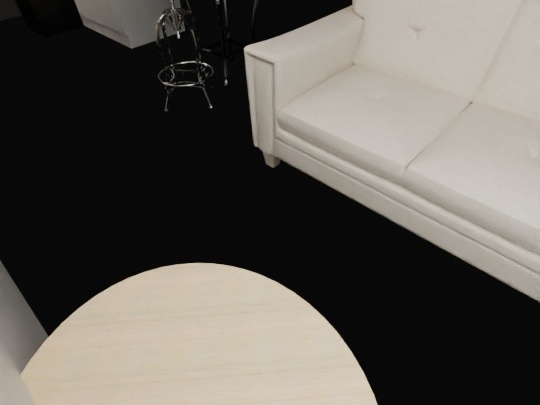} &
\includegraphics[width=\suppcellwidth]{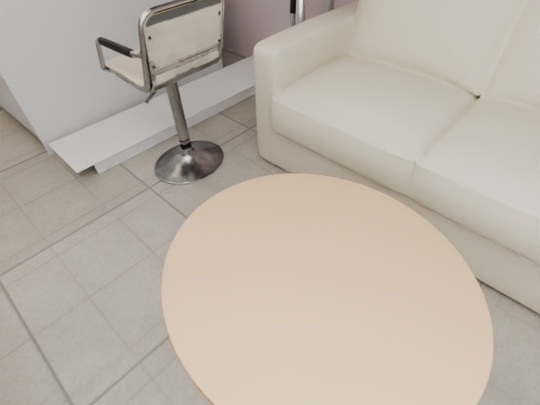} &
\includegraphics[width=\suppcellwidth]{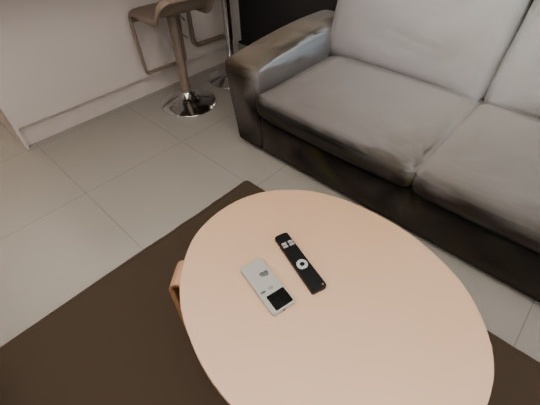} \\[2pt]
\includegraphics[width=\suppcellwidth]{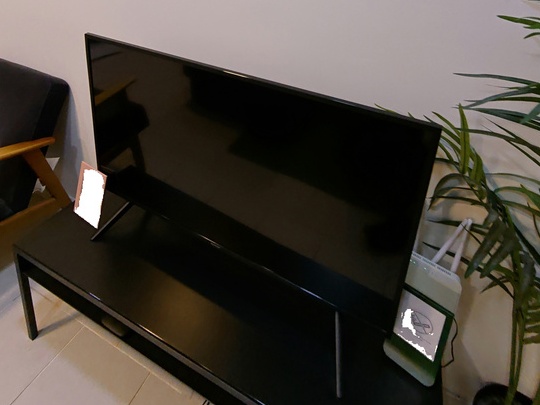} &
\includegraphics[width=\suppcellwidth]{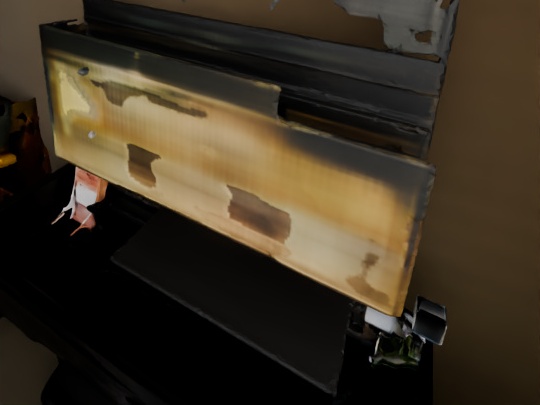} &
\includegraphics[width=\suppcellwidth]{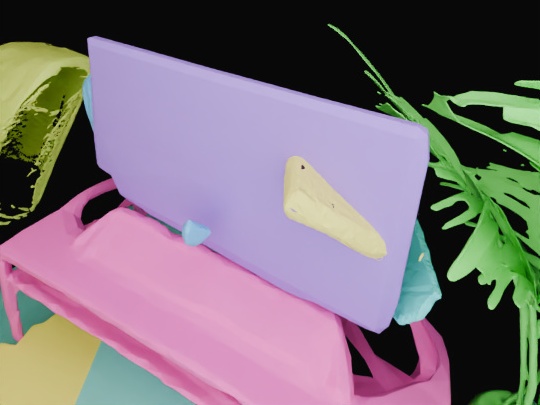} &
\includegraphics[width=\suppcellwidth]{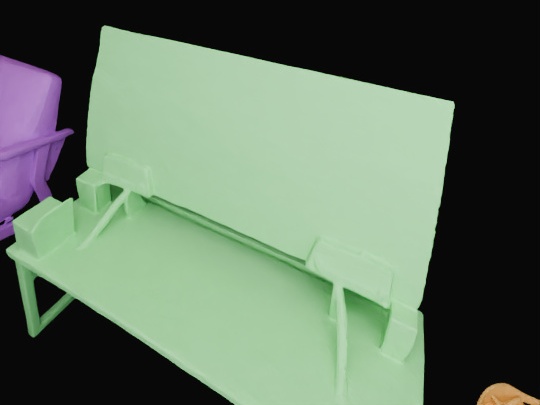} &
\includegraphics[width=\suppcellwidth]{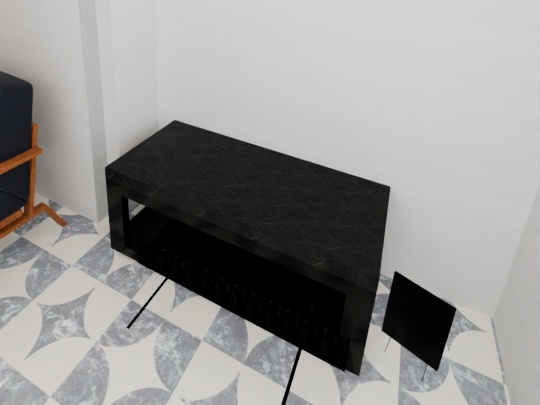} &
\includegraphics[width=\suppcellwidth]{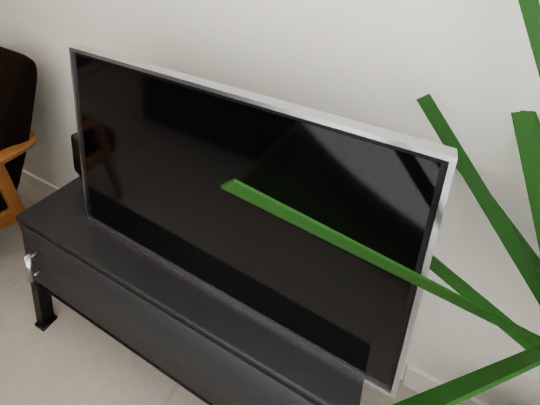} &
\includegraphics[width=\suppcellwidth]{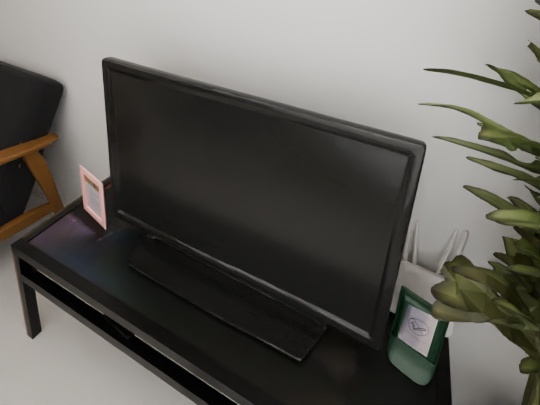} \\[2pt]
\includegraphics[width=\suppcellwidth]{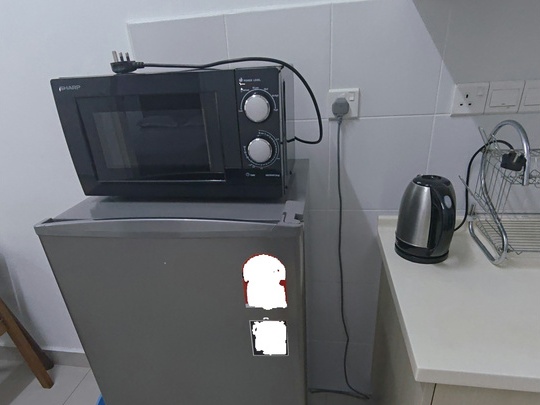} &
\includegraphics[width=\suppcellwidth]{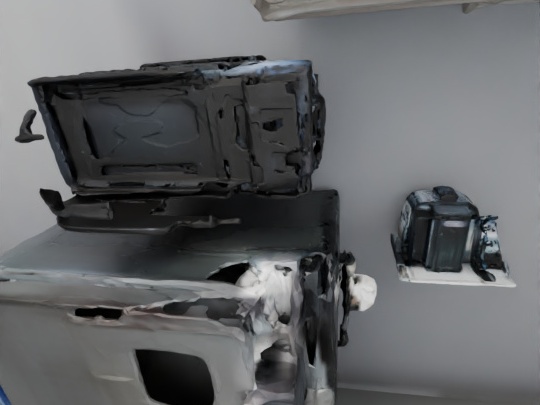} &
\includegraphics[width=\suppcellwidth]{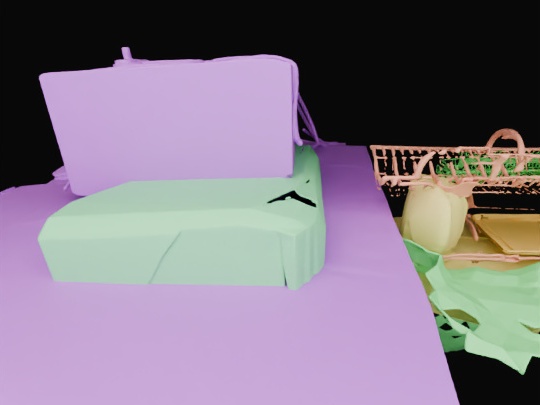} &
\includegraphics[width=\suppcellwidth]{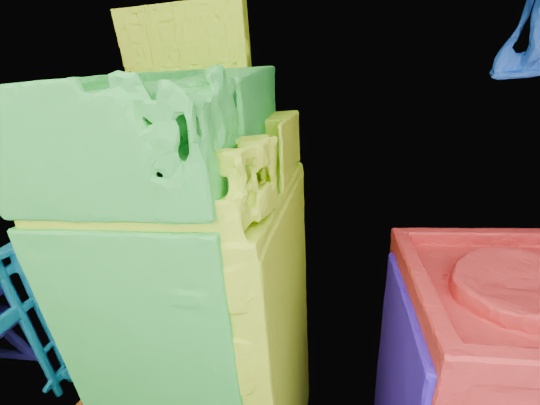} &
\includegraphics[width=\suppcellwidth]{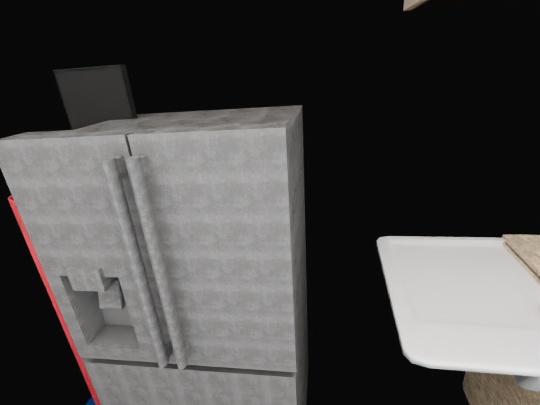} &
\includegraphics[width=\suppcellwidth]{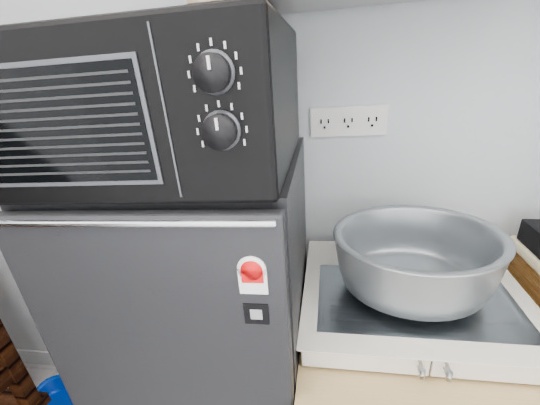} &
\includegraphics[width=\suppcellwidth]{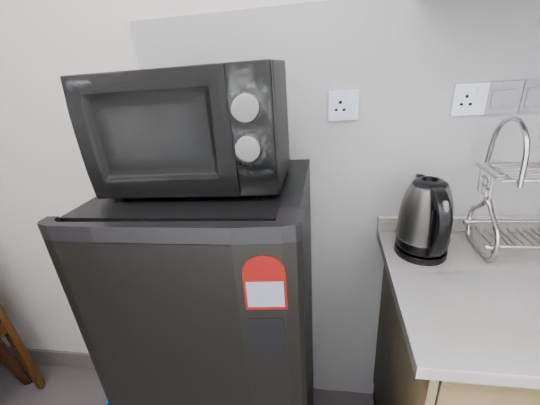} \\[2pt]
\includegraphics[width=\suppcellwidth]{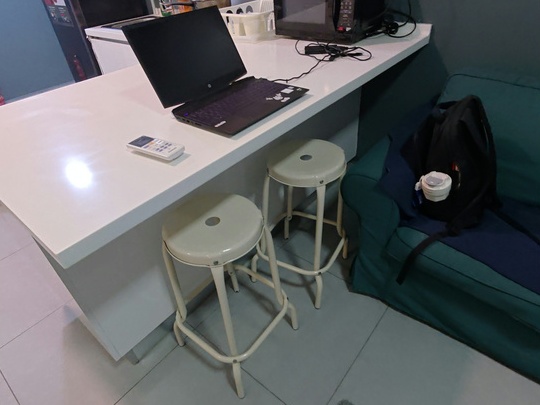} &
\includegraphics[width=\suppcellwidth]{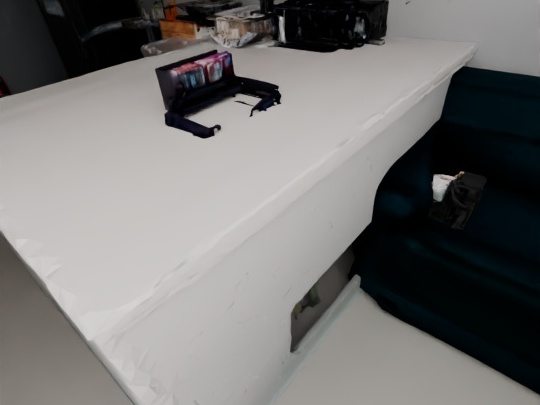} &
\includegraphics[width=\suppcellwidth]{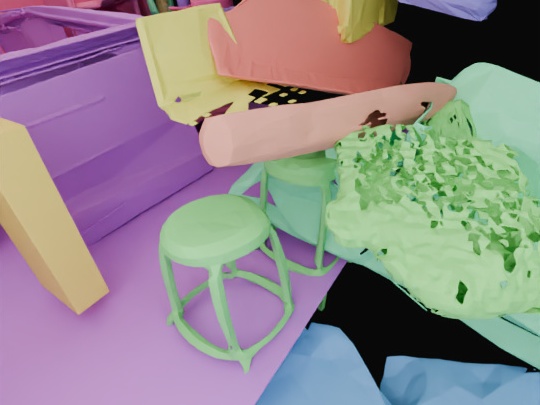} &
\includegraphics[width=\suppcellwidth]{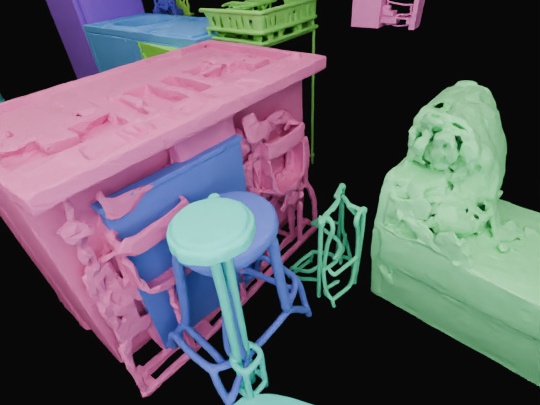} &
\includegraphics[width=\suppcellwidth]{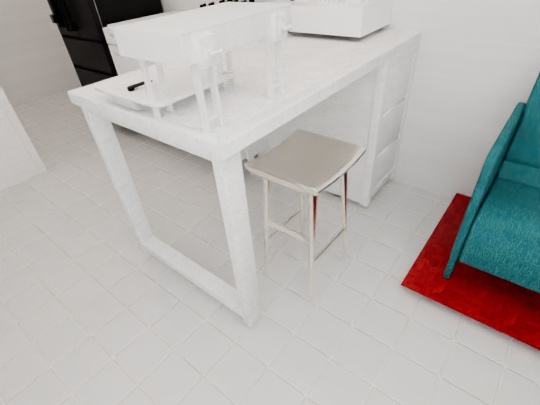} &
\includegraphics[width=\suppcellwidth]{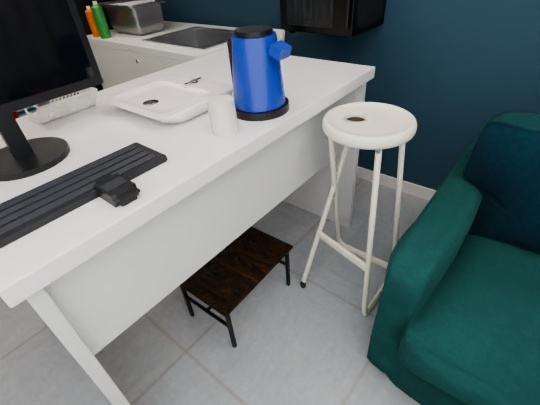} &
\includegraphics[width=\suppcellwidth]{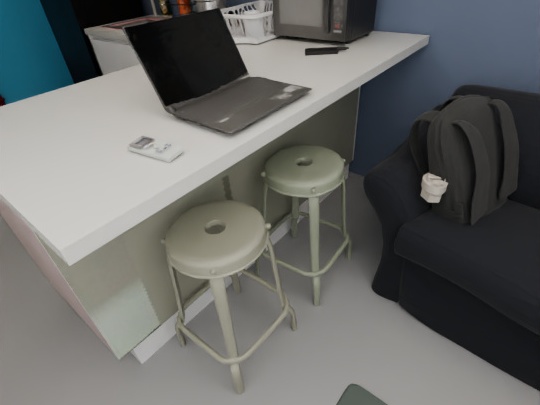} \\[2pt]
\end{tabular}
\endgroup
\caption{Comparison with all five multi-view reconstruction baselines evaluated in the main paper on ScanNet++ scenes (the first four rows) and KReal scenes (the last six rows). The first column is a captured RGB reference; each method's reconstructed scene is rendered from that camera. Missing objects and simplified shapes are retained as produced by the methods.}
\label{fig:supp:multi_view}
\end{figure*}

\paragraph{\new{Additional scenes and viewpoints.}}
\new{Figures~\ref{fig:supp:single_image} and~\ref{fig:supp:multi_view} show all reconstruction
baselines on shared scene/camera pairs from ScanNet++ and KReal.
The views cover furniture, repeated chairs, shelving, a microwave, and small tabletop
objects, allowing comparison of object omissions, shape simplification, and spatial
arrangement beyond the main-paper examples. Cameras agree within each row; lighting
and exposure are shared within each evaluation group. The panels reuse the saved
comparison renders without retouching individual results.}

\begin{figure*}[p]
\centering
\begingroup
\setlength{\tabcolsep}{0pt}
\renewcommand{\arraystretch}{1}
\def\suppcellwidth{\dimexpr(\textwidth-6pt)/4\relax}
\begin{tabular}{@{}c@{\hspace{2pt}}c@{\hspace{2pt}}c@{\hspace{2pt}}c@{}}
\makebox[\suppcellwidth][c]{\scriptsize 3DGS} & \makebox[\suppcellwidth][c]{\scriptsize GPT-video+tools} & \makebox[\suppcellwidth][c]{\scriptsize GPT-3DGS+tools} & \makebox[\suppcellwidth][c]{\scriptsize \textbf{Ours}} \\[3pt]
\includegraphics[width=\suppcellwidth]{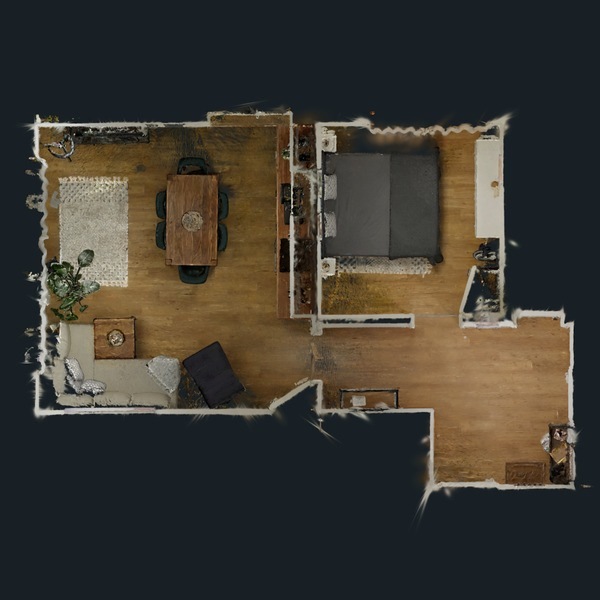} &
\includegraphics[width=\suppcellwidth]{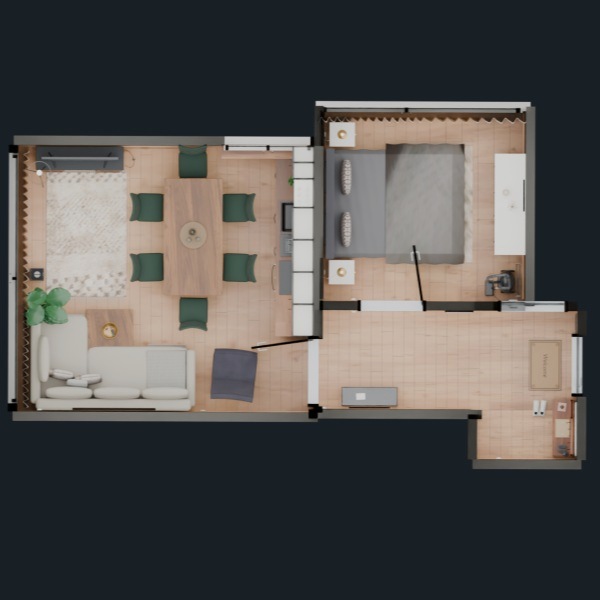} &
\includegraphics[width=\suppcellwidth]{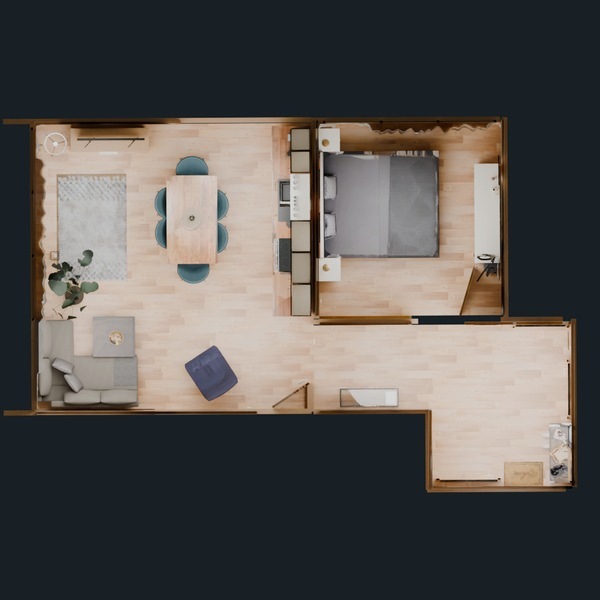} &
\includegraphics[width=\suppcellwidth]{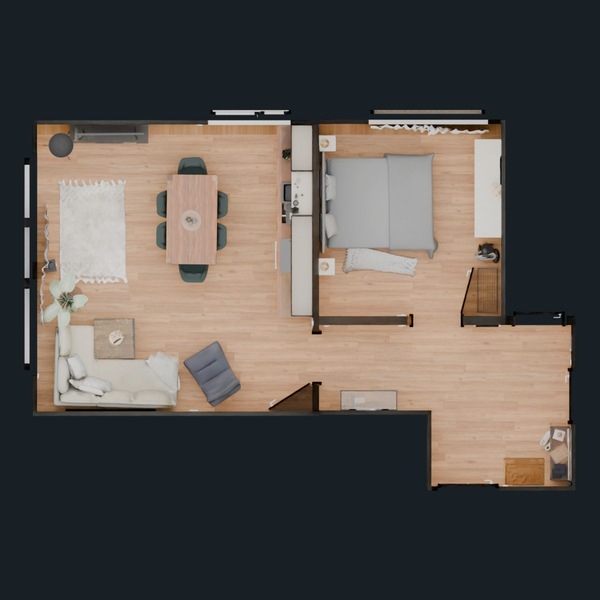} \\[2pt]
\includegraphics[width=\suppcellwidth]{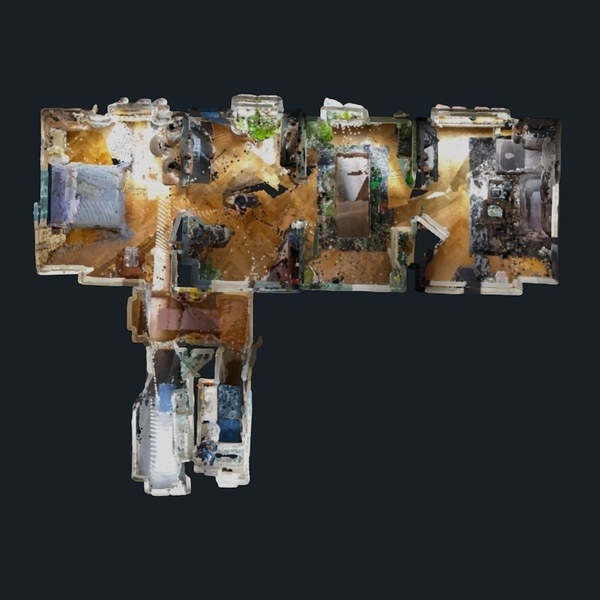} &
\includegraphics[width=\suppcellwidth]{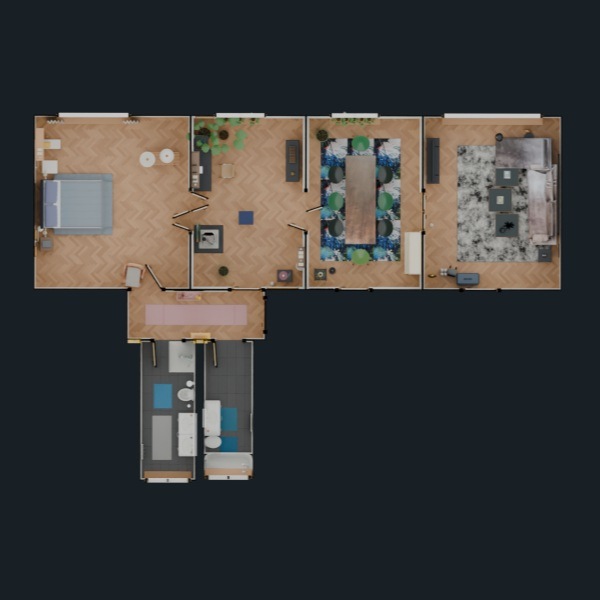} &
\includegraphics[width=\suppcellwidth]{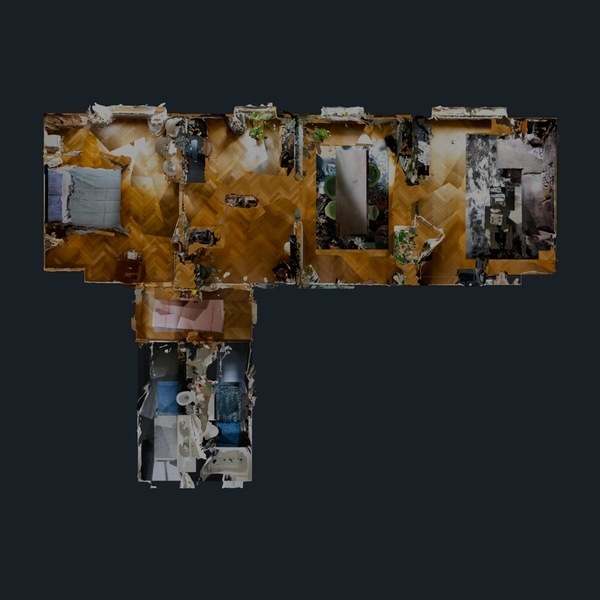} &
\includegraphics[width=\suppcellwidth]{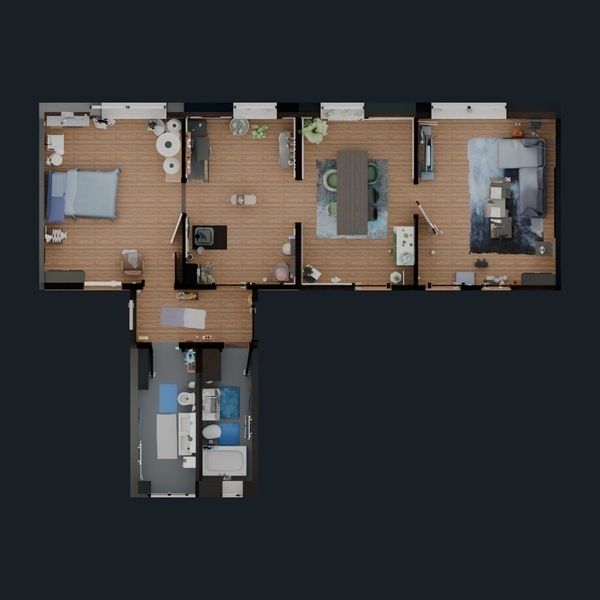} \\[2pt]
\includegraphics[width=\suppcellwidth]{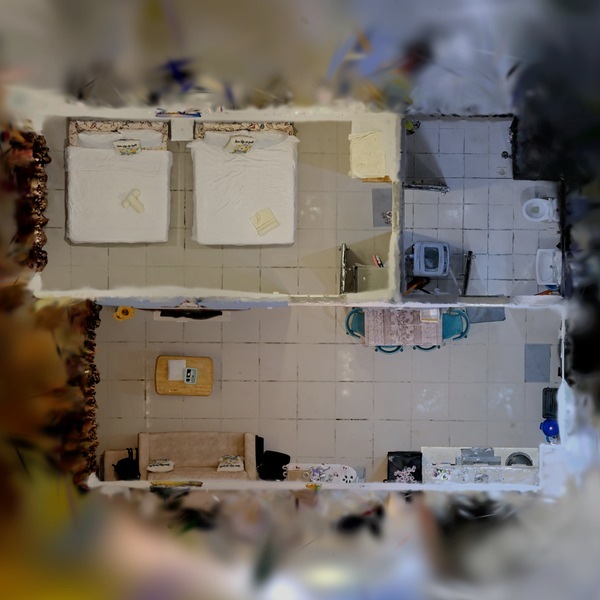} &
\includegraphics[width=\suppcellwidth]{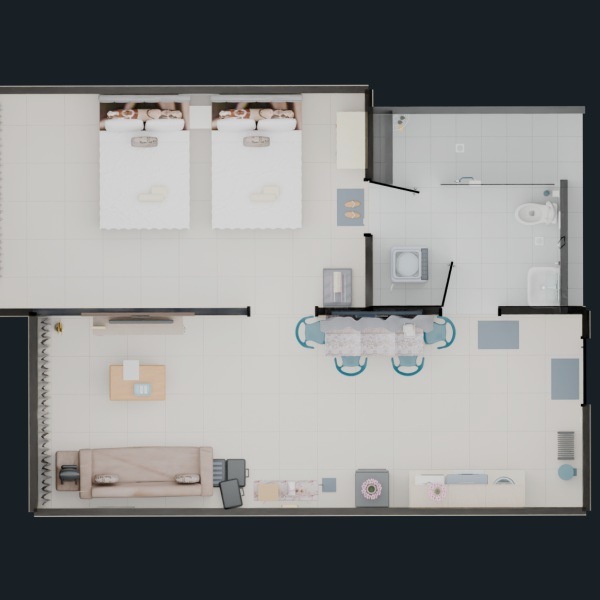} &
\includegraphics[width=\suppcellwidth]{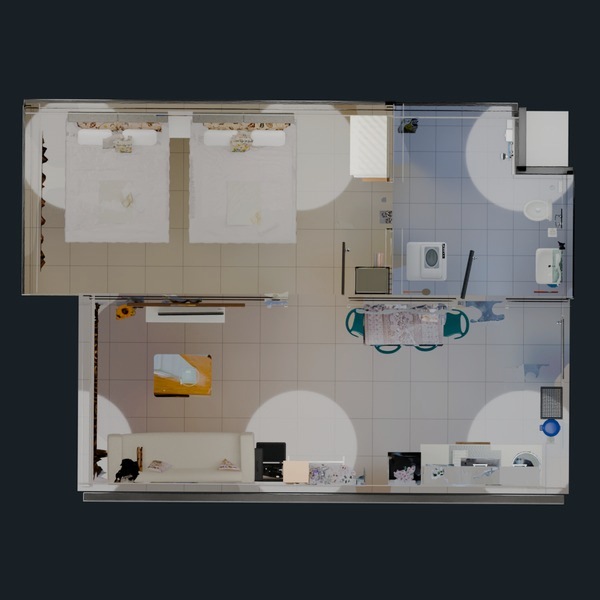} &
\includegraphics[width=\suppcellwidth]{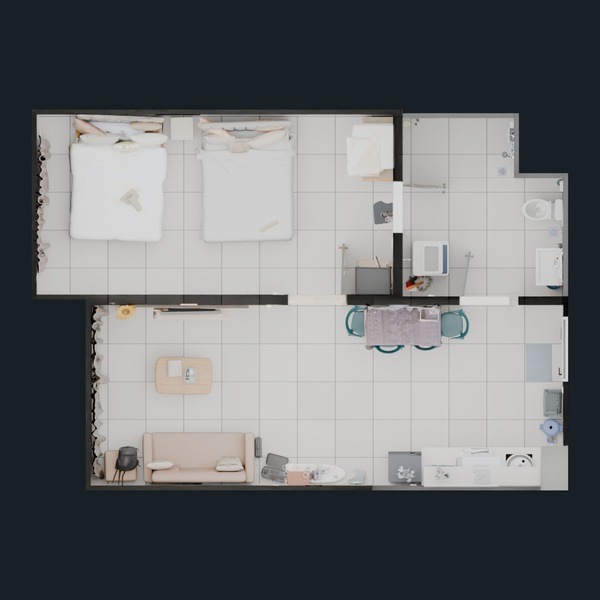} \\[2pt]
\includegraphics[width=\suppcellwidth]{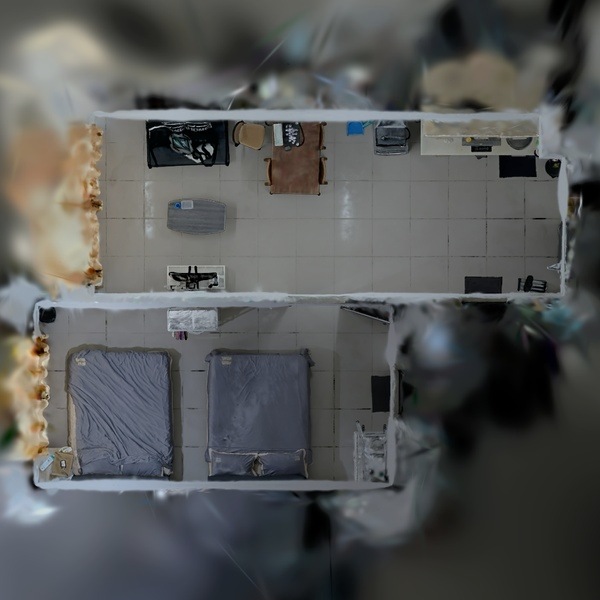} &
\includegraphics[width=\suppcellwidth]{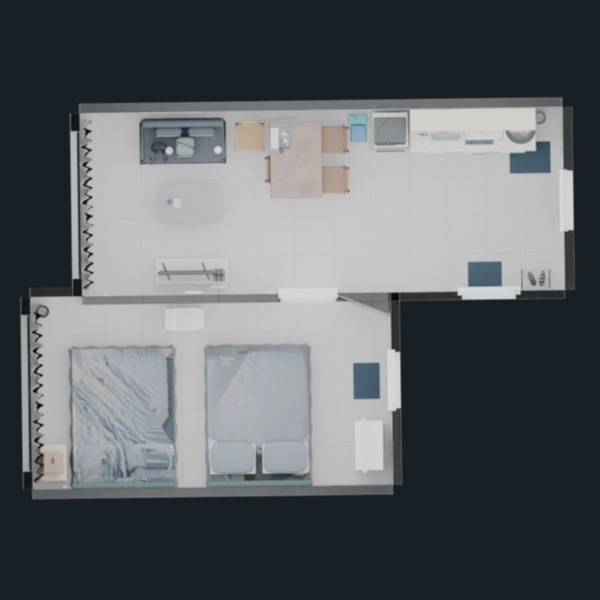} &
\includegraphics[width=\suppcellwidth]{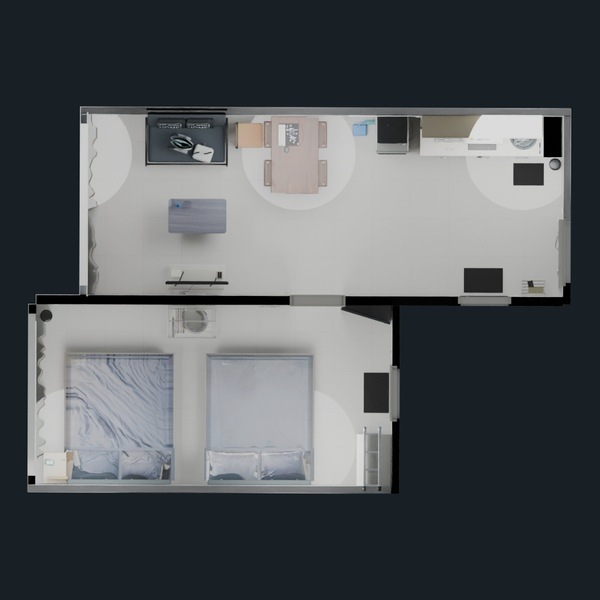} &
\includegraphics[width=\suppcellwidth]{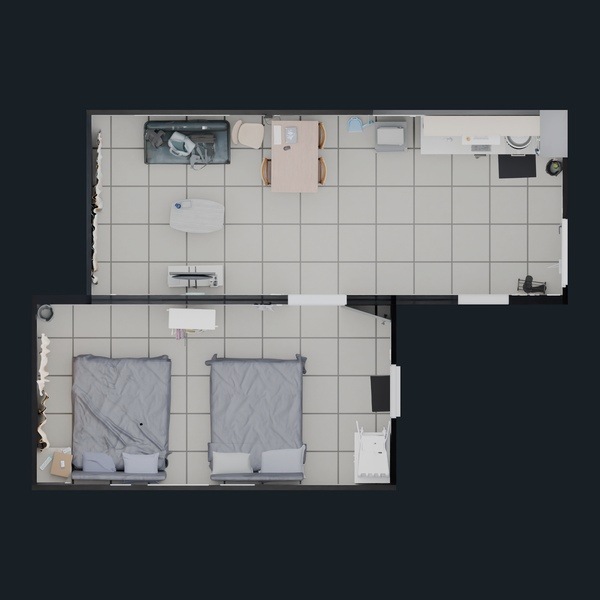} \\
\end{tabular}
\endgroup
\caption{Top-down layouts of two ScanNet++ scenes (first two rows) and two KReal scenes (last two rows) with the top 28\% of the room height removed. From left to right: the 3DGS reconstruction (captured appearance) and mesh renders of GPT-video+tools and GPT-3DGS+tools (autonomous GPT-6 Astra baselines without and with the 3DGS input), and \method{}. All views use an orthographic camera and the same section height; the GPT scenes are aligned to the scan for display, and the alignment is approximate for GPT-video+tools. Mesh renders share inspection lighting.}
\label{fig:supp:topdown}
\end{figure*}

\begin{figure*}[t]
\centering
\includegraphics[width=\textwidth]{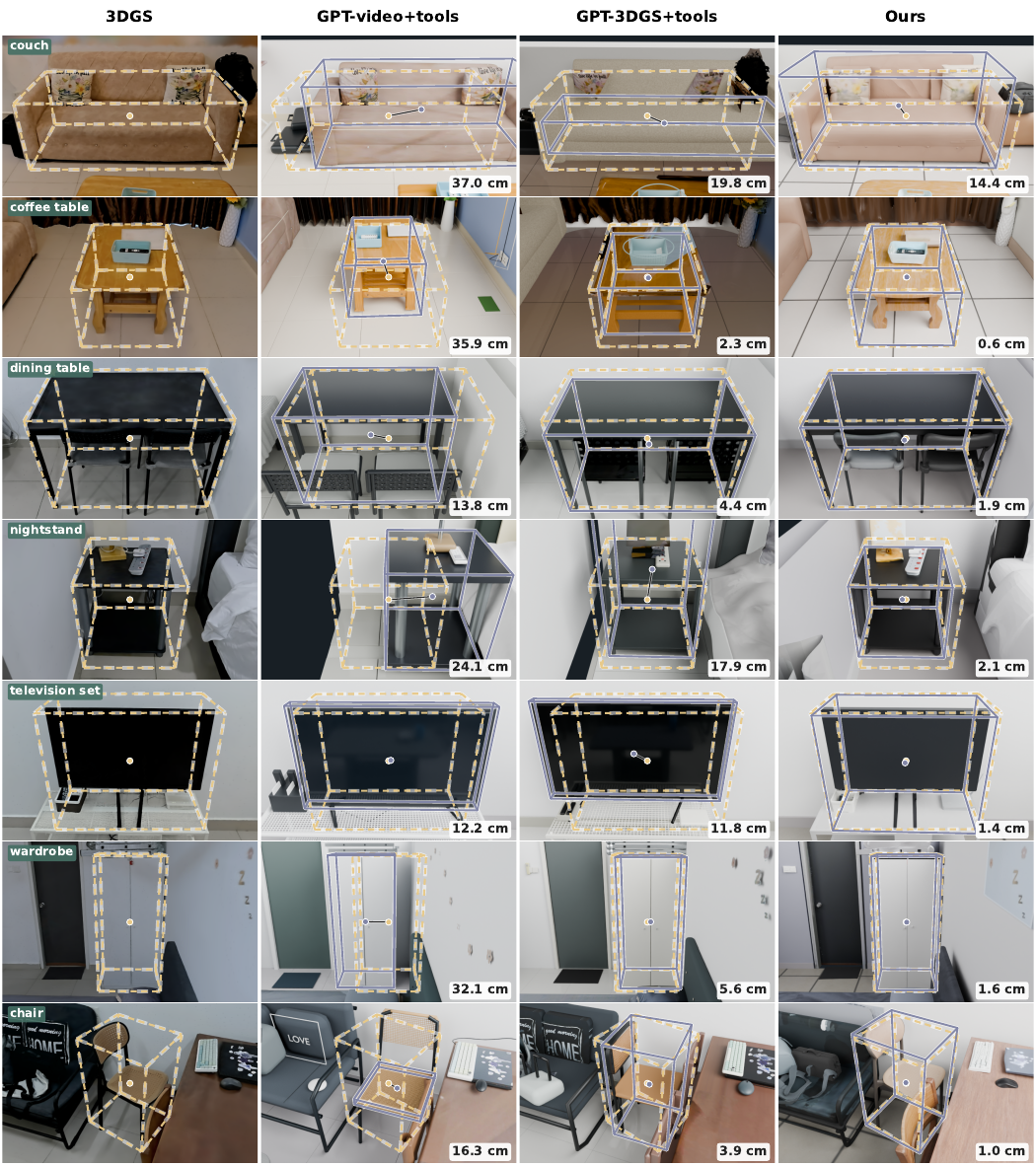}
\caption{Object localization on KReal scenes. Each row views one reference object (dashed box) from a shared camera. From left to right: the 3DGS reconstruction with the reference box, and the meshes of GPT-video+tools, GPT-3DGS+tools, and \method{} with the matched reconstructed box (solid); numbers are box-centre distances to the reference in cm. The examples are selected, not average cases. The GPT scenes are registered to the scan by a rotation and translation, which is approximate for GPT-video+tools.}
\label{fig:supp:loc}
\end{figure*}

\new{Figure~\ref{fig:supp:topdown} shows top-down views of four scenes with the upper
part of the scene removed: the 3DGS, the two autonomous GPT-6 Astra baselines, and
\method{}. It compares room layout and object placement, which are hard to judge from a
single viewpoint. Figure~\ref{fig:supp:loc} zooms in on single objects: each row views
one reference object from a camera aimed at it, with its reference box (dashed) and the
box of the matched reconstructed object (solid) for each method, and the box-centre
distance in cm.}

\paragraph{View selection.}
Fig.~\ref{fig:gs_ablation} shows two further examples of view selection after a rejected first attempt, a towel and a microwave, in addition to the example in the main paper. For each object, the agent renders closer and less occluded views from the 3DGS scene and combines them with the captured photos that best isolate the object. The mesh regenerated from these inputs matches the observed shape more closely than the rejected first attempt. All input views are selected automatically, without manual intervention.
\definecolor{TowelCaptureTag}{HTML}{456F64}
\definecolor{TowelGSTag}{HTML}{CB9280}

\ifdefined\towelw\else\newlength{\towelw}\fi
\ifdefined\towellabelw\else\newlength{\towellabelw}\fi
\ifdefined\towellabelsep\else\newlength{\towellabelsep}\fi
\ifdefined\towelsep\else\newlength{\towelsep}\fi
\ifdefined\towelgroupsep\else\newlength{\towelgroupsep}\fi

\providecommand{\towelimg}[2][]{%
  \includegraphics[width=\towelw,#1]{#2}%
}

\providecommand{\toweltagfont}{\sffamily\bfseries\fontsize{5}{6}\selectfont}

\providecommand{\toweltag}[3]{%
  \begin{tikzpicture}[baseline=(img.south)]
    \node[inner sep=0pt,outer sep=0pt,anchor=south west]
      (img) at (0,0) {#3};
    \node[
      anchor=north west,
      fill=#1,fill opacity=0.88,
      text=white,text opacity=1,
      rounded corners=0.9pt,
      inner xsep=1.6pt,inner ysep=1.1pt,
      font=\toweltagfont
    ] at ([xshift=1.5pt,yshift=-1.5pt]img.north west) {#2};
  \end{tikzpicture}%
}

\providecommand{\towelcapture}[1]{%
  \toweltag{TowelCaptureTag}{capture}{#1}%
}
\providecommand{\towelgs}[1]{%
  \toweltag{TowelGSTag}{gs}{#1}%
}

\providecommand{\towellabelstyle}{\sffamily\mdseries\scriptsize}
\providecommand{\towelrowlabel}[1]{%
  \makebox[\towellabelw][c]{%
    \rotatebox{90}{%
      \makebox[\towelw][c]{{\towellabelstyle #1}}%
    }%
  }%
}

\begin{figure}[t]
  \centering
  \setlength{\tabcolsep}{0pt}
  \renewcommand{\arraystretch}{0}

  \setlength{\towellabelw}{6pt}
  \setlength{\towellabelsep}{1.5pt}
  \setlength{\towelsep}{1.5pt}
  \setlength{\towelgroupsep}{5pt}
  \setlength{\towelw}{\dimexpr(\linewidth-\towellabelw-\towellabelsep-4\towelsep-\towelgroupsep)/6\relax}

  \begin{tabular}{
    @{}c@{\hspace{\towellabelsep}}
    c@{\hspace{\towelsep}}
    c@{\hspace{\towelsep}}
    c@{\hspace{\towelsep}}
    c@{\hspace{\towelgroupsep}}
    c@{\hspace{\towelsep}}
    c@{}
  }
    \towelrowlabel{First} &
    \towelcapture{\towelimg[trim=440 1074 606 484,clip]{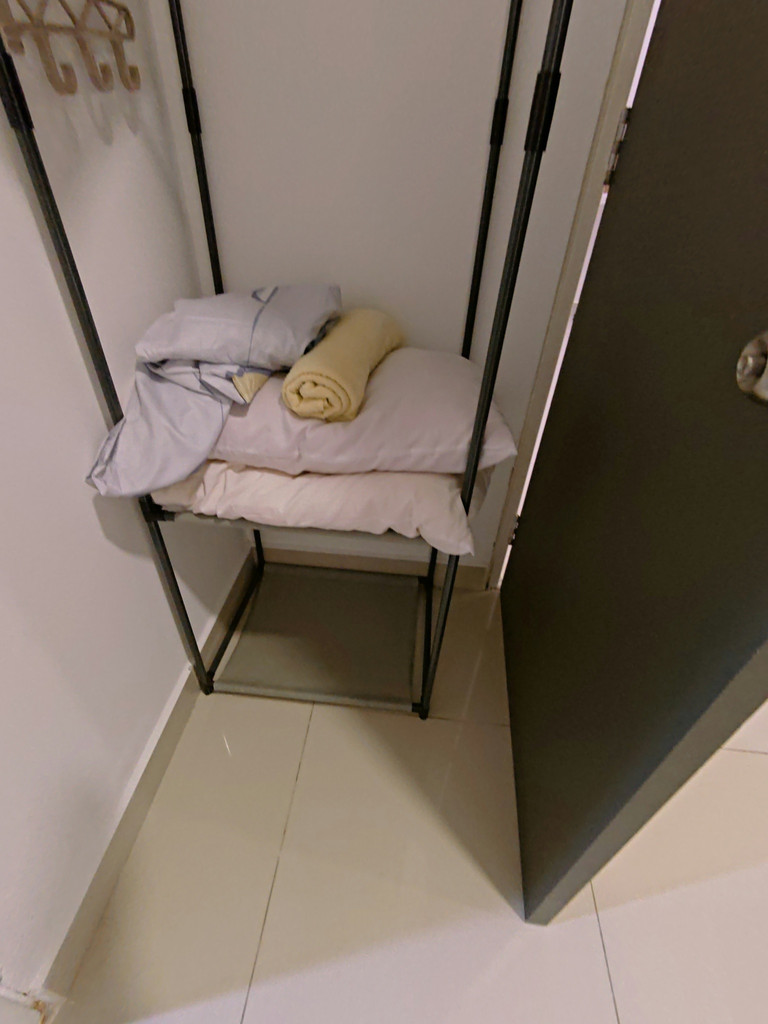}} &
    \towelcapture{\towelimg[trim=242 34 560 1280,clip]{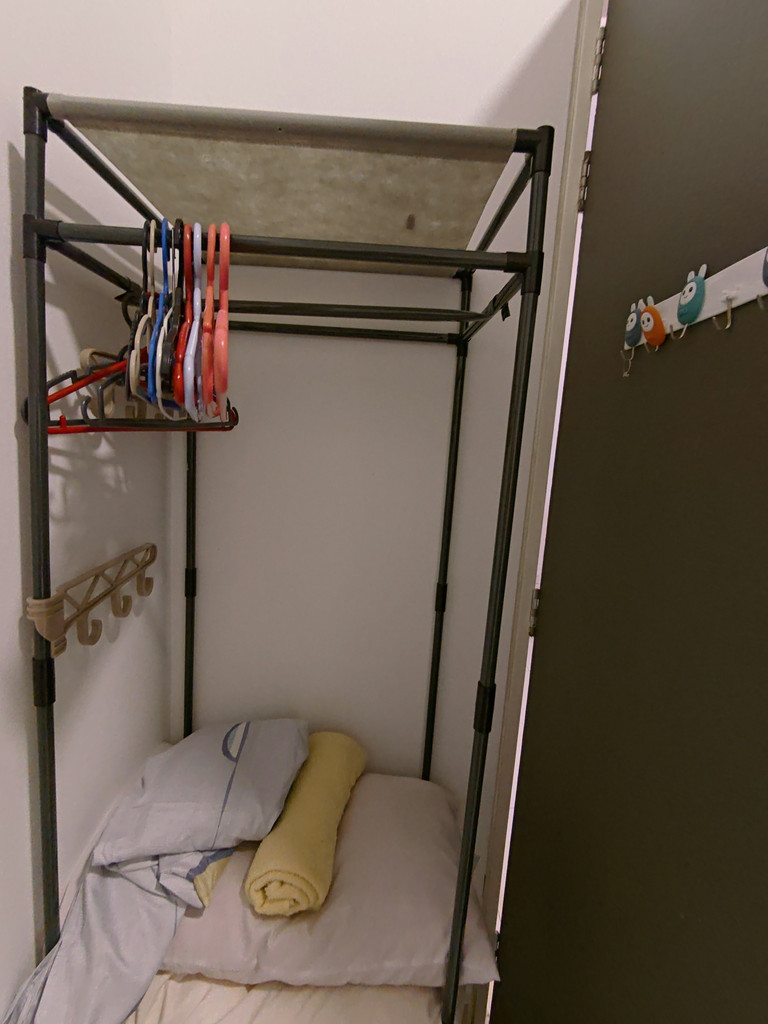}} &
    \towelcapture{\towelimg[trim=786 1562 264 0,clip]{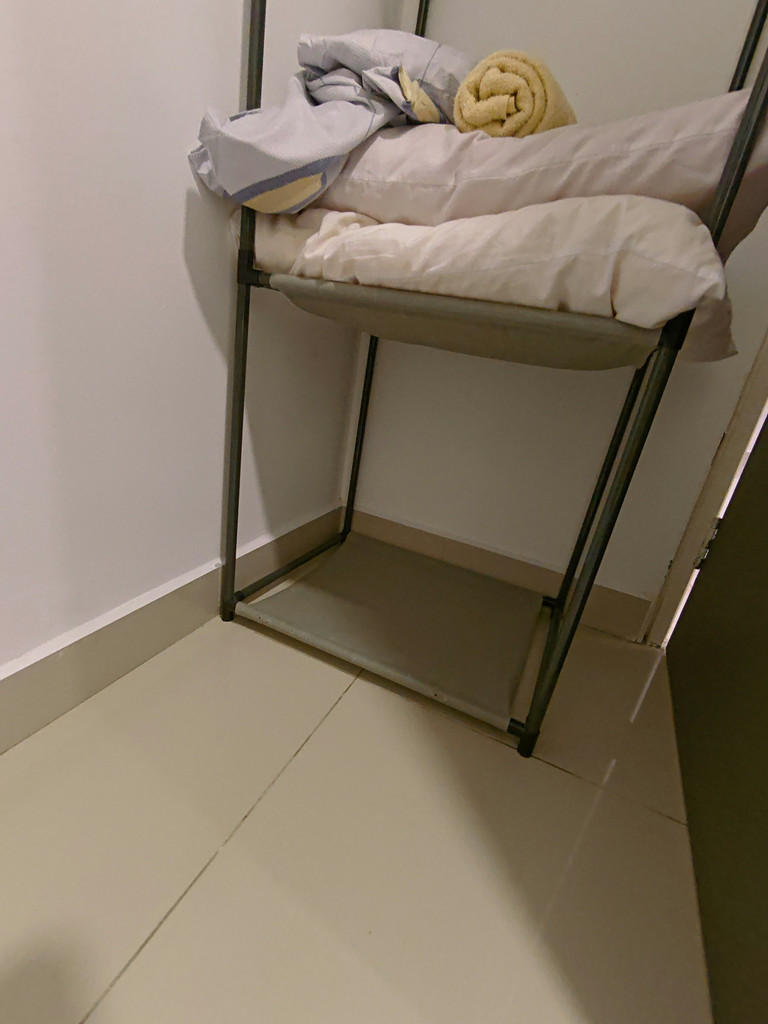}} &
    \towelcapture{\towelimg[trim=574 746 562 902,clip]{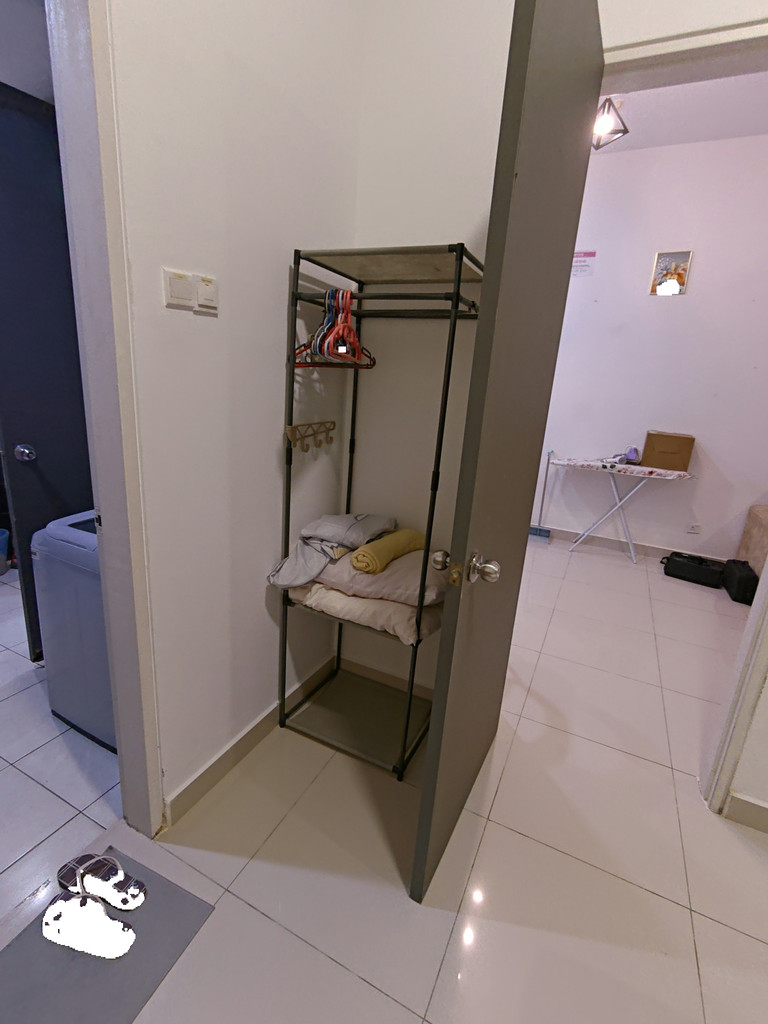}} &
    \towelimg{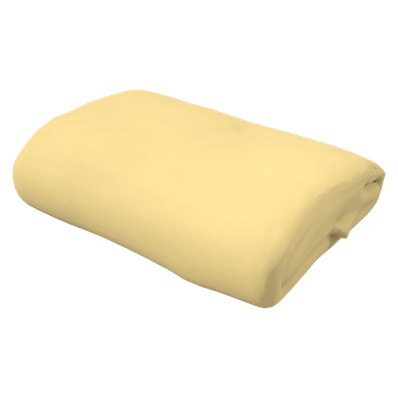} &
    \towelimg{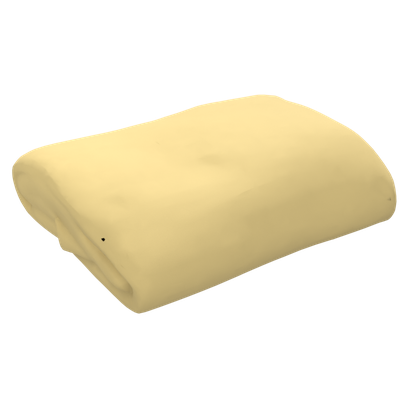}
    \\[\towelsep]

    \towelrowlabel{Second} &
    \towelcapture{\towelimg[trim=440 1074 606 484,clip]{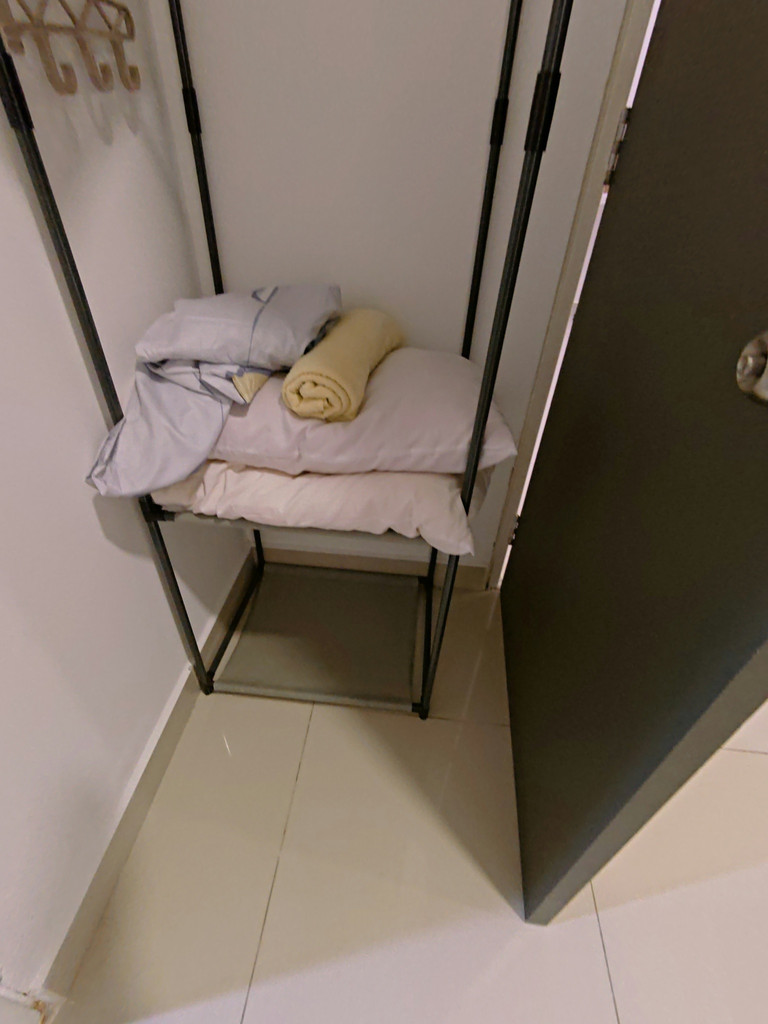}} &
    \towelcapture{\towelimg[trim=574 746 562 902,clip]{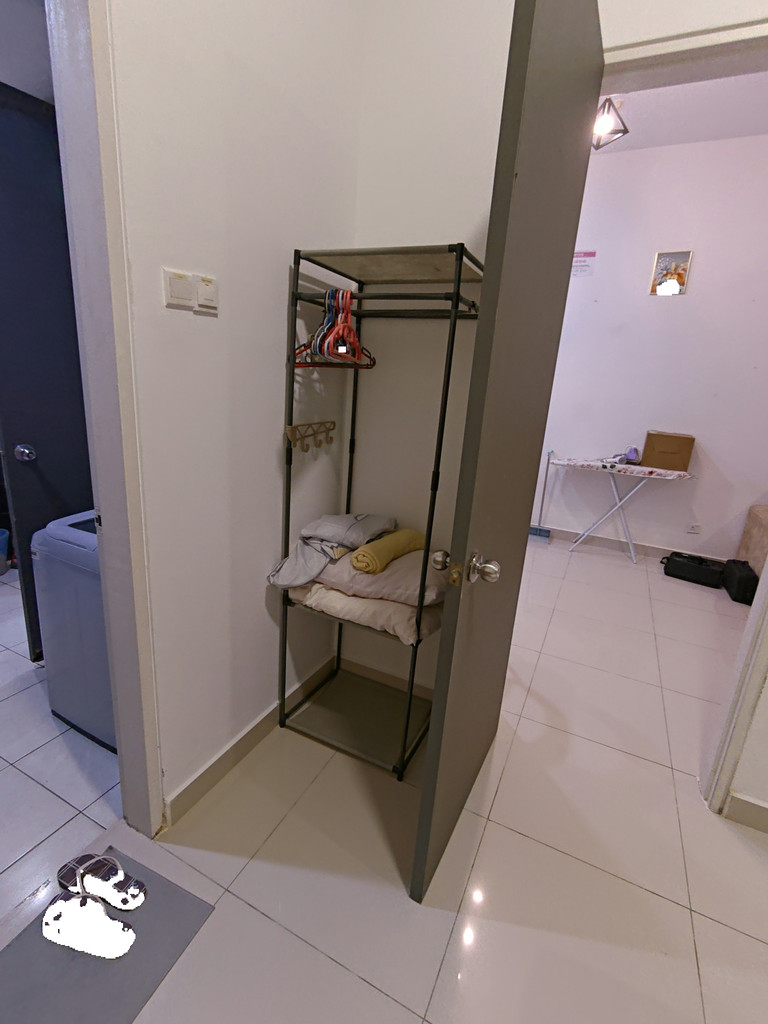}} &
    \towelgs{\towelimg[trim=0 0 0 0,clip]{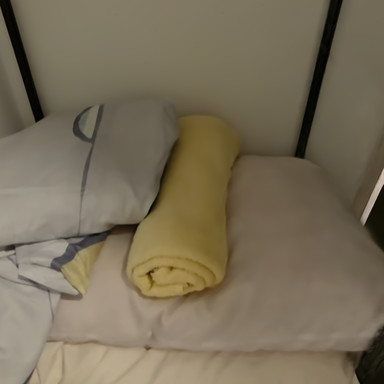}} &
    \towelgs{\towelimg[trim=12 0 0 12,clip]{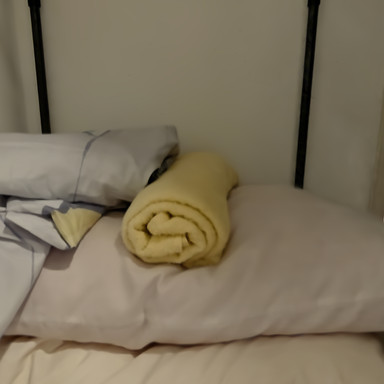}} &
    \towelimg{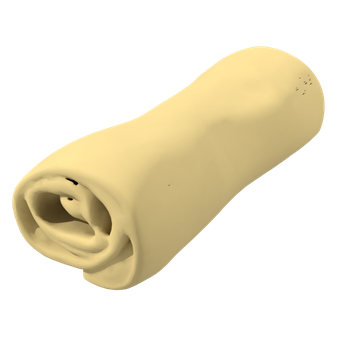} &
    \towelimg{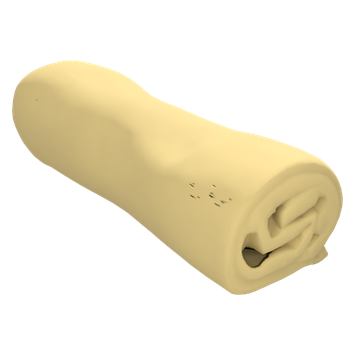}
  \end{tabular}

  \vspace{6pt}

  \begin{tabular}{
    @{}c@{\hspace{\towellabelsep}}
    c@{\hspace{\towelsep}}
    c@{\hspace{\towelsep}}
    c@{\hspace{\towelsep}}
    c@{\hspace{\towelgroupsep}}
    c@{\hspace{\towelsep}}
    c@{}
  }
    \towelrowlabel{First} &
    \towelcapture{\towelimg[trim=647 1215 489 433,clip]{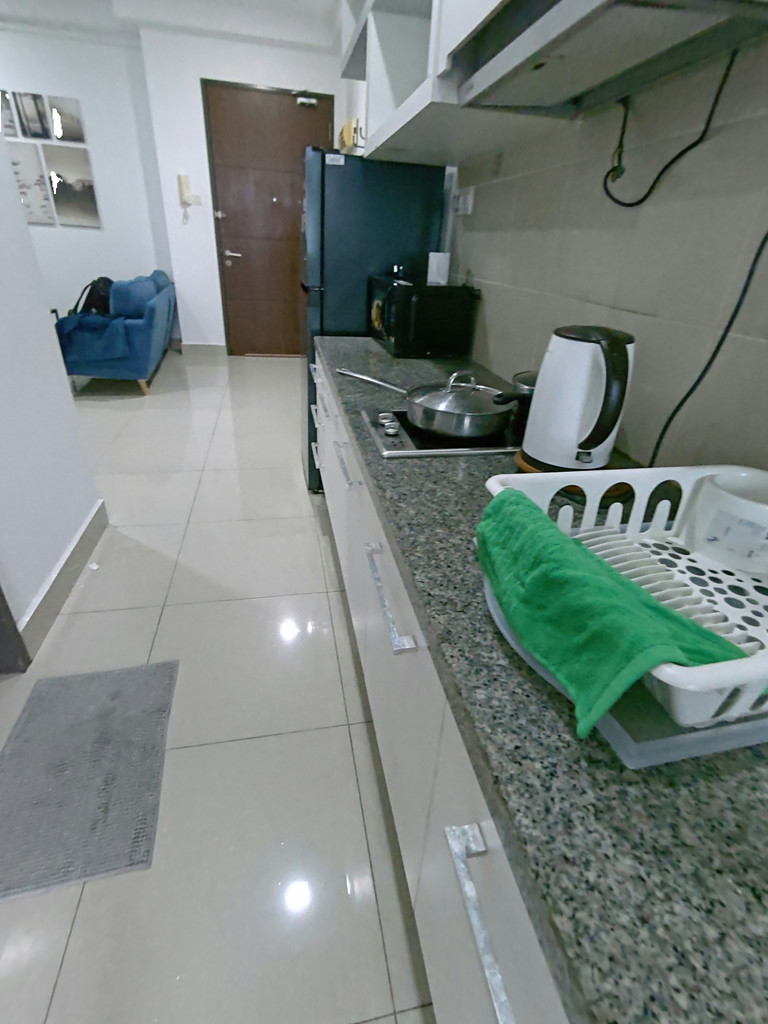}} &
    \towelcapture{\towelimg[trim=171 423 0 260,clip]{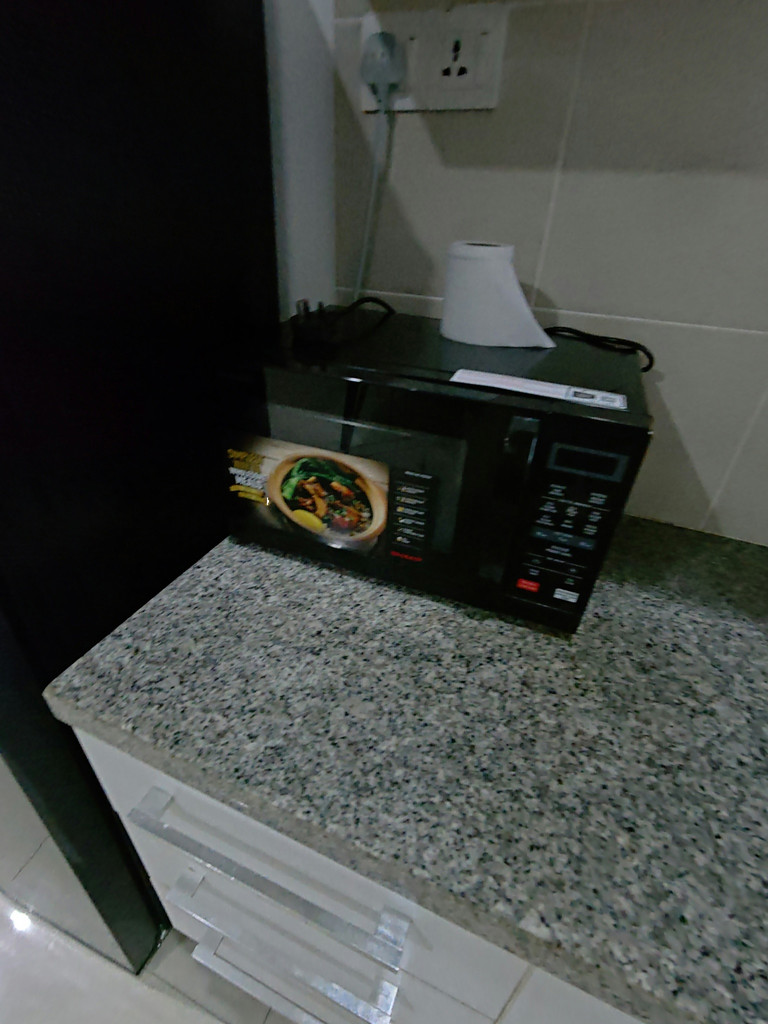}} &
    \towelcapture{\towelimg[trim=47 738 1089 910,clip]{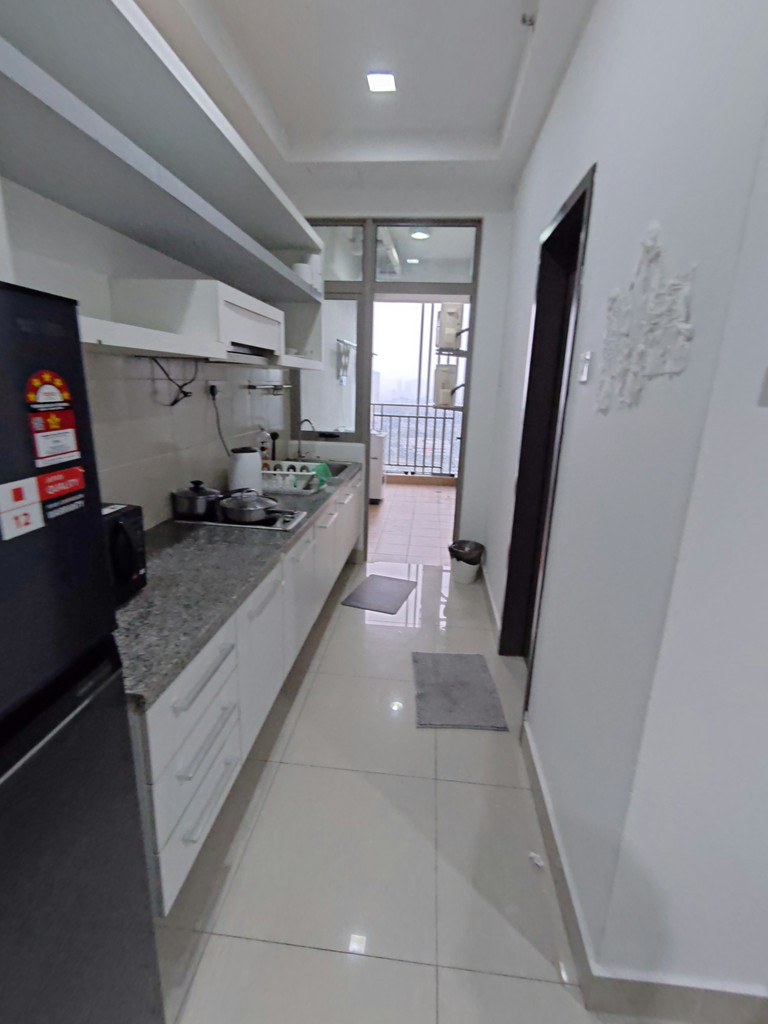}} &
    \towelgs{\towelimg[trim=0 0 0 0,clip]{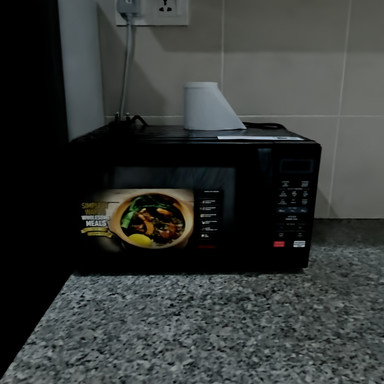}} &
    \towelimg{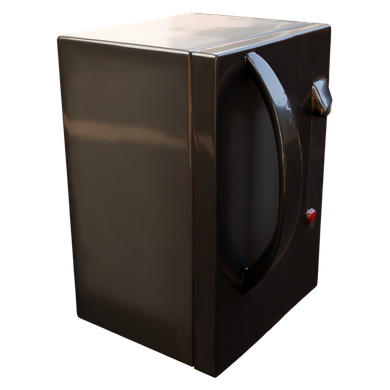} &
    \towelimg{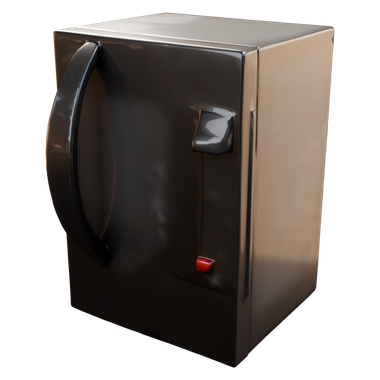}
    \\[\towelsep]

    \towelrowlabel{Second} &
    \towelcapture{\towelimg[trim=647 1215 489 433,clip]{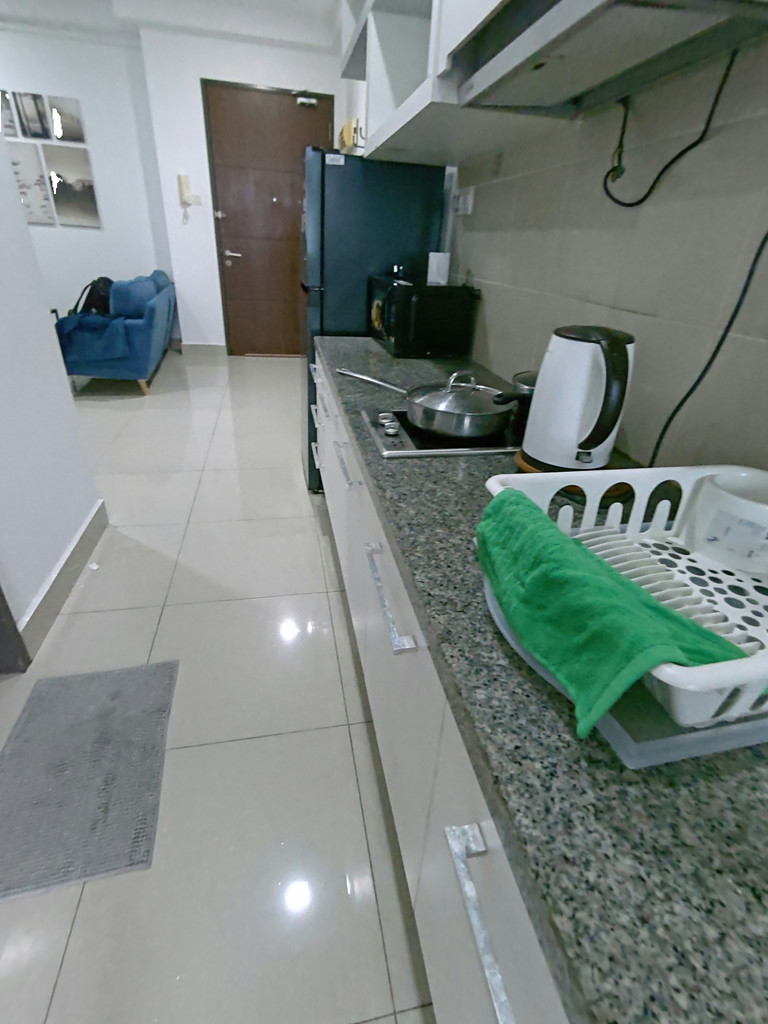}} &
    \towelgs{\towelimg[trim=0 0 0 0,clip]{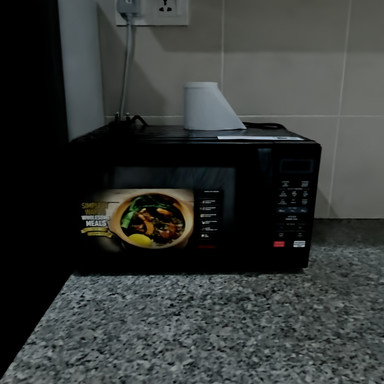}} &
    \towelgs{\towelimg[trim=19 1 1 19,clip]{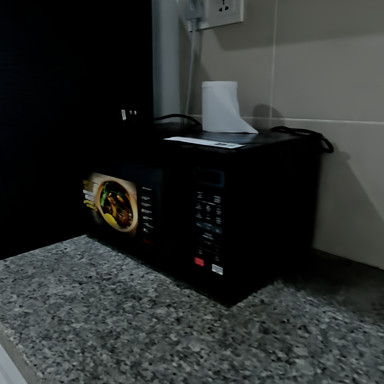}} &
    \towelgs{\towelimg[trim=0 0 0 0,clip]{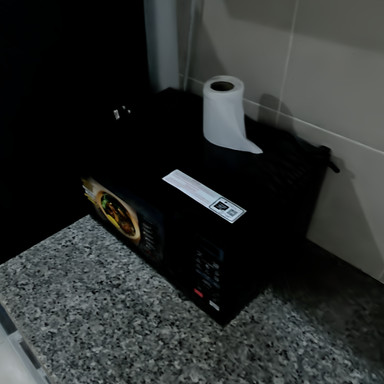}} &
    \towelimg{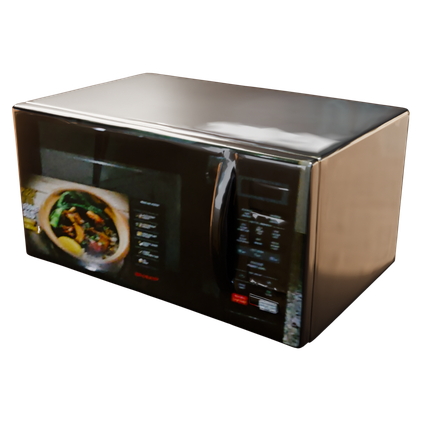} &
    \towelimg{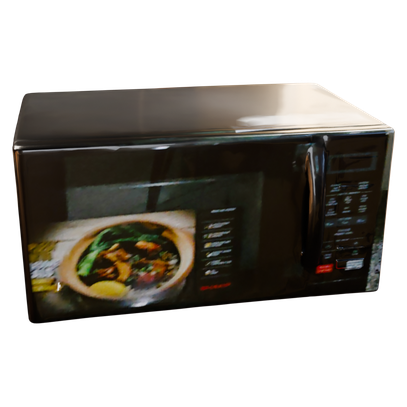}
    \\[2.5pt]

    & \multicolumn{4}{@{}c@{\hspace{\towelgroupsep}}}{{\towellabelstyle Input Views}}
    & \multicolumn{2}{@{}c@{}}{{\towellabelstyle Generated Mesh}}
  \end{tabular}

\caption{\textbf{Refining object reconstruction with Gaussian-scene views (towel, top; microwave, bottom).}
After an unsuccessful first attempt, the agent uses the 3DGS
scene to select and render new, closer and less occluded views
for regeneration. With these revised inputs, the regenerated
mesh better matches the observed shape of the object. All input
views are selected automatically.}
\label{fig:gs_ablation}
\end{figure}

\begin{figure*}[p]
  \centering
  \setlength{\tabcolsep}{2pt}
  \renewcommand{\arraystretch}{1}
  \footnotesize
  \begin{tabular}{@{}ccc@{}}
    \textbf{Original} & \textbf{Objects removed} & \textbf{Objects moved} \\[1pt]
    \includegraphics[width=0.32\textwidth]{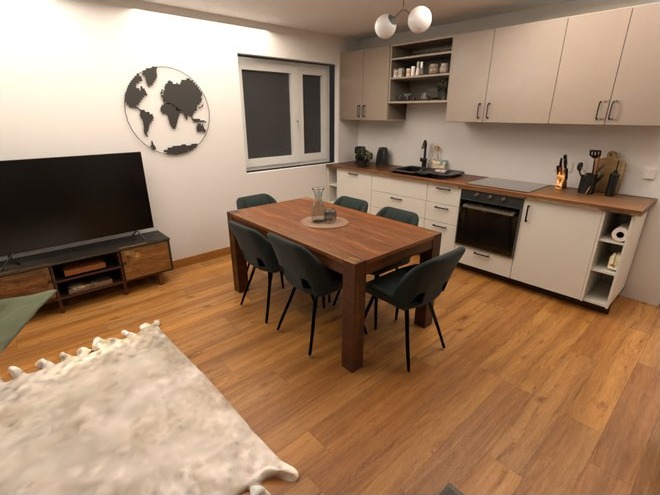} &
    \includegraphics[width=0.32\textwidth]{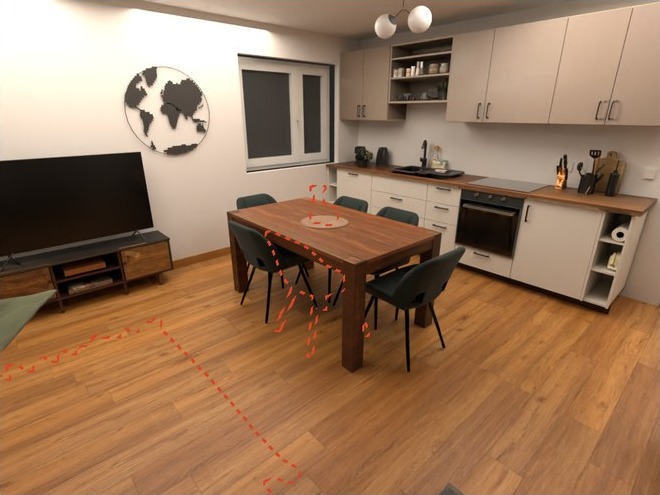} &
    \includegraphics[width=0.32\textwidth]{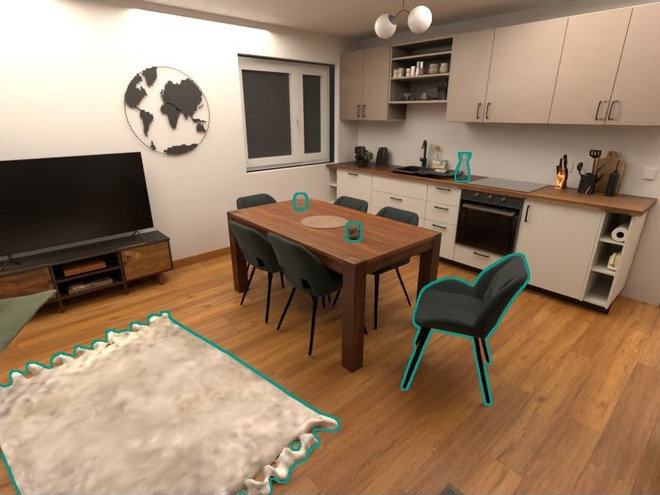} \\[5pt]
    \textbf{Copied + added} & \textbf{Transplanted} & \textbf{Combined edits} \\[1pt]
    \includegraphics[width=0.32\textwidth]{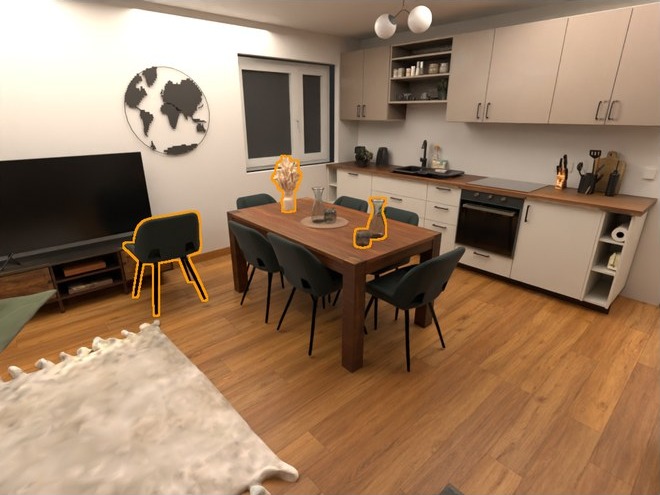} &
    \includegraphics[width=0.32\textwidth]{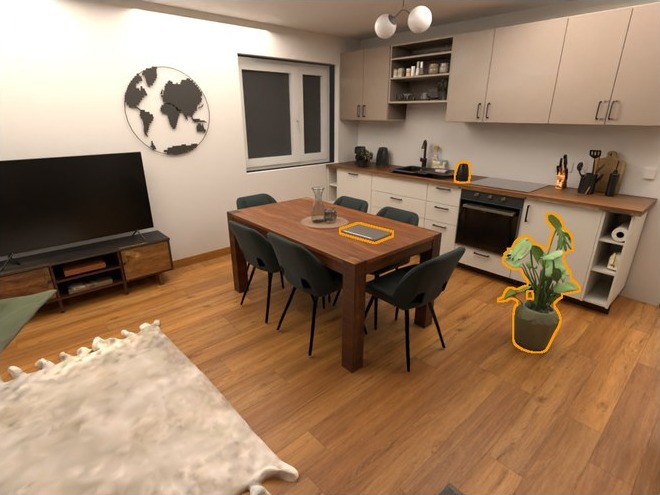} &
    \includegraphics[width=0.32\textwidth]{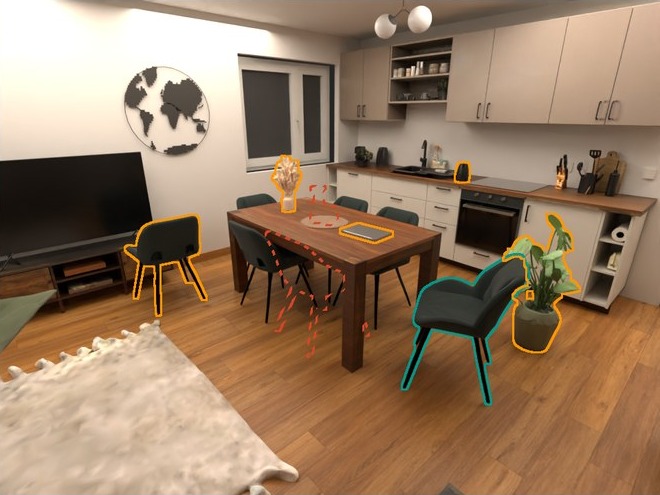} \\[5pt]
    \textbf{Original} & \textbf{Objects removed} & \textbf{Objects moved} \\[1pt]
    \includegraphics[width=0.32\textwidth]{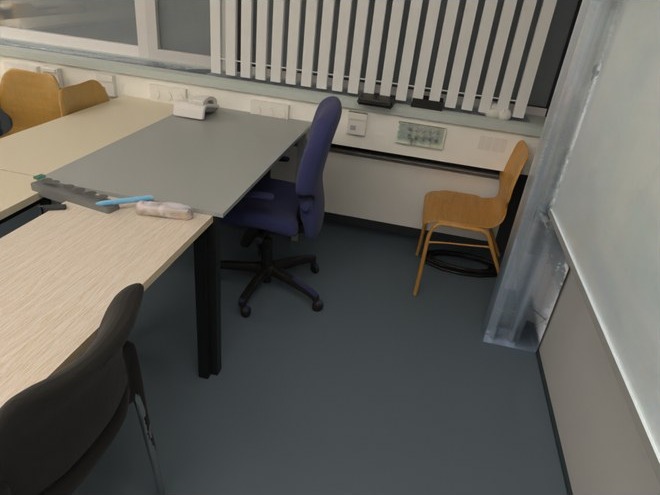} &
    \includegraphics[width=0.32\textwidth]{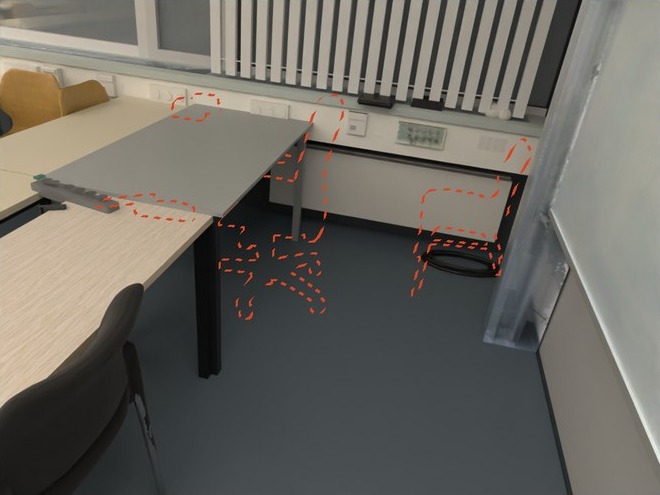} &
    \includegraphics[width=0.32\textwidth]{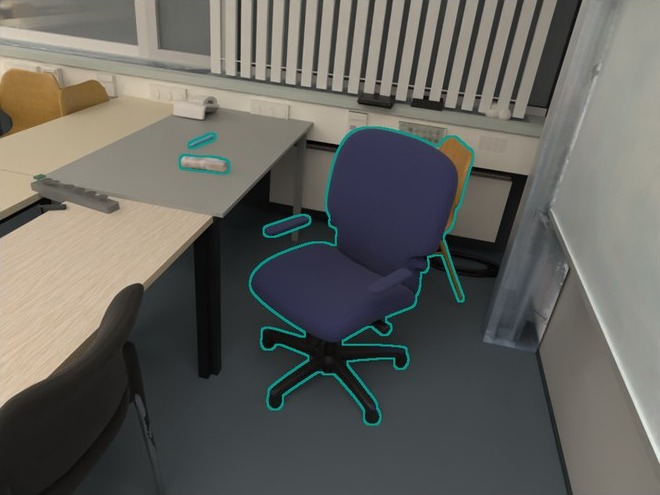} \\[5pt]
    \textbf{Copied + added} & \textbf{Transplanted} & \textbf{Combined edits} \\[1pt]
    \includegraphics[width=0.32\textwidth]{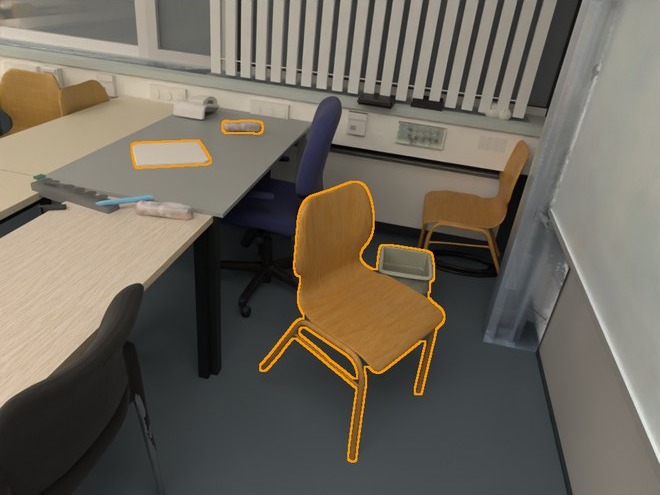} &
    \includegraphics[width=0.32\textwidth]{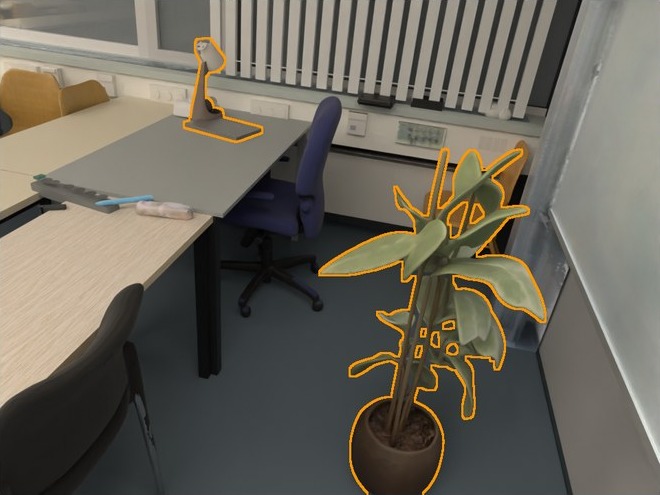} &
    \includegraphics[width=0.32\textwidth]{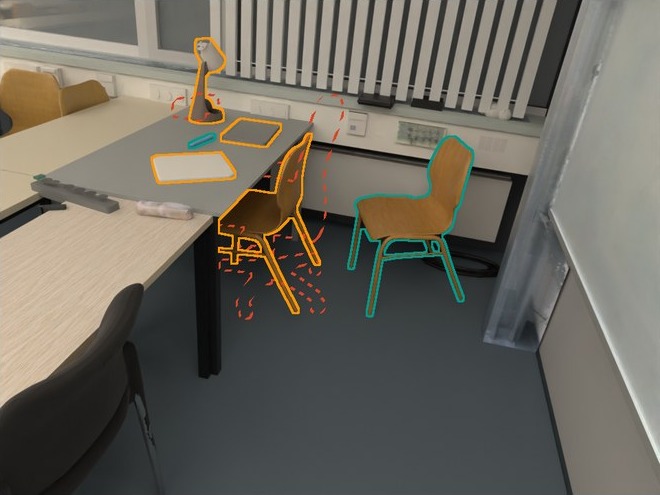} \\
  \end{tabular}
  \caption{\textbf{Object-level editing of reconstructed scenes.} Each scene (top two rows and bottom two rows: two ScanNet++ scenes) is shown from one fixed camera in six states of the final Blender scene. Edits act directly on the reconstructed object nodes without regeneration. \textcolor[HTML]{D9482B}{Dashed red}: removed objects (at their old position); \textcolor[HTML]{1C8C8C}{solid teal}: moved; \textcolor[HTML]{F29A1F}{solid orange}: copied, added, or transplanted. Copied objects share the source mesh, added objects come from elsewhere in the same scene, and transplanted objects come from other reconstructed scenes at their metric scale. Objects placed on a surface are snapped to its height; collisions are checked only with axis-aligned boxes.}
  \label{fig:supp:editing}
\end{figure*}

\paragraph{Editing demonstration.}
The final Blender scene contains a separate node for each reconstructed
object, allowing direct object-level editing. Figure~\ref{fig:supp:editing}
shows six versions of each of two scenes, rendered from a fixed camera.
We remove, move, and copy existing objects, add objects from elsewhere
in the same scene, and transfer objects from other reconstructed scenes
at their metric scale. All edits operate on existing meshes without
regeneration. Objects placed on a surface are snapped to the support
height estimated from their bounding boxes. Collision checks use
axis-aligned bounding boxes, so small intersections may remain.
These examples illustrate the editability of the reconstructed assets
and are excluded from the quantitative evaluation.

\begin{figure*}[p]
\centering
\begingroup
\setlength{\tabcolsep}{0pt}
\renewcommand{\arraystretch}{1}
\newlength{\zw}\setlength{\zw}{\dimexpr(\textwidth-12pt)/7\relax}
\scriptsize

\begin{tabular}{@{}c@{\hspace{2pt}}c@{\hspace{2pt}}c@{\hspace{2pt}}c@{\hspace{2pt}}c@{\hspace{2pt}}c@{\hspace{2pt}}c@{}}
RGB Capture & ShapeR & WorldSculpt & Fire3D & LiteReality & LiteReality-Agent & \textbf{Ours} \\[2pt]
\includegraphics[width=\zw]{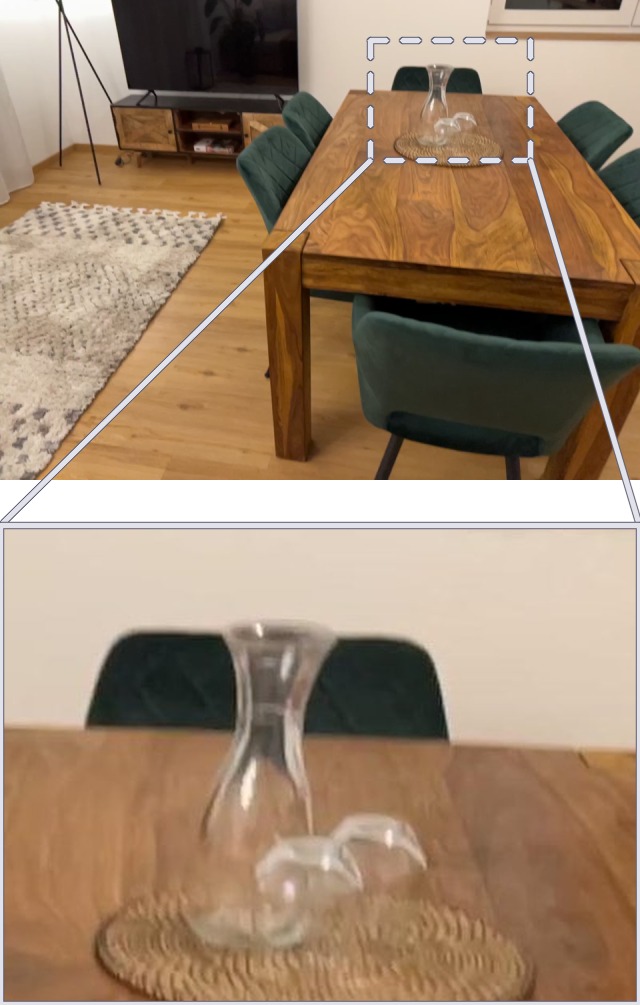} &
\includegraphics[width=\zw]{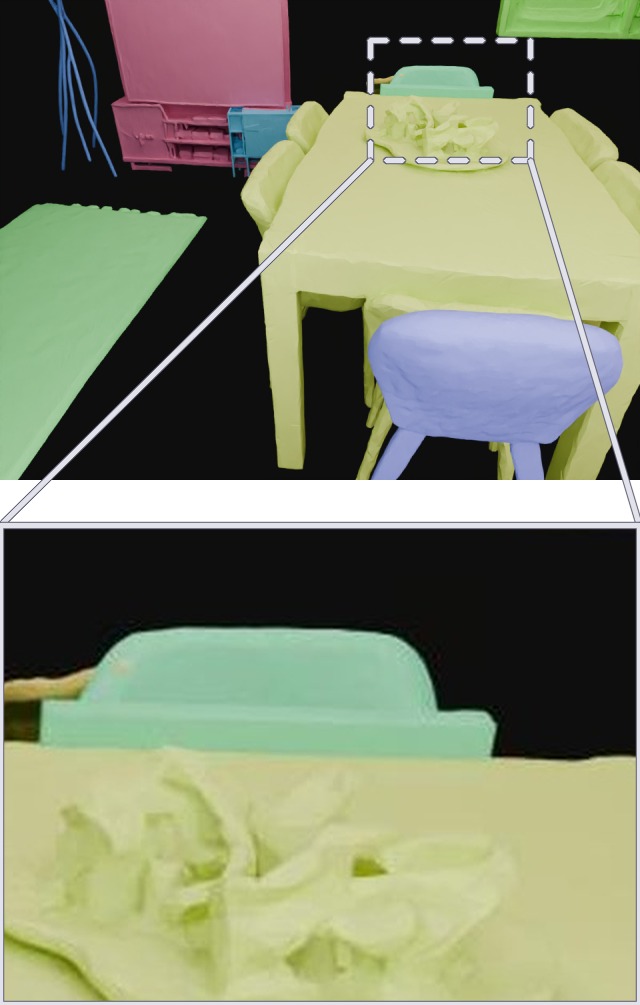} &
\includegraphics[width=\zw]{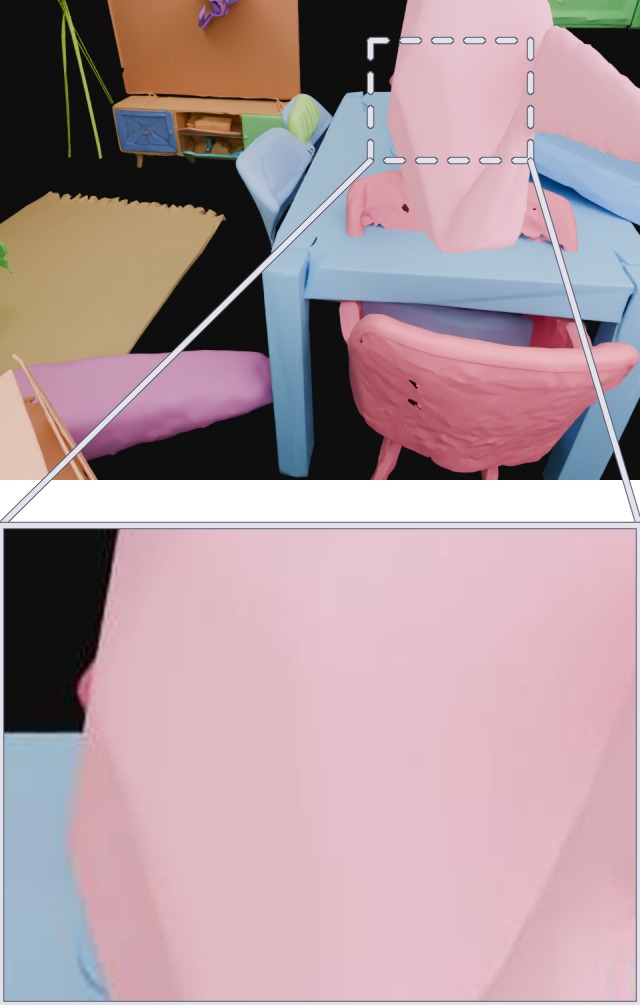} &
\includegraphics[width=\zw]{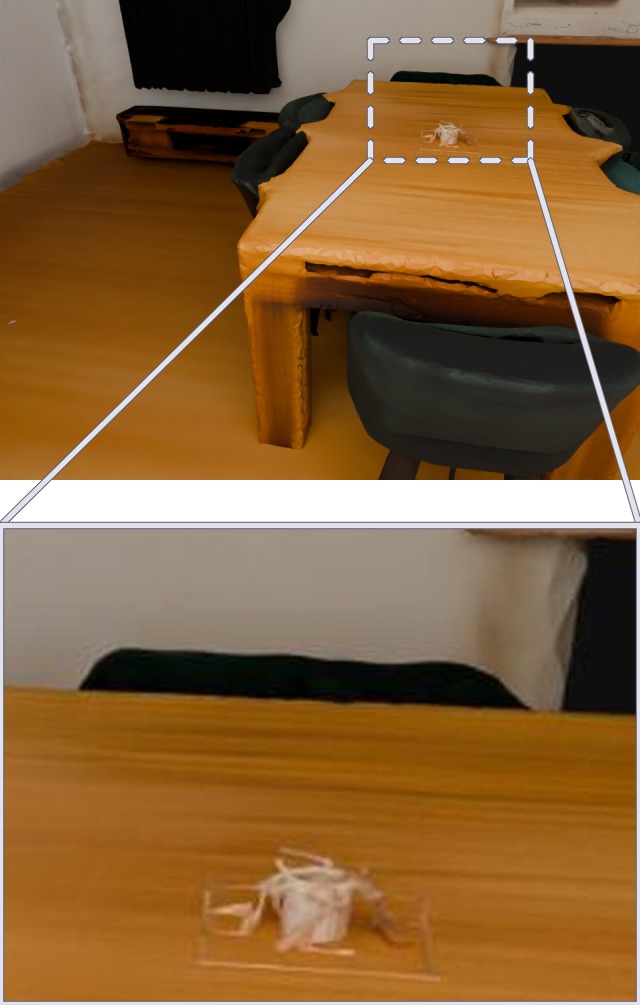} &
\includegraphics[width=\zw]{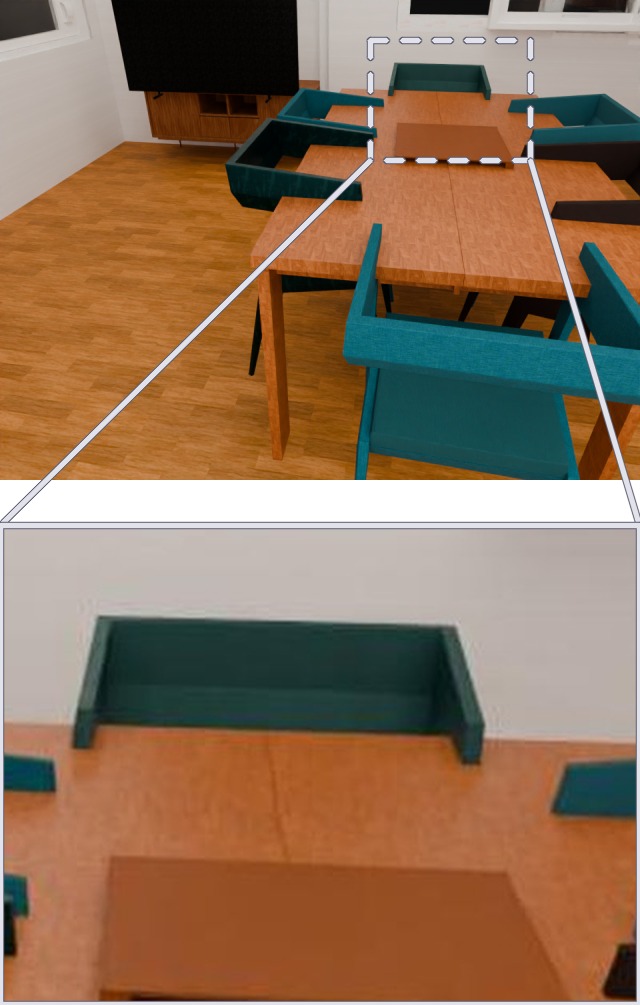} &
\includegraphics[width=\zw]{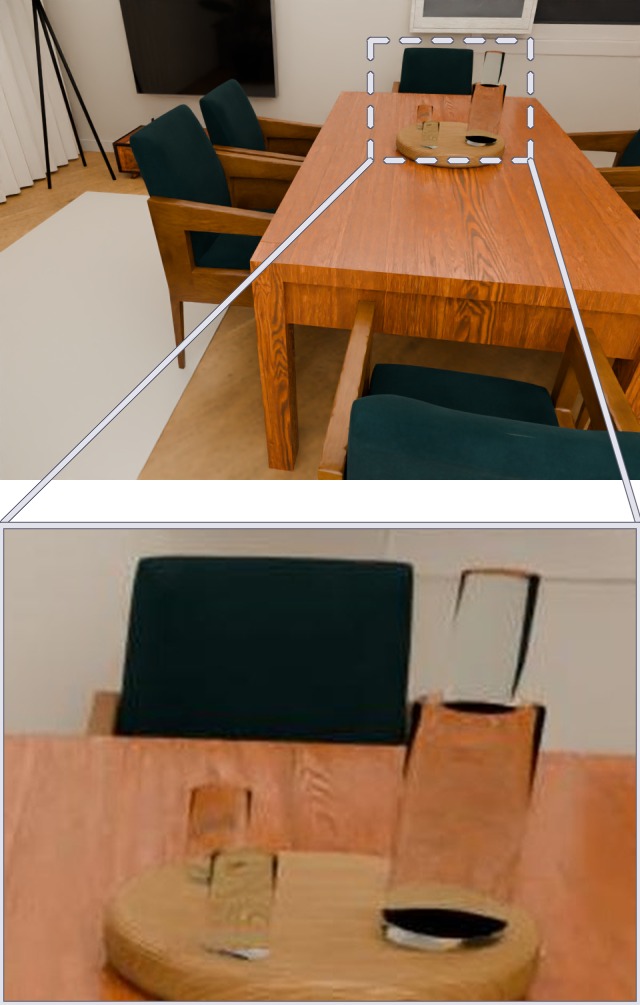} &
\includegraphics[width=\zw]{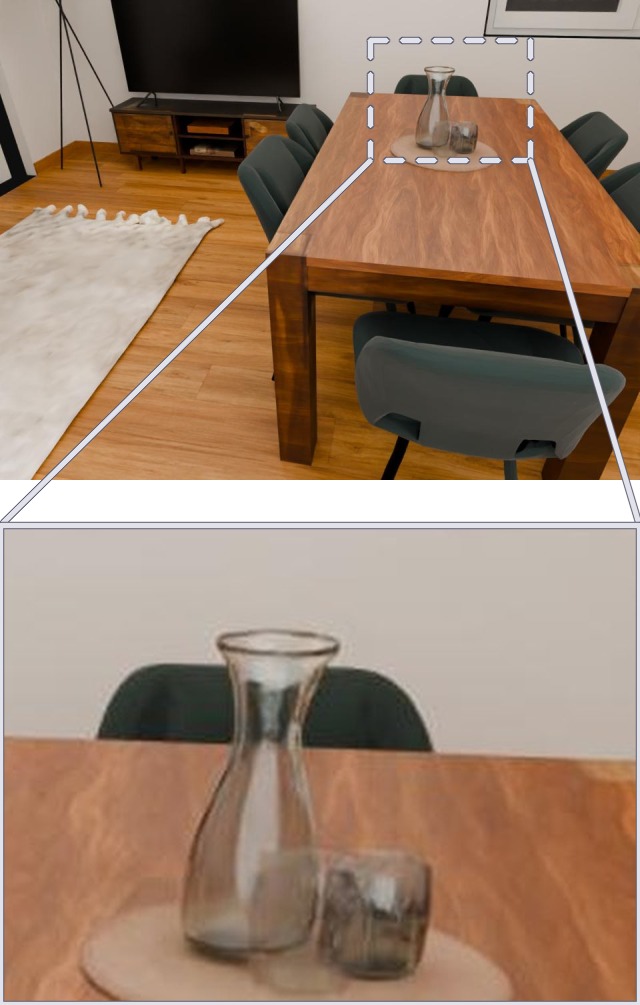} \\[4pt]
\includegraphics[width=\zw]{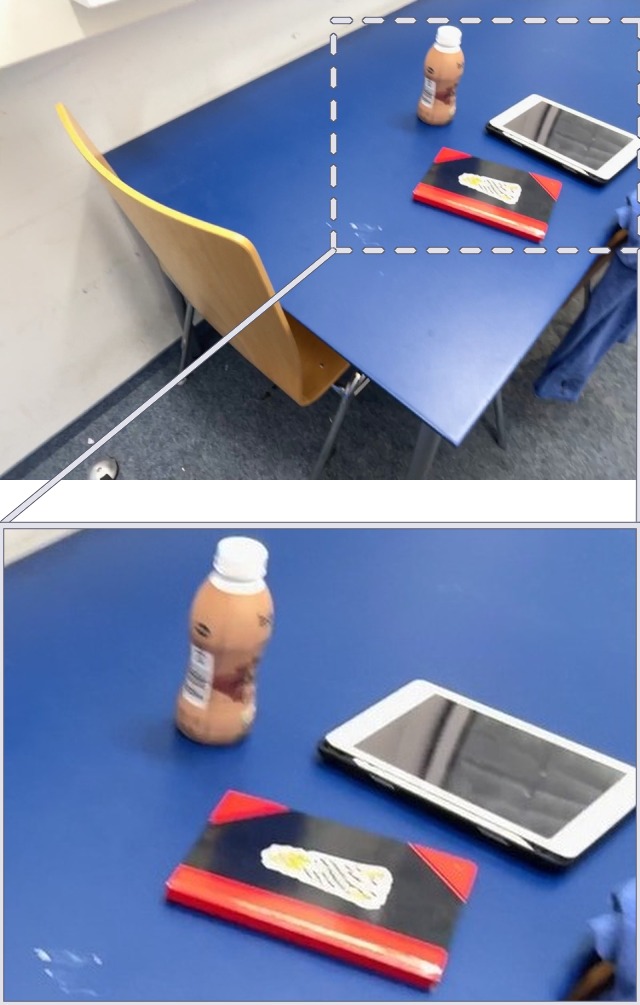} &
\includegraphics[width=\zw]{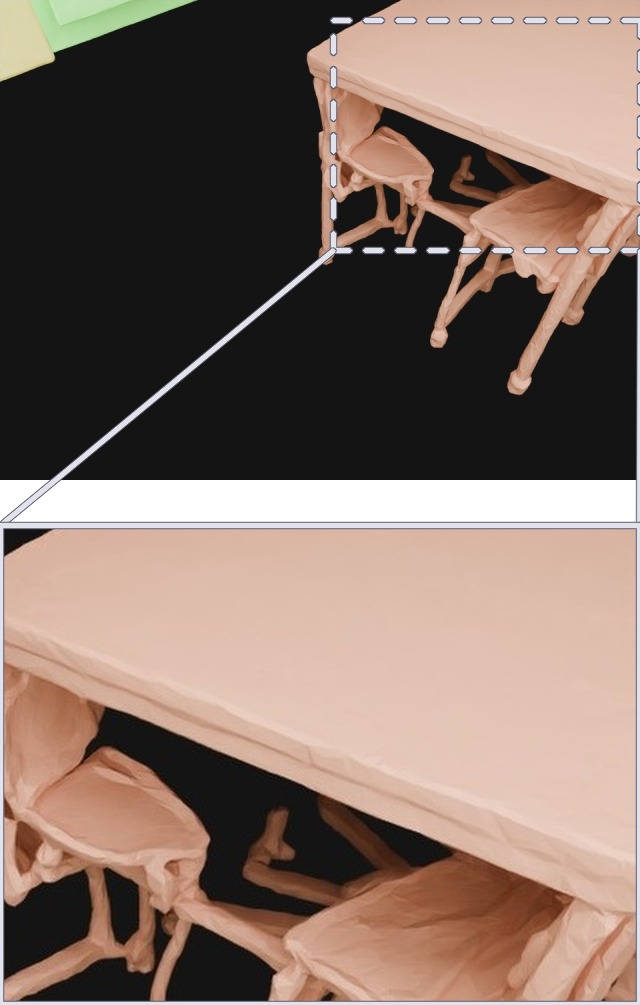} &
\includegraphics[width=\zw]{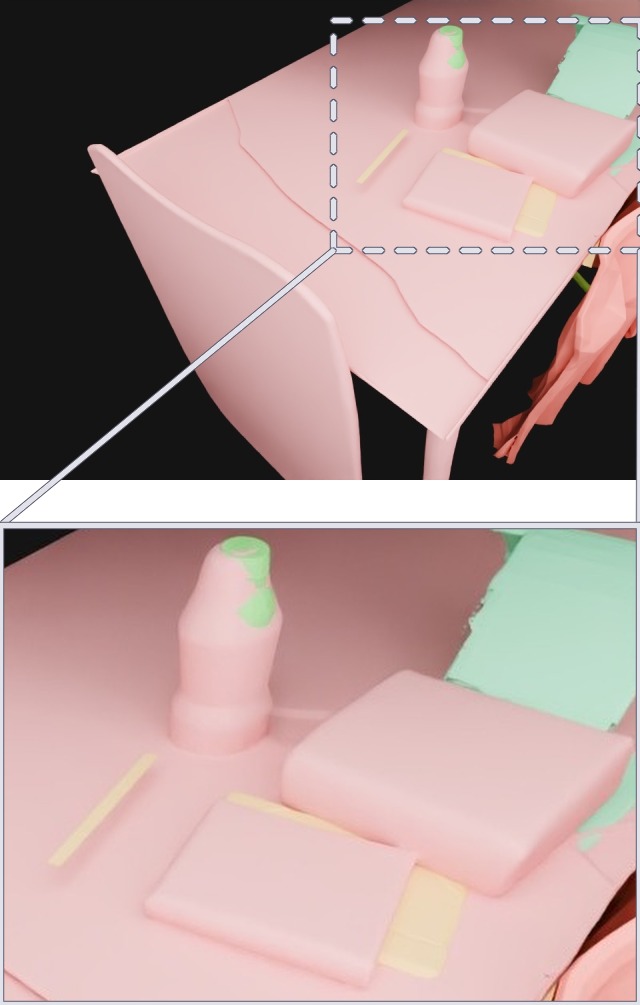} &
\includegraphics[width=\zw]{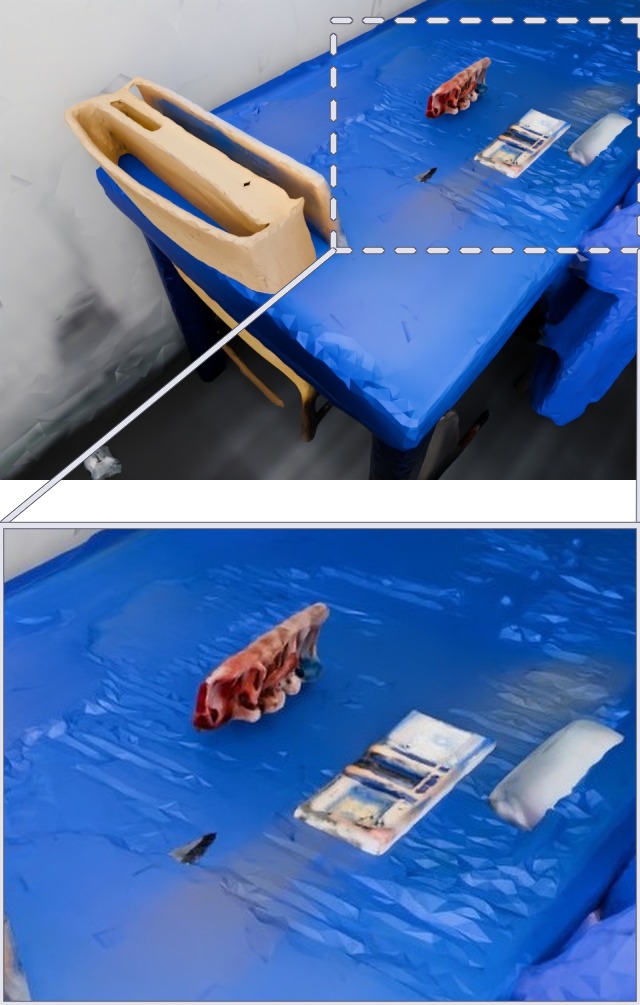} &
\includegraphics[width=\zw]{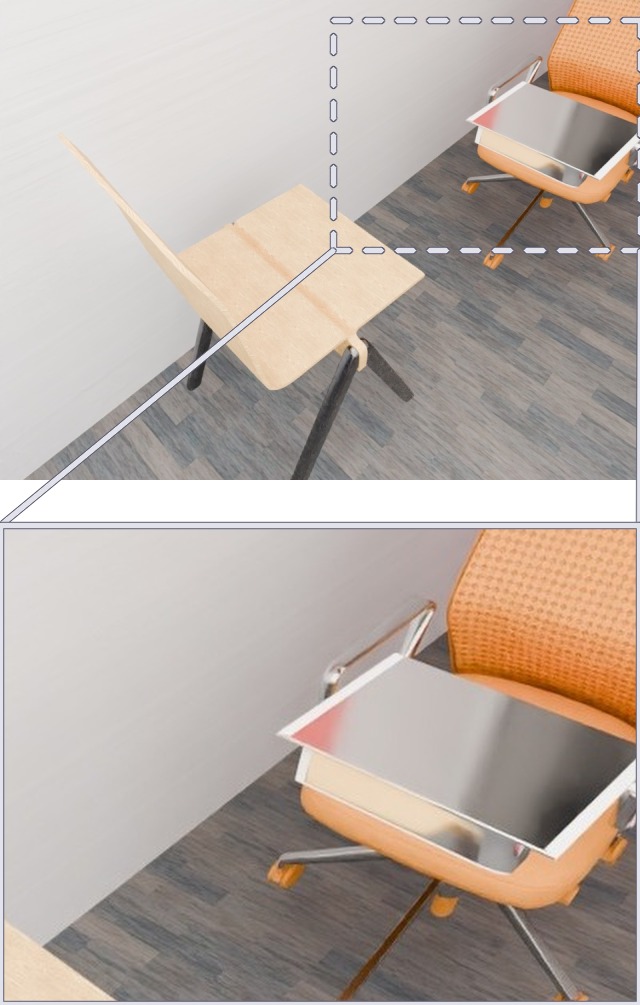} &
\includegraphics[width=\zw]{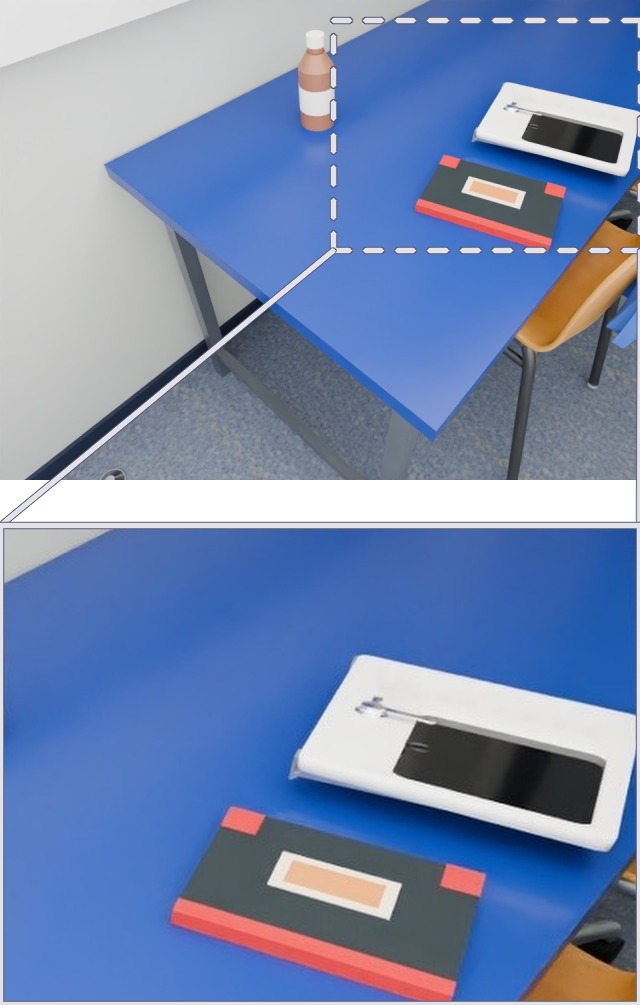} &
\includegraphics[width=\zw]{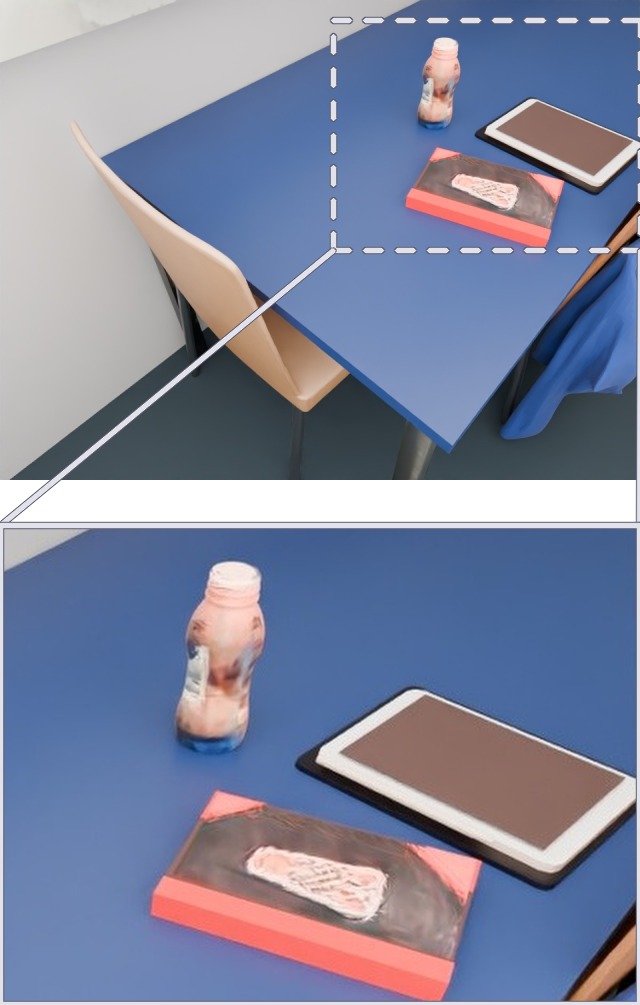} \\[4pt]
\includegraphics[width=\zw]{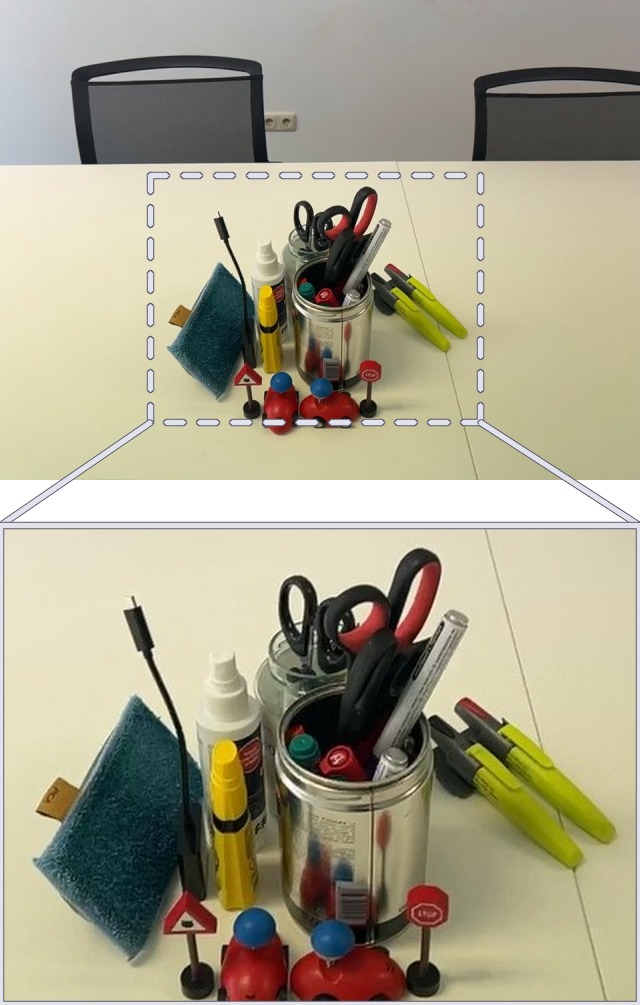} &
\includegraphics[width=\zw]{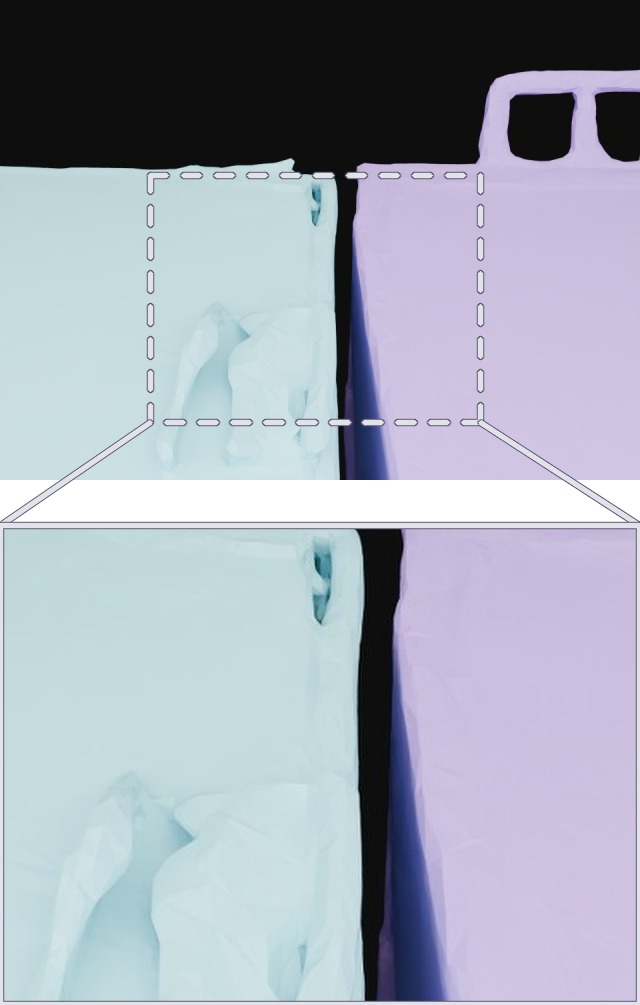} &
\includegraphics[width=\zw]{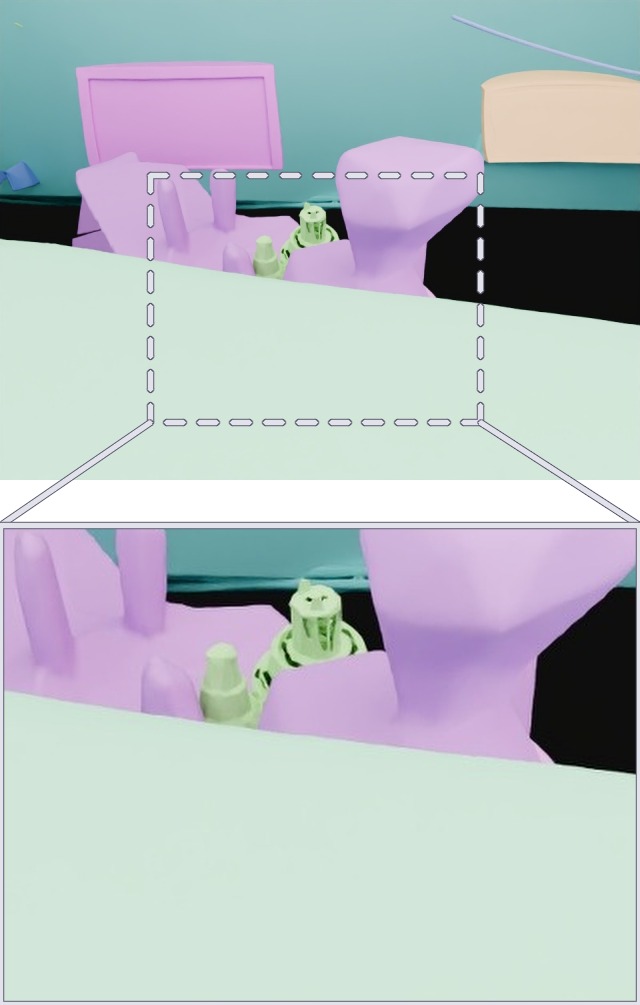} &
\includegraphics[width=\zw]{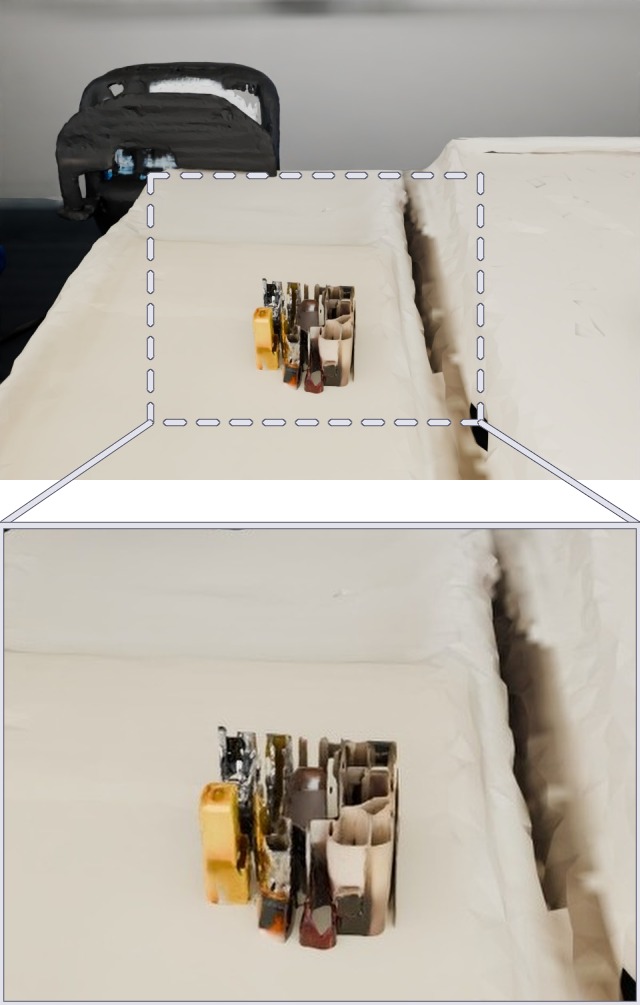} &
\includegraphics[width=\zw]{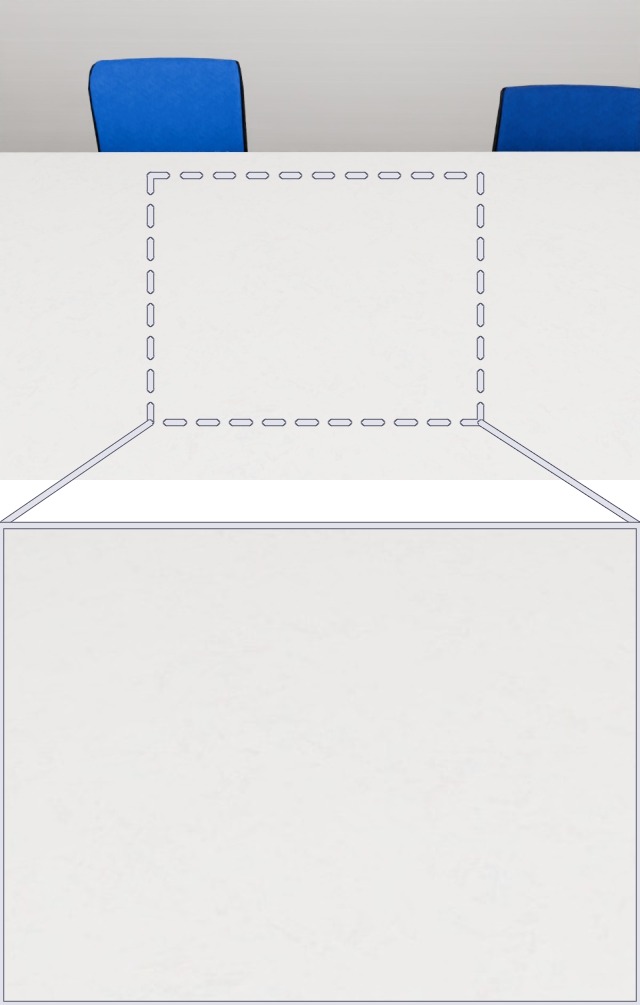} &
\includegraphics[width=\zw]{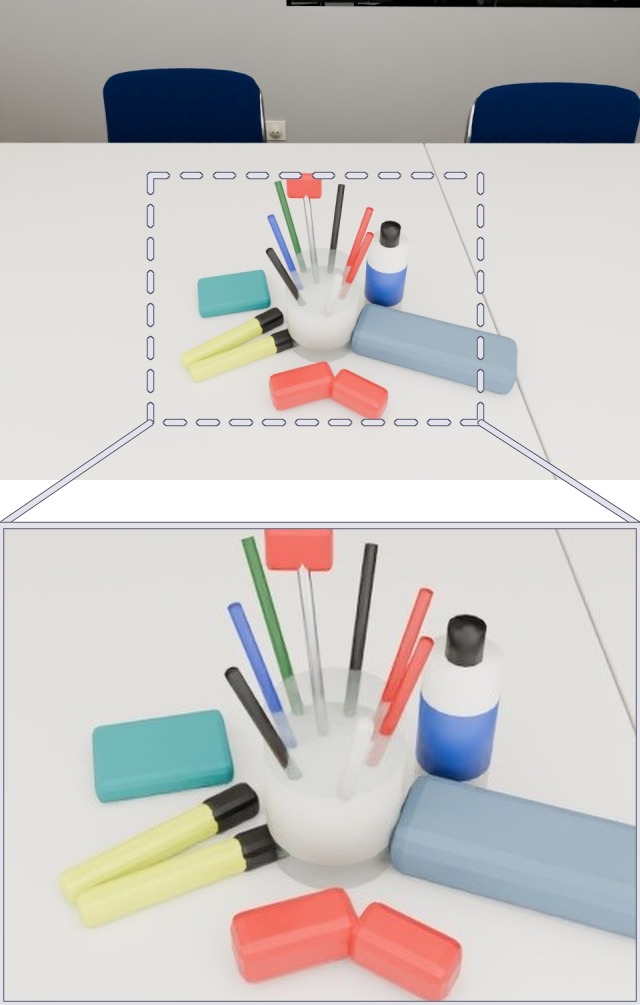} &
\includegraphics[width=\zw]{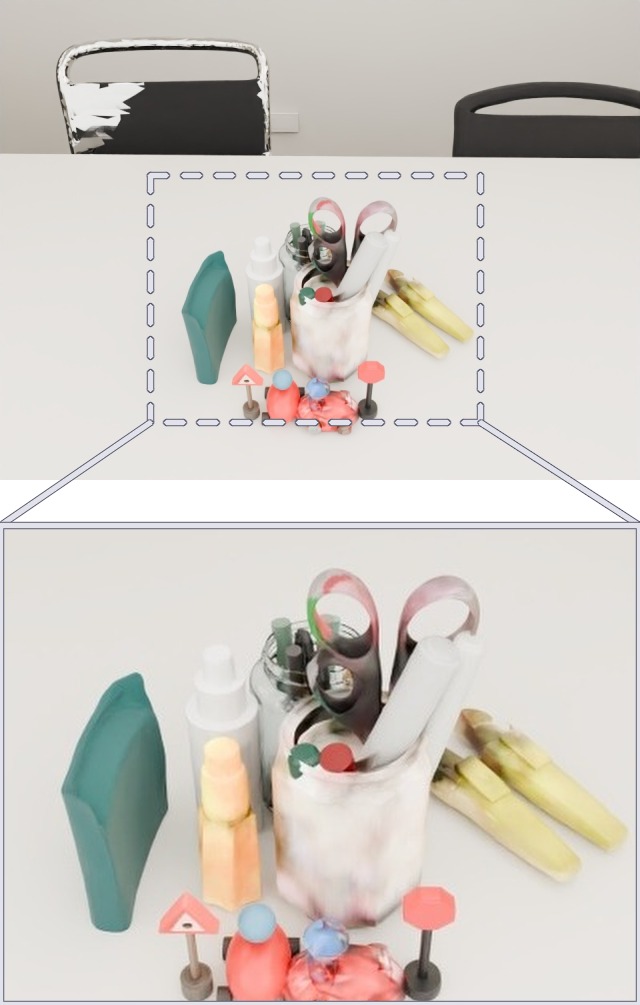} \\[4pt]
\includegraphics[width=\zw]{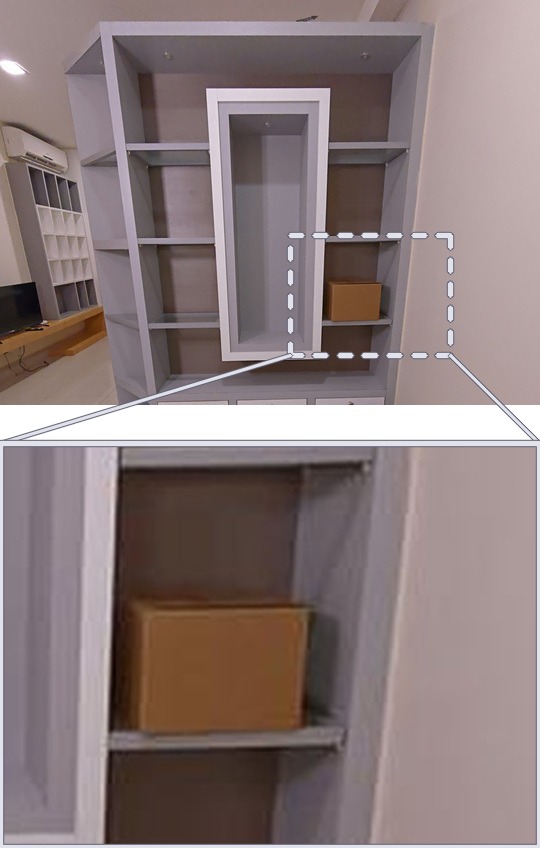} &
\includegraphics[width=\zw]{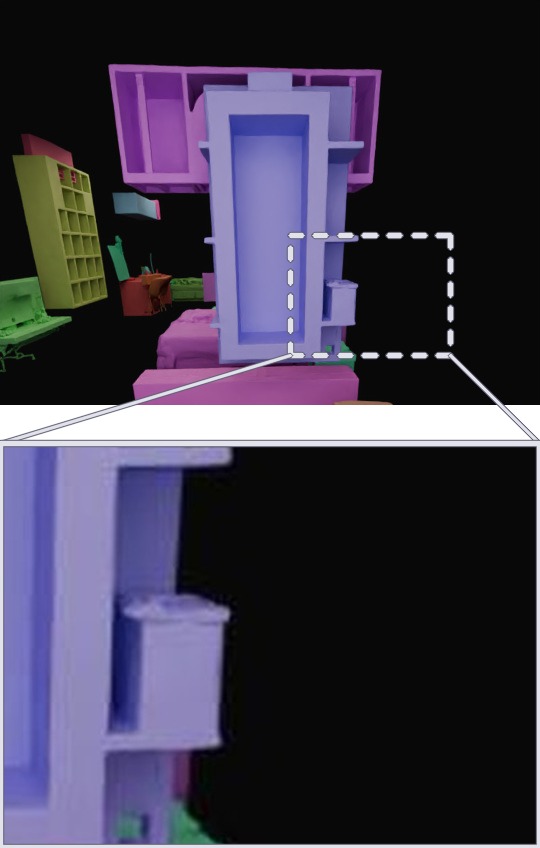} &
\includegraphics[width=\zw]{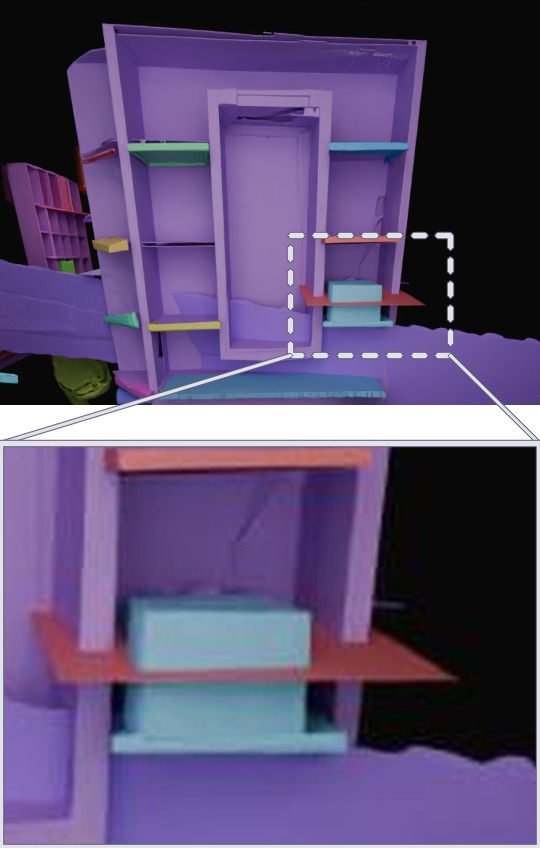} &
\includegraphics[width=\zw]{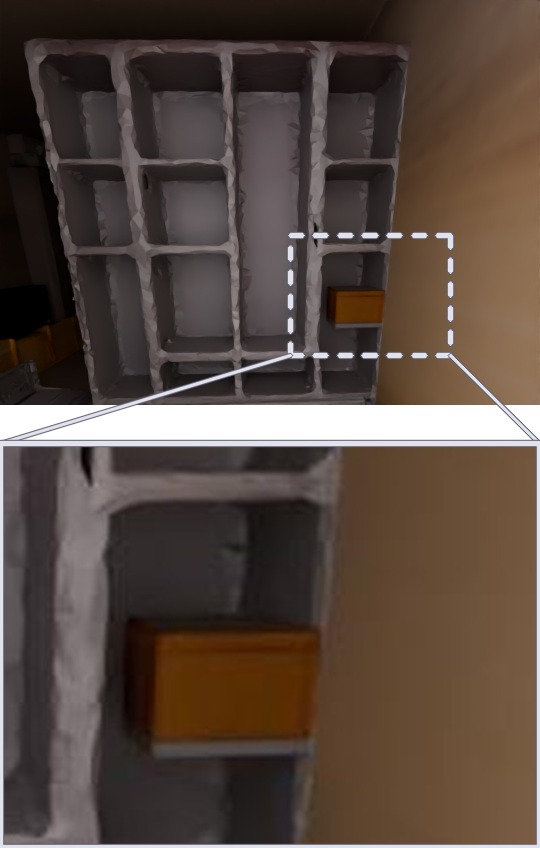} &
\includegraphics[width=\zw]{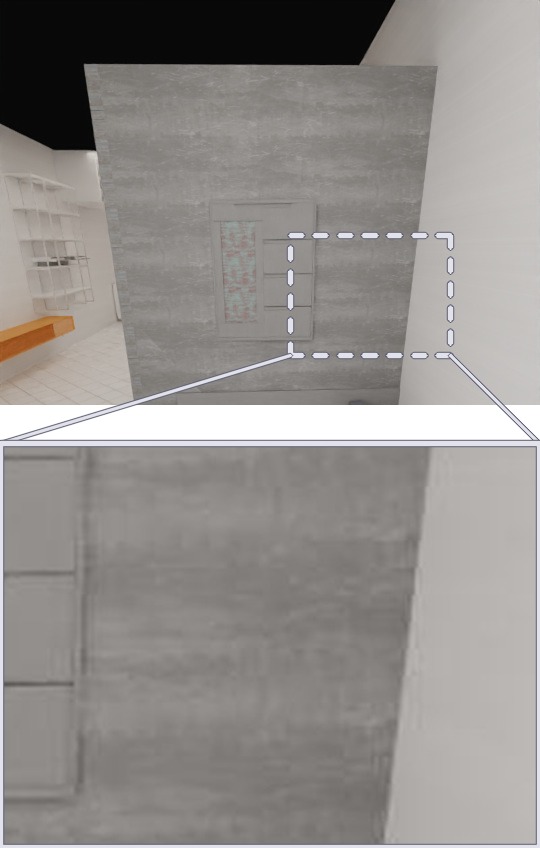} &
\includegraphics[width=\zw]{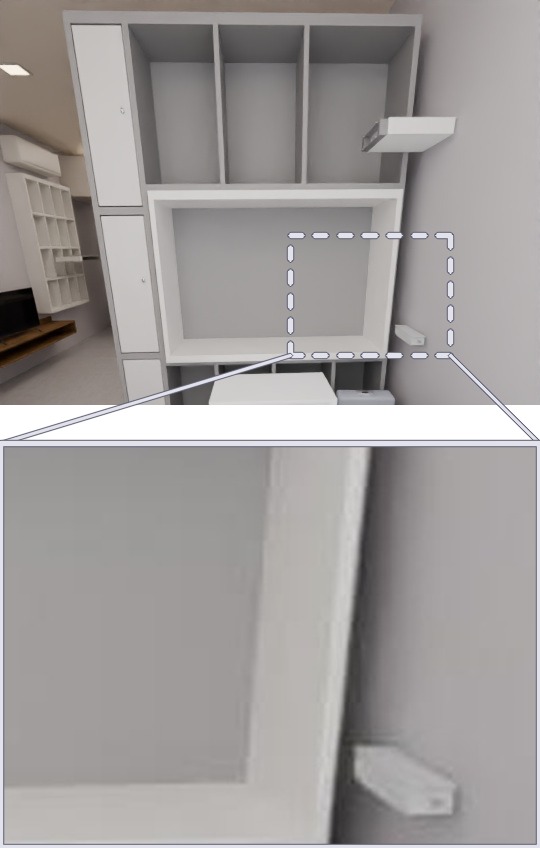} &
\includegraphics[width=\zw]{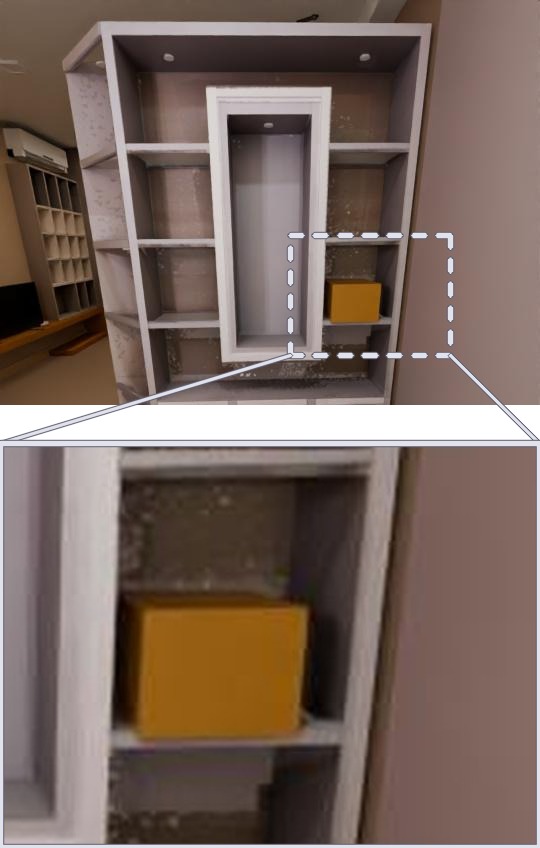} \\[4pt]
\includegraphics[width=\zw]{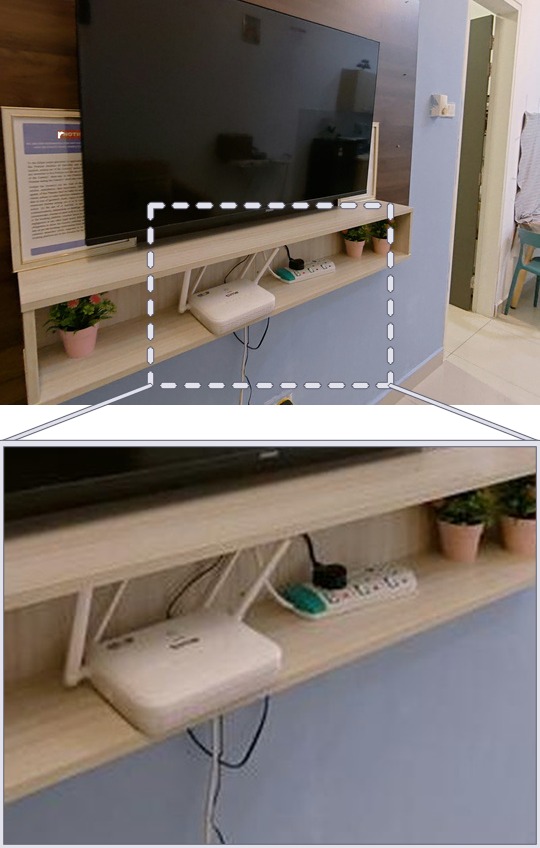} &
\includegraphics[width=\zw]{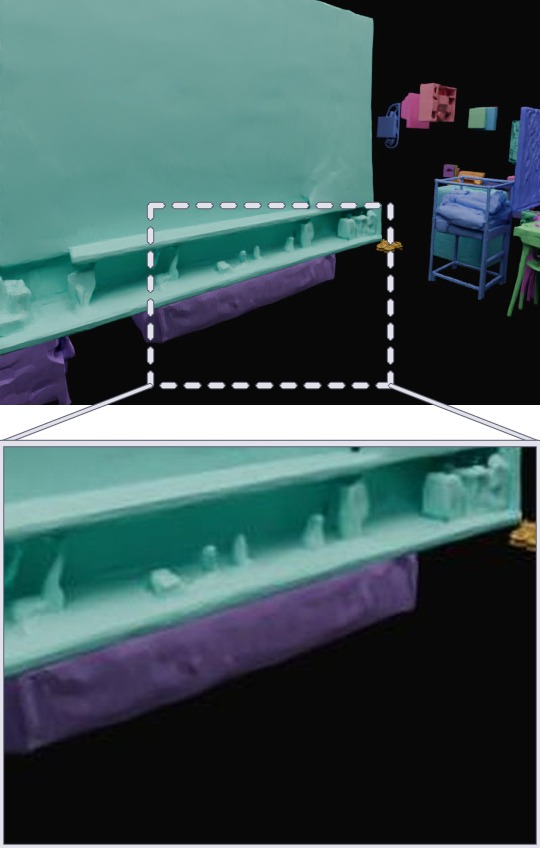} &
\includegraphics[width=\zw]{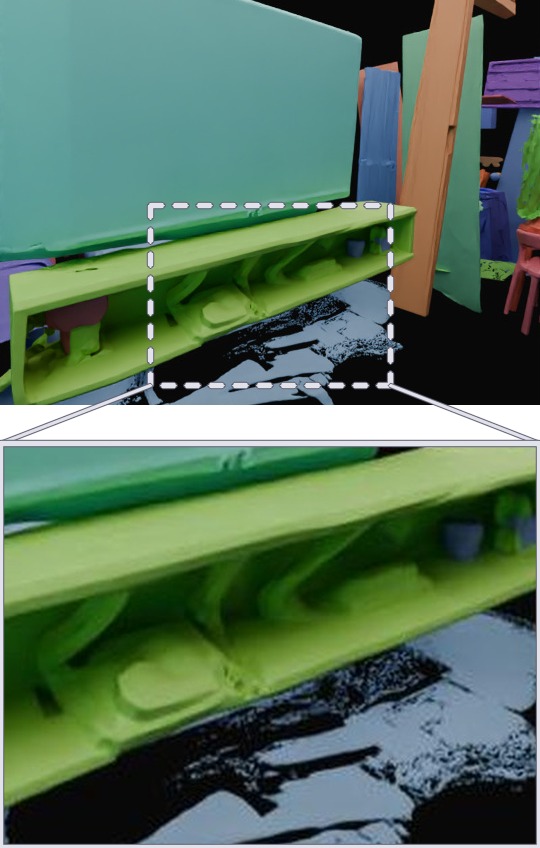} &
\includegraphics[width=\zw]{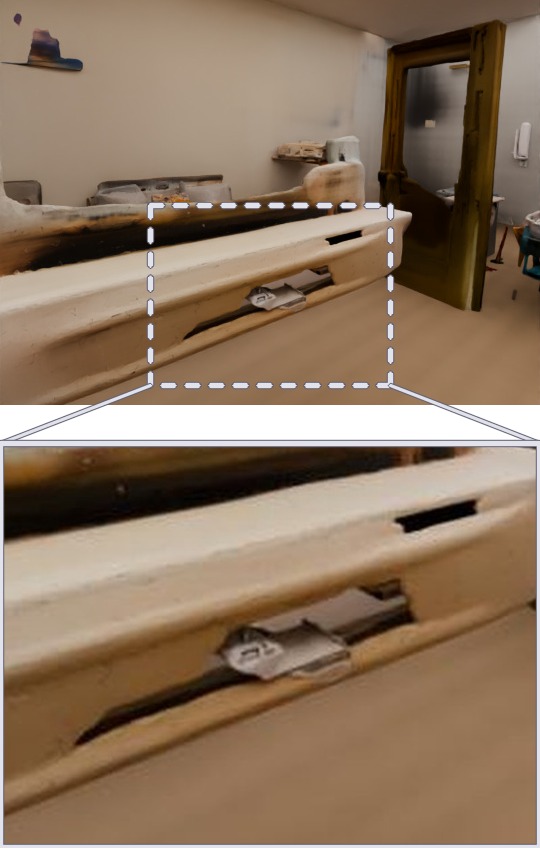} &
\includegraphics[width=\zw]{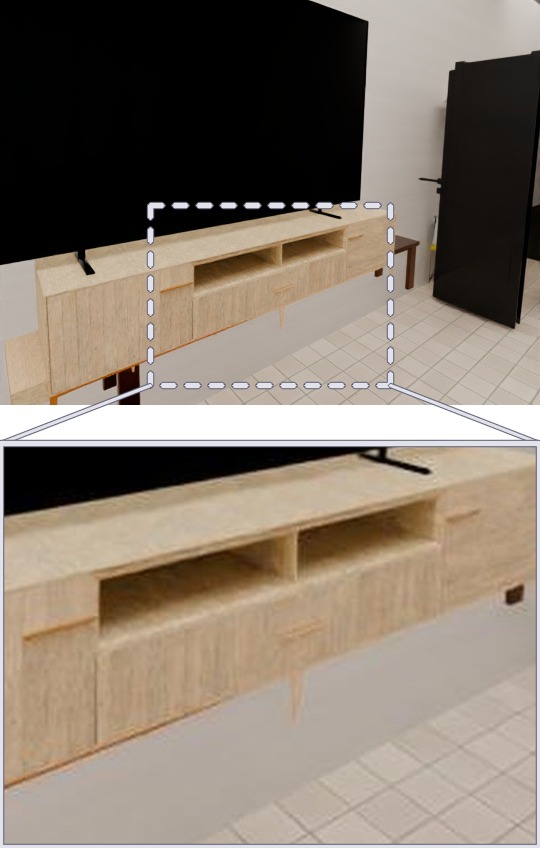} &
\includegraphics[width=\zw]{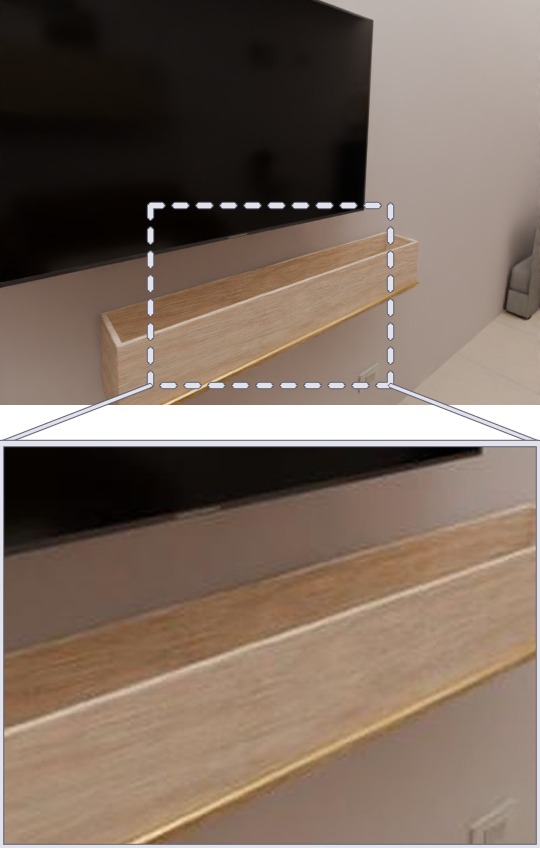} &
\includegraphics[width=\zw]{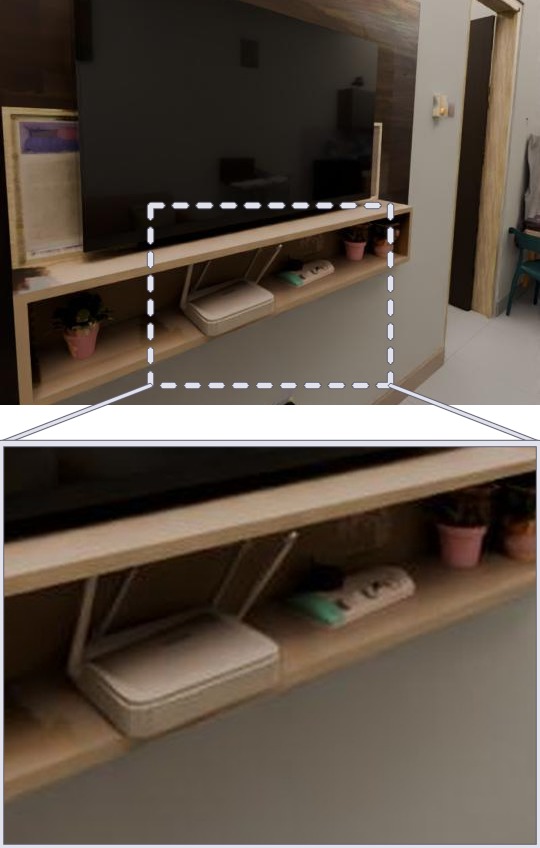} \\
\end{tabular}
\endgroup
\caption{Small-object close-ups from the main-paper comparison scenes. For each scene, the full image is shown with the cropped region marked by a dashed light-purple box, and the enlarged crop is shown below it, linked to the box by two lines; all methods are cropped at the same image location. The first three rows are ScanNet++ scenes: a carafe and a glass on a table; a bottle, a tablet, and a notebook on a desk; pens, scissors, a sponge, and small toys on a table. The last two rows are KReal scenes: a box on a shelf; a router, a power strip, and small plants on a shelf. Rendering materials differ across methods and should not be read as geometry differences.}
\label{fig:supp:small_zoom}
\end{figure*}

\paragraph{Small-object close-ups.}
Figure~\ref{fig:supp:small_zoom} compares small-object reconstructions
in five scenes from the main-paper comparison. Each column shows one
method, with the crop location marked in the full image and enlarged
below. All methods use the same crop region. The ScanNet++ examples show
a carafe and a glass on a dining table, a bottle, a tablet, and a notebook
on a desk, and pens, scissors, a sponge, and small toys on a table. The
KReal examples show a cardboard box on a shelf, and a router, a power
strip, and small plants on a TV shelf.
In these examples, \method{} reconstructs the items as separate objects
with recognizable shapes. Baselines often omit them, merge them with
nearby furniture, or represent them with coarse geometry. These examples
illustrate the small-object recovery differences reported in
Table~\ref{tab:supp:iou_small}. They were selected for visualization and
do not constitute a statistical sample. The examples show differences in object recovery, geometry, placement,
and appearance. In these selected views, \method{} also reproduces
colors and materials that more closely resemble the captured images.

\section{\texorpdfstring{\new{Remaining Failure Modes}}{Remaining Failure Modes}}
\label{supp:failures}
\begin{figure*}[p]
  \centering
  \setlength{\tabcolsep}{1.5pt}
  \renewcommand{\arraystretch}{1}
  \footnotesize
  \newcommand{\fcol}[1]{\includegraphics[width=0.243\textwidth]{figures/supp_failures/#1.jpg}}
  \begin{tabular}{@{}cccc@{}}
    \textbf{Photo, object boxed} & \textbf{Our reconstruction} & \textbf{Photo, object boxed} & \textbf{Our reconstruction} \\[2pt]
    \fcol{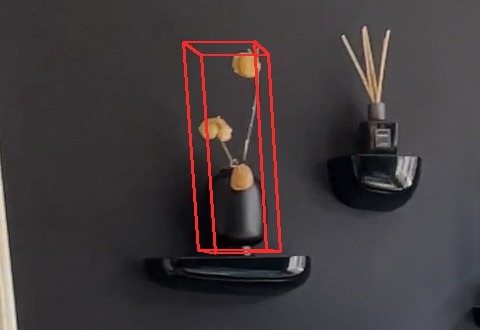} & \fcol{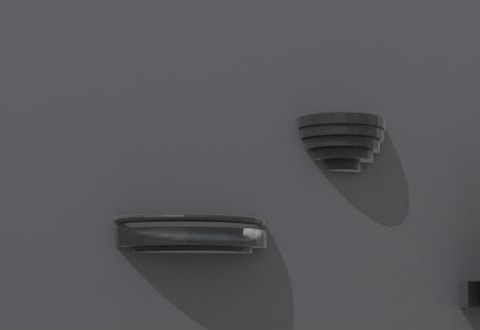} & \fcol{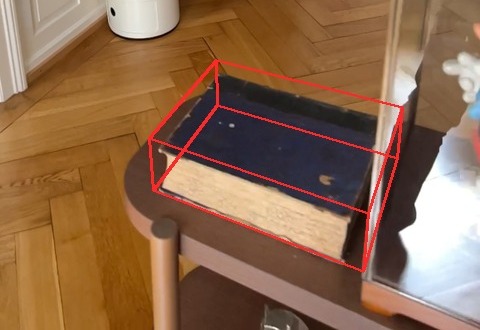} & \fcol{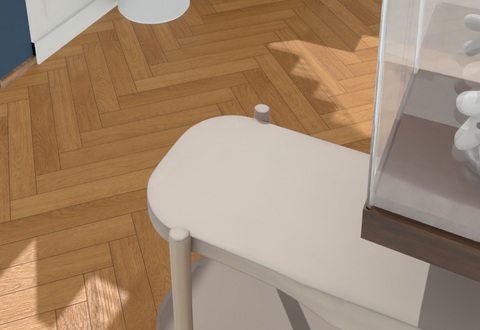} \\
    \multicolumn{2}{c}{\textbf{(a)} Missed small object} & \multicolumn{2}{c}{\textbf{(b)} Missed small object} \\[4pt]
    \fcol{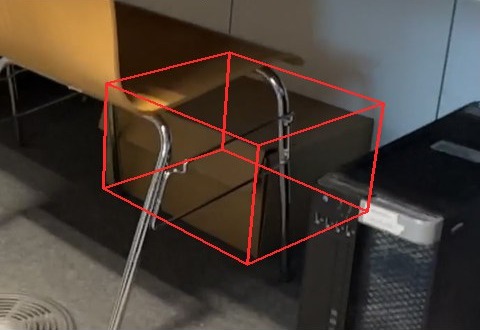} & \fcol{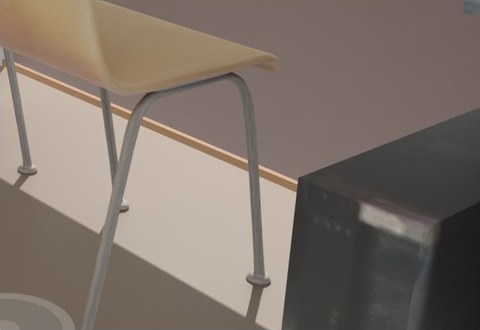} & \fcol{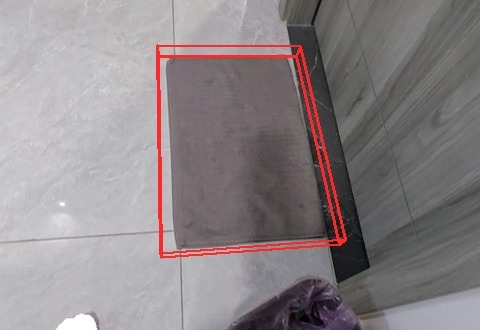} & \fcol{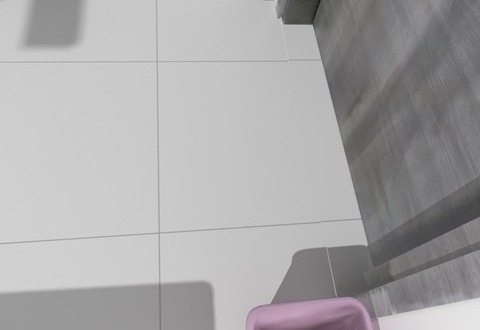} \\
    \multicolumn{2}{c}{\textbf{(c)} Missed occluded object} & \multicolumn{2}{c}{\textbf{(d)} Missed flat object} \\[4pt]
    \fcol{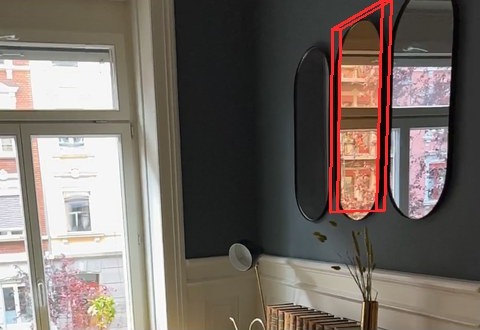} & \fcol{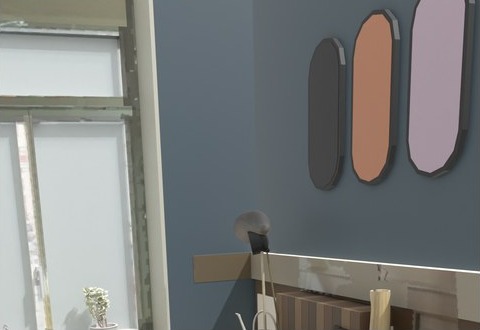} & \fcol{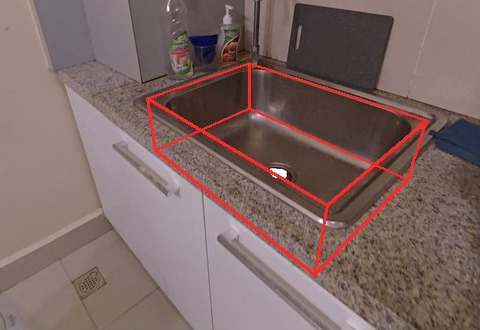} & \fcol{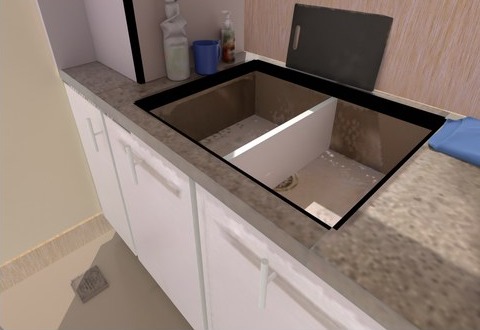} \\
    \multicolumn{2}{c}{\textbf{(e)} Reflective surface} & \multicolumn{2}{c}{\textbf{(f)} Reflective surface} \\[4pt]
    \fcol{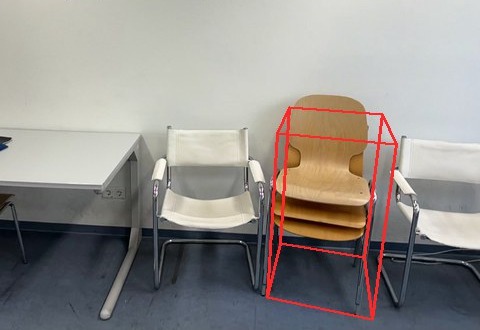} & \fcol{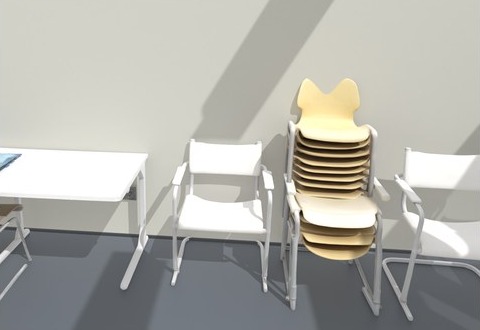} & \fcol{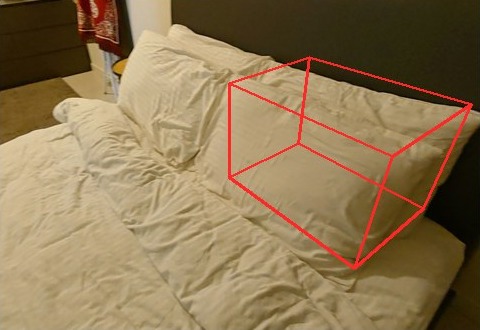} & \fcol{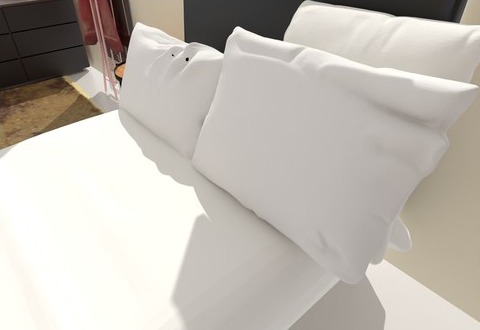} \\
    \multicolumn{2}{c}{\textbf{(g)} Duplicated instances} & \multicolumn{2}{c}{\textbf{(h)} Duplicated instances} \\[4pt]
    \fcol{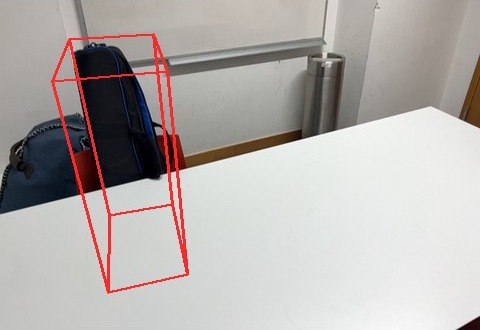} & \fcol{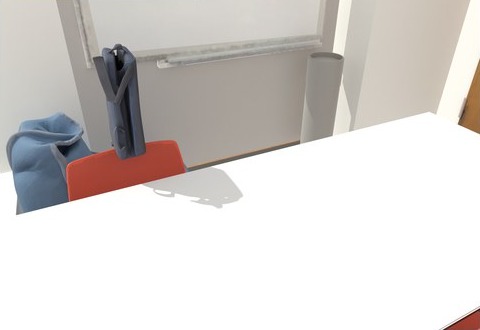} & \fcol{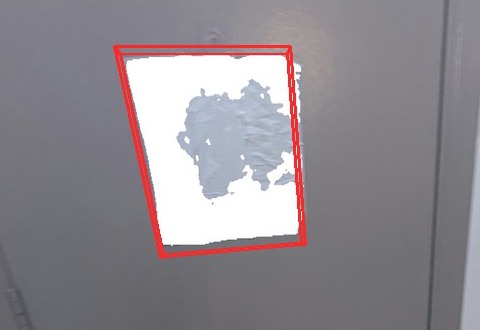} & \fcol{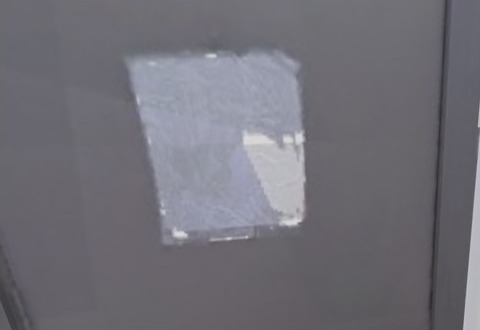} \\
    \multicolumn{2}{c}{\textbf{(i)} Generated mesh, wrong shape} & \multicolumn{2}{c}{\textbf{(j)} Generated mesh, smeared} \\[4pt]
    \fcol{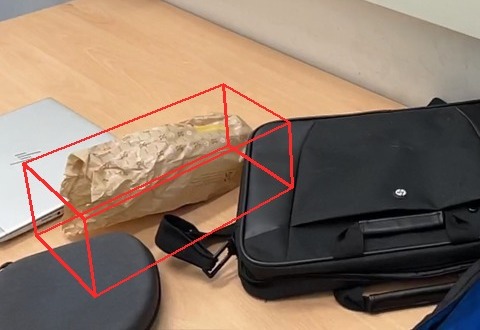} & \fcol{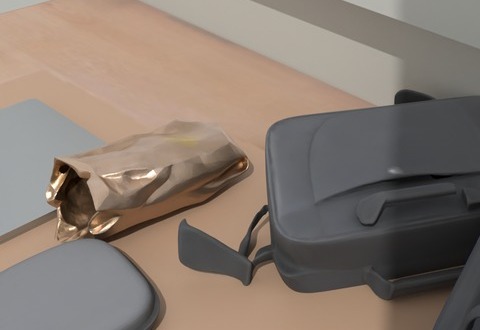} & \fcol{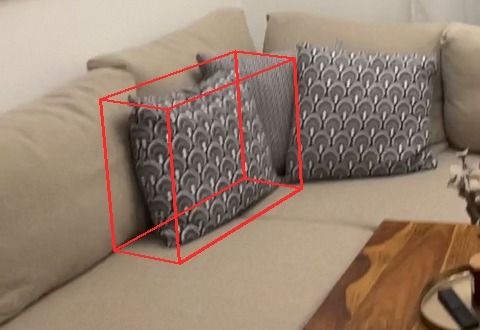} & \fcol{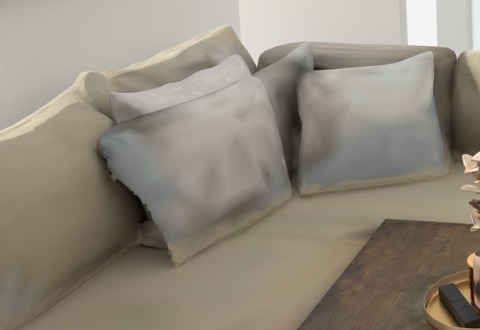} \\
    \multicolumn{2}{c}{\textbf{(k)} Wrong material, metallic} & \multicolumn{2}{c}{\textbf{(l)} Wrong material, pattern lost}
  \end{tabular}
  \caption{Failure cases of the final pipeline outputs on ScanNet++ and KReal. Each pair shows a captured frame with the annotated object boxed (left) and our reconstruction from the same camera pose (right). Renders use the evaluation alignment, so small offsets to the photo are possible.}
  \label{fig:supp:failures}
\end{figure*}

\new{Small or occluded objects can still lack usable observations or masks. Reflective,
transparent, and thin surfaces can produce unreliable Gaussian geometry, and closer
renderings may magnify these artifacts. Repeated instances can be merged or duplicated
during association. Generative priors may complete unseen surfaces plausibly while
missing parts or distorting proportions; procedural construction may simplify fine
geometry. These cases limit both inventory completeness and the fidelity of individual
editable assets.}
Figure~\ref{fig:supp:failures} shows examples of these cases from final scene reconstructions.

\clearpage

\clearpage

\clearpage

\clearpage
\begin{figure*}[p]
\centering
\includegraphics[width=\textwidth]{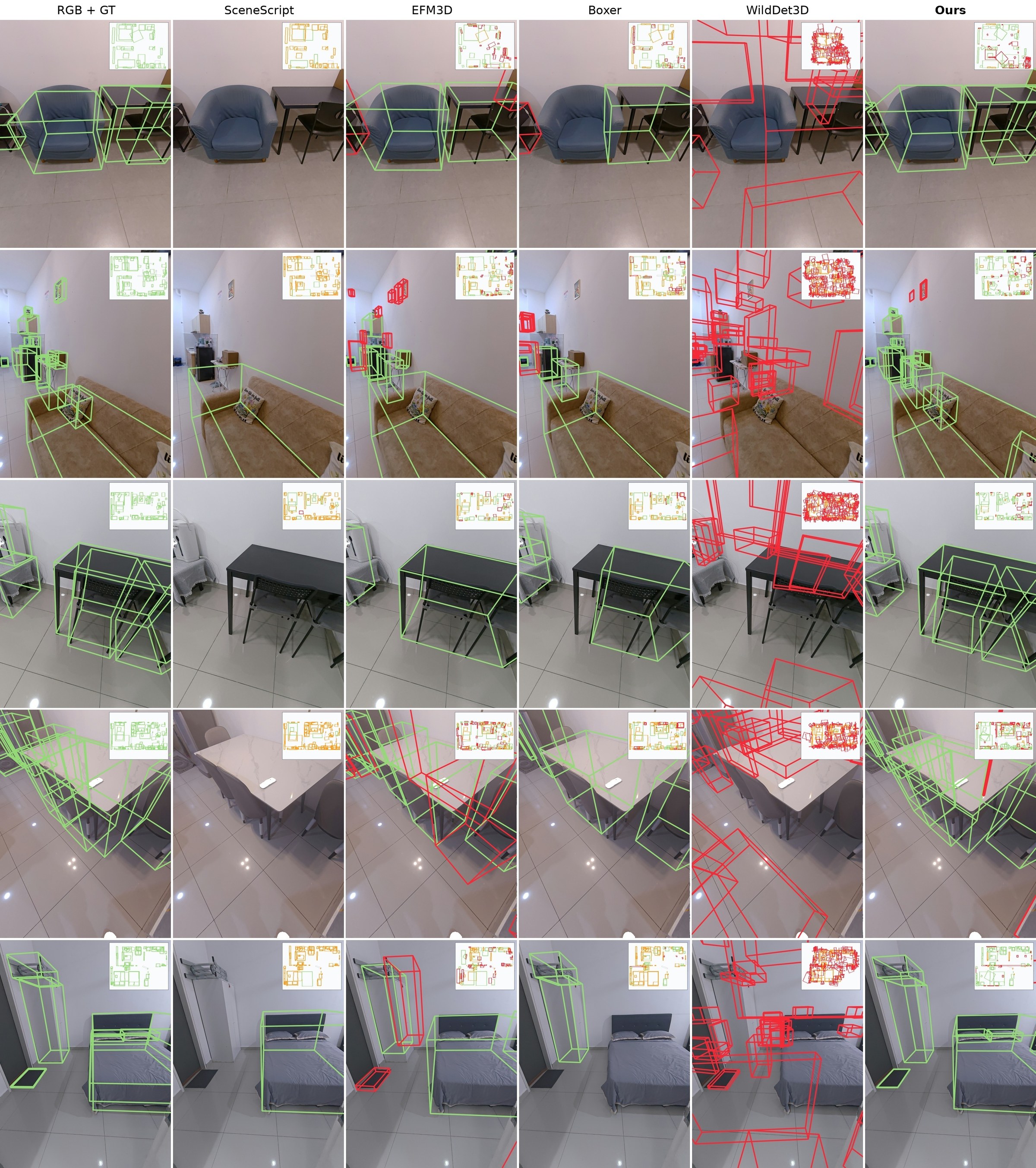}
\caption{Visualization of 3D bounding boxes on KReal captured frames. From left to right: reference boxes, SceneScript, EFM3D, Boxer, WildDet3D, and \method{}; each row shows one frame. Boxes are projected into the captured image and filtered by depth visibility. Green boxes match a reference object (3D IoU $\geq 0.25$), red boxes are unmatched predictions. The inset shows the top-down view of the whole scene (orange: missed reference objects).}
\label{fig:supp:box_vis}
\end{figure*}

\clearpage

\clearpage

\clearpage

\end{document}